\documentclass[10pt,letterpaper]{article}
\usepackage[letterpaper,textwidth=6.36in,textheight=9in,centering,footskip=30pt]{geometry}
\usepackage{times}
\usepackage[authoryear,round]{natbib}
\setcitestyle{authoryear,round,citesep={;},aysep={,},yysep={;}}
\usepackage{amsmath,amssymb,mathtools}
\usepackage{booktabs,array,graphicx,placeins,longtable}
\usepackage{algorithm,algorithmic}
\usepackage{microtype}
\usepackage{url,xcolor}
\usepackage[hidelinks,bookmarksnumbered]{hyperref}
\hypersetup{pdftitle={TREFIN: Interpretable Financial Forecasting through Typed State Dynamics},pdfauthor={Hongwei Ma, Junbin Gao}}
\makeatletter
\renewcommand{\section}{\@startsection{section}{1}{0pt}{-2.2ex plus -.4ex minus -.2ex}{1.0ex plus .2ex}{\large\bfseries\raggedright}}
\renewcommand{\subsection}{\@startsection{subsection}{2}{0pt}{-1.6ex plus -.3ex minus -.2ex}{.65ex plus .1ex}{\normalsize\bfseries\raggedright}}
\renewcommand{\subsubsection}{\@startsection{subsubsection}{3}{0pt}{-1.4ex plus -.2ex minus -.2ex}{.55ex plus .1ex}{\normalsize\itshape\raggedright}}
\renewcommand{\paragraph}{\@startsection{paragraph}{4}{0pt}{1.0ex plus .2ex minus .2ex}{-.65em}{\normalfont\normalsize\bfseries}}
\renewcommand{\maketitle}{%
  \begingroup\centering
  {\fontsize{20}{23}\selectfont\bfseries \@title\par}
  \vspace{7pt}
  {\large\@author\par}
  \endgroup\vspace{6pt}}
\makeatother
\renewenvironment{abstract}{\par\centerline{\bfseries Abstract}\vspace{1pt}\begin{list}{}{\setlength\leftmargin{1.5em}\setlength\rightmargin{1.5em}\setlength\topsep{0pt}}\item\relax}{\end{list}\par}
\newcommand{\fcnum}[1]{{\fontsize{9}{10}\selectfont\ensuremath{#1}}}

\newtheorem{theorem}{Theorem}
\newtheorem{lemma}{Lemma}
\title{TREFIN: Interpretable Financial Forecasting\\through Typed State Dynamics}
\author{Hongwei Ma\qquad Junbin Gao\\[3pt]
  {\normalsize The University of Sydney}\\[-1pt]
  {\small\texttt{\href{mailto:hongwei.ma@sydney.edu.au}{hongwei.ma@sydney.edu.au}}}}
\date{}

\begin{document}
\maketitle
\begin{abstract}
An interpretable financial forecast should expose the measurable state on which it depends. We introduce TREFIN (Typed Relational Evolution for Financial Forecasting), a probabilistic framework that links asset concepts, residual dependence, and market conditions through an observed-factor measurement procedure. Concepts and a signed residual graph evolve jointly, with distinct propagation rules for directional and risk-like quantities. Future measurements supervise the predicted states, which provide the sole information interface to an asymmetric, heavy-tailed return decoder. A system-level theorem establishes invariant state domains, distributional validity, finite-horizon error propagation, and a conditional downside-scale response. Explicit five-step bounds quantify local state and distributional sensitivity under stated perturbation and transition-defect budgets. On the 32-asset FinMultiTime panel, learned concept trajectories reduce aggregate mean absolute error relative to persistence in all 15 fold--lead comparisons. Return-score differences depend on the benchmark and period under matched validation-only mean calibration. Carrying the initial graph forward gives more accurate forecasts of the measured graph than the learned updates.
\end{abstract}

\section{Introduction}
\label{sec:introduction}

Two financial forecasts can predict similar expected returns and imply very different risks. One may reflect persistent price movement in a liquid market; another may arise during elevated downside variation and unusually strong dependence among assets. A point prediction alone does not distinguish these conditions. As \citet{cont2001stylized} documents, heavy tails, clustered volatility, and heterogeneous dependence are central features of financial returns. Weak directional predictability can coexist with persistent variation in risk. The efficient-market perspective of \citet{fama1970efficient} likewise makes predictability conditional on available information and the model of expected returns. A useful forecasting representation should therefore distinguish return direction, risk magnitude, and dependence, rather than compress them into an undifferentiated hidden vector.

Expressive learning is valuable for this problem. \citet{gu2020empirical} demonstrate gains from nonlinear predictor interactions, and \citet{kelly2024complexity} show that appropriately regularized complexity can improve return prediction. Economic structure need not oppose flexibility: \citet{chen2024deepasset} combine neural learning with asset-pricing restrictions. Recent forecasting models improve temporal and cross-variable representations, including patching in \citet{nie2023patchtst}, variate-centered attention in \citet{liu2024itransformer}, and market-guided stock modeling in \citet{li2024master}. The remaining question is not whether context or dependence matters. It is whether the state that produces a forecast has operational financial meanings, whether its predicted evolution can be checked, and whether its designated risk effects follow those meanings.

Concept bottleneck models introduced by \citet{koh2020cbm} offer a natural starting point by routing predictions through human-understandable variables. However, financial concepts are continuous, dependent estimates rather than error-free semantic labels. The leakage analysis of \citet{havasi2022leakage} further shows that soft concepts may transmit information beyond their intended meanings. Calling a coordinate volatility is not sufficient: its measurement, transformations, and role in the output must be specified. A future concept trajectory should also be evaluated against subsequent measurements, not justified solely by accurate return predictions.

\noindent\textbf{A financially typed predictive state.} Our hypothesis is that \emph{measurable financial quantities can retain useful short-horizon predictive information while supporting learned state evolution and distributional responses that remain testable}. Here a state is the model's interface to available history; a type specifies a coordinate's interpretation and admissible treatment. Negative dependence may reverse a directional signal, but should not turn a volatility magnitude into negative risk. This distinction motivates different relational operators for directional and risk-like coordinates. It restricts the information route while preserving nonlinear learning within it, without assuming that the chosen state contains all predictive information.

TREFIN implements this principle through a common observed-factor construction. Estimated factor exposures enter asset concepts, factor residuals define a signed dependence graph, and aggregate residual dependence helps characterize market conditions. The concept and graph states then evolve together. Future measurements supervise their trajectory, and an asymmetric return decoder uses only this interface. Selected risk coordinates enter downside scale through an explicitly positive channel. Consequently, the quantities used for prediction are also the quantities whose evolution and designated output effects can be inspected. Interpretation is attached to the computational mechanism, following the architectural perspective of \citet{rudin2019stop}, rather than inferred from a separate explanation model.

\begin{figure}[!t]
\centering
\includegraphics[width=\linewidth]{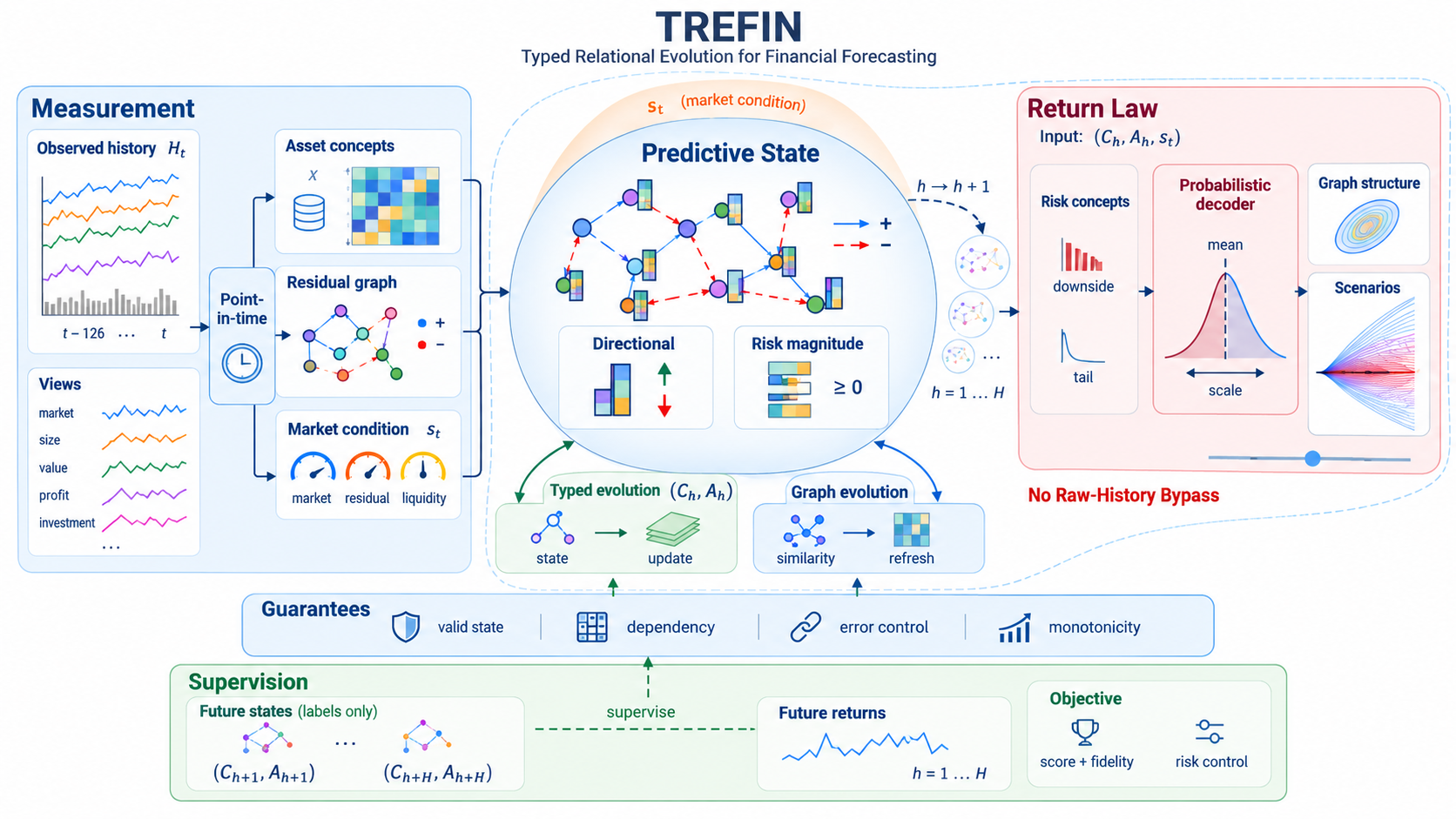}
\caption{TREFIN overview. At origin $t$, available history $\mathcal H_t$ yields an $N$-asset, $K$-concept state $\mathbf C_0$, signed residual graph $\mathbf A_0$, and market vector $\mathbf s_t$. Evolved states $(\mathbf C_h,\mathbf A_h)$ at lead $h\leq H$ feed the return law; $H$ is the prediction horizon and hats are suppressed in the schematic. Future measurements enter training losses only. Non-neural measurement remains subject to train-fitted preprocessing. Signed edges denote associations, and risk typing concerns propagation, not positivity of standardized coordinates. Risk masking constrains designated scale/dependence channels; the mean can use the full state.}
\label{fig:overview}
\end{figure}

Figure~\ref{fig:overview} summarizes this shared measurement--evolution--prediction route and its training supervision.

In the three FinMultiTime folds, learned concept trajectories improve aggregate concept MAE over persistence at every evaluated lead. The matched return comparisons quantify benchmark- and period-specific differences under validation-only mean calibration. Structural ablations evaluate the explicit graph pathway, typed propagation, state supervision, and graph updates. The system-level analysis establishes admissible states, valid return laws, and the designated conditional downside-scale response. Its numerical certificate quantifies local state and return-law sensitivity under explicit perturbation and transition-defect budgets.

\section{Related work}
\label{sec:related-summary}

Financial measurements provide anchors for interpretation: \citet{famaFrench2015} describe common-factor exposures, \citet{amihud2002} measures illiquidity, and \citet{barndorff2010semivariance} distinguishes downside variation. The factor-plus-residual perspective of \citet{fan2013poet} motivates separating systematic exposure from remaining dependence. These measurements do not themselves specify a learned forecast of their future evolution. Conversely, forecasting advances such as TimeXer by \citet{wang2024timexer}, TimeMixer++ by \citet{wang2025timemixerpp}, and Timer-XL by \citet{liu2025timerxl} do not require their internal coordinates to follow registered financial measurements. Concept bottlenecks and embeddings, studied by \citet{koh2020cbm} and \citet{zarlenga2022cem}, make semantics part of prediction, while \citet{rasul2021timegrad} and \citet{solano2026tedm} develop expressive probabilistic forecasting. TREFIN connects these concerns through a measured, supervised state trajectory with type-specific propagation and constrained risk responses. Appendix~\ref{sec:related-work} develops the full comparison across financial modeling, forecasting, concept-based interpretation, and residual graphs.

\section{Methodology}
\label{sec:main-method}

\subsection{Forecasting through measured financial states}

Let $N$ be the number of assets, $K$ the number of concepts per asset, and $H$ the forecast horizon. The forecast origin $t$ is the last observation available for prediction. Asset indices are $i,j\in\{1,\ldots,N\}$, concept indices are $k\in\{1,\ldots,K\}$, and return leads are $h\in\{1,\ldots,H\}$. With positive recorded price $P_{t,i}$ and observed one-period log risk-free return $r_t^{\mathrm{rf}}$, the excess log return and supervised target matrix are
\begin{equation}
 r_{t,i}=\log(P_{t,i}/P_{t-1,i})-r_t^{\mathrm{rf}},
 \qquad [\mathbf Y_t]_{h,i}=r_{t+h,i},\quad \mathbf Y_t\in\mathbb R^{H\times N}.
 \label{eq:main-target}
\end{equation}
These are $H$ future one-period returns, not a cumulative $H$-period return. All returns are in decimal units. The input consists of measured concepts $\mathbf C_{t,0}\in\mathbb R^{N\times K}$, a symmetric signed residual graph $\mathbf A_{t,0}\in\mathbb R^{N\times N}$ with zero diagonal, and market conditions $\mathbf s_t\in\mathbb R^3$. Reapplying the same causal measurements at time $t+h$ defines future concept and graph targets $\mathbf C_{t,h}$ and $\mathbf A_{t,h}$. Those targets supervise training but never enter a forecast as inputs.

\noindent\textbf{One decomposition, three complementary descriptions.} At each origin, an exponentially weighted ridge regression of each asset's past excess returns on observed factors yields estimated exposures and factor residuals. The exposures are coefficients estimated from data, not neural parameters. Residuals are returns after subtracting the fitted factor contribution and intercept. A regularized precision estimate of standardized residuals gives partial correlations; signed thresholding yields the initial graph. Thus the graph represents dependence remaining under the specified factor adjustment, not raw return correlation or identified causal transmission.

The principal model has $K=26$ concepts: momentum, upside/downside log-semivariance, jump share, and log illiquidity at lookbacks $L\in\{5,21,63,126\}$, plus signed-volume flow and five factor exposures. Here $L$ denotes a lookback length; $w_u^{(L)}\propto\exp(-3u/L)$ denotes its normalized weight at historical lag $u\in\{0,\ldots,L-1\}$.

Market conditions are market log realized variance, mean absolute residual partial correlation, and market-weighted log illiquidity. The shared decomposition separates common-factor exposure, remaining cross-asset structure, and the aggregate environment. Jump and flow coordinates remain operational daily proxies. Appendix~\ref{sec:state-measurement} gives every estimator, normalization, safeguard, and availability rule.

Training-only robust scaling defines coordinate bounds $b_k^-\leq C_{ik}\leq b_k^+$ and the concept box $\mathcal C$. The graph set $\mathcal A$ contains symmetric zero-diagonal matrices whose Frobenius norm is at most the train-estimated radius $B_A>0$; the Frobenius norm is the square root of the sum of squared entries. The operators $\Pi_{\mathcal C}$ and $\Pi_{\mathcal A}$ are Euclidean projections onto these sets. We initialize predicted states with the measurements, $\widehat{\mathbf C}_{t,0}=\mathbf C_{t,0}$ and $\widehat{\mathbf A}_{t,0}=\mathbf A_{t,0}$, and hold $\mathbf s_t$ fixed over the short horizon. Hats distinguish predictions from measured targets. Below, we suppress only the fixed origin index $t$ in predicted states.

\begin{table}[!t]
\centering
\small
\caption{The 26-coordinate measured interface. Multiscale families use lookbacks $\{5,21,63,126\}$. Propagation type follows financial meaning; the final column identifies the designated positive downside-scale channel.}
\label{tab:main-concepts}
\begin{tabular}{lrrl}
\toprule
Family & Coordinates & Propagation & Positive risk channel\\
\midrule
Momentum & 4 & Signed & ---\\
Signed-volume flow & 1 & Signed & ---\\
Observed-factor exposures & 5 & Signed & ---\\
Upside log-semivariance & 4 & Unsigned & ---\\
Downside log-semivariance & 4 & Unsigned & Yes\\
Jump share & 4 & Unsigned & Yes\\
Log illiquidity & 4 & Unsigned & Yes\\
\bottomrule
\end{tabular}
\end{table}

\subsection{Types determine the joint state dynamics}

For any admissible graph $\mathbf A$, define the signed and unsigned Laplacians
\begin{equation}
 \mathbf L_s(\mathbf A)=\operatorname{diag}(|\mathbf A|\mathbf1_N)-\mathbf A,
 \qquad
 \mathbf L_u(\mathbf A)=\operatorname{diag}(|\mathbf A|\mathbf1_N)-|\mathbf A|.
 \label{eq:main-laplacians}
\end{equation}
Here $|\mathbf A|$ is entrywise absolute value, $\mathbf1_N$ is the all-one vector, and $\operatorname{diag}$ makes a diagonal matrix from a vector. Let $d_k=1$ for directional concepts (momentum, flow, and exposures) and $d_k=0$ for risk-like concepts (both semivariances, jump share, and illiquidity). For column $\mathbf C_{:,k}$, the typed operator is
\begin{equation}
 (\mathcal L_{\mathbf A}[\mathbf C])_{:,k}
 =\{d_k\mathbf L_s(\mathbf A)+(1-d_k)\mathbf L_u(\mathbf A)\}\mathbf C_{:,k}.
 \label{eq:main-typed}
\end{equation}
Signed coupling regards opposing directional values across a negative edge as agreement; magnitude-based coupling smooths risk-like coordinates without reversing their financial meaning. Both Laplacians are positive semidefinite, meaning their quadratic forms are nonnegative (Lemma~\ref{lem:typed-psd}). This property motivates the propagation rule independently of predictive training.

Let $\boldsymbol\gamma(\mathbf s_t)\in\mathbb R_+^K$, $D(\mathbf s_t)>0$, and $\mathbf b(\mathbf s_t)\in\mathbb R^K$ be bounded neural functions specifying damping, diffusion strength, and common forcing. The positive Euler step $\Delta$ and graph refresh fraction $\eta_A\in(0,1]$ are fixed hyperparameters. A bounded nonlinear correction $\mathbf F_h\in\mathbb R^{N\times K}$ uses each asset's current concepts, graph-aggregated concepts, market conditions, and learned lead embedding $\mathbf e_h$. A symmetric zero-diagonal proposal $\mathbf G_h$ uses the current concepts, market conditions, and the same embedding. For transition steps $h\in\{0,\ldots,H-1\}$,
\begin{align}
 \widehat{\mathbf C}_{h+1}
 &=\Pi_{\mathcal C}\!\left[\widehat{\mathbf C}_h+\Delta\left\{
 -\widehat{\mathbf C}_h\operatorname{diag}(\boldsymbol\gamma(\mathbf s_t))
 -D(\mathbf s_t)\mathcal L_{\widehat{\mathbf A}_h}[\widehat{\mathbf C}_h]
 +\mathbf1_N\mathbf b(\mathbf s_t)^\top+\mathbf F_h\right\}\right],
 \label{eq:main-concept-step}\\
 \widehat{\mathbf A}_{h+1}
 &=\Pi_{\mathcal A}\big[(1-\eta_A)\widehat{\mathbf A}_h+\eta_A\mathbf G_h\big].
 \label{eq:main-graph-step}
\end{align}
Both updates read the same old state; the graph proposal never reads $\widehat{\mathbf C}_{h+1}$. Damping controls persistence, typed diffusion transfers relational information, and bounded forcing supplies nonlinear flexibility within the projected domain. Figure~\ref{fig:overview} distinguishes this predictive route from its training-only supervision. Appendix~\ref{sec:dynamics} specifies the networks and their parameter bounds.

\subsection{A distribution whose direct risk response is inspectable}

The state at lead $h$ is decoded with embedding $\mathbf e_h$; its preceding transition used $\mathbf e_{h-1}$. The decoder predicts a bounded mean parameter $\mu_{h,i}$, positive upside/downside scales $\sigma^+_{h,i},\sigma^-_{h,i}$, and Student degrees of freedom $\nu_h>2$. Let $\mathcal R$ contain the downside-semivariance, jump-share, and illiquidity coordinates. To isolate their direct effect, a feature vector $\boldsymbol\psi^{\mathrm{free}}_{h,i}$ masks these coordinates in both the local concepts and their graph aggregate, while retaining the market state and lead. With train-fitted return scale $a_i^r>0$, fixed scale floor $a_0>0$, learned scalar network $f_-$, and learned positive weights $w_k^{\mathcal R}$,
\begin{equation}
 \sigma^-_{h,i}=a_i^r\!\left[a_0+\operatorname{softplus}\!\left(
 f_-(\boldsymbol\psi^{\mathrm{free}}_{h,i})+
 \sum_{k\in\mathcal R}w_k^{\mathcal R}\widehat C_{h,ik}\right)\right],
 \label{eq:main-risk-scale}
\end{equation}
where $\operatorname{softplus}(x)=\log(1+e^x)$. The weights are a positive softmax allocation with bounded total strength. Holding the graph, other concepts, market state, and lead fixed therefore gives $\partial\sigma^-_{h,i}/\partial\widehat C_{h,ik}>0$ for every $k\in\mathcal R$. The guarantee concerns this direct decoder response; the mean can use the full state. Masking both local and aggregated risk features excludes these coordinates from the unconstrained scale and dependence pathways.

The mean head reads
$\boldsymbol\psi^{\mathrm{full}}_{h,i}=
[\widehat{\mathbf C}_{h,i:},(\widehat{\mathbf A}_h\widehat{\mathbf C}_h)_{i:},
\mathbf s_t^\top,\mathbf e_h^\top]^\top$ and has the form
\begin{equation}
 \mu_{h,i}=\varrho a_i^rM_\mu
 \tanh f_\mu(\boldsymbol\psi^{\mathrm{full}}_{h,i}),
 \label{eq:main-mean-head}
\end{equation}
where $M_\mu>0$ is fixed and $\varrho$ is the positive validation-calibration
coefficient ($\varrho=1$ before calibration).
This is the registered point forecast and the expectation of the ideal
centered law; equation~\eqref{eq:jitter-mean-bias} gives the implemented
sampler's exact expectation.

The graph also determines cross-sectional dependence. With learned baseline precision vector $\mathbf q_h$ having entries above the fixed floor $\epsilon_Q>0$, learned coupling $\lambda_{Q,h}>0$, and identity matrix $\mathbf I_N$, define
\begin{equation}
 \mathbf Q_h=\operatorname{diag}(\mathbf q_h)
 +\lambda_{Q,h}\mathbf L_s(\widehat{\mathbf A}_h)+\epsilon_Q\mathbf I_N.
 \label{eq:main-precision}
\end{equation}
Positive semidefiniteness of the signed Laplacian makes $\mathbf Q_h$ strictly positive definite. Normalizing $\mathbf Q_h^{-1}$ supplies the dependence matrix for a symmetric Student-mixture innovation $\boldsymbol\xi_h\in\mathbb R^N$. The precision and tail heads use risk-masked features. In the ideal unit-marginal-variance law, define $[x]_+=\max(x,0)$ and $\kappa(\nu_h)=\mathbb E[[\xi_{h,i}]_+]$, where $\mathbb E$ denotes expectation. A generated excess-return scenario is
\begin{equation}
 \widehat y_{t,h,i}=\mu_{h,i}
 +\sigma^+_{h,i}[\xi_{h,i}]_+
 -\sigma^-_{h,i}[-\xi_{h,i}]_+
 -\kappa(\nu_h)(\sigma^+_{h,i}-\sigma^-_{h,i}).
 \label{eq:main-scenario}
\end{equation}
The correction separates mean from asymmetric shock scales. A shared Student mixing variable couples assets within each lead, while innovations at different leads are conditionally independent. Appendix~\ref{sec:decoder} gives the complete sampler, including its numerical floors, both correlation jitters, and the exact expectation in equation~\eqref{eq:jitter-mean-bias}. No raw-history path bypasses the concept--graph--market interface.

\subsection{Joint supervision and a system-level guarantee}
\label{sec:main-theory}

Following the proper-scoring framework of \citet{gneitingRaftery2007}, we average the cross-sectional score in equation~\eqref{eq:energy-score} over training origins and leads to obtain $\mathcal L_{\mathrm{ES}}$. Let $\mathcal L_C$ and $\mathcal L_A$ be normalized Huber losses between predicted and measured concept and graph paths, respectively; a Huber loss is quadratic for small errors and linear for large errors. Let $\mathcal L_{\mathrm{gain}}$ be the soft state-sensitivity penalty. With nonnegative fixed weights $\lambda_C,\lambda_A,\lambda_G$ and neural parameter vector $\theta$, the effective training objective is
\begin{equation}
 \mathcal L(\theta)=\mathcal L_{\mathrm{ES}}+
 \lambda_C\mathcal L_C+\lambda_A\mathcal L_A+
 \lambda_G\mathcal L_{\mathrm{gain}}.
 \label{eq:main-objective}
\end{equation}
The implementation also records a monotonicity penalty that is identically zero under the positive risk parameterization. Auxiliary losses include anchored lead zero and all future leads, with train-estimated increment scales balancing coordinates. The targets, rolling factor coefficients, measured graphs, and scalers are fixed during neural optimization. Future-state supervision penalizes deviations from named quantities, while the proper score trains the return distribution. The two tests are complementary: accurate returns do not guarantee faithful states, and faithful states do not guarantee accurate returns. Appendix~\ref{sec:objective} specifies every loss reduction and coefficient.

\noindent\textbf{Constructive finite-horizon control.} For fixed trained parameters and market conditions, compare the rollout with any admissible reference path $(\mathbf C_h^\star,\mathbf A_h^\star)$. Define its two-block error vector
$\boldsymbol\delta_h=(\|\widehat{\mathbf C}_h-\mathbf C_h^\star\|_F,\|\widehat{\mathbf A}_h-\mathbf A_h^\star\|_F)^\top$.
Let $\mathbf M\in\mathbb R_+^{2\times2}$ upper-bound the four transition-block sensitivities uniformly over the state domain and leads. Let $\boldsymbol\varepsilon_q\in\mathbb R_+^2$ bound the concept and graph discrepancies between reference state $q+1$ and one learned transition from reference state $q$. Finite such sensitivities exist for the fixed finite-weight networks on the compact domains.

\begin{theorem}[Finite-horizon state-to-distribution contract]
\label{thm:main-contract}
Starting from an admissible measured state, every TREFIN rollout remains in $\mathcal C\times\mathcal A$ and produces a valid cross-sectional return law with positive scales and finite first moment. For each $h\in\{1,\ldots,H\}$, the componentwise error satisfies
\begin{equation}
 \boldsymbol\delta_h\leq\mathbf M^h\boldsymbol\delta_0+
 \sum_{q=0}^{h-1}\mathbf M^{h-1-q}\boldsymbol\varepsilon_q.
 \label{eq:main-bound}
\end{equation}
Here $q$ indexes transition steps and $\mathbf M^0$ is the $2\times2$ identity. At fixed other decoder inputs, each designated risk coordinate increases its asset's downside scale.
\end{theorem}

\noindent\emph{Proof sketch.} Euclidean projection gives state invariance; Laplacian positivity and parameter floors give valid probability parameters. Iterating $\boldsymbol\delta_{q+1}\leq\mathbf M\boldsymbol\delta_q+\boldsymbol\varepsilon_q$ yields the bound. Positive risk weights and the positive derivative of softplus give the direct response. Appendix~\ref{app:method-proof} proves the expanded result, with explicit constants and decoder regularity conditions for a distribution-error extension. The bound separates initial measurement error from transition mismatch; it does not require either error to contract. The training penalty encourages lower sensitivity but is not a global certificate.

The same decomposition connects state fidelity to distributional error under an explicit decoder condition. Let $W_1$ be the minimum expected Euclidean distance over couplings of two probability laws. Suppose the fixed decoder is $L_D$-Lipschitz in $W_1$ under the sum of the concept and graph norms, where $L_D\geq0$ is uniform over leads. Let $\widehat{\mathbb P}_h$ and $\mathbb P_h^\star$ be the forecast and reference laws, and let $\varepsilon_D\geq0$ bound the decoder's error at the reference states. With $\mathbf1_2=(1,1)^\top$, the triangle inequality gives
\begin{equation}
 W_1(\widehat{\mathbb P}_h,\mathbb P_h^\star)
 \leq L_D\mathbf1_2^\top\boldsymbol\delta_h+\varepsilon_D.
 \label{eq:main-distribution-bound}
\end{equation}
Together with equation~\eqref{eq:main-bound}, this separates initial measurement error, accumulated transition mismatch, and decoder approximation. State-path supervision addresses a different source of forecast error from return scoring; neither objective substitutes for the other.

\noindent\textbf{Uniform local state and distributional sensitivity.}
For fixed fitted parameters, market input, lead schedule and calibration,
let $E_h$ be the product Frobenius neighborhood of the nominal state
$(\widehat{\mathbf C}_h,\widehat{\mathbf A}_h)$, with radii
$\mathbf r=(R_C,R_A)^\top$, intersected with
$\mathcal C\times\mathcal A$.
Appendix~\ref{app:quantitative-theory} constructs a nonnegative transition
matrix $\mathbf M_h$ uniformly on each $E_h$ and explicit coefficients
$\boldsymbol\ell_{D,h}$ for the complete fitted decoder.
For an admissible reference path, the computable recursion
\begin{equation}
 \mathbf v_0\ge\boldsymbol\delta_0,\qquad
 \mathbf v_{h+1}=\mathbf M_h\mathbf v_h+\boldsymbol\varepsilon_h
 \label{eq:main-local-bound}
\end{equation}
certifies $\boldsymbol\delta_h\le\mathbf v_h$ and containment if
$\mathbf v_h\le\mathbf r$ at every prefix. The distributional bound becomes
$W_1(\widehat{\mathbb P}_h,\mathbb P_h^\star)
\le\boldsymbol\ell_{D,h}^{\top}\mathbf v_h+\varepsilon_D$.

\begin{figure}[!t]
\centering
\includegraphics[width=\linewidth]{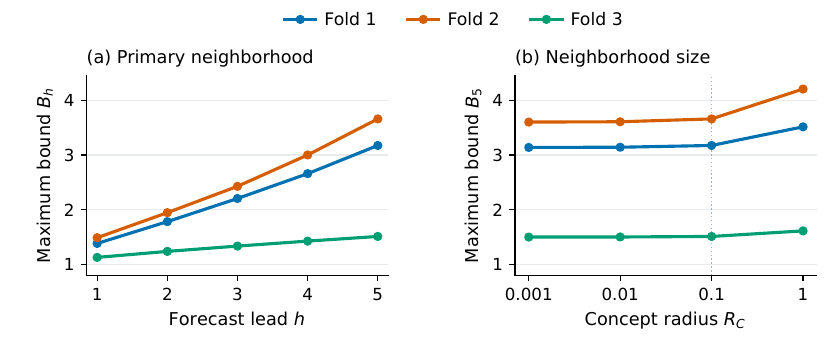}
\caption{Uniform neighborhood bounds for the fitted five-step dynamics. Left: maximum amplification over 160 trajectories per fold at $(R_C,R_A)=(0.1,0.05)$. Right: five-step maxima over four neighborhood radii, with $R_A=R_C/2$. Amplification uses the weighted block-max norm of the two Frobenius state errors; every prefix satisfies containment for initial fraction $0.1$.}
\label{fig:main-finite-horizon}
\end{figure}

At $(R_C,R_A)=(0.1,0.05)$, initial error $\boldsymbol\delta_0\le0.1\mathbf r$ and zero transition defects, the prefix bounds certify containment around all 480 fitted trajectories from the 15 reference forecasting checkpoints. Five-step amplification bounds have maxima $3.174$, $3.659$, and $1.512$ across folds. With per-step defects $\boldsymbol\varepsilon_h\le0.05\mathbf r$, maximum normalized prefix bounds are $0.751$, $0.843$, and $0.448$. Figure~\ref{fig:main-finite-horizon} shows all four radii. Complete-kernel local $L_D$ medians are $36.084$, $43.536$, and $31.318$ (Table~\ref{tab:quant-decoder}).

These calculations certify local sensitivity of the fitted dynamics and return law under the stated budgets. Applying the certificate to realized measurement paths requires verifying the transition-defect bounds and prefix containment on those paths. A bound relative to the target conditional return law also requires a bound on the decoder discrepancy in equation~\eqref{eq:main-distribution-bound}.

\noindent\textbf{Selection and prediction.} Checkpoint selection uses validation energy score. An optional scalar $\varrho\in[0.05,1]$ then shrinks only the structural mean: $\widehat{\mathbf y}^{(s)}(\varrho)=\varrho\boldsymbol\mu^{\mathrm{str}}+\boldsymbol\epsilon^{(s)}$, where $\boldsymbol\mu^{\mathrm{str}}$ is the pre-calibration mean vector and $\boldsymbol\epsilon^{(s)}$ its scenario innovation. Pairwise scenario differences are unchanged, so the validation objective is convex in $\varrho$. After selection, a fresh model reloads the checkpoint before the final test evaluation. All measurement fitting and tuning exclude test outcomes (Algorithm~\ref{alg:trefin}).

\section{Experiments}
\label{sec:main-experiments}

\subsection{Protocol and predictive performance}

We use the numerical U.S. panel of FinMultiTime introduced by \citet{xu2025finmultitime}, with five observed Fama--French factors, $N=32$ assets, and $H=5$ daily excess-return leads. The main split trains on 2009--2017, validates on 2018--2019, and tests on 2020--2021, with 500 common test origins. Training seeds are $\{1,7,19,37,73\}$. TREFIN has 95,258 trainable parameters and hidden width 64. AdamW uses learning rate $10^{-3}$, weight decay $10^{-4}$, batch size 64, a 20-epoch ceiling, and validation-based patience six. Training, validation, and testing use 16, 64, and 256 scenarios, respectively. The transition uses $\Delta=0.20$ and $\eta_A=0.10$; loss weights are $\lambda_C=0.25$, $\lambda_A=0.08$, and $\lambda_G=0.10$. A cosine learning-rate schedule and gradient-norm clipping at one control optimization. Appendix~\ref{app:experimental-protocol} specifies the purged boundaries, source provenance, and complete configuration.

Two later expanding-window folds test on 2022--2023 and 2024--March 2025, with 496 and 306 eligible origins. Measurements, normalization, model selection, and calibration respect each fold's time boundary. We report mean squared error (MSE), its square root (RMSE), mean absolute error (MAE), energy score (ES), and the released multi-step information coefficient and ratio (msIC/msIR). The last two use Pearson correlation along the five-lead horizon, not cross-sectional rank correlation. Appendix~\ref{app:experimental-metrics} defines all reductions.

TEDM, Timer-XL, TimeXer, and TimeMixer++ receive the same validation-only mean-calibration opportunity as TREFIN. Each backbone uses 126 observations of 32-asset excess returns; TREFIN uses its measured concept, graph and market states. TEDM supplies native diffusion scenarios, while the three point backbones use centered joint training-residual paths. For each backbone, fold and seed, validation ES selects between two learning rates under a 100-epoch cap and 15-epoch patience; calibration follows checkpoint selection. Appendix~\ref{app:matched-protocols} specifies the adapters, information sets and selection rules. The original comparison is retained in Table~\ref{tab:main-results}; nine additional native implementations receive matched calibration in Appendix~\ref{app:native-calibration}.

\begin{table}[!t]
\centering
\small
\setlength{\tabcolsep}{4pt}
\caption{Three-period prediction under shared validation-only mean calibration (upper block, five-seed means; bold marks its best value). Lower block: simple financial references on identical targets. MSE is multiplied by $10^4$ and ES by $10^2$. Complete sample SDs, metrics, and protocols appear in Appendices~\ref{app:matched-comparisons} and~\ref{app:financial-references}.}
\label{tab:main-crossfold}
\begin{tabular}{lrrrrrr}
\toprule
Method & \multicolumn{2}{c}{Fold 1} & \multicolumn{2}{c}{Fold 2} & \multicolumn{2}{c}{Fold 3} \\
 & MSE & ES & MSE & ES & MSE & ES \\
\midrule
TEDM & 6.8296 & 10.5919 & 4.0795 & 9.1533 & 3.4004 & 8.4141 \\
Timer-XL & 6.8352 & 9.2117 & \textbf{4.0761} & 7.7254 & 3.3905 & 7.0099 \\
TimeXer & 6.8370 & 9.2142 & 4.0767 & 7.7278 & 3.3903 & 7.0100 \\
TimeMixer++ & 6.8363 & 9.2123 & 4.0767 & 7.7263 & 3.3905 & \textbf{7.0096} \\
TREFIN & \textbf{6.8171} & \textbf{8.9744} & 4.0781 & \textbf{7.6372} & \textbf{3.3899} & 7.0101 \\
\midrule
Zero return & 6.8360 & --- & 4.0761 & --- & 3.3905 & --- \\
Training mean & 6.8346 & --- & 4.0807 & --- & 3.3907 & --- \\
EWMA--Student & --- & 8.9370 & --- & 7.6325 & --- & 6.9888 \\
\bottomrule
\end{tabular}
\end{table}

\noindent\textbf{Paired return comparisons.} Table~\ref{tab:main-crossfold} reports fold means. All six primary paired MSE intervals against TEDM and Timer-XL include zero, and all six Holm-adjusted tests are nonsignificant. TREFIN has lower ES than TEDM in all three folds and Timer-XL in fold 2 after Holm adjustment (Table~\ref{tab:revision-backbone-circular-block-20}). Against the zero forecast, the paired MSE intervals include zero in folds 1 and 2, and zero has lower mean MSE in fold 2. The small fold-3 advantage over zero reaches nominal significance with 20-origin blocks (unadjusted $p=0.037$) and is sensitive to block length ($p=0.058$ with 10-origin blocks). EWMA--Student has lower mean ES in all three folds, with the primary individual interval excluding zero only in fold 3 (Table~\ref{tab:compact-financial_paired}).

Validation-only shrinkage reduces displayed MSE from $6.8542$ to $6.8171$ and ES from $9.0060$ to $8.9744$, while preserving msIC/msIR. It also reduces MSE's across-seed standard deviation from $0.0414$ to $0.0066$. This is consistent with correcting the amplitude of a weak mean signal, not changing its ordering. Three expanding-window folds comprise 15 fitted models: shrinkage helps MSE and ES in the first two periods but slightly worsens them in the third (Table~\ref{tab:rolling-results}).

\subsection{Interpretability and the roles of state components}

\begin{figure}[!t]
\centering
\includegraphics[width=\linewidth]{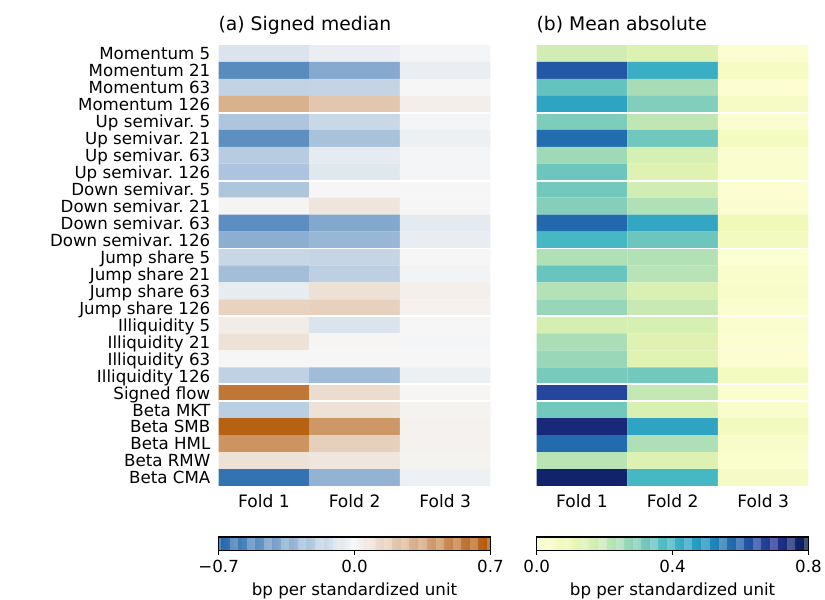}
\caption{Conditional responses of the calibrated mean parameter to all 26 measured concepts. Left: signed median own-asset derivative. Right: mean absolute derivative. Units are basis points per robust-standardized concept unit; scales are shared across folds. Appendix~\ref{app:mean-responses} gives complete response summaries.}
\label{fig:main-mean-response}
\end{figure}

Figure~\ref{fig:main-mean-response} extends the fixed-input decoder intervention to all 26 concept coordinates and three folds. Each coordinate/fold aggregates 25,600 direct own-asset derivatives from five seeds, 32 held-out origins, five leads, and 32 assets. The graph, other coordinates, market state, lead and parameters remain fixed at the evolved state. In fold 1, median responses for CMA, SMB, flow and 21-day momentum are $-0.637$, $+0.661$, $+0.558$ and $-0.518$ basis points per standardized unit. The mean has an unrestricted state-dependent response; positive mean calibration preserves its derivative signs. These are properties of the fitted predictor, not causal effects of changing market risk.

\begin{figure}[!t]
\centering
\includegraphics[width=\linewidth]{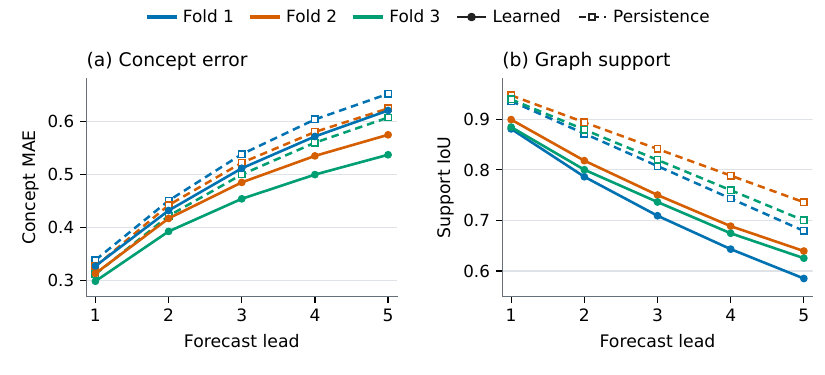}
\caption{Future-state accuracy against persistence. Solid lines denote learned dynamics and dashed lines persistence; colors identify the three chronological folds. Concept MAE averages all 26 train-standardized coordinates. Graph IoU uses off-diagonal edges with $|A_{ij}|>0.05$. Lead zero is anchored and excluded.}
\label{fig:main-persistence}
\end{figure}

Figure~\ref{fig:main-persistence} compares the reference concept trajectories with persistence $\widehat C_h=C_0$. Aggregate concept MAE is lower at all 15 fold--lead pairs and decreases by 4.64\%, 6.82\%, and 9.12\% across folds; averaging all five leads, 12/26, 15/26 and 17/26 coordinates improve. Graph persistence $\widehat A_h=A_0$ has higher IoU and lower continuous off-diagonal MAE at all 15 fold/lead pairs, including lead five, which spans a refit. Both forecasts use the same measurements, refitted every five observations. Appendix~\ref{app:persistence-reference} gives every coordinate/lead comparison.

\begin{table}[!htbp]
\centering
\small
\setlength{\tabcolsep}{4pt}
\caption{Learning graph updates versus retaining $A_0$, with matched three-fold retraining and validation-only configuration selection and mean calibration. Five-seed mean $\pm$ sample SD; state errors average leads 1--5. Appendix~\ref{app:frozen-graph-retraining} gives the protocol and complete results.}
\label{tab:main-frozen-graph}
\begin{tabular}{@{}llrrr@{}}
\toprule
Fold & Variant & MSE $\times10^4$ & ES $\times10^2$ & Concept MAE \\
\midrule
1 & Full & $6.8169\pm 0.0059$ & $8.9770\pm 0.0144$ & $0.4925\pm 0.0047$ \\
1 & FrozenGraph & $6.8185\pm 0.0031$ & $8.9485\pm 0.0135$ & $0.4916\pm 0.0011$ \\
\addlinespace[2pt]
2 & Full & $4.0787\pm 0.0025$ & $7.6379\pm 0.0040$ & $0.4700\pm 0.0187$ \\
2 & FrozenGraph & $4.0779\pm 0.0020$ & $7.6342\pm 0.0045$ & $0.4611\pm 0.0030$ \\
\addlinespace[2pt]
3 & Full & $3.3899\pm 0.0008$ & $7.0094\pm 0.0052$ & $0.4360\pm 0.0008$ \\
3 & FrozenGraph & $3.3902\pm 0.0001$ & $7.0142\pm 0.0071$ & $0.4327\pm 0.0007$ \\
\bottomrule
\end{tabular}
\end{table}

\noindent\textbf{Graph evolution after matched retraining.} Table~\ref{tab:main-frozen-graph} compares Full with FrozenGraph, which retains $A_0$ throughout typed propagation and decoding, across three folds and five seeds. Both receive validation-only configuration selection and mean calibration. FrozenGraph has lower concept and off-diagonal graph MAE in all three folds (Table~\ref{tab:frozen-graph-full-metrics}). Carrying the initial graph forward gives the stronger measured-graph forecasts. In the retraining comparison, mean return scores favor different variants across folds. Full has lower mean MSE in folds 1 and 3 and lower mean ES in fold 3. FrozenGraph has lower mean ES in folds 1 and 2. Full also has lower ES than NoGraph in fold 1 under both protocols, a comparison of the complete explicit graph pathway (Table~\ref{tab:compact-structural_fixed_paired}). Appendix~\ref{app:frozen-graph-retraining} details the retained-graph comparison.

\noindent\textbf{Typed propagation and state supervision.} In fold 1, unsigned-only has lower ES than Full under the fixed and validation-selected protocols (Holm-adjusted $p=0.0016$ and $0.0066$). Signed-only has slightly lower ES under the fixed protocol, and its paired ES interval includes zero after validation selection (Table~\ref{tab:compact-structural_fixed_paired}). Typing specifies propagation semantics. Negative edges can favor opposing directional values under the signed rule. The unsigned graph term smooths risk-like quantities by edge magnitude and leaves constant profiles unchanged. Removing joint state-path supervision in the fixed configuration raises concept MAE from 0.4923 to 0.7087 (Table~\ref{tab:main-structure}).

\noindent\textbf{Testing the structural predictions.} Across 15 first-test-origin rollout audits, graph symmetry and diagonal errors and concept-box violations are zero; the minimum precision eigenvalue is at least $0.1048$. Fixed-graph risk interventions have minimum positive finite-difference slope at least $3.01\times10^{-4}$. These checks agree with Theorem~\ref{thm:main-contract}. The uniform neighborhood bounds in Appendix~\ref{app:quantitative-theory} extend these checks to finite-horizon state and distributional sensitivity.

\subsection{Sensitivity, efficiency, and scope}

The graph-measurement penalty $\alpha_G$ determines sparsity and is selected on training origins; $0.10$ is chosen in each fold from $\{0.01,0.03,0.10,0.30\}$. The validation-only scalar $\varrho$ adjusts mean amplitude after training. Replaying five frozen checkpoints at 39 scalar settings yields convex score-difference curves, as predicted by the common-translation construction. Selected five-seed mean scalars vary across folds ($0.478$, $0.430$, $0.072$), reflecting period-dependent signal strength. Appendix~\ref{app:hyperparameter-details} retains these selection curves; the four-candidate structural selection is reported separately.

Training on the archived RTX 4090 averages $74.15\pm10.69$ seconds across 15 uncalibrated fits, including epoch evaluation but excluding state preprocessing; calibrated runs take $77.98\pm11.24$ seconds. The small neural parameter count does not remove the dense decoder's cubic asset-dimension factorization cost. An hourly BTCF spot/futures refit obtains RMSE $0.005527$ and ES $0.003833$ over 8,597 test origins. This establishes applicability after adapting measurements and refitting, not zero-shot transfer (Appendices~\ref{app:efficiency} and~\ref{app:cross-domain}).

The nominal 90\% intervals cover $80.12\%$, $85.79\%$, and $86.54\%$ of held-out scalar returns in the three U.S. periods. Mean shrinkage preserves scenario dispersion, so good squared error and ES do not imply fully calibrated tails. We therefore evaluate the positive innovation scale $X'=\mu+a(X-\mu)$, $a>0$, with the forecast model fixed. It preserves the point forecast and state trajectory and multiplies the designated downside-scale derivative by $a$ when $a$ is fixed at the origin. Table~\ref{tab:main-interval} reports coverage, width and ES together. Fixed scaling uses validation labels only; causal rolling scaling uses the latest 126 completed origins satisfying $u+5\le t$. The latter is a sequential protocol and attains 88.65\%, 90.42\% and 89.13\% coverage. Appendix~\ref{app:interval-calibration} specifies all four scale-selection methods.

\begin{table}[!t]
\centering
\small
\setlength{\tabcolsep}{4pt}
\caption{Positive innovation scaling: five-seed average 90\% coverage (\%), interval width (percentage points of return), and ES ($\times10^2$). Fixed calibration uses validation labels; rolling calibration uses only completed past origins. The point forecast is unchanged.}
\label{tab:main-interval}
\begin{tabular}{rlrrr}
\toprule
Fold & Scale selection & Coverage & Width & ES \\
\midrule
1 & Original & 80.123 & 5.276 & 8.974 \\
1 & Fixed validation 90\% & 84.440 & 6.033 & 8.894 \\
1 & Causal rolling 90\% & 88.652 & 7.418 & 8.961 \\
\midrule
2 & Original & 85.795 & 5.591 & 7.637 \\
2 & Fixed validation 90\% & 92.988 & 7.342 & 7.698 \\
2 & Causal rolling 90\% & 90.422 & 6.602 & 7.649 \\
\midrule
3 & Original & 86.540 & 4.888 & 7.010 \\
3 & Fixed validation 90\% & 89.007 & 5.365 & 6.996 \\
3 & Causal rolling 90\% & 89.125 & 5.417 & 7.001 \\
\bottomrule
\end{tabular}
\end{table}

\section{Conclusion}
\label{sec:conclusion}

TREFIN connects prediction and interpretation through a financially typed state. Its return decoder uses learned trajectories of named financial concepts that can be checked against future measurements. On FinMultiTime, the learned trajectories improve aggregate concept MAE over persistence in all 15 fold--lead comparisons. Each designated risk coordinate increases its asset's downside scale at fixed other decoder inputs. The five-step certificate quantifies local sensitivity of the fitted system under stated budgets. The matched return results depend on the benchmark and period, and the measured-graph forecasts favor persistence.
\label{end:main}
\FloatBarrier
\subsection*{AI use statement}

In this work, we used generative AI tools during manuscript preparation for editing and polishing. We have not used generative AI tools dataset processing in this process, and translation and qualitative analysis were not applicable. Additionally, we used generative AI tools for manuscript organization and figure-label editing. We take responsibility for the final content of this work, including text or
artifacts produced with the aid of generative AI.

\subsection*{Ethics statement}
The work studies predictive models using financial-market datasets and does not establish investment profitability or suitability for deployment. Reported interpretations concern the computational mechanism, not identified causal effects or individual financial recommendations. Data licensing, universe selection, market changes, and interval undercoverage limit downstream use. Any practical application requires independent validation, appropriate risk controls, and consideration of transaction costs and the consequences of prediction errors.

\subsection*{Reproducibility statement}
Appendix~\ref{sec:state-measurement} specifies point-in-time measurements and preprocessing, Appendix~\ref{app:method-proof} gives assumptions and complete proofs, and Appendix~\ref{app:experimental-protocol} documents splits, hyperparameters, seeds, and execution provenance. Algorithm~\ref{alg:trefin} describes checkpoint selection, reloading, and final testing; the equation-to-code map links mathematical objects to implementation files. Full seed statistics, ablation provenance, scoring definitions, and additional diagnostics are provided in the experimental appendices. The experimental appendices report the matched comparisons, per-run selection records, state diagnostics, and numerical verification of the theoretical bounds. Code and experimental materials are available at \url{https://github.com/Lucasmhw/TREFIN}.

\bibliographystyle{plainnat}
\bibliography{references}
\clearpage
\appendix
\section{Extended related work}
\label{sec:related-work}

\paragraph{Financial measurements and representations.}
Volatility and correlation models \citep{engle1982arch,bollerslev1986garch,engle2002dcc}, momentum and liquidity measures \citep{jegadeeshTitman1993,amihud2002}, and downside and jump variation \citep{barndorff2010semivariance,barndorff2006jumps} motivate distinct state coordinates. Daily signed dollar volume and jump-share proxies have different observational meanings from order-book imbalance \citep{cont2014orderbook} and high-frequency jump tests. Observed-factor measurements \citep{famaFrench1993,famaFrench2015} also differ from conditional latent-factor learning \citep{kelly2019characteristics,gu2021autoencoder} and economically restricted neural pricing \citep{chen2024deepasset}. Flexible return representations remain valuable \citep{gu2020empirical,jiang2023imagining,kelly2024complexity}. TREFIN targets lead-specific return distributions with measurable future-state predictions; its rolling observed-factor coefficients are estimated inputs, not learned risk prices. A common factor adjustment links exposures, residual edges and market dependence.

\paragraph{Forecasting architectures and distributions.}
Linear, patch-based, variate-attention and period-based forecasters \citep{zeng2023dlinear,nie2023patchtst,liu2024itransformer,wu2023timesnet}, multiscale models \citep{challu2023nhits,wang2024timemixer,wang2025timemixerpp}, and exogenous or market-guided models \citep{wang2024timexer,li2024master} supply complementary inductive biases. Pretraining and language-model adaptation \citep{das2024timesfm,woo2024moirai,ansari2024chronos,jin2024timellm,liu2025timerxl} require transfer protocols distinct from task training. Recurrent, diffusion and flow-based methods provide flexible predictive scenarios \citep{salinas2020deepar,rasul2021timegrad,liu2025sundial,solano2026tedm}. TREFIN's additional requirement is a supervised path of financial measurements and explicit conditional risk responses. Its cryptocurrency experiment refits the model; its innovation law couples assets within each lead, with conditionally independent innovations across leads.

\paragraph{Concepts and operational interpretation.}
Attribution and concept sensitivity \citep{ribeiro2016lime,lundberg2017shap,kim2018tcav}, structured forecasting \citep{oreshkin2020nbeats,lim2021tft}, and interpretable architectures \citep{rudin2019stop} offer distinct explanations. Concept bottlenecks and their pretrained, label-free or language-aligned extensions \citep{koh2020cbm,yuksekgonul2023posthoc,oikarinen2023labelfree,moayeri2023textconcept}, richer embeddings and intervention training \citep{zarlenga2022cem,zarlenga2023intervention}, and auxiliary supervision \citep{sheth2023auxiliary} motivate semantic interfaces. TREFIN uses continuous, multiscale measurements with separately evaluated future trajectories. Soft-concept leakage \citep{havasi2022leakage} makes structural routing, measured-state fidelity and downstream accuracy distinct criteria; predictor interventions assess conditional computational responses.

\paragraph{Residual graphs and probabilistic evaluation.}
Learned forecasting graphs \citep{wu2020mtgnn} differ from our specified residual partial-correlation estimand. We apply sparse precision estimation \citep{friedman2008glasso} to observed-factor residuals; POET \citep{fan2013poet} instead combines latent components and residual thresholding. Edges represent conditional linear association. Building on signed spectral operators \citep{kunegis2010signed} and graph diffusion \citep{chamberlain2021grand}, TREFIN propagates directional coordinates through signed relations and risk coordinates through edge magnitudes. These operators connect supervised states, valid distributional readout and finite-horizon sensitivity guarantees. Proper distribution scoring \citep{gneitingRaftery2007} and calibration/sharpness assessment \citep{gneiting2007calibration} remain separate empirical evaluations. Financial benchmarks \citep{xu2025finmultitime,wang2025fintsbridge} support task-aligned comparisons; chronological evaluation separates validation selection from held-out testing \citep{harvey2016crosssection}.

\section{Complete model specification}

\label{sec:methodology}

The measurement--transition--decoder route in Section~\ref{sec:main-method} is

\begin{equation}
 \begin{aligned}
  \underbrace{\mathcal H_t}_{\text{available history}}
  &\xrightarrow{\;\mathcal M\;}
  \underbrace{(\mathbf C_{t,0},\mathbf A_{t,0},\mathbf s_t)}_{\text{measured input}},\\[-1mm]
  (\mathbf C_{t,0},\mathbf A_{t,0},\mathbf s_t)
  &\xrightarrow{\;\Phi_{\theta,0:H-1}\;}
  \underbrace{\{\widehat{\mathbf C}_{t,h},\widehat{\mathbf A}_{t,h}\}_{h=1}^{H}}_{\text{predicted state path}},\\[-1mm]
  \{\widehat{\mathbf C}_{t,h},\widehat{\mathbf A}_{t,h}\}_{h=1}^{H}
  &\xrightarrow{\;\mathcal D_\theta\;}
  \underbrace{\{\widehat{\mathbf y}_{t,h}^{(s)}:1\leq h\leq H,\ 1\leq s\leq S\}}_{\text{return scenarios}} .
 \end{aligned}
 \label{eq:method-roadmap}
\end{equation}
$\mathcal M$ is deterministic, $\Phi_\theta$ and $\mathcal D_\theta$ are learned,
and $s$ indexes Monte Carlo scenarios. Hats denote predictions; future measurements
are training labels. Raw history enters only through the measured interface.

\subsection{Problem formulation, notation, and information boundary}
\label{sec:problem}

We use the asset, concept, origin and lead indices of Section~\ref{sec:main-method};
$u\geq0$ indexes historical lags. State paths include $h=0$, whereas return leads
are $1{:}H$. Norms $\|\cdot\|_F$ and $\|\cdot\|_2$ denote Frobenius and Euclidean
norms; $\operatorname{diag}$ forms a diagonal matrix, $\odot$ is elementwise
multiplication, and $[x]_+=\max(x,0)$. Identity and all-one arrays are $\mathbf I_N$
and $\mathbf1_N$. Activations act elementwise:
$\sigma(x)=(1+e^{-x})^{-1}$, $\operatorname{softplus}(x)=\log(1+e^x)$ and
$\operatorname{SiLU}(x)=x\sigma(x)$.

For recorded price $P_{t,i}>0$, distinguish total and excess log returns:

\begin{equation}
 g_{t,i}=\log\!\left(\frac{P_{t,i}}{P_{t-1,i}}\right),
 \qquad
 r_{t,i}=g_{t,i}-r^{\mathrm{rf}}_t.
 \label{eq:return-definition}
\end{equation}
The date-aligned risk-free return is $r_t^{\mathrm{rf}}=\log(1+\mathrm{RF}_t)$,
with Ken French daily simple returns converted to decimals; datasets with an
explicit zero-risk-free policy use a registered zero series
\citep{frenchDataLibrary}. Both labels and asset concepts use $r_{t,i}$, so the
variation measures below are excess-return analogues. With
$\mathbf r_t=(r_{t,1},\ldots,r_{t,N})^\top$, the supervised path is

\begin{equation}
 \mathbf Y_t=
 \begin{bmatrix}
  \mathbf r_{t+1}^{\top}\\[-1mm]
  \vdots\\
  \mathbf r_{t+H}^{\top}
 \end{bmatrix}
 \in\mathbb R^{H\times N},
 \qquad
 [\mathbf Y_t]_{h,i}=r_{t+h,i}.
 \label{eq:return-target}
\end{equation}
Each row is a distinct future interval return in decimal units, not a cumulative
$H$-period return. Generated scenarios are defined in
equation~\eqref{eq:asymmetric-student}.

The input supplied to the neural model is
\begin{equation}
 \mathcal I_t=(\mathbf C_{t,0},\mathbf A_{t,0},\mathbf s_t),
 \quad
 \mathbf C_{t,0}\in\mathbb R^{N\times K},\quad
 \mathbf A_{t,0}\in\mathbb R^{N\times N},\quad
 \mathbf s_t\in\mathbb R^{3}.
 \label{eq:model-input}
\end{equation}
$\mathbf C_{t,0}$ contains standardized named concepts; $\mathbf A_{t,0}$ is the
zero-diagonal signed residual-dependence graph; and $\mathbf s_t$ contains market
log variance, mean absolute residual dependence and market-weighted log
illiquidity. Their estimators follow in Section~\ref{sec:state-measurement}.

Given $\mathcal I_t$, TREFIN with trainable parameters $\theta$ recursively predicts future concept and graph states and parameterizes the conditional path law
\begin{equation}
 \widehat{\mathbb P}_{\theta}(\mathbf Y_t\mid\mathcal I_t)
 =\bigotimes_{h=1}^{H}
 \widehat{\mathbb P}_{\theta,h}
 \!\left(\mathbf r_{t+h}\mid
 \widehat{\mathbf C}_{t,h},\widehat{\mathbf A}_{t,h},\mathbf s_t\right),
 \qquad
 \widehat{\boldsymbol\mu}_{t,1:H}\in\mathbb R^{H\times N},
 \label{eq:learning-map}
\end{equation}
Each factor is a joint $N$-asset law. Innovations are independent across leads
conditional on the deterministic predicted state path; $\widehat{\boldsymbol\mu}$
is the registered point-mean parameter (equations~\eqref{eq:decoder-mean}
and~\eqref{eq:jitter-mean-bias}). Future states
$\{\mathbf C_{t,h},\mathbf A_{t,h}\}_{h=1}^H$ are measured auxiliary labels;
prediction receives only $\mathcal I_t$.

Let $\mathcal F_t$ denote all information available by the forecast origin.  The modeling hypothesis is the approximate predictive sufficiency statement
\begin{equation}
 \mathbb P(\mathbf Y_t\mid\mathcal F_t)
 \approx
 \mathbb P(\mathbf Y_t\mid\mathbf C_{t,0},\mathbf A_{t,0},\mathbf s_t).
 \label{eq:sufficiency-hypothesis}
\end{equation}
This is an empirical sufficiency hypothesis, tested by state-path errors and
held-out forecast scores. The enforced architectural boundary is exact: raw
histories cannot enter the dynamics or decoder after constructing $\mathcal I_t$.

\subsection{Point-in-time measurement of the predictive financial state}
\label{sec:state-measurement}

All measurements use observations dated at most $t$. The same factor fit supplies
concept exposures and graph residuals; graph dependence enters the market state.
Robust scaling follows measurement.

\subsubsection{Multi-scale expert concept atlas}

Let $\Lambda=\{L_1<\cdots<L_{n_L}\}\subset\mathbb N$ be the concept lookbacks in native observation
intervals. The daily configuration uses $\Lambda=\{5,21,63,126\}$, factor lookback
$L_g=126$ and market lookback $L_m=21$, with $L_g,L_m\in\mathbb N$; hourly data use hourly intervals.
For lag $u=0,\ldots,L-1$, the normalized recency weight is

\begin{equation}
 w^{(L)}_u=
 \frac{\exp(-u/\tau_L)}{\sum_{v=0}^{L-1}\exp(-v/\tau_L)},
 \qquad \tau_L=L/3,
 \label{eq:lag-weights}
\end{equation}
Thus $\sum_u w_u^{(L)}=1$ and recent observations receive greater weight.
For dollar trading volume $V^\$_{t,i}>0$, the concept families follow momentum
\citep{jegadeeshTitman1993}, semivariance \citep{barndorff2010semivariance},
illiquidity \citep{amihud2002} and the variance--bipower decomposition
\citep{barndorff2006jumps}. The equations give both the levels and stored transforms.

For each $L\in\Lambda$, define weighted momentum and the positive and negative weighted realized semivariances of the excess-return series by
\begin{align}
 m^{(L)}_{t,i}
   &=\sum_{u=0}^{L-1}w^{(L)}_u r_{t-u,i},
 &&\text{weighted momentum},                                          \label{eq:concept-momentum}\\
 \mathrm{SV}^{+,(L)}_{t,i}
   &=\sum_{u=0}^{L-1}w^{(L)}_u[r_{t-u,i}]_+^2,
 &v^{+,(L)}_{t,i}&=\log\!\left(\mathrm{SV}^{+,(L)}_{t,i}+10^{-10}\right),
 \label{eq:concept-up}\\
 \mathrm{SV}^{-,(L)}_{t,i}
   &=\sum_{u=0}^{L-1}w^{(L)}_u[-r_{t-u,i}]_+^2,
 &v^{-,(L)}_{t,i}&=\log\!\left(\mathrm{SV}^{-,(L)}_{t,i}+10^{-10}\right),
 \label{eq:concept-down}\\
 \mathrm{ILLIQ}^{(L)}_{t,i}
   &=\sum_{u=0}^{L-1}w^{(L)}_u
      \frac{|r_{t-u,i}|}{V^{\$}_{t-u,i}+10^{-8}},
 &\ell^{(L)}_{t,i}&=\log\!\left(\mathrm{ILLIQ}^{(L)}_{t,i}+10^{-18}\right).
 \label{eq:concept-illiq}
\end{align}
The stored coordinates are $m^{(L)},v^{+,(L)},v^{-,(L)},\ell^{(L)}$;
the fixed constants keep logarithms and volume division defined. They use the
excess-return series in equation~\eqref{eq:return-definition}.

Define weighted realized variance and normalized bipower variation by

\begin{align}
 \mathrm{RV}^{(L)}_{t,i}
 &=\mathrm{SV}^{+,(L)}_{t,i}+\mathrm{SV}^{-,(L)}_{t,i}
 =\sum_{u=0}^{L-1}w^{(L)}_u r_{t-u,i}^2,\nonumber\\
 \mathrm{BV}^{(L)}_{t,i}
 &=\frac{\pi}{2Z_L}\sum_{u=0}^{L-2}
 \sqrt{w^{(L)}_{u+1}w^{(L)}_u}
 |r_{t-u-1,i}|\,|r_{t-u,i}|,
 \qquad
 Z_L=\sum_{u=0}^{L-2}\sqrt{w^{(L)}_{u+1}w^{(L)}_u},
 \label{eq:rv-bv}
\end{align}
where $Z_L>0$ is the finite-window normalization.  The resulting coordinate is
\begin{equation}
 j^{(L)}_{t,i}=
 \frac{[\mathrm{RV}^{(L)}_{t,i}-\mathrm{BV}^{(L)}_{t,i}]_+}
      {\mathrm{RV}^{(L)}_{t,i}+10^{-10}}.
 \label{eq:concept-jump}
\end{equation}
At daily frequency, $j^{(L)}$ is a bounded jump-share proxy, not a
high-frequency consistent jump estimator. The additional flow coordinate uses
return-signed dollar volume over the longest lookback:

\begin{equation}
 o^{\mathrm{daily}}_{t,i}=
 \frac{\sum_{u=0}^{L_{n_L}-1}w^{(L_{n_L})}_u
       \operatorname{sign}(r_{t-u,i})V^{\$}_{t-u,i}}
      {\sum_{u=0}^{L_{n_L}-1}w^{(L_{n_L})}_uV^{\$}_{t-u,i}+10^{-12}},
 \label{eq:daily-ofi}
\end{equation}
Here $\operatorname{sign}(x)\in\{-1,0,1\}$. If interval imbalance $o_{t,i}$ is
observed directly, use $o^{\mathrm{int}}_{t,i}=o_{t,i}$ without smoothing.
These distinct estimators occupy the same registered coordinate $o^\star_{t,i}$.

\subsubsection{Systematic factor exposure and factor residuals}

Observed factor returns $\mathbf f_q\in\mathbb R^{d_f}$ are inputs. Their
$L_g$-window regression slopes become concept exposures, and residuals define
the graph. The U.S. experiment uses the five Fama--French factors

\begin{equation}
 \mathbf f_q=
 \bigl[f_q^{\mathrm{MKT-RF}},f_q^{\mathrm{SMB}},f_q^{\mathrm{HML}},
       f_q^{\mathrm{RMW}},f_q^{\mathrm{CMA}}\bigr]^\top .
 \label{eq:factor-vector}
\end{equation}
MKT--RF is the excess market return; SMB, HML, RMW and CMA are the published
small-minus-big, high-minus-low book-to-market, robust-minus-weak profitability
and conservative-minus-aggressive investment portfolio returns
\citep{famaFrench1993,famaFrench2015}. Date-matched values from the Ken French
file are converted from percentages to decimals, without reconstructing or
optimizing the portfolios \citep{frenchDataLibrary}. Other datasets may register
another explicitly named observed factor vector.

For each asset $i$ and forecast origin $t$, the intercept estimator $\widehat\alpha_{t,i}\in\mathbb R$ and factor-exposure estimator $\widehat{\boldsymbol\beta}_{t,i}\in\mathbb R^{d_f}$ are defined by
\begin{equation}
 (\widehat\alpha_{t,i},\widehat{\boldsymbol\beta}_{t,i})
 =\arg\min_{a\in\mathbb R,\,\mathbf b\in\mathbb R^{d_f}}
 \left\{
 \sum_{u=0}^{L_g-1}w^{(L_g)}_u
 \big(r_{t-u,i}-a-\mathbf b^\top\mathbf f_{t-u}\big)^2
 +\lambda_\beta\lVert\mathbf b\rVert_2^2
 \right\},
 \label{eq:factor-ridge}
\end{equation}
$\lambda_\beta>0$ is fixed. Coefficients are re-estimated at every origin,
outside backpropagation. Appendix~\ref{app:factor-implementation} gives the joint
matrix solve, unpenalized intercept and $10^{-10}$ numerical jitter.

Each slope measures local exposure conditional on the other observed factors.
For $q=t-L_g+1,\ldots,t$, the fitted residual is

\begin{equation}
 \varepsilon_{q,i}^{(t)}=
 r_{q,i}-\widehat\alpha_{t,i}-
 \widehat{\boldsymbol\beta}_{t,i}^{\top}\mathbf f_q.
 \label{eq:factor-residual}
\end{equation}
The superscript $(t)$ identifies the fitting window. Thus graph estimation uses
dependence remaining after the registered common-factor adjustment.

Combining the five concept families evaluated at all $n_L$ registered lookback lengths, one order-flow coordinate, and the $d_f$ factor exposures gives the raw concept vector
\begin{equation}
\begin{aligned}
 \widetilde{\mathbf c}_{t,i}
 &=\bigl[
 \{m^{(L)}_{t,i}\}_{L\in\Lambda},
 \{v^{+,(L)}_{t,i}\}_{L\in\Lambda},
 \{v^{-,(L)}_{t,i}\}_{L\in\Lambda},
 \{j^{(L)}_{t,i}\}_{L\in\Lambda},\\[-2pt]
 &\hspace{2.8em}
 \{\ell^{(L)}_{t,i}\}_{L\in\Lambda},
 o^\star_{t,i},
 \widehat{\boldsymbol\beta}_{t,i}^{\top}
 \bigr]^{\top}\in\mathbb R^K,
 \qquad K=5n_L+1+d_f,
 \label{eq:concept-order}
\end{aligned}
\end{equation}
Here $o^\star$ selects the daily or directly observed interval flow estimator,
and $[\widetilde{\mathbf C}_{t,0}]_{i,:}=\widetilde{\mathbf c}_{t,i}^{\top}$.
The order is fixed across preprocessing, masks, losses, checkpoints and plots;
equation~\eqref{eq:measured-state-map} supplies its train-fitted transform.

\subsubsection{Signed direct-residual graph}

Within the same factor-fitting window, standardize residuals before estimating
cross-asset dependence:

\begin{align}
 \bar\varepsilon^{(t)}_i
 &=\sum_{u=0}^{L_g-1}w_u^{(L_g)}\varepsilon_{t-u,i}^{(t)},\nonumber\\
 s_i^{\varepsilon,(t)}
 &=\left[\sum_{u=0}^{L_g-1}w_u^{(L_g)}
 \big(\varepsilon_{t-u,i}^{(t)}-\bar\varepsilon_i^{(t)}\big)^2+10^{-10}\right]^{1/2}>0,\nonumber\\
 z_{q,i}^{\varepsilon,(t)}
 &=\frac{\varepsilon_{q,i}^{(t)}-\bar\varepsilon_i^{(t)}}{s_i^{\varepsilon,(t)}},
 \qquad
 \mathbf z_q^{\varepsilon,(t)}=
 (z_{q,1}^{\varepsilon,(t)},\ldots,z_{q,N}^{\varepsilon,(t)})^\top.
 \label{eq:residual-standardization}
\end{align}
The positive floor prevents zero division. The weighted standardized covariance is

\begin{equation}
 \mathbf S_t=\sum_{u=0}^{L_g-1}w^{(L_g)}_u
 \mathbf z_{t-u}^{\varepsilon,(t)}\mathbf z_{t-u}^{\varepsilon,(t)\top}+10^{-6}\mathbf I_N.
 \label{eq:residual-covariance}
\end{equation}

For a graph-estimation penalty $\alpha_G>0$, the Graphical Lasso estimate \citep{friedman2008glasso} is
\begin{equation}
 \widehat{\boldsymbol\Theta}_t=
 \arg\min_{\boldsymbol\Theta\succ\mathbf0}
 \Big\{\operatorname{tr}(\mathbf S_t\boldsymbol\Theta)
 -\log\det\boldsymbol\Theta
 +\alpha_G\lVert\boldsymbol\Theta\rVert_{1,\mathrm{off}}\Big\},
 \label{eq:glasso}
\end{equation}
Here $\boldsymbol\Theta\succ\mathbf0$ is positive definite and
$\|\boldsymbol\Theta\|_{1,\mathrm{off}}=\sum_{i\ne j}|\Theta_{ij}|$.
Convert precision to partial correlations and gated signed edges:

\begin{equation}
 \rho^{\varepsilon}_{t,ij}=
 -\frac{\widehat\Theta_{t,ij}}
 {\sqrt{\widehat\Theta_{t,ii}\widehat\Theta_{t,jj}}},
 \qquad
 \widetilde A_{t,ij}=
 \begin{cases}
 \rho^{\varepsilon}_{t,ij}\,
 \sigma\!\left((|\rho^{\varepsilon}_{t,ij}|-c_A)/\tau_A\right),&i\neq j,\\
 0,&i=j,
 \end{cases}
 \label{eq:partial-graph}
\end{equation}

The fixed $c_A,\tau_A>0$ are the gate threshold and temperature. Set
$\widetilde{\mathbf A}_{t,0}=(\widetilde A_{t,ij})$ at each refit. The graph and
partial correlations are carried forward between registered refits, without
interpolation or future estimates. Select $\alpha_G$ once on purged training
origins, then freeze it before neural fitting. The criterion combines
next-residual Gaussian negative log likelihood and edge-support instability;
Appendix~\ref{app:graph-selection} specifies the scoring residual, tie rule,
fallbacks and cadence. This preprocessing selection is not differentiated.

\subsubsection{Market boundary condition}

The market state aggregates volatility, residual dependence and illiquidity.

Let $\pi_{q,i}\geq0$ be the point-in-time portfolio weight of asset $i$ with $\sum_i\pi_{q,i}=1$; when such weights are absent, the registered policy is $\pi_{q,i}=1/N$.  Recall that $g_{q,i}=\log(P_{q,i}/P_{q-1,i})$ is the total log return from equation~\eqref{eq:return-definition}.  The lagged-weight market excess log return is
\begin{equation}
 r^m_q=
 \log\!\left(1+\sum_{i=1}^{N}\pi_{q-1,i}\big(\exp(g_{q,i})-1\big)\right)
 -r^{\mathrm{rf}}_q.
 \label{eq:market-return}
\end{equation}

For a registered market lookback $L_m\in\Lambda$, the unstandardized market state is
\begin{equation}
 \widetilde{\mathbf s}_t=
 \begin{bmatrix}
 \log\!\left(\sum_{u=0}^{L_m-1}w^{(L_m)}_u(r^m_{t-u})^2+10^{-12}\right)\\[1mm]
 \displaystyle\frac{2}{N(N-1)}\sum_{1\leq i<j\leq N}|\rho^{\varepsilon}_{t,ij}|\\[2mm]
 \displaystyle\sum_{i=1}^{N}\pi_{t-1,i}\ell^{(L_m)}_{t,i}
 \end{bmatrix}\in\mathbb R^3.
 \label{eq:market-state}
\end{equation}
The middle coordinate uses factor-residual, rather than raw-return, dependence.
The measured $\mathbf s_t$ is held fixed during the $H$-step forecast.

\subsubsection{Leakage-free robust scaling and compact state sets}

Fit scalers only to measured current states at purged training origins, excluding
future labels and validation/test observations. Concept coordinates pool origins
and assets; market coordinates pool origins. For median $m_x$, use scale
$a_x=1.4826\operatorname{median}|x-m_x|$ if it exceeds $10^{-6}$, otherwise
$(Q_{0.75}-Q_{0.25})/1.349$, then standard deviation, with floor $10^{-6}$.
For standardized $\bar x=(x-m_x)/a_x$, training quantiles define

\begin{equation}
 [b_x^-,b_x^+]=
 [Q_{q_-}(\bar x)-\eta_b\Delta Q_x,\;
  Q_{q_+}(\bar x)+\eta_b\Delta Q_x],
 \qquad
 \Delta Q_x=\max\{Q_{q_+}(\bar x)-Q_{q_-}(\bar x),10^{-6}\},
 \label{eq:robust-bounds}
\end{equation}
Here $0\leq q_-<q_+\leq1$ and margin $\eta_b\geq0$ are fixed. Denote the concept intervals
by $[b_k^-,b_k^+]$ and the train-fitted standardize-and-clip maps by
$\mathcal T_C,\mathcal T_s$. Market intervals define
$\mathcal S=\{\mathbf s:b_{s,j}^-\le s_j\le b_{s,j}^+,\ j=1,2,3\}$.
Graph entries are not centered or rescaled; $B_A>0$ is 1.05 times the registered
high training quantile of $\|\widetilde{\mathbf A}_{t,0}\|_F$, defining

\begin{equation}
 \mathcal A=\{\mathbf A\in\mathbb R^{N\times N}:\mathbf A=\mathbf A^\top,
  \operatorname{diag}(\mathbf A)=\mathbf0,\ \lVert\mathbf A\rVert_F\leq B_A\},
 \label{eq:graph-state-set}
\end{equation}
 where $\Pi_{\mathcal A}$ symmetrizes, zeros the diagonal, and radially projects onto the Frobenius ball.  To close the measured-state notation, let $\widetilde{\mathbf C}_{t,h}:=\widetilde{\mathbf C}_{t+h,0}$ and $\widetilde{\mathbf A}_{t,h}:=\widetilde{\mathbf A}_{t+h,0}$ be the raw concept matrix and raw residual graph obtained by reapplying the preceding causal estimators at calendar time $t+h$.  The quantities supplied as inputs or labels are exactly
\begin{equation}
 \mathbf C_{t,h}=\mathcal T_C(\widetilde{\mathbf C}_{t,h}),\qquad
 \mathbf A_{t,h}=\Pi_{\mathcal A}(\widetilde{\mathbf A}_{t,h}),\qquad
 \mathbf s_t=\mathcal T_s(\widetilde{\mathbf s}_t),
 \quad h\in\{0,\ldots,H\}.
 \label{eq:measured-state-map}
\end{equation}
The measured states at $h=0$ are inputs; those at $h>0$ are training labels.
Initialize the predicted paths by

\begin{equation}
 \widehat{\mathbf C}_{t,0}:=\mathbf C_{t,0},\qquad
 \widehat{\mathbf A}_{t,0}:=\mathbf A_{t,0},
 \label{eq:state-anchors}
\end{equation}
All later states are predicted. The fold-specific maps, intervals and $B_A$ are
train estimates, not neural parameters.

\subsection{Semantics-aware concept--graph closed-loop dynamics}
\label{sec:dynamics}

At fixed origin $t$, write $\widehat{\mathbf C}_h,\widehat{\mathbf A}_h$ for its
predicted states. The learned lead embedding is $\mathbf e_h\in\mathbb R^{d_e}$;
$\Delta>0$ is the registered Euler step. Each MLP has three affine layers and two
SiLU activations, with weights shared across assets. This makes the transition
equivariant to joint asset permutation. The dynamics residual adds a final
$\tanh$; measurements retain the un-hatted notation of
equation~\eqref{eq:measured-state-map}.

\subsubsection{Typed diffusion is dictated by concept semantics}

For any $\mathbf A\in\mathcal A$, define its absolute degree vector $\mathbf d_A=|\mathbf A|\mathbf1_N$, the signed Laplacian $\mathbf L_s(\mathbf A)=\operatorname{diag}(\mathbf d_A)-\mathbf A$, and the unsigned Laplacian $\mathbf L_u(\mathbf A)=\operatorname{diag}(\mathbf d_A)-|\mathbf A|$, where $|\mathbf A|$ is elementwise absolute value.  Let $d_k\in\{0,1\}$ be a fixed semantic type: $d_k=1$ for momentum, order flow, and all factor betas, and $d_k=0$ for both semivariances, jump share, and illiquidity.  If $\mathbf C_{:,k}$ is column $k$ of $\mathbf C$, the typed graph operator $\mathcal L_{\mathbf A}:\mathbb R^{N\times K}\to\mathbb R^{N\times K}$ is
\begin{equation}
 \big(\mathcal L_{\mathbf A}[\mathbf C]\big)_{:,k}
 =d_k\mathbf L_s(\mathbf A)\mathbf C_{:,k}
 +(1-d_k)\mathbf L_u(\mathbf A)\mathbf C_{:,k}.
 \label{eq:typed-laplacian}
\end{equation}
Signed propagation treats opposite directional values across a negative edge as
agreement; unsigned propagation does not reverse risk-coordinate signals.

\begin{lemma}[Positive-semidefinite typed dissipation]
\label{lem:typed-psd}
For every symmetric zero-diagonal $\mathbf A$ and every $\mathbf x\in\mathbb R^N$, both $\mathbf L_s(\mathbf A)$ and $\mathbf L_u(\mathbf A)$ are positive semidefinite.  Consequently,
\begin{align}
 \mathbf x^\top\mathbf L_s(\mathbf A)\mathbf x
 &=\frac12\sum_{i,j}|A_{ij}|(x_i-\operatorname{sign}(A_{ij})x_j)^2\geq0,\nonumber\\
 \mathbf x^\top\mathbf L_u(\mathbf A)\mathbf x
 &=\frac12\sum_{i,j}|A_{ij}|(x_i-x_j)^2\geq0,
 \label{eq:laplacian-quadratic}
\end{align}
so every column selected by equation~\eqref{eq:typed-laplacian} has a nonnegative diffusion energy.
\end{lemma}

The identity follows by expanding each square and using $A_{ij}=A_{ji}$; it is also the signed-Laplacian construction studied by \citet{kunegis2010signed}.  Lemma~\ref{lem:typed-psd} is an algebraic guarantee and does not depend on training data.

\subsubsection{Parallel old-state update}

Let $g_\gamma:\mathbb R^3\to\mathbb R^K$, $g_D:\mathbb R^3\to\mathbb R$, and $g_b:\mathbb R^3\to\mathbb R^K$ denote learned MLPs.  For registered constants $0<\gamma_{\min}<\gamma_{\max}$, $D_{\max}>0$, and $b_{\max}>0$, define regime-conditioned damping, diffusion, and common forcing by
\begin{align}
 \boldsymbol\gamma(\mathbf s_t)
 &=\gamma_{\min}\mathbf1_K
 +(\gamma_{\max}-\gamma_{\min})\sigma(g_\gamma(\mathbf s_t))\in\mathbb R^K,\nonumber\\
 D(\mathbf s_t)&=D_{\max}\sigma(g_D(\mathbf s_t))\in(0,D_{\max}),\nonumber\\
 \mathbf b(\mathbf s_t)&=b_{\max}\tanh(g_b(\mathbf s_t))\in(-b_{\max},b_{\max})^K.
 \label{eq:regime-parameters}
\end{align}
Let $F_\theta$ be the bounded residual MLP, let $r_F>0$ be its fixed residual multiplier, and define the local node features
\begin{equation}
 \mathbf x_{h,i}=
 [\widehat{\mathbf C}_{h,i:}^{\top},\ (\widehat{\mathbf A}_h\widehat{\mathbf C}_h)_{i:}^{\top},\
 \mathbf s_t^{\top},\ \mathbf e_h^{\top}]^{\top}
 \in\mathbb R^{2K+3+d_e}.
 \label{eq:dynamics-local-feature}
\end{equation}
The learned residual row is $\mathbf F_{h,i:}=r_FF_\theta(\mathbf x_{h,i})^\top$, hence every entry of $\mathbf F_h\in\mathbb R^{N\times K}$ lies in $(-r_F,r_F)$.  If $\Pi_{\mathcal C}$ clips coordinate $k$ to its train-defined interval $[b_k^-,b_k^+]$, the concept step is
\begin{equation}
 \widehat{\mathbf C}_{h+1}=\Pi_{\mathcal C}\!\left[
 \widehat{\mathbf C}_h
 +\Delta\left\{-\widehat{\mathbf C}_h\operatorname{diag}(\boldsymbol\gamma(\mathbf s_t))
 -D(\mathbf s_t)\mathcal L_{\widehat{\mathbf A}_h}[\widehat{\mathbf C}_h]
 +\mathbf1_N\mathbf b(\mathbf s_t)^\top
 +\mathbf F_h\right\}\right].
 \label{eq:concept-dynamics}
\end{equation}
The fixed amplitude $r_F$ bounds the nonlinear correction to damping, typed
diffusion and common forcing.

The graph is simultaneously proposed from the \emph{old} predicted concept state.  Let $U_\theta$ and $V_\theta$ be separate learned MLP encoders into $d_g\in\mathbb N$ graph dimensions and define, for node input $\mathbf q_{h,i}=[\widehat{\mathbf C}_{h,i:}^{\top},\mathbf s_t^\top,\mathbf e_h^\top]^\top$,
\begin{align}
 \mathbf u_{h,i}&=U_\theta(\mathbf q_{h,i})\in\mathbb R^{d_g},
 &\mathbf v_{h,i}&=V_\theta(\mathbf q_{h,i})\in\mathbb R^{d_g},\nonumber\\
 S_{h,ij}&=
 \frac{\mathbf u_{h,i}^{\top}\mathbf u_{h,j}-
       \mathbf v_{h,i}^{\top}\mathbf v_{h,j}}{\sqrt{d_g}},
 &G_{h,ij}&=\begin{cases}
 \tanh(S_{h,ij})\sigma((|S_{h,ij}|-c_G)/\tau_G),&i\neq j,\\
 0,&i=j,
 \end{cases}
 \label{eq:graph-proposal}
\end{align}
The fixed $c_G,\tau_G>0$ control the gate. The difference of similarity and
opposition Gram matrices is symmetric. With refresh $\eta_A\in(0,1]$,

\begin{equation}
 \widehat{\mathbf A}_{h+1}=\Pi_{\mathcal A}
 \big((1-\eta_A)\widehat{\mathbf A}_h+\eta_A\mathbf G_h\big).
 \label{eq:graph-dynamics}
\end{equation}
Both updates use $(\widehat{\mathbf C}_h,\widehat{\mathbf A}_h)$ in parallel;
the graph proposal never reads $\widehat{\mathbf C}_{h+1}$.

\subsection{A valid, heavy-tailed, asymmetric cross-sectional decoder}
\label{sec:decoder}

Transition $h-1\to h$ uses $\mathbf e_{h-1}$; readout uses $\mathbf e_h$.
For the downside-semivariance, jump-share and illiquidity indices $\mathcal R\subset\{1,\ldots,K\}$,
let $m_k^{\mathcal R}=\mathbf1\{k\in\mathcal R\}$ and
$\widehat{\mathbf N}_h=\widehat{\mathbf A}_h\widehat{\mathbf C}_h$. Form

\begin{align}
 \boldsymbol\psi^{\mathrm{full}}_{h,i}
 &= [\widehat{\mathbf C}_{h,i:}^{\top},\widehat{\mathbf N}_{h,i:}^{\top},\mathbf s_t^\top,\mathbf e_h^\top]^\top,
 \nonumber\\
 \boldsymbol\psi^{\mathrm{free}}_{h,i}
 &= [((\mathbf1_K-\mathbf m^{\mathcal R})\odot\widehat{\mathbf C}_{h,i:})^\top,
 ((\mathbf1_K-\mathbf m^{\mathcal R})\odot\widehat{\mathbf N}_{h,i:})^\top,
 \mathbf s_t^\top,\mathbf e_h^\top]^\top,
 \label{eq:decoder-features}
\end{align}
Here $\mathbf m^{\mathcal R}=(m_1^{\mathcal R},\ldots,m_K^{\mathcal R})^\top$.
The mean uses full features; scale, precision and tail networks exclude risk
coordinates from both local and aggregated features.

Let $a_i^r>0$ be the train-only robust return scale of asset $i$, computed as $1.4826$ times the training-label median absolute deviation with standard-deviation fallback and floor $10^{-4}$.  Let $M_\mu>0$ be a fixed mean-bound multiplier, $a_0>0$ a fixed scale floor, and let $f_\mu,f_+,f_-,f_q$ be scalar-output MLPs.  The structural mean, calibrated mean, and positive-shock scale are
\begin{align}
 \mu^{\mathrm{str}}_{h,i}
 &=a_i^r M_\mu\tanh(f_\mu(\boldsymbol\psi^{\mathrm{full}}_{h,i})),
 &\mu_{h,i}&=\varrho\,\mu^{\mathrm{str}}_{h,i},
 \label{eq:decoder-mean}\\
 \sigma^+_{h,i}
 &=a_i^r\left(a_0+\operatorname{softplus}(f_+(\boldsymbol\psi^{\mathrm{free}}_{h,i}))\right)>0,
 \label{eq:decoder-up-scale}
\end{align}
The point-mean array uses $\mu_{h,i}$; $\varrho=1$ during training and is optionally
calibrated on validation data. For trainable logits
$\mathbf a^{\mathcal R}\in\mathbb R^{|\mathcal R|}$, scalar $a_s$ and fixed
$R_{\max}>0$, the positive risk slopes are

\begin{equation}
 w_k^{\mathcal R}=R_{\max}\sigma(a_s)
 \frac{\exp(a_k^{\mathcal R})}{\sum_{q\in\mathcal R}\exp(a_q^{\mathcal R})}>0,
 \qquad k\in\mathcal R,
 \label{eq:risk-weights}
\end{equation}
Their sum is below $R_{\max}$. The downside scale is

\begin{equation}
 \sigma^-_{h,i}=a_i^r\left[a_0+\operatorname{softplus}\!\left(
 f_-(\boldsymbol\psi^{\mathrm{free}}_{h,i})+
 \sum_{k\in\mathcal R}w_k^{\mathcal R}\widehat C_{h,ik}\right)\right]>0.
 \label{eq:decoder-down-scale}
\end{equation}
Holding all other coordinates, the graph, market state, and lead fixed,
\begin{equation}
 \frac{\partial\sigma^-_{h,i}}{\partial \widehat C_{h,ik}}
 =a_i^r w_k^{\mathcal R}\,
 \sigma\!\left(f_-(\boldsymbol\psi^{\mathrm{free}}_{h,i})+
 \sum_{q\in\mathcal R}w_q^{\mathcal R}\widehat C_{h,iq}\right)>0
 \quad(k\in\mathcal R).
 \label{eq:conditional-monotonicity}
\end{equation}
This strict derivative is per robust-scale unit of the named concept, conditional
on the other decoder inputs. It concerns the direct readout, not a rerolled
intervention that changes other states.

To form a valid cross-sectional dependence law, define
\begin{align}
 q_{h,i}&=\epsilon_Q+\operatorname{softplus}(f_q(\boldsymbol\psi^{\mathrm{free}}_{h,i}))>\epsilon_Q,
 \nonumber\\
 \lambda_{Q,h}&=0.01+\operatorname{softplus}\!\left(
 f_\lambda\!\left(\frac1N\sum_{i=1}^N\boldsymbol\psi^{\mathrm{free}}_{h,i}\right)\right)>0,
 \nonumber\\
 \nu_h&=\nu_{\min}+\operatorname{softplus}\!\left(
 f_\nu\!\left(\frac1N\sum_{i=1}^N\boldsymbol\psi^{\mathrm{free}}_{h,i}\right)\right)>\nu_{\min}>2,
 \label{eq:precision-parameters}
\end{align}
where $\epsilon_Q>0$ and $\nu_{\min}>2$ are fixed constants and $f_\lambda,f_\nu$ are scalar MLPs.  The graph-structured precision, covariance, and correlation are
\begingroup
\begin{align}
 \mathbf Q_h&=\operatorname{diag}(\mathbf q_h)
 +\lambda_{Q,h}\mathbf L_s(\widehat{\mathbf A}_h)+\epsilon_Q\mathbf I_N,
 &\boldsymbol\Sigma_h&=\mathbf Q_h^{-1},\nonumber\\
 \mathbf D_h^{\Sigma}
 &=\operatorname{diag}\!\left(
      \max\{\Sigma_{h,ii},\epsilon_\Sigma\}\right)_{i=1}^N,
 &\mathbf R_h&=(\mathbf D_h^{\Sigma})^{-1/2}
 \boldsymbol\Sigma_h
 (\mathbf D_h^{\Sigma})^{-1/2}+\epsilon_R\mathbf I_N,
 \label{eq:decoder-correlation}
\end{align}
\endgroup
Here $\mathbf q_h=(q_{h,1},\ldots,q_{h,N})^\top$,
$\epsilon_\Sigma=10^{-8}$ and $\epsilon_R=10^{-5}$.
Lemma~\ref{lem:typed-psd} and the precision floors ensure positive definiteness.
The normalized base $\mathbf R_{0,h}=\mathbf R_h-\epsilon_R\mathbf I_N$
has diagonal at most one, with equality when the covariance floor is inactive.
The sampler uses $\mathbf J_h\mathbf J_h^\top=\mathbf B_h
=\mathbf R_{0,h}+2\epsilon_R\mathbf I_N$, including both jitters.
Appendix~\ref{app:quant-coupling} establishes floor inactivity throughout the
reported neighborhoods and parameter enclosures.

For scenario $s\in\{1,\ldots,S\}$, draw
$\mathbf g_h^{(s)}\sim\mathcal N(\mathbf0,\mathbf I_N)$ and
$\chi_h^{(s)}\sim\chi^2_{\nu_h}$ independently across scenarios and leads,
and set
\begingroup
\begin{equation}
 \boldsymbol\xi_h^{(s)}=
 \sqrt{\frac{\nu_h-2}{\max\{\chi_h^{(s)},\epsilon_\chi\}}}
 \,\mathbf J_h\mathbf g_h^{(s)},\qquad
 \kappa(\nu)=
 \frac{\sqrt{\nu-2}\,\Gamma((\nu-1)/2)}
      {2\sqrt\pi\,\Gamma(\nu/2)},
 \label{eq:unit-t-innovation}
\end{equation}
\endgroup
where $\epsilon_\chi=10^{-8}$ is the registered chi floor,
$\chi^2_\nu$ denotes the chi-square distribution, and $\Gamma$ is the
gamma function. Setting the two correlation jitters and chi floor to
zero gives the ideal Student innovation with unit marginal variance
when covariance normalization is unclipped. The implemented innovation
is symmetric and has finite second moment. The asymmetric return
scenario is
\begin{equation}
 \widehat y_{t,h,i}^{(s)}=\mu_{h,i}
 +\sigma^+_{h,i}[\xi_{h,i}^{(s)}]_+
 -\sigma^-_{h,i}[-\xi_{h,i}^{(s)}]_+
 -\kappa(\nu_h)(\sigma^+_{h,i}-\sigma^-_{h,i}).
 \label{eq:asymmetric-student}
\end{equation}
The observed outcome is $r_{t+h,i}$. The ideal unjittered, unfloored law has
$\mathbb E[\xi_+]=\mathbb E[(-\xi)_+]=\kappa(\nu)$ and hence mean $\mu$;
equation~\eqref{eq:jitter-mean-bias} gives the implemented sampler's exact
expectation. Assets share one chi-square scale per lead; leads have independent
innovations conditional on their coupled predicted states.

\subsection{Joint supervision with a proper distribution objective}
\label{sec:objective}

For a minibatch of $B$ origins $t_1,\ldots,t_B$, define observed and generated
cross-sectional returns by

\begin{equation}
 \mathbf y_{b,h}:=\mathbf r_{t_b+h},\quad
 [\mathbf y_{b,h}]_i=r_{t_b+h,i},\qquad
 [\widehat{\mathbf y}^{(s)}_{b,h}]_i:=\widehat y_{t_b,h,i}^{(s)},
 \quad i\in\{1,\ldots,N\},\ s\in\{1,\ldots,S\}.
 \label{eq:minibatch-label-scenario}
\end{equation}
With $S\geq2$ scenarios of shape $[S,B,H,N]$, the energy-score estimator is

\begin{equation}
 \mathcal L_{\mathrm{ES}}=
 \frac1{BH}\sum_{b=1}^{B}\sum_{h=1}^{H}
 \left[
 \frac1S\sum_{s=1}^{S}\lVert\widehat{\mathbf y}^{(s)}_{b,h}-\mathbf y_{b,h}\rVert_2
 -\frac{1}{2S(S-1)}\sum_{\substack{s,s'=1\\s\neq s'}}^{S}
 \lVert\widehat{\mathbf y}^{(s)}_{b,h}-\widehat{\mathbf y}^{(s')}_{b,h}\rVert_2
 \right].
 \label{eq:energy-score}
\end{equation}
All ordered unequal scenario pairs are included; memory chunking preserves both
sums. This proper multivariate score \citep{gneitingRaftery2007} averages the
$N$-asset cross-sectional score over leads, rather than scoring a flattened
$HN$-dimensional temporal copula.

Future-state supervision penalizes deviations from the measured concept and graph targets.  Define the unit-threshold Huber function
\begin{equation}
 \operatorname{Huber}(x)=
 \begin{cases}\tfrac12x^2,&|x|<1,\\|x|-\tfrac12,&|x|\geq1.\end{cases}
 \label{eq:huber}
\end{equation}
Let $a_k^C>0$ be the train-only scale $\max\{1.4826\operatorname{median}|C_{t,h+1,ik}-C_{t,h,ik}|,10^{-3}\}$ over training paths, and let $a^A>0$ be the analogous off-diagonal graph-increment scale floored at $10^{-4}$.  For predictions $\widehat{\mathbf C}_{b,h}$ and $\widehat{\mathbf A}_{b,h}$, including the anchored input at $h=0$, the auxiliary losses are
\begin{align}
 \mathcal L_C
 &=\frac{1}{B(H+1)NK}\sum_{b=1}^{B}\sum_{h=0}^{H}
 \sum_{i=1}^{N}\sum_{k=1}^{K}
 \operatorname{Huber}\!\left(
 \frac{\widehat C_{b,h,ik}-C_{b,h,ik}}{a_k^C}\right),
 \label{eq:concept-loss}\\
 \mathcal L_A
 &=\frac{1}{B(H+1)N(N-1)}
 \sum_{b=1}^{B}\sum_{h=0}^{H}\sum_{i\neq j}
 \operatorname{Huber}\!\left(
 \frac{\widehat A_{b,h,ij}-A_{b,h,ij}}{a^A}\right).
 \label{eq:graph-loss}
\end{align}
The main model uses all $K$ concept coordinates.  In the registered no-risk ablation only, a fixed active-coordinate mask removes risk coordinates from both the state and the denominator of equation~\eqref{eq:concept-loss}.  The $h=0$ terms verify that input sanitization has preserved the measured initial state; they contain no future information.

Let $\widehat\rho_B\geq0$ denote the differentiable state-conditional small-gain radius defined in Section~\ref{sec:system-theorem}, let $\rho_\star\in(0,1)$ be a fixed training target, and define $\mathcal L_{\mathrm{gain}}=[\widehat\rho_B-\rho_\star]_+^2$.  The risk slope audit is $\mathcal L_{\mathrm{mono}}=|\mathcal R|^{-1}\sum_{k\in\mathcal R}[-w_k^{\mathcal R}]_+^2$, which is identically zero up to numerical error because equation~\eqref{eq:risk-weights} is positive.  Let $\theta$ collect exactly the parameters updated by backpropagation: all weights and biases of $g_\gamma,g_D,g_b,F_\theta,U_\theta,V_\theta,f_\mu,f_+,f_-,f_q,f_\lambda,f_\nu$, all lead embeddings $\{\mathbf e_h\}_{h=0}^{H}$, and the risk logits $(\mathbf a^{\mathcal R},a_s)$.  With fixed nonnegative loss weights $\lambda_C,\lambda_A,\lambda_M,\lambda_G$, the optimized objective is
\begin{equation}
 \mathcal L(\theta)=\mathcal L_{\mathrm{ES}}
 +\lambda_C\mathcal L_C+\lambda_A\mathcal L_A
 +\lambda_M\mathcal L_{\mathrm{mono}}+\lambda_G\mathcal L_{\mathrm{gain}}.
 \label{eq:total-loss}
\end{equation}
Labels, measured states, factor coefficients, scalers, bounds, selected
$\widehat\alpha_G$ and loss weights remain fixed during this optimization.
The optional $\varrho$ is selected only after choosing the neural checkpoint.

\subsubsection{Validation-only predictable-signal calibration}

After selecting the best neural checkpoint, the optional calibrated configuration adjusts only the predictable mean.  Write every stored validation scenario as $\widehat{\mathbf y}^{(s)}=\boldsymbol\mu^{\mathrm{str}}+\boldsymbol\epsilon^{(s)}$, where $\boldsymbol\epsilon^{(s)}$ is its realized scenario innovation.  For $\varrho\in[\varrho_{\min},1]$ with fixed $\varrho_{\min}=0.05$, calibration returns
\begin{equation}
 \widehat{\mathbf y}^{(s)}(\varrho)=
 \varrho\boldsymbol\mu^{\mathrm{str}}+\boldsymbol\epsilon^{(s)}.
 \label{eq:signal-calibration}
\end{equation}
Every pairwise difference $\widehat{\mathbf y}^{(s)}(\varrho)-\widehat{\mathbf y}^{(s')}(\varrho)$ is invariant in $\varrho$, while the first term of equation~\eqref{eq:energy-score} is a sum of Euclidean norms of affine functions of $\varrho$ and is therefore convex.  Bounded scalar minimization, including both endpoints as candidates, obtains the global validation optimum to tolerance $10^{-5}$.  Strict positivity preserves the sign of every nonzero structural mean.  Validation calibration occurs after checkpoint selection and never inspects test outcomes.

\subsection{System-level validity and finite-horizon sensitivity}
\label{sec:system-theorem}

For fixed parameters, validity and finite-horizon propagation do not require
asymptotic contraction. Define the train-derived concept box

\begin{equation}
 \mathcal C=\{\mathbf C\in\mathbb R^{N\times K}:b_k^-\leq C_{ik}\leq b_k^+
 \ \text{for every }i,k\}
 \label{eq:concept-state-set}
\end{equation}
from the coordinate intervals in equation~\eqref{eq:robust-bounds}.  Let $\Phi_h(\mathbf C,\mathbf A;\mathbf s)$ denote the joint map in equations~\eqref{eq:concept-dynamics}--\eqref{eq:graph-dynamics} at lead $h$, for a fixed admissible market state $\mathbf s\in\mathcal S$.  Suppose nonnegative constants $m_{CC},m_{CA},m_{AC},m_{AA}$ simultaneously upper-bound the four state-map blocks so that, for any two admissible states $(\mathbf C,\mathbf A)$ and $(\mathbf C',\mathbf A')$,

\begin{equation}
 \begin{bmatrix}
 \lVert\Phi_h^C(\mathbf C,\mathbf A;\mathbf s)-
             \Phi_h^C(\mathbf C',\mathbf A';\mathbf s)\rVert_F\\
 \lVert\Phi_h^A(\mathbf C,\mathbf A;\mathbf s)-
             \Phi_h^A(\mathbf C',\mathbf A';\mathbf s)\rVert_F
 \end{bmatrix}
 \leq
 \mathbf M
 \begin{bmatrix}\lVert\mathbf C-\mathbf C'\rVert_F\\
                 \lVert\mathbf A-\mathbf A'\rVert_F\end{bmatrix},
 \quad
 \mathbf M=
 \begin{bmatrix}m_{CC}&m_{CA}\\m_{AC}&m_{AA}\end{bmatrix},
 \label{eq:block-gain}
\end{equation}
where $\Phi_h^C$ and $\Phi_h^A$ are the concept and graph outputs, the vector inequality is componentwise, and $\mathbf M\in\mathbb R_+^{2\times2}$ is a nonnegative block sensitivity matrix, uniform over the registered states and the $H$ lead maps.  Such finite constants exist for the fixed finite-weight networks on the compact state sets; explicit conservative choices are given in Appendix~\ref{app:method-proof}.  The spectral-radius summary retained by the implementation is
\begin{equation}
 \rho(\mathbf M)=\frac12\left[m_{CC}+m_{AA}+
 \sqrt{(m_{CC}-m_{AA})^2+4m_{CA}m_{AC}}\right].
 \label{eq:spectral-radius}
\end{equation}

No condition that this radius be below one is required in the following result.

\begin{theorem}[TREFIN validity and finite-horizon error propagation]
\label{thm:system}
Fix trained parameters and a market state $\mathbf s\in\mathcal S$.  Then:
\begin{enumerate}
 \item[(i)] \textbf{State and distribution validity.}  Starting from $(\mathbf C_0,\mathbf A_0)\in\mathcal C\times\mathcal A$, every predicted state remains in $\mathcal C\times\mathcal A$.  At every lead, $\mathbf Q_h$ is strictly positive definite, $\sigma^+_{h,i}$ and $\sigma^-_{h,i}$ are strictly positive, $\nu_h>2$, and equation~\eqref{eq:asymmetric-student} has a finite first moment, equal to $\mu_{h,i}$ in the ideal unjittered, unfloored law.
 \item[(ii)] \textbf{Finite-horizon sensitivity.}  For two trajectories sharing the fixed market state and lead schedule, define $\boldsymbol\delta_h=[\lVert\mathbf C_h-\mathbf C'_h\rVert_F,\lVert\mathbf A_h-\mathbf A'_h\rVert_F]^\top\in\mathbb R_+^2$, their concept/graph error vector at lead $h$.  If both trajectories follow the learned transition, then
 \begin{equation}
  \boldsymbol\delta_h\leq\mathbf M^h\boldsymbol\delta_0,
  \qquad h\in\{1,\ldots,H\}.
  \label{eq:finite-horizon-gain}
 \end{equation}
  More generally, suppose the primed trajectory is an admissible reference path.  At step $q\in\{0,\ldots,H-1\}$, let $\boldsymbol\varepsilon_q=[\varepsilon_{C,q},\varepsilon_{A,q}]^\top\in\mathbb R_+^2$ bound the Frobenius distances between its next state and the learned transition evaluated at its current state, separately for concepts and graph.  Define the state-set diameter vector $\mathbf d=[(N\sum_{k=1}^K(b_k^+-b_k^-)^2)^{1/2},\,2B_A]^\top$.  Then
 \begin{equation}
  \boldsymbol\delta_h\leq
  \min\!\left\{\mathbf d,\;
  \mathbf M^h\boldsymbol\delta_0+
  \sum_{q=0}^{h-1}\mathbf M^{h-1-q}\boldsymbol\varepsilon_q\right\},
  \label{eq:defect-bound}
 \end{equation}
 where the minimum is componentwise and $\mathbf M^0$ is the $2\times2$ identity.  Thus the bound separates measurement/initialization error from finite-step transition error; it is not a claim that either error decays.  For an optional distributional extension, let $W_1$ denote first Wasserstein distance (the minimum expected Euclidean distance over couplings of two laws).  Assume that the fixed decoder has a finite Lipschitz constant $L_D\geq0$ in $W_1$ under the sum of the two state-block norms, uniformly over the registered leads.  Let $\varepsilon_D\geq0$ bound its distributional error at the reference states.  Writing $\widehat{\mathbb P}_h$ for the predicted law, $\mathbb P_h^\star$ for the reference law, and $\mathbf1_2=(1,1)^\top$, we additionally have
 \begin{equation}
  W_1(\widehat{\mathbb P}_{h},\mathbb P_h^\star)
  \leq L_D\mathbf1_2^\top\boldsymbol\delta_h+\varepsilon_D,
  \label{eq:distribution-bound}
 \end{equation}
 This extension explicitly requires decoder regularity and a reference-law defect bound; the finite-horizon state bound itself does not.
 \item[(iii)] \textbf{Direct risk monotonicity and safe calibration.}  Holding $\widehat{\mathbf A}_h$, $\mathbf s_t$, $\mathbf e_h$, and every entry of $\widehat{\mathbf C}_h$ except one $\widehat C_{h,ik}$ with $k\in\mathcal R$ fixed, downside scale is strictly increasing in that entry as in equation~\eqref{eq:conditional-monotonicity}.  The validation objective induced by equation~\eqref{eq:signal-calibration} is convex; its pairwise energy term, tail innovations, and scenario dispersion are unchanged, and $\varrho>0$ preserves mean-forecast sign.
\end{enumerate}
\end{theorem}

Appendix~\ref{app:method-proof} gives the code-matched constants and full proof.

The structural matrix, training sensitivity regularizer, and sampled Jacobian estimates serve complementary roles. The regularizer encourages smaller sensitivity during optimization; the structural matrix bounds admissible state differences. Appendix~\ref{app:quantitative-theory} derives tighter uniform neighborhood matrices, verifies finite-horizon containment, and evaluates explicit state-to-distribution coefficients for the fitted models.

\subsection{Leakage-free optimization, selection, and final prediction}
\label{sec:training-protocol}

Algorithm~\ref{alg:trefin} specifies the chronological fitting and test protocol.
The maximum lookback and horizon determine usable origins. Boundary purging is
at least $H$ observations: the last training label precedes the first validation
origin, and the last validation label precedes the first test origin.
Only purged training origins fit measurement/scaling quantities.
AdamW uses cosine annealing and global gradient clipping; each epoch logs
fixed-random-number train/validation ES, MSE, RMSE, MAE and loss components.
Configured validation-ES improvement and patience select the checkpoint.
The fresh-reload mean-equality test has tolerance $10^{-7}$, preceding one final
256-scenario test evaluation. MAPE is excluded because excess returns cross zero.

\begin{algorithm}[t]
\caption{TREFIN training and final-test protocol at one chronological fold}
\label{alg:trefin}
\begin{algorithmic}[1]
\REQUIRE Point-in-time balanced panel; factors; registered windows, split boundaries, and hyperparameters.
\STATE Form excess-return labels by equation~\eqref{eq:return-target}; purge and embargo all split boundaries.
\STATE On training origins only, select $\alpha_G$ using equation~\eqref{eq:alpha-selection}; fit robust scalers, coordinate boxes, $B_A$, $a_i^r$, $a_k^C$, and $a^A$.
\FOR{each causal origin $t$ in chronological preprocessing order}
 \STATE Refit equation~\eqref{eq:factor-ridge}; measure equation~\eqref{eq:concept-order} and equation~\eqref{eq:market-state}.
 \STATE On the registered cadence, estimate equations~\eqref{eq:glasso}--\eqref{eq:partial-graph}; otherwise carry the preceding graph forward.
 \STATE Store input $(\mathbf C_{t,0},\mathbf A_{t,0},\mathbf s_t)$, future return label $\mathbf Y_t$, and auxiliary paths $\{\mathbf C_{t,h},\mathbf A_{t,h}\}_{h=0}^{H}$.
\ENDFOR
\FOR{each training epoch}
 \FOR{each shuffled training minibatch}
  \STATE Roll equations~\eqref{eq:concept-dynamics} and \eqref{eq:graph-dynamics} for $H$ steps; sample equation~\eqref{eq:asymmetric-student}.
  \STATE Differentiate equation~\eqref{eq:total-loss}; clip the gradient norm; take one AdamW step.
 \ENDFOR
 \STATE Evaluate fixed-random-number train and validation metrics; save best and last checkpoints; apply validation early stopping.
\ENDFOR
\STATE Reload the best checkpoint; optionally solve the validation-only convex calibration in equation~\eqref{eq:signal-calibration}; save it back to the checkpoint.
\STATE Instantiate a fresh model, reload the saved checkpoint, and require validation-mean equality below $10^{-7}$.
\STATE Access the test block once; save means, distribution parameters, $S_{\mathrm{test}}=256$ scenarios, metrics, invariant checks, and structural/local certificate reports.
\end{algorithmic}
\end{algorithm}

\paragraph{Parameter roles.}
The neural parameters are enumerated before equation~\eqref{eq:total-loss}.
Measurement formulas, coordinate order/types, factors, windows, candidate grids,
refit cadence, widths, projection rules and loss weights are registered; fitted
coefficients, states, scalers and bounds are deterministic training/origin
estimates. Only $\varrho$ is optimized on validation data.

\paragraph{Implementation scope.}
The loader requires a balanced panel and rejects duplicate asset--time rows,
nonpositive prices or dollar volumes, missing factors, and recorded availability
later than observation time. It includes no learned imputer. The U.S. cohort is
training-era liquidity selected, rather than a survivorship-free historical
index; daily flow/jump measures are proxies, and interval imbalance is not a
limit-order-book representation.

\FloatBarrier

\FloatBarrier
\section{Derivations and full proofs}

\label{app:method-proof}

We give the executable constants and full proof of Theorem~\ref{thm:system}.

\subsection{Tensor contract and forecast timing}

For one minibatch, the input tensors have shapes
\begin{equation}
 \mathbf C_0:[B,N,K],\qquad
 \mathbf A_0:[B,N,N],\qquad
 \mathbf s:[B,3].
 \label{eq:appendix-input-shapes}
\end{equation}
The recurrent outputs have shapes $\widehat{\mathbf C}_{1:H}:[B,H,N,K]$ and $\widehat{\mathbf A}_{1:H}:[B,H,N,N]$; after prepending the sanitized input, the supervised paths are $[B,H+1,N,K]$ and $[B,H+1,N,N]$.  Return means and distribution parameters use $[B,H,N]$, cross-sectional matrices use $[B,H,N,N]$, and sampled returns use $[S,B,H,N]$.  The old-state update and readout timing follow Sections~\ref{sec:dynamics} and \ref{sec:decoder}.

Only the measured current state is a prediction input
(equations~\eqref{eq:return-target} and~\eqref{eq:measured-state-map}).

\subsection{Matrix implementation of the rolling factor fit}
\label{app:factor-implementation}

For equation~\eqref{eq:factor-ridge}, index chronological rows by
$q_\ell=t-L_g+\ell$, $\ell=1,\ldots,L_g$, and define

\begin{equation}
 [\mathbf X_t]_{\ell,:}=\begin{bmatrix}1&\mathbf f_{q_\ell}^{\top}\end{bmatrix},\qquad
 [\mathbf D_t^{\mathrm{lag}}]_{\ell,\ell}=w^{(L_g)}_{L_g-\ell},\qquad
 [\mathbf R_t^{\mathrm{win}}]_{\ell,i}=r_{q_\ell,i}.
 \label{eq:factor-matrix-definitions}
\end{equation}
The design, lag-weight and return matrices have shapes
$L_g\times(1+d_f)$, $L_g\times L_g$ and $L_g\times N$.
With $\mathbf D_f=\operatorname{diag}(0,1,\ldots,1)$ leaving the intercept
unpenalized, the joint solve is

\begin{equation}
 \widehat{\mathbf B}_t=
 (\mathbf X_t^\top\mathbf D_t^{\mathrm{lag}}\mathbf X_t+
  \lambda_\beta\mathbf D_f+10^{-10}\mathbf I_{1+d_f})^{-1}
 \mathbf X_t^\top\mathbf D_t^{\mathrm{lag}}\mathbf R_t^{\mathrm{win}},
 \qquad
 [\widehat{\mathbf B}_t]_{:,i}=
 \begin{bmatrix}\widehat\alpha_{t,i}\\
 \widehat{\boldsymbol\beta}_{t,i}\end{bmatrix}.
 \label{eq:factor-closed-form}
\end{equation}
The fixed $10^{-10}$ jitter stabilizes the simultaneous weighted-ridge solves.

\subsection{Train-only selection of the measured residual graph}
\label{app:graph-selection}

Let $\mathcal G_A\subset\mathbb R_{>0}$ be the ordered, registered candidate list for the Graphical-Lasso penalty and let $\mathcal T_A$ be the selected set of scoring origins inside the purged training fold.  For candidate $\alpha\in\mathcal G_A$, write $\widehat{\boldsymbol\Theta}_t(\alpha)$ and $\rho^{\varepsilon}_{t,ij}(\alpha)$ for equations~\eqref{eq:glasso} and \eqref{eq:partial-graph} evaluated with that candidate.  The immediately following standardized residual used only for candidate scoring is
\begin{equation}
 \breve z_{t+1,i}^{\varepsilon,(t)}=
 \frac{r_{t+1,i}-\widehat\alpha_{t,i}-
 \widehat{\boldsymbol\beta}_{t,i}^{\top}\mathbf f_{t+1}}
 {s_i^{\varepsilon,(t)}},
 \qquad
 \breve{\mathbf z}_{t+1}^{\varepsilon,(t)}=
 (\breve z_{t+1,1}^{\varepsilon,(t)},\ldots,
  \breve z_{t+1,N}^{\varepsilon,(t)})^\top.
 \label{eq:next-residual-score}
\end{equation}
The scoring residual uses the fitted in-window scale without subtracting the
fitted residual mean again. For support
$\mathcal E_t(\alpha)=\{(i,j):i\ne j,\ |\rho^\varepsilon_{t,ij}(\alpha)|\ge c_A\}$
and fixed instability weight $\zeta_A\ge0$, minimize

\begin{align}
 \mathcal J_A(\alpha)
 &=\frac{1}{|\mathcal T_A|}\sum_{t\in\mathcal T_A}
 \frac12\left[
 \breve{\mathbf z}_{t+1}^{\varepsilon,(t)\top}
 \widehat{\boldsymbol\Theta}_t(\alpha)
 \breve{\mathbf z}_{t+1}^{\varepsilon,(t)}
 -\log\det\widehat{\boldsymbol\Theta}_t(\alpha)\right]
 +\zeta_A\mathcal U_A(\alpha),
 \label{eq:alpha-selection}\\
 \mathcal U_A(\alpha)
 &=\frac{1}{|\mathcal T_A|-1}
 \sum_{t\in\mathcal T_A\setminus\{\min\mathcal T_A\}}
 \left[1-
 \frac{|\mathcal E_t(\alpha)\cap\mathcal E_{t^-}(\alpha)|}
 {|\mathcal E_t(\alpha)\cup\mathcal E_{t^-}(\alpha)|\vee1}\right],
 \label{eq:edge-instability}
\end{align}
where $t^-$ is the preceding selected origin, $|\cdot|$ is set cardinality, and $a\vee b=\max(a,b)$.  The selected penalty is $\widehat\alpha_G=\arg\min_{\alpha\in\mathcal G_A}\mathcal J_A(\alpha)$; an exact tie takes the first candidate in the registered order.  This selection is completed before neural training and is not differentiated through.  Graphical Lasso uses at most 500 coordinate-descent iterations with tolerance $10^{-4}$; on failure the implementation retries $1.5\alpha$ and $2.25\alpha$ and otherwise records a ridge-covariance pseudoinverse fallback.  Daily graphs are refitted every five observations and carried forward causally between refits, whereas interval BTCF graphs are refitted every observation.  Concepts, betas, and the market state are recomputed at every origin.

\subsection{The exact structural gain matrix computed by the repository}
\label{app:gain-constants}

Let $\mathbf c^{\max}\in\mathbb R_+^K$ and $\mathbf s^{\max}\in\mathbb R_+^3$ be the coordinatewise absolute bounds
\begin{equation}
 c_k^{\max}=\max(|b_k^-|,|b_k^+|),
 \qquad
 s_j^{\max}=\max(|b_{s,j}^-|,|b_{s,j}^+|),
 \label{eq:absolute-state-bounds}
\end{equation}
where $[b_{s,j}^-,b_{s,j}^+]$ is the train-defined interval of market coordinate $j\in\{1,2,3\}$.  Define
\begin{equation}
 B_C=\sqrt N\lVert\mathbf c^{\max}\rVert_2,
 \qquad
 B_e=\max_{0\leq h\leq H}\lVert\mathbf e_h\rVert_2,
 \qquad
 B_x=\sqrt{\lVert\mathbf c^{\max}\rVert_2^2+
                 \lVert\mathbf s^{\max}\rVert_2^2+B_e^2}.
 \label{eq:certificate-input-bounds}
\end{equation}
Then $\lVert\mathbf C\rVert_F\leq B_C$ on $\mathcal C$, and $B_x$ bounds a single node input to each graph encoder.

For an MLP $T$ with three learned weight matrices $\mathbf W^T_1,\mathbf W^T_2,\mathbf W^T_3$, define the implemented spectral Lipschitz proxy
\begin{equation}
 \operatorname{Lip}(T)=1.1^2\prod_{r=1}^{3}\lVert\mathbf W^T_r\rVert_2,
 \label{eq:mlp-lipschitz}
\end{equation}
Here $\|\mathbf W\|_2$ is spectral norm; each SiLU derivative is bounded by 1.1
and the final $\tanh$ is one-Lipschitz. The residual blocks are

\begin{equation}
 L_{F,C}=r_F\operatorname{Lip}(F_\theta)\sqrt{1+B_A^2},
 \qquad
 L_{F,A}=r_F\operatorname{Lip}(F_\theta)B_C.
 \label{eq:residual-block-lipschitz}
\end{equation}
The first bound follows because changing concepts changes the concatenated pair $(\mathbf C,\mathbf A\mathbf C)$ by at most $\sqrt{1+\lVert\mathbf A\rVert_2^2}$ times the concept perturbation.  The second follows from $\lVert(\mathbf A-\mathbf A')\mathbf C\rVert_F\leq\lVert\mathbf A-\mathbf A'\rVert_F\lVert\mathbf C\rVert_F$.

The code uses the conservative graph-Laplacian constants
\begin{equation}
 \overline L_A=2\sqrt{\max(1,N-1)}B_A,
 \qquad
 c_A^{\mathrm{op}}=\sqrt{\max(1,N-1)}+1.
 \label{eq:laplacian-certificate-constants}
\end{equation}
With these constants, its global concept blocks are exactly
\begin{align}
 m_{CC}
 &=\max\Big\{
 |1-\Delta\gamma_{\min}|,
 |1-\Delta\gamma_{\max}|,\nonumber\\[-2pt]
 &\hspace{4.5em}
 |1-\Delta\gamma_{\min}-\Delta D_{\max}\overline L_A|,
 |1-\Delta\gamma_{\max}-\Delta D_{\max}\overline L_A|
 \Big\}+\Delta L_{F,C},
 \label{eq:certificate-mcc}\\
 m_{CA}&=\Delta\big(D_{\max}c_A^{\mathrm{op}}B_C+L_{F,A}\big).
 \label{eq:certificate-mca}
\end{align}
The four endpoints in equation~\eqref{eq:certificate-mcc} cover the registered damping interval and the endpoints of the nonnegative diffusion spectrum; equation~\eqref{eq:certificate-mca} collects graph sensitivity of typed diffusion and the residual network.

Biases do not affect a network's Lipschitz constant but do affect its output-norm bound.  For a graph encoder $T\in\{U_\theta,V_\theta\}$, define a deterministic recurrence $b_0^T=B_x$ and, for its affine layers $r\in\{1,2,3\}$,
\begin{equation}
 b_r^T=\lVert\mathbf W_r^T\rVert_2b_{r-1}^T+\lVert\mathbf b_r^T\rVert_2,
 \label{eq:encoder-output-recurrence}
\end{equation}
where $\mathbf b_r^T$ is the learned bias.  Since $|\operatorname{SiLU}(x)|\leq|x|$ coordinatewise, no extra factor is needed in this norm recurrence.  Let $B_U=\sqrt N b_3^U$, $B_V=\sqrt N b_3^V$, $L_U=\operatorname{Lip}(U_\theta)$, and $L_V=\operatorname{Lip}(V_\theta)$.  The score and gated-proposal bounds used by the repository are
\begin{equation}
 L_S=\frac{2B_UL_U+2B_VL_V}{\sqrt{d_g}},
 \qquad
 L_G=\left(1+\frac{1}{4\tau_G}\right)L_S.
 \label{eq:graph-proposal-lipschitz}
\end{equation}
Indeed, $\lVert\mathbf U\mathbf U^\top-\mathbf U'\mathbf U'^\top\rVert_F\leq
(\lVert\mathbf U\rVert_F+\lVert\mathbf U'\rVert_F)\lVert\mathbf U-\mathbf U'\rVert_F$, and similarly for $\mathbf V$.  For scalar $g(x)=\tanh(x)\sigma((|x|-c_G)/\tau_G)$, the product rule gives $|g'(x)|\leq1+1/(4\tau_G)$ wherever differentiable, and the same bound extends through the removable point at $x=0$.  Therefore the global graph blocks are
\begin{equation}
 m_{AC}=\eta_A L_G,
 \qquad
 m_{AA}=1-\eta_A.
 \label{eq:certificate-graph-blocks}
\end{equation}
These blocks form $\mathbf M$ and equation~\eqref{eq:spectral-radius}, evaluated
by \texttt{structural\_gain\_bound} after training uniformly over registered
states and finite lead embeddings. No contraction condition is imposed.

\paragraph{Training and local diagnostics are separate objects.}
The differentiable quantity $\widehat\rho_B$ in equation~\eqref{eq:total-loss} replaces $B_C$ and $B_A$ by maxima visited in the current batch, uses the actual spectral norm of the current graph, and uses the exact largest absolute eigenvalue of the current linear typed-diffusion operator.  It remains a state-conditional regularizer, not a certified substitute for the uniform constants.  Separately, the audit estimates the four local Jacobian block norms at sampled predicted states by Jacobian-vector/vector-Jacobian power iteration and reports their local radii.  Finite power iteration need not reach the largest singular value; its estimates are not guaranteed upper bounds, even at the sampled states.

\subsection{Full proof of Theorem~\ref{thm:system}}

\paragraph{Step 1: nonexpansive state projections.}
Coordinatewise clipping is the Euclidean projection onto the closed convex box $\mathcal C$ and is nonexpansive in Frobenius norm.  Symmetrization followed by zeroing the diagonal is the orthogonal projection onto the linear space of symmetric zero-diagonal matrices.  Radial scaling by $\min\{1,B_A/\lVert\mathbf A\rVert_F\}$ is the Euclidean projection of that space onto its closed Frobenius ball.  Their composition is $\Pi_{\mathcal A}$ and maps every proposal to $\mathcal A$.  Hence equations~\eqref{eq:concept-dynamics} and \eqref{eq:graph-dynamics} preserve $\mathcal C\times\mathcal A$ from any admissible initialization.

\paragraph{Step 2: legal probability parameters.}
By Lemma~\ref{lem:typed-psd}, $\mathbf L_s(\widehat{\mathbf A}_h)\succeq\mathbf0$.  Because $q_{h,i}>\epsilon_Q$ and $\lambda_{Q,h}>0$,
\begin{equation}
 \mathbf x^\top\mathbf Q_h\mathbf x
 >2\epsilon_Q\lVert\mathbf x\rVert_2^2
 \quad\text{for every nonzero }\mathbf x\in\mathbb R^N.
 \label{eq:precision-lower-bound}
\end{equation}
Thus $\mathbf Q_h$, $\boldsymbol\Sigma_h$, and the normalized base correlation are positive definite.  Adding either correlation jitter preserves positive definiteness, so Cholesky factorization exists.  Equations~\eqref{eq:decoder-up-scale} and \eqref{eq:decoder-down-scale} have the positive floor $a_i^ra_0$, and equation~\eqref{eq:precision-parameters} enforces $\nu_h>\nu_{\min}>2$; the latent Student variable therefore has finite variance and finite first absolute moment.

\paragraph{Step 3: asymmetric centering and the numerical sampler.}
For an ideal unjittered, unfloored unit-variance Student marginal,
\begingroup
\begin{equation}
 \mathbb E[\xi_+]=\mathbb E[(-\xi)_+]
 =\frac{\sqrt{\nu-2}\,\Gamma((\nu-1)/2)}
        {2\sqrt\pi\,\Gamma(\nu/2)}
 =\kappa(\nu).
 \label{eq:kappa-proof}
\end{equation}
\endgroup
Substitution in equation~\eqref{eq:asymmetric-student} gives
$\mathbb E[\widehat y]=\mu$ for this ideal law.
For the implemented innovation, put
\begingroup
\[
 \kappa_t(\nu)=\frac{\sqrt{\nu-2}}{\sqrt{2\pi}}\,
 \mathbb E_{\chi\sim\chi^2_\nu}
       [\max\{\chi,t\}^{-1/2}],
 \qquad t=\epsilon_\chi .
\]
\endgroup
Conditional on $\chi$, a centered Gaussian with marginal variance
$B_{h,ii}$ has positive-part mean $\sqrt{B_{h,ii}/(2\pi)}$.
Thus symmetry and conditioning give the exact numerical expectation
\begingroup
\begin{equation}
 \mathbb E[\widehat y_{t,h,i}^{\mathrm{code}}]-\mu_{h,i}
 =\left[\sqrt{B_{h,ii}}\,\kappa_{\epsilon_\chi}(\nu_h)
                     -\kappa(\nu_h)\right]
              (\sigma^+_{h,i}-\sigma^-_{h,i}).
 \label{eq:jitter-mean-bias}
\end{equation}
\endgroup
When the covariance-diagonal floor is inactive,
$B_{h,ii}=1+2\epsilon_R$.
At $t=0$, the gamma inverse-half moment gives
$\kappa_0(\nu)=\kappa(\nu)$; removing both jitters then recovers exact
ideal centering. The complete-kernel bounds in
Appendix~\ref{app:quantitative-theory} include the floors, both jitters
and the deterministic centering function as implemented.

\paragraph{Step 4: finite-horizon error decomposition.}
Let $\boldsymbol\delta_h$ be the two-component state error in Theorem~\ref{thm:system}.  Apply the triangle inequality by inserting the learned next state evaluated at the reference current state.  Equation~\eqref{eq:block-gain} bounds the difference between the two learned updates, while the definition of $\boldsymbol\varepsilon_h$ bounds the remaining reference-transition defect.  Consequently,
\begin{equation}
 \boldsymbol\delta_{h+1}\leq\mathbf M\boldsymbol\delta_h+\boldsymbol\varepsilon_h.
 \label{eq:finite-defect-recurrence}
\end{equation}
All entries of $\mathbf M$ are nonnegative, so multiplying a componentwise inequality by $\mathbf M$ preserves its order. Starting from $h=0$, induction gives the uncapped finite-sum term in equation~\eqref{eq:defect-bound}.
If both trajectories follow the learned map, all defects vanish and equation~\eqref{eq:finite-horizon-gain} follows.  Independently, admissibility bounds each concept-entry difference by $b_k^+-b_k^-$; summing the squared entry bounds gives the first component of $\mathbf d$.  The triangle inequality and the graph-ball bound give $\lVert\mathbf A_h-\mathbf A'_h\rVert_F\leq2B_A$.  Taking the componentwise minimum yields equation~\eqref{eq:defect-bound}.  Only a finite matrix sum is used: no convergent infinite series or spectral-radius condition is needed.  The state-set diameter guarantees bounded admissible differences but does not force two trajectories to become closer.

\paragraph{Step 5: distribution propagation.}
On the compact state set, every fixed finite-weight MLP is Lipschitz; all positive floors keep inversion, correlation normalization, Cholesky factorization, and the Student degrees of freedom away from singular boundaries.  The theorem explicitly records the resulting distribution-kernel regularity as the decoder premise rather than silently identifying Student variables with different learned degrees of freedom.  Apply that premise between the predicted state and the reference state, then add the decoder defect by the triangle inequality, to obtain equation~\eqref{eq:distribution-bound}.

\paragraph{Step 6: risk monotonicity and calibration.}

Risk coordinates are deleted from $\boldsymbol\psi^{\mathrm{free}}$, so differentiating equation~\eqref{eq:decoder-down-scale} with respect to one held-out risk coordinate has no hidden derivative through $f_-$.  Equations~\eqref{eq:risk-weights} and \eqref{eq:conditional-monotonicity} then give a strictly positive derivative.  For calibration, the translation cancellation and affine-norm convexity established after equation~\eqref{eq:signal-calibration} prove the global one-dimensional optimum and complete the theorem.

\subsection{Configured principal instantiation}
\label{app:principal-config}

The principal calibrated U.S. daily instantiation uses a balanced panel of $N=32$ assets and $d_f=5$ factor coordinates $\{\mathrm{MKT-RF},\mathrm{SMB},\mathrm{HML},\mathrm{RMW},\mathrm{CMA}\}$, hence $K=26$.  It registers $H=5$, $\Lambda=\{5,21,63,126\}$, $L_g=126$, $L_m=21$, $\lambda_\beta=0.10$, graph candidates $\alpha_G\in\{0.01,0.03,0.10,0.30\}$ evaluated at 12 training origins, $\zeta_A=0.05$, $(c_A,\tau_A)=(0.10,0.05)$, at most 500 Graphical-Lasso iterations with tolerance $10^{-4}$, and daily graph-refit stride five.  The concept/market projection uses $(q_-,q_+)=(0.001,0.999)$ and $\eta_b=0.05$; $B_A$ uses the $0.999$ training quantile of graph Frobenius norm with a $0.05$ outward margin.  Equal-weight market aggregation, a required risk-free column, and the daily signed-dollar-volume flow proxy complete the data configuration.

Every MLP has hidden width 64.  The state model uses $d_e=12$, $d_g=24$, $\Delta=0.20$, $(\gamma_{\min},\gamma_{\max})=(0.12,0.90)$, $D_{\max}=0.15$, $b_{\max}=0.40$, $\eta_A=0.10$, $(c_G,\tau_G)=(0.10,0.05)$, $\epsilon_Q=0.02$, $\nu_{\min}=2.10$, $M_\mu=5$, $a_0=0.05$, $R_{\max}=1$, and $r_F=0.01$.  Optimization is deterministic and uses 20 maximum epochs, batch size 64, learning rate $10^{-3}$, AdamW weight decay $10^{-4}$, cosine annealing, gradient clip one, early-stopping patience six with validation-energy minimum improvement $10^{-6}$, and 16/64/256 scenarios for training/validation/final test.  The fixed loss weights are $(\lambda_C,\lambda_A,\lambda_M,\lambda_G)=(0.25,0.08,0.01,0.10)$ with $\rho_\star=0.995$.  Fixed evaluation seed 271828 supplies common random numbers.  If enabled, signal calibration searches $\varrho\in[0.05,1]$ to tolerance $10^{-5}$.  These values document the resolved repository configuration; they are not universal constants of the architecture.

The five seeds $\{1,7,19,37,73\}$ use the three chronological folds in
Table~\ref{tab:split-contract}. The 15 fitted fold--seed models each have paired
uncalibrated/calibrated evaluations (Table~\ref{tab:rolling-results}), not 30
independent fits.

\subsection{Equation-to-code audit map}

Source paths below are relative to the implementation package root.

\begin{center}

\begin{tabular}{@{}>{\raggedright\arraybackslash}p{0.25\linewidth}>{\raggedright\arraybackslash}p{0.28\linewidth}>{\raggedright\arraybackslash}p{0.38\linewidth}@{}}
\toprule
Mathematical object & Executable source & Implementation detail\\
\midrule
Equations~\eqref{eq:lag-weights}--\eqref{eq:concept-order} & \path{concepts.py} & Coordinate order, daily/interval flow modes, rolling weighted ridge\\
Equations~\eqref{eq:glasso}--\eqref{eq:partial-graph} & \path{graph.py} & Signed partial correlations, retry schedule, explicit fallback\\
Splits, state labels, scaling & \path{data/dataset.py} & Train-current-state fit scope, purge/embargo, $h=0{:}H$ auxiliary paths\\
Equations~\eqref{eq:concept-dynamics}--\eqref{eq:asymmetric-student} & \path{model.py} & Parallel old-state update, SiLU residual, SPD precision, mean correction\\
Equations~\eqref{eq:energy-score}--\eqref{eq:total-loss} & \path{losses.py} & Exact unequal all-pairs score and scaled Huber auxiliaries\\
Equation~\eqref{eq:signal-calibration} & \path{calibration.py} & Validation only, positive gate, pairwise invariance\\
Checkpoint/test protocol & \path{trainer.py}, \path{experiment.py} & Epoch train/validation only; fresh reload; final test once\\
Local certificates & \path{certificates.py} & JVP/VJP estimates are local diagnostics, not global proof\\
\bottomrule
\end{tabular}
\end{center}

Resolved configurations and saved origin/input hashes identify the evaluated data.

\FloatBarrier

\FloatBarrier
\section{Extended experimental results}
\label{sec:experiments}

\subsection{Experimental design}
\label{sec:experimental-design}
The original comparison uses the daily numerical FinMultiTime panel \citep{xu2025finmultitime}, FF5 measurements \citep{famaFrench2015}, 32 assets and five future one-observation excess log returns. Fold 1 has 80,000 scalar test targets with overlapping forecast windows. Appendix~\ref{app:experimental-protocol} specifies all dates, purged origins, inputs, preprocessing, five seeds and execution settings; Appendix~\ref{app:experimental-metrics} defines every reduction and unit. The 95,258-parameter TREFIN model uses a strict concept--graph--market interface. Its validation-only scalar changes mean amplitude without retraining the dynamics or distributional shape.

Table~\ref{tab:main-results} retains the original statistical and neural comparison. The separately specified native implementations and four task-adapted backbones have their own input channels, objectives and selection budgets (Appendices~\ref{app:matched-protocols}--\ref{app:native-calibration}); their results are not interchangeable with the original table.

% Data-exact consolidation generated by build_original_comparisons.py.
\begingroup
\fontsize{9}{10.5}\selectfont
\setlength{\tabcolsep}{2.2pt}
\renewcommand{\arraystretch}{1.05}
\newcommand{\origcompact}[2]{$#1(#2)$}
\setlength{\LTpre}{\smallskipamount}
\setlength{\LTpost}{\smallskipamount}
\setlength{\LTcapwidth}{\linewidth}
\begin{longtable}{@{}lrrrrrr@{}}
\caption{Original forecasting comparisons and fixed-checkpoint interventions. Values are five-seed means; parentheses give sample standard deviations in units of the last displayed decimal, e.g., $6.8171(66)$ denotes $6.8171\pm0.0066$. Metric multipliers apply to both quantities. Panels A--B retain their separate evaluation settings. The identical TREFIN expanding-window results appear once, with their original precision, in Table~\ref{tab:rolling-results}.}\label{tab:main-results}\label{tab:main-results-distribution}\label{tab:input-interventions}\\
\toprule
Setting & \shortstack{MSE\\$\times10^4$} & \shortstack{RMSE\\$\times10^2$} & \shortstack{MAE\\$\times10^2$} & \shortstack{ES\\$\times10^2$} & \shortstack{msIC\\$\times10^2$} & \shortstack{msIR\\$\times10^2$}\\
\midrule
\endfirsthead
\multicolumn{7}{l}{\tablename~\thetable{} (continued)}\\
\toprule
Setting & \shortstack{MSE\\$\times10^4$} & \shortstack{RMSE\\$\times10^2$} & \shortstack{MAE\\$\times10^2$} & \shortstack{ES\\$\times10^2$} & \shortstack{msIC\\$\times10^2$} & \shortstack{msIR\\$\times10^2$}\\
\midrule
\endhead
\midrule
\multicolumn{7}{r}{Continued on next page}\\
\endfoot
\bottomrule
\endlastfoot
\multicolumn{7}{@{}p{\linewidth}@{}}{\textbf{A. Main comparison.} Bold and underline indicate the best and second-best means.}\\*
ShrunkVAR & \origcompact{7.2052}{153} & \origcompact{2.6842}{28} & \origcompact{1.7456}{41} & \origcompact{9.4520}{412} & \origcompact{0.3124}{1820} & \origcompact{0.5510}{3105}\\[2pt]
\shortstack[l]{HistGradient\\Boosting} & \origcompact{7.1824}{210} & \origcompact{2.6800}{39} & \origcompact{1.7325}{55} & \origcompact{9.5015}{520} & \origcompact{0.3541}{1950} & \origcompact{0.6234}{3410}\\[2pt]
StateMLP & \origcompact{7.1513}{345} & \origcompact{2.6742}{64} & \origcompact{1.7258}{82} & \origcompact{9.3842}{614} & \origcompact{0.3805}{2104} & \origcompact{0.6845}{3850}\\[2pt]
RawHistoryMLP & \origcompact{7.2504}{512} & \origcompact{2.6927}{95} & \origcompact{1.7602}{110} & \origcompact{9.6055}{840} & \origcompact{0.2501}{2510} & \origcompact{0.4102}{4500}\\[2pt]
GRU & \origcompact{7.0856}{421} & \origcompact{2.6619}{79} & \origcompact{1.7104}{95} & \origcompact{9.2560}{550} & \origcompact{0.4208}{2215} & \origcompact{0.7850}{4120}\\[2pt]
\midrule
DLinear & \origcompact{6.9852}{315} & \origcompact{2.6430}{59} & \origcompact{1.6985}{74} & \origcompact{9.1540}{480} & \origcompact{0.4855}{2310} & \origcompact{0.9120}{4450}\\[2pt]
PatchTST & \origcompact{6.9524}{284} & \origcompact{2.6367}{53} & \origcompact{1.6912}{68} & \origcompact{9.1235}{410} & \origcompact{0.5120}{2150} & \origcompact{0.9854}{4620}\\[2pt]
iTransformer & \origcompact{6.9215}{245} & \origcompact{2.6309}{46} & \origcompact{1.6854}{55} & \origcompact{9.0842}{385} & \origcompact{0.5405}{2080} & \origcompact{1.0540}{4750}\\[2pt]
MASTER & \origcompact{6.9408}{350} & \origcompact{2.6345}{66} & \origcompact{1.6885}{80} & \origcompact{9.1055}{450} & \origcompact{\mathbf{0.6125}}{2510} & \origcompact{1.1450}{4900}\\[2pt]
TimeXer & \origcompact{6.8954}{210} & \origcompact{2.6259}{40} & \origcompact{1.6815}{50} & \origcompact{9.0520}{340} & \origcompact{0.5558}{2140} & \origcompact{1.0850}{4820}\\[2pt]
TimeMixer++ & \origcompact{6.8625}{185} & \origcompact{2.6196}{35} & \origcompact{1.6758}{42} & \origcompact{9.0185}{295} & \origcompact{0.5704}{2250} & \origcompact{\mathbf{1.1985}}{4880}\\[2pt]
Timer-XL & \origcompact{6.8552}{150} & \origcompact{2.6182}{28} & \origcompact{1.6724}{38} & \origcompact{8.9950}{250} & \origcompact{0.5755}{2300} & \origcompact{1.1520}{4950}\\[2pt]
TEDM & \origcompact{\underline{6.8415}}{220} & \origcompact{\underline{2.6156}}{42} & \origcompact{\mathbf{1.6685}}{55} & \origcompact{\mathbf{8.9650}}{280} & \origcompact{0.5650}{2410} & \origcompact{1.1305}{4920}\\[2pt]
\midrule
TREFIN (uncal.) & \origcompact{6.8542}{414} & \origcompact{2.6180}{79} & \origcompact{1.6764}{66} & \origcompact{9.0060}{359} & \origcompact{\underline{0.5864}}{2442} & \origcompact{\underline{1.1915}}{5005}\\[2pt]
TREFIN (cal.) & \origcompact{\mathbf{6.8171}}{66} & \origcompact{\mathbf{2.6110}}{13} & \origcompact{\underline{1.6704}}{3} & \origcompact{\underline{8.9744}}{160} & \origcompact{\underline{0.5864}}{2442} & \origcompact{\underline{1.1915}}{5005}\\[2pt]
\midrule
\multicolumn{7}{@{}p{\linewidth}@{}}{\textbf{B. Fixed-checkpoint input interventions.} No parameters or calibration scalars are refitted; the Full calibrated reference is the TREFIN (cal.) row in panel A.}\\*
Graph input zero & \origcompact{6.8204}{39} & \origcompact{2.6116}{7} & \origcompact{1.6711}{4} & \origcompact{9.0795}{134} & \origcompact{0.2142}{3302} & \origcompact{0.4321}{6682}\\[2pt]
Market input zero & \origcompact{6.8208}{61} & \origcompact{2.6117}{12} & \origcompact{1.6711}{5} & \origcompact{8.9761}{106} & \origcompact{0.3310}{2679} & \origcompact{0.6781}{5540}\\[2pt]
Risk inputs zero & \origcompact{6.8180}{63} & \origcompact{2.6111}{12} & \origcompact{1.6705}{3} & \origcompact{9.0305}{178} & \origcompact{0.4433}{3323} & \origcompact{0.8975}{6747}\\[2pt]
\end{longtable}
\endgroup

\subsection{Predictive performance and variation across seeds}
\label{sec:main-performance}
Calibrated TREFIN ranks first in MSE/RMSE and second in MAE/ES/msIC/msIR in the original fold-1 comparison. Relative to TEDM, its displayed MSE and RMSE means improve by $0.36\%$ and $0.18\%$, respectively; TEDM has lower MAE/ES, MASTER higher msIC, and TimeMixer++ higher msIR. These ranks describe the original fold-1 setting. Table~\ref{tab:revision-backbone-circular-block-20} reports paired tests for the matched backbone comparison. The same 15 TREFIN fits appear in the complete rolling comparison (Table~\ref{tab:rolling-results}). Calibration improves mean MSE/ES in folds 1--2 but slightly worsens both in fold 3, and fold 2 has negative mean msIC/msIR. Seed deviations describe fitting variability within each period, not independent market replications or future-market confidence intervals. The interpretation claim concerns inspectable states and conditional response constraints, rather than demonstrated human decision quality or causal identification.

\subsection{Mechanism analysis: information use, state behavior, and guarantees}
\label{sec:mechanism-analysis}
Fixed-checkpoint interventions in Table~\ref{tab:input-interventions}B measure input dependence, whereas the retrainings in Appendices~\ref{app:structural-pilot}, \ref{app:structural-retraining} and \ref{app:frozen-graph-retraining} measure performance after adaptation. Initial graph removal raises ES by about $1.17\%$, and replacing risk coordinates raises it by $0.63\%$; market-vector replacement has a smaller effect. Standardized zero means the train-fitted median, and removed initial states can regenerate during rollout. Thus these interventions alone do not establish that a channel or its evolution is indispensable. The original graph-free pilot, five-seed structural variants and three-fold Full/FrozenGraph comparison retain their distinct protocols and outcomes.

\begin{figure}[!htbp]
\centering
\includegraphics[width=.49\linewidth]{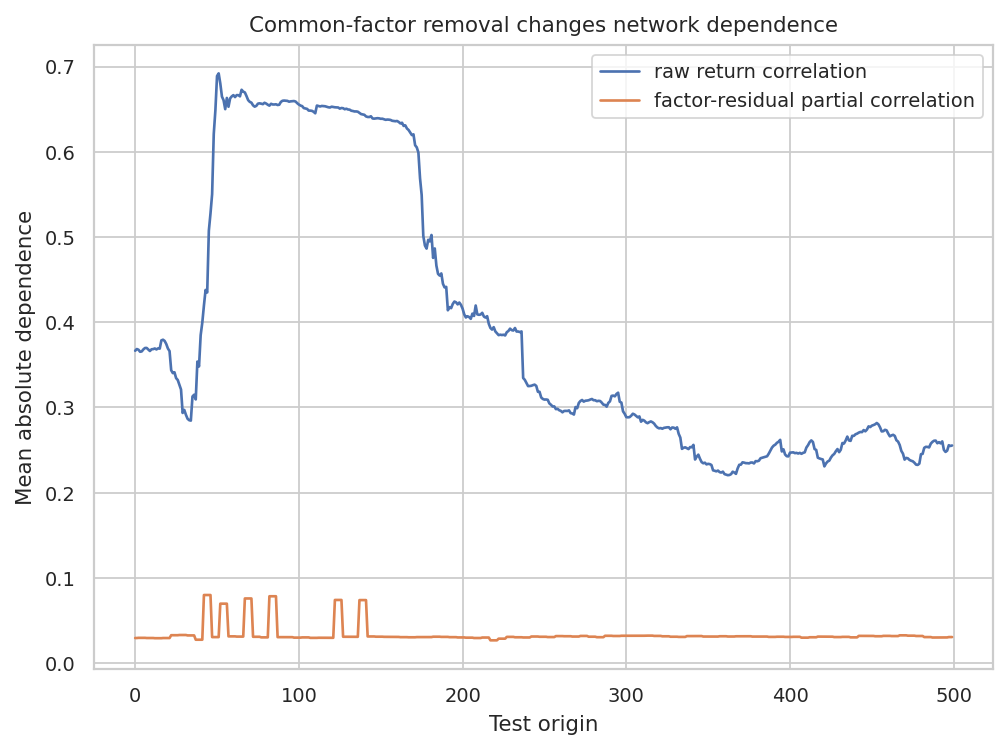}\hfill
\includegraphics[width=.49\linewidth]{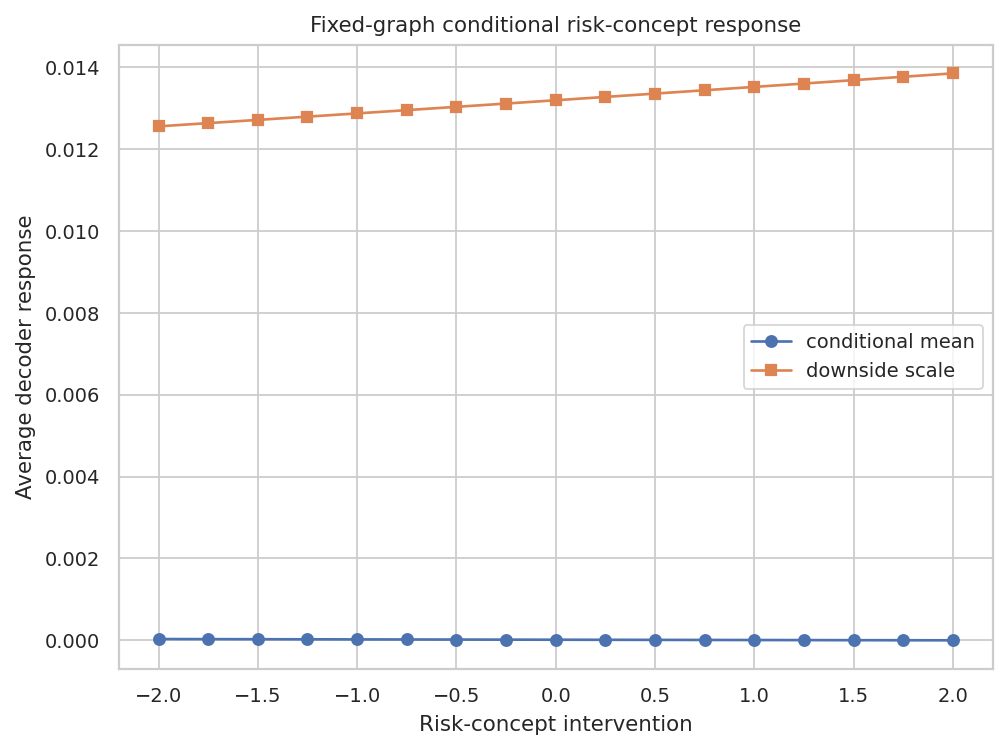}
\caption{Inspectable state and response, fold 1, seed 1. Left: raw return correlation versus factor-residual partial dependence. Right: mean and downside-scale responses to a standardized downside-semivariance coordinate at the first test origin, with all other decoder inputs fixed.}
\label{fig:main-state}
\end{figure}

Figure~\ref{fig:main-state} contrasts raw correlation with factor-residual partial dependence and shows a named-risk response. Complete future-state and direct point-mean diagnostics are in Appendices~\ref{app:persistence-reference} and \ref{app:mean-responses}; implementation checks and uniform local guarantees are in Appendices~\ref{app:theory-audit} and \ref{app:quantitative-theory}.

\begin{figure}[!htbp]
\centering
\includegraphics[width=\linewidth]{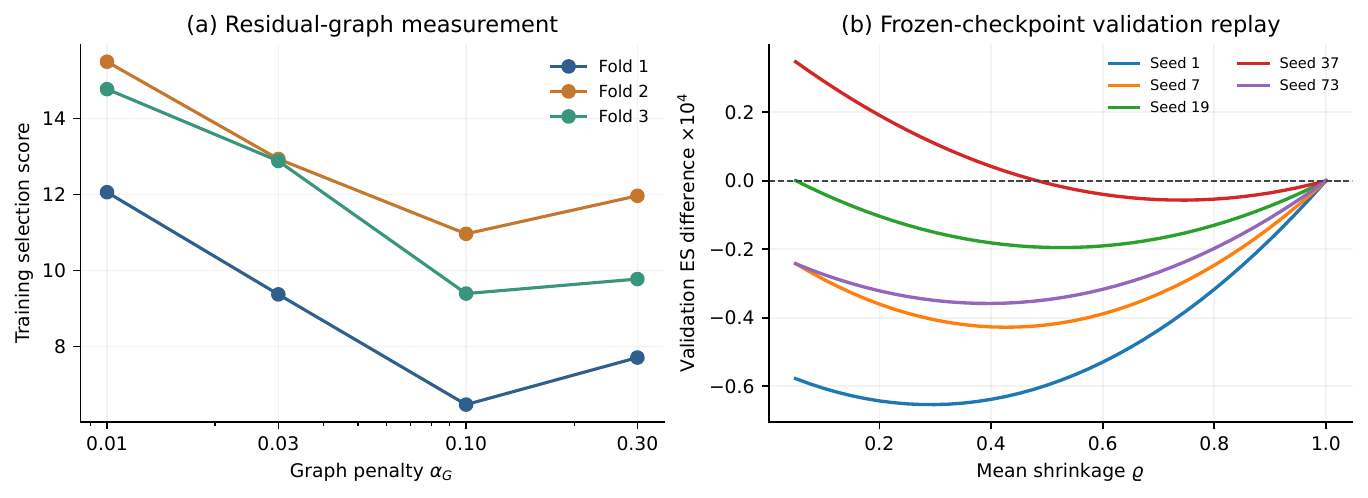}
\caption{Data-selected controls. Left: training-only residual-graph selection across three folds. Right: validation energy-score differences relative to no mean shrinkage, across five frozen checkpoints and 39 scalar settings. Each curve uses fixed scenarios; no test outcomes select either control.}
\label{fig:main-sensitivity}
\end{figure}

\subsection{Sensitivity, computational cost, and cross-domain applicability}
\label{sec:sensitivity-transfer}
Figure~\ref{fig:main-sensitivity} examines the two data-selected controls: training-only graph sparsity and validation-only mean amplitude. Appendix~\ref{app:hyperparameter-details} gives every candidate score, selected scalar and replay setting; the separate structural search in Appendix~\ref{app:structural-retraining} changes dynamics and supervision. Runtime accounting and its exclusions are given once in Appendix~\ref{app:efficiency}. The separately refitted BTCF experiment changes the asset class, sampling frequency and measurement configuration (Appendix~\ref{app:cross-domain}); it is not zero-shot transfer. Mean calibration translates scenarios, while the interval-scale protocols in Appendix~\ref{app:interval-calibration} change dispersion and report their own coverage, width and ES.

\FloatBarrier

\section{Experimental protocol and additional analyses}

\label{app:experimental-details}

\subsection{Metrics, units, and uncertainty}
\label{app:experimental-metrics}

\paragraph{Point-error reductions.}
Let $\mathcal T_{\rm te}$ be the set of eligible test origins, and let $n_{\rm te}=|\mathcal T_{\rm te}|$ be its cardinality.  Recall that $r_{t+h,i}$ is the observed excess log return for asset $i$ at lead $h$ from origin $t$, and $\mu_{t,h,i}$ denotes the corresponding decoded point forecast (the origin-explicit version of $\mu_{h,i}$ in the Methodology).  Define the scalar prediction error $e_{t,h,i}=\mu_{t,h,i}-r_{t+h,i}$.  For one fitted checkpoint the reductions are
\begin{equation}
 \begin{aligned}
 \mathrm{MSE}&=\frac{1}{n_{\rm te}HN}\sum_{t\in\mathcal T_{\rm te}}\sum_{h=1}^{H}\sum_{i=1}^{N}e_{t,h,i}^2,
 &\mathrm{RMSE}&=\sqrt{\mathrm{MSE}},\\
 \mathrm{MAE}&=\frac{1}{n_{\rm te}HN}\sum_{t\in\mathcal T_{\rm te}}\sum_{h=1}^{H}\sum_{i=1}^{N}|e_{t,h,i}|.
 \end{aligned}
 \label{eq:experimental-point-metrics}
\end{equation}
Here $N$ is the number of assets and $H$ the forecast horizon; all assets and leads have equal weight.  Raw MSE has squared-return units, while RMSE and MAE have return-decimal units.  Tables multiply MSE by $10^4$ and RMSE/MAE by $10^2$ solely for display.  We square each run's full-precision RMSE only when its older archive lacks an explicit MSE field, never the rounded table entry or the across-seed mean.

\paragraph{Distributional score.}
ES is equation~\eqref{eq:energy-score} with $B=n_{\rm te}$, where $B$ denotes the number of evaluated origins, and $S=256$ joint cross-sectional scenarios per origin and lead.  The Euclidean norm is over the $N$ assets only.  All unequal scenario pairs enter the second term, with denominator $2S(S-1)$ for the ordered-pair form.  Equivalently, the code sums each unordered pair once and divides by $S(S-1)$.  There is no division by $N$ inside the norm, and no concatenation of the $H$ leads into one vector.  Thus ES values from the 32-asset and two-asset tasks are not directly comparable in magnitude.  Table multipliers do not alter scoring or checkpoint selection.

\paragraph{Exact msIC and msIR semantics.}
For each origin $t\in\mathcal T_{\rm te}$ and asset $i\in\{1,\ldots,N\}$, define the across-lead averages
\begin{equation}
 \bar r_{t,i}=\frac1H\sum_{h=1}^H r_{t+h,i},\qquad
 \bar\mu_{t,i}=\frac1H\sum_{h=1}^H\mu_{t,h,i}.
 \label{eq:ic-centering}
\end{equation}
The bars denote averages over the $H$ future leads of a single origin--asset pair, not averages over origins or assets.  Define the corresponding population standard deviations
\begin{equation}
 s^r_{t,i}=\left[\frac1H\sum_{h=1}^H(r_{t+h,i}-\bar r_{t,i})^2\right]^{1/2},\qquad
 s^\mu_{t,i}=\left[\frac1H\sum_{h=1}^H(\mu_{t,h,i}-\bar\mu_{t,i})^2\right]^{1/2}.
 \label{eq:ic-standard-deviations}
\end{equation}
Here the superscripts $r$ and $\mu$ identify observed and forecast paths, respectively.  With the fixed numerical threshold $\epsilon_{\rm IC}=10^{-12}$, the per-origin, per-asset correlation is
\begin{equation}
 c_{t,i}=\begin{cases}
 \displaystyle\frac{H^{-1}\sum_{h=1}^{H}(r_{t+h,i}-\bar r_{t,i})(\mu_{t,h,i}-\bar\mu_{t,i})}{s^r_{t,i}s^\mu_{t,i}},
 &s^r_{t,i}s^\mu_{t,i}>\epsilon_{\rm IC},\\[3pt]
 0,&\text{otherwise}.
 \end{cases}
 \label{eq:ic-pair}
\end{equation}
The symbol $c_{t,i}$ denotes a Pearson correlation, without a rank transform.  Degenerate or numerically near-constant path pairs receive zero and remain in the averages; the archive also records the fraction passing the threshold.  Define $\bar c_i=n_{\rm te}^{-1}\sum_{t\in\mathcal T_{\rm te}}c_{t,i}$ and $s_i^c=[n_{\rm te}^{-1}\sum_{t\in\mathcal T_{\rm te}}(c_{t,i}-\bar c_i)^2]^{1/2}$, the mean and population standard deviation across origins for asset $i$.  Then
\begin{equation}
 \mathrm{msIC}=\frac1N\sum_{i=1}^N\bar c_i,\qquad
 \mathrm{msIR}=\frac1N\sum_{i=1}^N\frac{\bar c_i}{\max(s_i^c,\epsilon_{\rm IC})}.
 \label{eq:information-reductions}
\end{equation}
The ratio is computed per asset before averaging; it is neither the ratio of two cross-asset averages nor an annualized trading Sharpe ratio.  Multiplication by $10^2$ is display scaling, not annualization.  With only five leads, these correlations can be noisy.  Positive mean shrinkage leaves the mathematical correlation unchanged, except for floating-point effects or a change in the threshold-validity mask.  This explains the paired TREFIN rows without claiming new ranking information from calibration.

\paragraph{Seed aggregation and inference.}
Let $m_j$ denote any one scalar metric from seed index $j\in\{1,\ldots,J\}$, with $J=5$.  We report $\bar m=J^{-1}\sum_jm_j$ and $s_m=[(J-1)^{-1}\sum_j(m_j-\bar m)^2]^{1/2}$.  The symbol $s_m$ is a sample standard deviation over fitted models; it is not the per-path population standard deviation in equation~\eqref{eq:ic-standard-deviations}.  We do not average predictions into an ensemble before computing the table.  Common test observations induce dependence between model evaluations, and overlapping horizons induce temporal dependence.  Summary means and deviations alone do not support a paired significance test.  No significance claim is attached to the main-table ranking.  The completed comparisons in Appendix~\ref{app:paired-comparisons} use seed-averaged per-origin losses, preserving assets and leads within each origin and resampling consecutive-origin blocks.

\subsection{Data, splits, and reproducible configuration}
\label{app:experimental-protocol}

\begin{table}[!htbp]
\centering
\caption{Exact date blocks and usable origin counts.  Counts include history requirements and horizon-boundary purging.  Folds are not pooled when reporting seed standard deviations.}
\label{tab:split-contract}

\setlength{\tabcolsep}{3pt}
\begin{tabular}{@{}cllr@{}}
\toprule
Fold & Split & Inclusive data-date block & Usable origins\\
\midrule
1 & Train & 2009-01-02--2017-12-29 & 2,135\\
& Validation & 2018-01-02--2019-12-31 & \fcnum{498} \\
& Test & 2020-01-02--2021-12-31 & \fcnum{500} \\
2 & Train & 2009-01-02--2019-12-31 & 2,638\\
& Validation & 2020-01-02--2021-12-31 & \fcnum{500} \\
& Test & 2022-01-03--2023-12-29 & \fcnum{496} \\
3 & Train & 2009-01-02--2021-12-31 & 3,143\\
& Validation & 2022-01-03--2023-12-29 & \fcnum{496} \\
& Test & 2024-01-02--2025-03-28 & \fcnum{306} \\
\bottomrule
\end{tabular}
\end{table}

\paragraph{Universe and input semantics.}
The archived asset order is AAPL, AMZN, BA, BIDU, BKNG, C, CAT, CMCSA, CVX, DIS, EBAY, GE, GILD, GOOG, GS, HAL, IBM, INTC, JNJ, JPM, KO, MRK, MSFT, MU, ORCL, PFE, QCOM, T, V, WFC, WMT, XOM.  This is a retrospectively coverage-filtered balanced cohort with training-era liquidity selection, not a historical index-membership reconstruction.  The factor order is MKT\_RF, SMB, HML, RMW, CMA.  Factor returns and the risk-free series are converted consistently to decimal units; the interval risk-free log return is formed by the code's \texttt{log1p} conversion.  The numerical OHLCV artifact provides the observed price/volume inputs, where OHLCV denotes open, high, low, close, and volume.  Upstream corporate-action adjustment flags and first-release factor vintages are not independently established by the archive.  Thus causal processing means no later observation enters an earlier state under the stored observation-time contract; it does not certify a first-publication-time historical reconstruction.

\paragraph{Boundary handling and rolling evaluation.}
The date blocks in Table~\ref{tab:split-contract} identify allowed observations; they are not identical to the first and last forecast origins.  For example, fold 1 begins forecasting on 2009-07-02 after the lookback requirement, its last training origin is 2017-12-21, and its last test origin is 2021-12-23.  Their future labels remain inside their assigned blocks.  Five-observation boundary purging removes origins whose complete target path would cross a split boundary.  During a test period, each later forecast may use observations already realized by its origin, but model parameters and train-derived scalers remain frozen.  This is rolling-origin prediction, not a single forecast made at the beginning of the entire test period.

\paragraph{Hyperparameters and realized selections.}
Appendix~\ref{app:principal-config} records every principal data, architecture, loss, and optimizer constant.  Table~\ref{tab:configuration-summary} collects the execution-relevant choices and separates fixed values from fitted quantities.  In particular, the configured placeholder \texttt{graph\_alpha: 0.03} is overridden by training-only candidate selection: the effective value is $\widehat\alpha_G=0.10$ in all three U.S. folds, as recorded in \texttt{prepared\_metadata.json}.  The selected penalty is not a backpropagated parameter.  Rolling factor betas are independently re-estimated at each origin, not learned by the neural optimizer.

\begin{table}[!htbp]
\centering
\caption{Principal U.S. configuration.  Detailed mathematical meanings and remaining numerical safeguards are specified in Appendix~\ref{app:principal-config}.}
\label{tab:configuration-summary}
\label{tab:revision-resolved-trefin}

\fontsize{9}{10.5}\selectfont
\begin{tabular}{@{}p{.31\linewidth}p{.61\linewidth}@{}}
\toprule
Group & Values and fit scope\\
\midrule
Observed state & 32 assets; 26 concepts; 3 market coordinates; FF5 factors\\
Lookbacks & Concept lengths 5/21/63/126; graph 126; market 21; forecast 5\\
Graph measurement & Ridge 0.10; four graph penalties; 12 training scoring origins; selected 0.10; refit every 5 observations\\
Neural widths & Hidden 64; lead embedding 12; graph embedding 24\\
Transition & Step 0.20; damping range 0.12--0.90; diffusion cap 0.15; forcing cap 0.40; graph refresh 0.10; additive residual scale 0.01\\
Decoder & Precision floor 0.02; degrees-of-freedom lower bound 2.1; mean multiplier 5; scale floor 0.05; risk-strength cap 1\\
Loss coefficients & Concept 0.25; graph 0.08; monotonicity audit 0.01; sensitivity penalty 0.10; radius target 0.995\\
Optimizer & AdamW; learning rate 0.001; weight decay 0.0001; cosine schedule with 20-epoch period; norm clip 1\\
Training budget & Batch 64; at most 20 epochs; patience 6; minimum validation-ES improvement $10^{-6}$\\
Scenarios and RNG & Train 16; validation 64; test 256; evaluation seed 271828; training seeds 1/7/19/37/73\\
Post-fit selection & One positive mean scalar on validation; bounds [0.05,1]; tolerance $10^{-5}$; dynamics unchanged\\
Saved artifacts & Resolved configuration, input hashes, prepared states, best/last checkpoints, epoch logs, test forecasts, audits, figures\\
\bottomrule
\end{tabular}
\end{table}

\paragraph{Execution and reproducibility.}
The principal archives use Python 3.12.3, PyTorch 2.8.0+cu128 and an NVIDIA GeForce RTX 4090, with recorded seeds and deterministic settings. Epoch evaluation uses only train/validation data. A fresh instance reloads the selected checkpoint and reproduces validation means within $10^{-7}$ maximum absolute error before final testing saves means, scenarios, targets, origins and distribution parameters. Held-out interventions are diagnostic only. Asset/origin arrays and preprocessing/input hashes identify each dataset; Appendices~\ref{app:matched-protocols} and \ref{app:resolved-comparisons} specify the additional comparisons.

\subsection{Retrained graph-free pilot and interpretation of ablations}
\label{app:structural-pilot}

The original archive contains one structurally graph-free retraining pilot.  It uses fold 1, seed 1, the uncalibrated reference configuration, and the same prepared data.  The ablated implementation forces the graph to zero at initialization, every transition, and decoding.  Graph-related parameter tensors remain registered, so its registered parameter count of 95,258 does not imply that all those parameters influence predictions.  The run trains for 10 epochs, selects epoch 4 by validation ES, reloads the checkpoint, and then evaluates the test split.  The historical resolved configuration retains graph-loss weight 0.08; because the graph output is fixed at zero, that graph-target term is parameter-independent.  The completed five-seed structural study in Appendix~\ref{app:structural-retraining} removes that constant by setting its coefficient to zero.  Both fixed and validation-selected five-seed configurations are reported separately from this historical pilot.

\begin{table}[!htbp]
\centering
\caption{Original graph-free retraining pilot, fold 1, seed 1. Both rows are uncalibrated single-run results; scales follow Table~\ref{tab:main-results}. The matched five-seed structural comparisons are in Appendix~\ref{app:structural-retraining}.}
\label{tab:retrained-pilot}

\setlength{\tabcolsep}{4pt}
\begin{tabular}{@{}lrrrrrr@{}}
\toprule
Model & MSE & RMSE & MAE & ES & msIC & msIR\\
\midrule
Full, seed 1 & \fcnum{6.9169} & \fcnum{2.6300} & \fcnum{1.6868} & \fcnum{9.0526} & \fcnum{0.7330} & \fcnum{1.5002} \\
Graph-free, retrained & \fcnum{6.8495} & \fcnum{2.6171} & \fcnum{1.6750} & \fcnum{9.0557} & \fcnum{0.9333} & \fcnum{1.9062} \\
\bottomrule
\end{tabular}
\end{table}

The graph-free model has slightly worse ES but better point errors and information metrics in this pilot.  For ES, the archived mean per-origin loss difference (graph-free minus full) is $3.14\times10^{-5}$ in raw units.  Circular block bootstrap with block length five, 2,000 replicates, and random seed 314161 gives the 95\% interval $[-3.10\times10^{-4},\,3.77\times10^{-4}]$.  Each resampling unit is a consecutive-origin block; the cross-section and all five leads remain grouped within an origin.  These paired estimates describe the original single-seed pilot.  The matched five-seed comparisons in Appendix~\ref{app:structural-retraining} additionally test the full graph pathway, propagation types and state supervision under fixed and validation-selected settings.

\subsection{Sensitivity and training behavior}
\label{app:hyperparameter-details}

\paragraph{Graph-measurement selection.}
Table~\ref{tab:graph-sensitivity} reports the complete archived candidate scores from equation~\eqref{eq:alpha-selection}.  The criterion is next-residual Gaussian negative log likelihood plus 0.05 times edge-support instability, evaluated only at 12 selected training origins in each fold.  Every fold selects 0.10, but the score need not vary monotonically with sparsity.  Candidates 0.01 and 0.03 also trigger substantially more solver fallbacks in the selection runs.  Thus the chosen value reflects both predictive residual fit and the explicitly implemented estimation procedure.  This table is a sensitivity analysis of preprocessing selection, not a test-error sweep over four retrained forecasting systems.

\begin{table}[!htbp]
\centering
\caption{Training-only graph-selection score (lower is better), with fallback counts in parentheses out of 12 scoring origins.  Bold marks the selected candidate within each fold.}
\label{tab:graph-sensitivity}

\begin{tabular}{@{}crrr@{}}
\toprule
Graph penalty & Fold 1 & Fold 2 & Fold 3\\
\midrule
0.01 & 12.0613 (11) & 15.4976 (11) & 14.7760 (11)\\
0.03 & 9.3710 (7) & 12.9363 (9) & 12.8833 (10)\\
0.10 & \textbf{6.4681} (2) & \textbf{10.9653} (1) & \textbf{9.3920} (2)\\
0.30 & 7.7068 (0) & 11.9670 (1) & 9.7746 (1)\\
\bottomrule
\end{tabular}
\end{table}

\paragraph{Validation-selected mean amplitude.}
The selected $\varrho$ has five-seed mean $\pm$ sample standard deviation $0.4779\pm0.1597$, $0.4305\pm0.0555$, and $0.0720\pm0.0492$ in folds 1--3.  Across all 15 calibrations it ranges from 0.05 to 0.7179.  Every archived validation ES improves, by a mean $9.97\times10^{-5}$ in raw units.  This is expected because the unchanged model at $\varrho=1$ remains an admissible endpoint; it is not independent evidence of test improvement.  Four of five fold-3 optima are at the lower bound, consistent with a particularly weak validation-period mean signal.  The slightly worse fold-3 test errors in Table~\ref{tab:rolling-results} demonstrate the distinction between optimizing a convex validation objective and guaranteeing generalization.

For Figure~\ref{fig:main-sensitivity}, we additionally reload all five fold-1 checkpoints leave weights fixed, temporarily set the mean scalar to one in memory, and collect 64 validation scenarios using seed 271845.  We evaluate $\varrho$ on 39 equally spaced points from 0.05 to one with identical realized innovations within each run.  ES differences require only the first energy term because the pairwise term cancels.  The grid minimizers for training seeds 1, 7, 19, 37, and 73 are 0.300, 0.425, 0.525, 0.750, and 0.400, respectively.  All discrete second differences are nonnegative within $10^{-12}$ tolerance.  This supplementary replay uses CPU PyTorch; its random draws need not equal the original GPU draws.  Checkpoint hashes are verified unchanged, no test predictions are generated, and these grid minimizers do not replace the archived scalar choices.

\begin{figure}[!htbp]
\centering
\includegraphics[width=.49\linewidth]{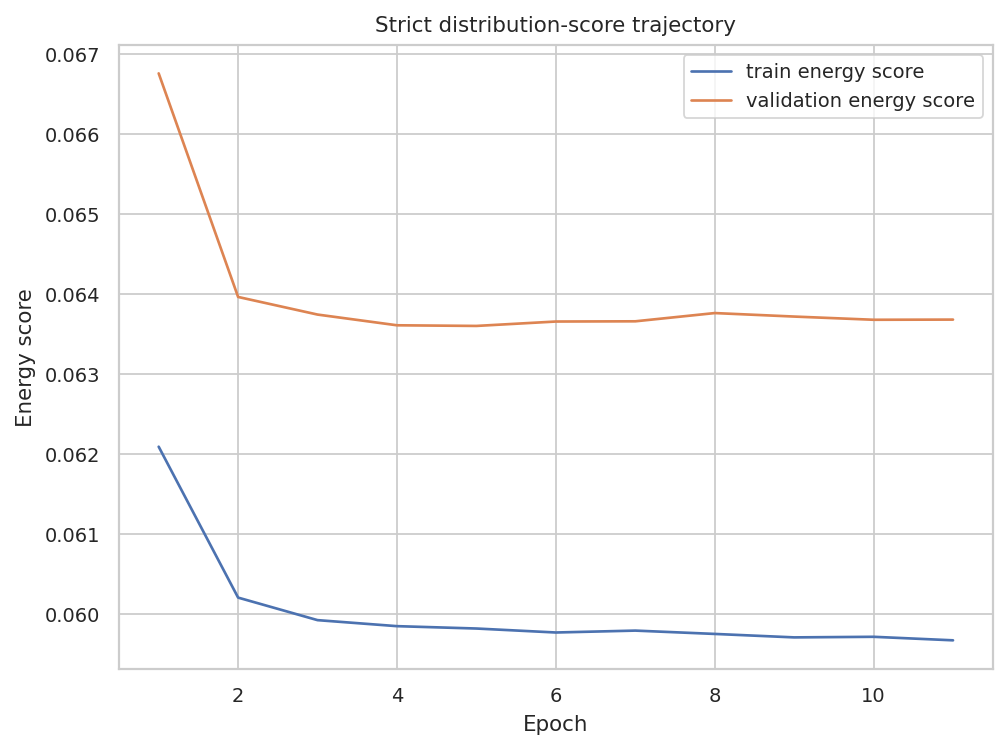}\hfill
\includegraphics[width=.49\linewidth]{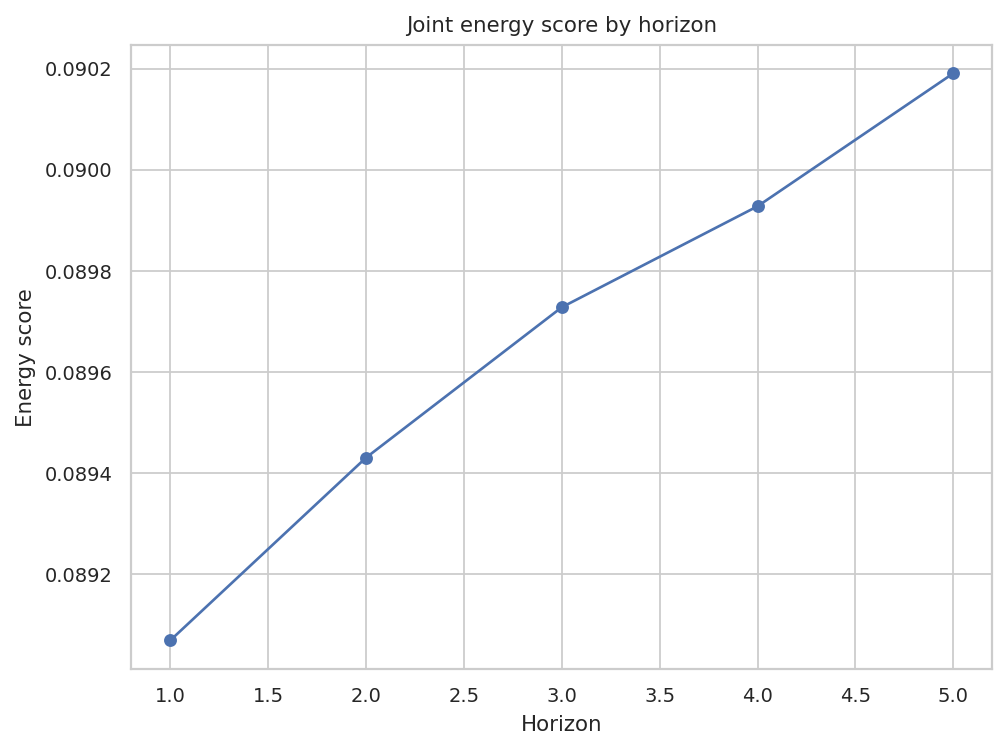}
\caption{Archived learning and forecast diagnostics for fold 1, seed 1.  Left: train/validation distribution-loss history; right: final calibrated test ES by lead.  The panels use different evaluation sample counts and periods, so their absolute vertical values are not a common train--test scale comparison.  No per-epoch test curve is used.}
\label{fig:learning-and-error}
\end{figure}

\paragraph{Learning dynamics.}
Figure~\ref{fig:learning-and-error} reuses the saved fold-1, seed-1 loss curve and leadwise energy scores.  Train/validation curves are evaluated after each epoch under fixed evaluation draws, whereas test results are computed only after selection.  Auxiliary penalties and ES have different scales, so changes in total loss and forecast error are not numerically interchangeable.  The displayed leadwise ES rises from approximately 0.0891 at the first lead to 0.0902 at the fifth; this is a within-task descriptive pattern, not a horizon-generalization study beyond the trained five-step horizon.

\subsection{State trajectories and distributional diagnostics}
\label{app:state-diagnostics}

\begin{figure}[!htbp]
\centering
\includegraphics[width=\linewidth]{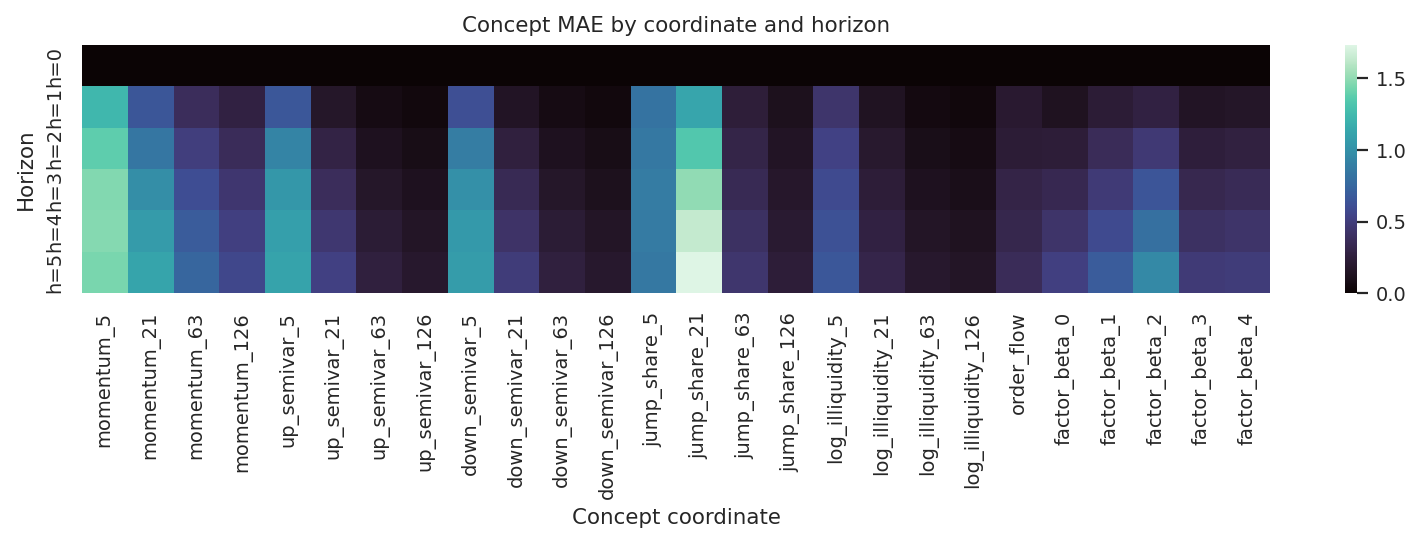}\\[3pt]
\includegraphics[width=.62\linewidth]{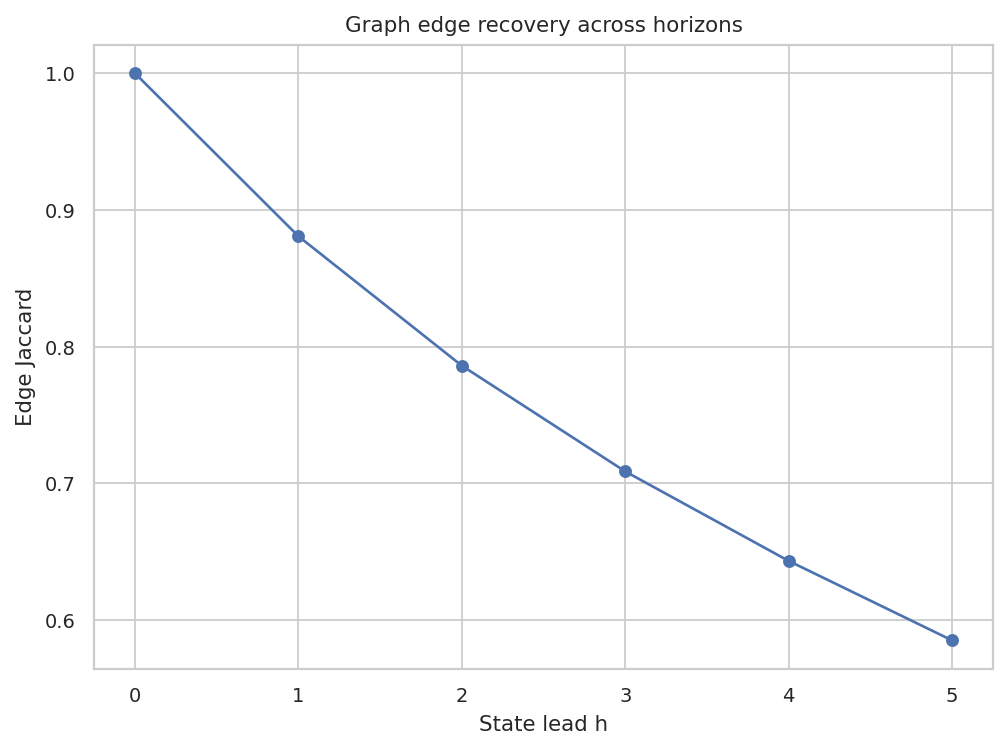}
\caption{Concept and graph-path diagnostics for the calibrated fold-1, seed-1 run.  Top: robust-standardized absolute concept error, averaged over origins and assets.  Bottom: thresholded graph-support overlap by lead.  Zero-lead agreement is anchored input agreement; subsequent columns/points describe predicted future states.  These measurements test the state interface against its explicitly defined auxiliary targets.}
\label{fig:concept-graph-diagnostics}
\end{figure}

\paragraph{Concept extrapolation.}
The heatmap in Figure~\ref{fig:concept-graph-diagnostics} averages absolute error between predicted and measured projected concept coordinates over test origins and assets, retaining coordinate and lead axes.  Values are in the model's robust-standardized units, not original return or volume units.  The input row at lead zero is anchored by construction and is not a forecast achievement.  Errors differ substantially across coordinates: the 21-observation jump-share proxy is among the largest, and short-window risk/momentum coordinates generally change more rapidly than long-window measurements.  The error pattern makes the state approximation falsifiable.  Appendix~\ref{app:persistence-reference} supplies the matched persistence comparison. Learned dynamics lower aggregate concept MAE by $4.64\%$, $6.82\%$ and $9.12\%$ in folds 1--3, with every coordinate and lead reported separately.

\paragraph{Graph support.}
The adjacent panel compares predicted and measured graph supports after thresholding absolute edge weights at 0.05.  It averages per-origin intersection-over-union values; an empty union is assigned zero by the implementation.  The curve falls from the anchored value one at lead zero to approximately 0.59 at lead five.  This quantifies deterioration in the measured edge-support match, not recovery of a true causal network.  The target graphs are themselves estimated and are causally carried forward between five-observation refits, which can make short-lead support persistence easier to achieve.
Graph persistence has higher support IoU in all 15 fold/lead comparisons. Support IoU omits the signed weights used by typed propagation, graph-aggregated decoder inputs and return precision; the complete graph pathway is evaluated by matched retraining in Appendix~\ref{app:structural-retraining}.

\begin{figure}[!htbp]
\centering
\includegraphics[width=.49\linewidth]{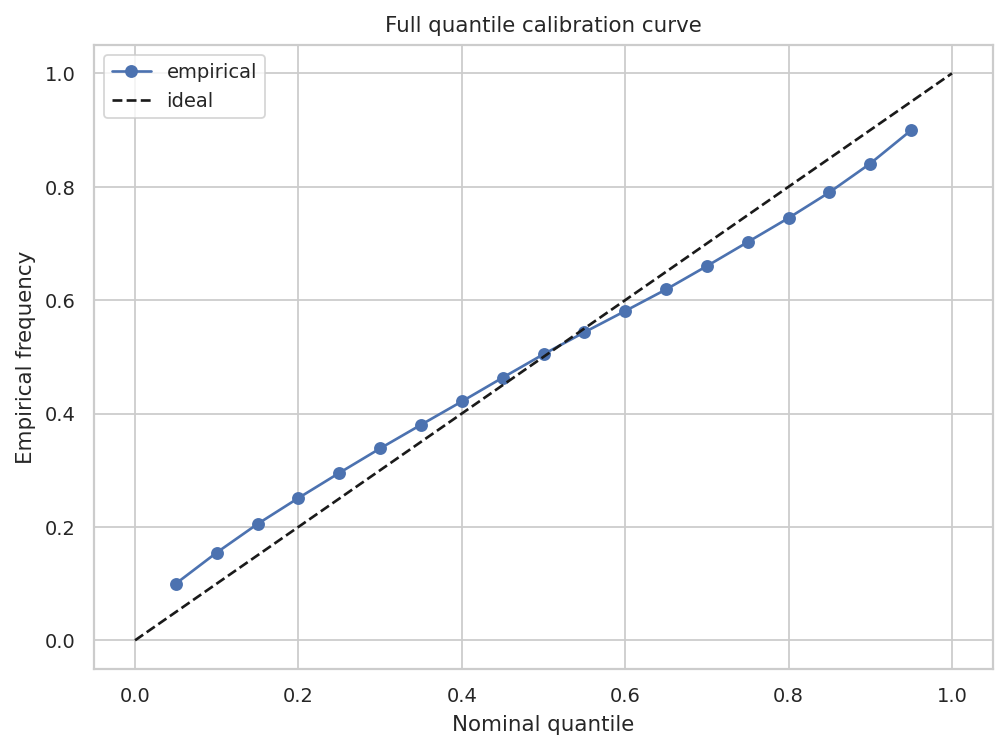}\hfill
\includegraphics[width=.49\linewidth]{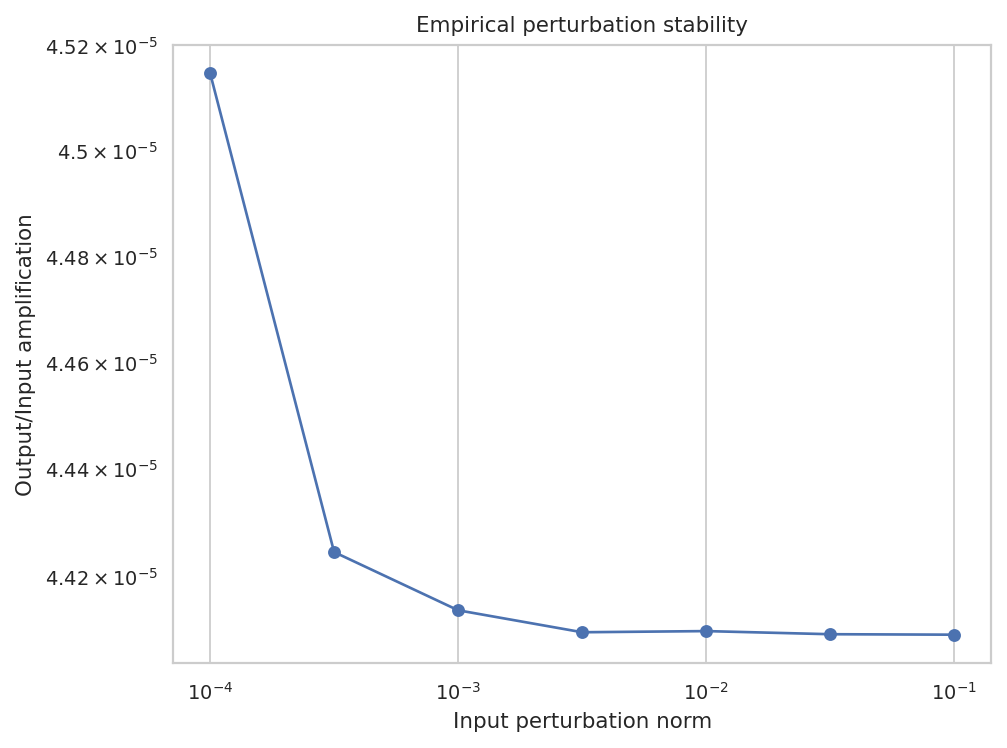}
\caption{Different meanings of reliability, illustrated by the archived calibrated fold-1, seed-1 run.  Left: empirical frequency below each forecast quantile versus its nominal probability; deviation from the diagonal shows imperfect distributional calibration.  Right: mean-forecast perturbation amplification at one origin along one fixed random concept-space direction.  Small directional response is not a worst-case Lipschitz bound and does not imply calibrated predictive uncertainty.}
\label{fig:coverage-and-perturbation}
\end{figure}

\paragraph{Coverage is distinct from signal shrinkage.}
For a nominal interval probability, the code takes the corresponding equal-tailed empirical quantiles of the 256 marginal scenarios and reports the fraction of scalar labels within them.  For nominal 90\% intervals, the calibrated coverage is $80.123\pm0.289\%$, $85.795\pm0.849\%$, and $86.540\pm0.356\%$ across seeds in folds 1--3; the deviations are percentage points.  Figure~\ref{fig:coverage-and-perturbation} shows the associated empirical quantile curve for the representative fold-1 run.  Its discrepancy from the diagonal indicates distributional miscalibration.  Since $\varrho$ only translates scenarios and leaves each forecast's width unchanged, its successful validation selection cannot resolve this tail-coverage error in general.
Appendix~\ref{app:interval-calibration} evaluates fixed validation scaling and a separate causal rolling update using only completed forecast outcomes. The latter gives average coverage $88.652\%$, $90.422\%$ and $89.125\%$ across the three folds, with interval widths and ES reported alongside coverage.

\subsection{System-level theory audit: what was actually checked}
\label{app:theory-audit}

\begin{table}[!htbp]
\centering
\caption{Audit scope and observed outcomes across the 15 U.S. fitted state models.  Calibrated/uncalibrated copies are not counted twice because mean shrinkage leaves the audited state dynamics unchanged.  Numerical checks corroborate implementation; the analytic arguments establish the structural properties.}
\label{tab:theory-audit}

\begin{tabular}{@{}>{\raggedright\arraybackslash}p{.27\linewidth}>{\raggedright\arraybackslash}p{.35\linewidth}>{\raggedright\arraybackslash}p{.30\linewidth}@{}}
\toprule
Property & Actual audit domain & Observed outcome\\
\midrule
State feasibility & First test origin; predicted five-step path & Graph symmetry/diagonal errors 0; box violation 0\\
Positive precision & First test origin; all five leads & Minimum eigenvalue across runs $\geq0.1048$\\
Conditional risk response & First test origin; one risk coordinate; 17 fixed-graph decoder interventions & All slopes positive; minimum $\geq3.01\times10^{-4}$\\
Local sensitivity estimate & 8 origins per train/validation/test split, 5 leads, 15 models; 4 power iterations & 1,800 states; largest estimated block-matrix radius 0.9740\\
Original structural sensitivity summary & Conservative registered-box constants after fitting & Radius range 43.36--60.65; refined bounds in Appendix~\ref{app:quantitative-theory}\\
Calibration translation & Archived validation scenarios; first scenario pair checked numerically & Maximum pairwise-difference discrepancy $5.56\times10^{-17}$\\
\bottomrule
\end{tabular}
\end{table}

The conditional risk experiment uses the first risk coordinate, the five-observation downside-semivariance concept.  At the first test origin, it varies the coordinate jointly for all assets over 17 equally spaced standardized values from $-2$ to $2$, while holding the decoder graph, other concept coordinates, market state, and lead fixed.  The reported finite-difference slopes are slopes of the average downside scale with respect to this common coordinate setting, not asset-specific causal effects.  The analytic coordinatewise derivative in equation~\eqref{eq:conditional-monotonicity} has a broader domain than this sampled numerical check; closed-loop interventions that also alter future states are not covered by the same derivative claim.

For local sensitivity, up to eight evenly spaced origins per split and all five predicted steps are evaluated with four Jacobian-vector/vector-Jacobian power iterations per block norm. Estimated radii below one cannot exclude larger norms in unsampled directions or after more iterations. Conversely, the conservative registered-box radii do not prove realized instability. The uniform neighborhood bounds, 480-trajectory evaluation, containment budgets and decoder coefficients are reported in Appendix~\ref{app:quantitative-theory}; their reference-law comparison retains transition and decoder defects.

The perturbation panel in Figure~\ref{fig:coverage-and-perturbation} changes the initial concept tensor along one unit-Frobenius-norm Gaussian direction drawn with seed 90210, at seven perturbation magnitudes from $10^{-4}$ to $10^{-1}$.  It reports the Frobenius norm of the change in the complete five-lead mean tensor divided by the perturbation magnitude.  The market state and initial graph are fixed.  This is a realized directional response of the calibrated forecast; shrinking its mean also shrinks this diagnostic.  It is not evidence that the recurrent state map has a smaller worst-case gain.

\subsection{Efficiency and computational accounting}
\label{app:efficiency}

\begin{table}[!htbp]
\centering
\caption{Archived wall-clock stages in seconds, mean $\pm$ sample standard deviation over the 15 U.S. fold--seed settings on RTX 4090.  Cross-fold variability includes different numbers of origins and selected epochs.  Stage totals are not matched baseline speed comparisons.}
\label{tab:runtime}

\begin{tabular}{@{}lrr@{}}
\toprule
Stage & Uncalibrated & Calibrated\\
\midrule
Training, epoch evaluation, selection & $74.15\pm10.69$ & $77.98\pm11.24$\\
Prediction, scoring, diagnostic input interventions & $34.35\pm4.75$ & $34.31\pm4.86$\\
\bottomrule
\end{tabular}
\end{table}

The training stage includes forward/backward optimization, complete post-epoch train/validation metrics, checkpoint selection, and optional scalar calibration.  The archived prediction timer includes lightweight diagnostic-model scoring and the three input interventions alongside forecasting, so its total measures combined diagnostic evaluation.  These stages exclude the subsequent theory audit and do not measure peak device memory.  Cached state preparation is shared across seeds; cold end-to-end runtime additionally includes rolling factor regressions and Graphical-Lasso fits.
For computational scaling, keep model widths fixed and consider one forecast origin with $N$ assets, $H$ leads, and $S$ scenarios per lead.  Dense graph/state operations require quadratic cross-sectional storage per lead, and dense precision inversion/Cholesky costs $O(HN^3)$ arithmetic.  Applying the resulting factors to scenario shocks costs $O(SHN^2)$.  Saving all scenarios requires $O(SHN)$ storage per origin.  Here $O(\cdot)$ denotes asymptotic order up to fixed-width constants.  Exact all-pairs ES evaluation has an additional $O(S^2HN)$ distance-computation cost per origin.  The implementation uses dense linear algebra even when the measured graph has small or zero edge weights.  Scalability to substantially larger asset universes requires a separate benchmark.

\subsection{Cross-domain refitting on BTCF}
\label{app:cross-domain}

\paragraph{A distinct financial measurement regime.}
The BTCF artifact distributed with FinTSBridge \citep{wang2025fintsbridge} contains hourly observations of Bitcoin spot and perpetual futures.  We use its two price/volume series and official chronological block boundaries, reformulated as future excess log-return prediction.  The sole observed factor is the equal-weight contemporaneous spot/futures log return, denoted BTC\_COMMON in the data.  It is used only up to the current origin when measuring betas and residuals.  The risk-free series is explicitly zero.  Unlike the daily flow proxy, the flow coordinate uses twice taker-buy base volume divided by total base volume, minus one, for each recorded interval.  This is still interval-aggregated flow, not a limit-order-book representation.

The official preprocessed artifact does not recover original absolute price levels; the adapter exponentiates relative log prices so their successive log differences match the supplied series.  Absolute dollar volumes therefore contain an unavailable normalization constant and are not directly comparable across the two instruments.  The source has 73 non-unit-hour gaps, which are retained as consecutive observed-sequence steps rather than imputed.  Thus a five-step prediction spans five subsequent records and need not always span exactly five clock hours.  These boundaries prevent presenting the experiment as a new raw-tick or fully point-in-time microstructure benchmark.

\paragraph{Configuration and results.}
The model is refitted from scratch with seed 1.  With one factor and four concept lookbacks, it has 22 asset-level concept coordinates and 56,086 trainable parameters.  Concept lookbacks remain 5/21/63/126 observations; the graph lookback is 512, the market lookback is 21, and the graph is refitted at every observation.  Hidden/lead/graph-embedding widths are 48/8/16.  Batch size is 256, the epoch ceiling is 12, and patience is four; the remaining transition constants and loss weights follow the principal configuration.  No post-training mean-shrinkage step is used in this archived run.  The best validation checkpoint is epoch 10 of 12 completed epochs.  Training-stage time is 266.09 seconds on the archived GPU setup.

The usable train/validation/test origin counts are 29,593/4,298/8,597.  The test block begins 2023-12-08 03:00 and ends 2024-11-30 23:00, with origins purged at its end to keep all five labels in the block.  Table~\ref{tab:btcf} reports the single run without artificial seed deviations.  Because this changes the universe, factor construction, sampling frequency, and width, it establishes that the measurement contract can be instantiated in another domain.  It does not isolate a transfer benefit, demonstrate zero-shot generalization, or justify comparison to published price-level metrics on the original task.

\begin{table}[!htbp]
\centering
\caption{BTCF refitting experiment, seed 1; all values are in raw units.  ES is two-dimensional per lead, unlike the 32-dimensional U.S. task.  No multi-seed uncertainty is implied.}
\label{tab:btcf}

\begin{tabular}{@{}lrrrrrr@{}}
\toprule
Model & MSE & RMSE & MAE & ES & msIC & msIR\\
\midrule
TREFIN & \fcnum{0.00003055} & \fcnum{0.005527} & \fcnum{0.003624} & \fcnum{0.003833} & \fcnum{0.002470} & \fcnum{0.005015} \\
\bottomrule
\end{tabular}
\end{table}

\paragraph{Evidence scope.}
The original comparison, BTCF refit and completed studies in Appendices~\ref{app:completed-experiments}--\ref{app:resolved-comparisons} answer their declared tasks and are not pooled into a single generalization claim.

\FloatBarrier

\section{Quantitative state-to-distribution guarantees}
\label{app:quantitative-theory}

This appendix constructs uniform local bounds for the fitted concept--graph transition and complete return kernel. The quantitative state guarantee combines an architecture-specific matrix on each rollout neighborhood with prefix containment, including nonzero transition defects. Throughout, fitted parameters, the observed market state and the lead schedule are fixed. The state domains are the concept box $\mathcal C$ and the symmetric zero-diagonal graph ball $\mathcal A$. Norms on these two blocks are Frobenius norms. We use the nominal rollout $\mathbf z_h=(\mathbf C_h,\mathbf A_h)$, with $\mathbf z_{h+1}=\Phi_h(\mathbf z_h)$, suppressing hats in this appendix. Transition $h$ uses $\mathbf e_h$, and decoding its output uses $\mathbf e_{h+1}$.

Theorem~\ref{thm:system} and Appendix~\ref{app:method-proof} establish state invariance, positive-definite precision and the conditional own-risk response. The bounds below quantify local propagation and decoder regularity under these joint structural conditions.

\subsection{Uniform transition bounds on a rollout neighborhood}
\label{app:quant-state}

For $\mathbf r=(R_C,R_A)^\top>0$, define the convex product neighborhood
\begin{equation}
 E_h=(\mathcal C\times\mathcal A)\cap
 \{(\mathbf C,\mathbf A):
 \|\mathbf C-\mathbf C_h\|_F\le R_C,\
 \|\mathbf A-\mathbf A_h\|_F\le R_A\}.
 \label{eq:quant-neighborhood}
\end{equation}
We construct $\mathbf M_h\ge0$ such that the block difference between
$\Phi_h(\mathbf z)$ and $\Phi_h(\mathbf z')$ is bounded by
$\mathbf M_h(\|\mathbf C-\mathbf C'\|_F,\|\mathbf A-\mathbf A'\|_F)^\top$
for every pair $\mathbf z,\mathbf z'\in E_h$.

\subsubsection{Laplacian geometry and typed graph action}

\begin{lemma}[Uniform Laplacian differences]
\label{lem:quant-laplacian}
For $N\ge2$ and symmetric zero-diagonal graphs,
\begin{equation}
 \|\mathbf L_t(\mathbf A)-\mathbf L_t(\mathbf A')\|_2
 \le c_N\|\mathbf A-\mathbf A'\|_F,\qquad
 c_N=\sqrt{\frac{N-1}{2}}+\sqrt{\frac{N-1}{N}},
 \quad t\in\{s,u\}.
 \label{eq:quant-laplacian-lip}
\end{equation}
\end{lemma}

\noindent\emph{Proof.}
For a symmetric zero-diagonal matrix $\mathbf H$, each row has squared norm at most $\|\mathbf H\|_F^2/2$. Its largest absolute eigenvalue is at most $\sqrt{(N-1)/N}\|\mathbf H\|_F$: its eigenvalues sum to zero, and Cauchy--Schwarz applied to the other $N-1$ eigenvalues proves the claim. The degree difference has maximum magnitude at most $\sqrt{(N-1)/2}\|\mathbf A-\mathbf A'\|_F$. For the signed Laplacian, combine this with the spectral bound on $\mathbf A-\mathbf A'$. For the unsigned Laplacian, apply the same bounds to $|\mathbf A|-|\mathbf A'|$, whose Frobenius norm is at most $\|\mathbf A-\mathbf A'\|_F$. \hfill$\square$

Let $\mathcal K_d=\{k:d_k=1\}$ and $\mathcal K_u=\{1,\ldots,K\}\setminus\mathcal K_d$. Independent edge coordinates $u_e=\sqrt2 A_{ij}$ preserve the graph Frobenius norm. On a fixed sign region, with signed incidence matrix $\mathbf B_s$,
\[
 J_A[\mathbf L_s(\mathbf A)\mathbf C_{:,k}]\,\dot{\mathbf u}
 =\frac1{\sqrt2}\mathbf B_s
 \operatorname{diag}\!\left((\mathbf B_s^\top\mathbf C_{:,k})
 \operatorname{sign}(A_e)\right)\dot{\mathbf u}.
\]
We have $\|\mathbf B_s\|_2\le\sqrt{2(N-1)}$, while the ordinary complete-graph incidence norm is $\sqrt N$. Let $p_k$ be the sum of the two largest $|C_{ik}|$, and let $w_k=\max_i C_{ik}-\min_i C_{ik}$. Summing the squared coordinate bounds gives
\begin{equation}
 T_{\mathrm{inc}}(\mathbf C)^2
 =(N-1)\sum_{k\in\mathcal K_d}p_k^2
 +\frac N2\sum_{k\in\mathcal K_u}w_k^2.
 \label{eq:quant-incidence}
\end{equation}
This bounds the Frobenius operator norm of $\mathbf A\mapsto\mathcal L_{\mathbf A}[\mathbf C]$ on every sign region.

A second bound exploits the fact that unsigned Laplacians annihilate constant columns. Center each unsigned column at its midrange, denote the resulting block by $\widetilde{\mathbf C}_u$, and put $\widetilde{\mathbf C}=[\mathbf C_d,\widetilde{\mathbf C}_u]$. The degree and adjacency contributions give
\begin{equation}
 T_{\mathrm{da}}(\mathbf C)=
 \sqrt{N-1}\max_i\|\widetilde{\mathbf C}_{i,:}\|_2
 +\sqrt{\|\mathbf C_d\|_2^2+\|\widetilde{\mathbf C}_u\|_2^2}.
 \label{eq:quant-degree-adjacency}
\end{equation}
Indeed, the squared degree changes sum to at most $(N-1)\|\Delta\mathbf A\|_F^2$, and the two adjacency actions are bounded by their respective concept-block spectral norms. Set $T(\mathbf C)=\min(T_{\mathrm{inc}},T_{\mathrm{da}})$. The graph segment crosses finitely many sign regions, and the typed map is continuous at zero edges; integrating the regionwise inequalities proves the same bound across sign changes. By Lemma~\ref{lem:quant-laplacian}, a uniform bound on $E_h$ is $T(\mathbf C_h)+c_NR_C$.

\subsubsection{Residual and graph-proposal terms}

For a three-linear-layer MLP with two SiLU activations, define
$K_F=1.1^2\|\mathbf W_2\|_2\|\mathbf W_3\|_2$ and split its first layer into state-input blocks $\mathbf W_C,\mathbf W_N$ for $(\mathbf C,\mathbf A\mathbf C)$. Fixed market and lead inputs contribute no state derivative. For symmetric $\mathbf A$, diagonalization reduces the concept-input operator norm to
$\max_{\lambda\in\operatorname{spec}(\mathbf A)}
\|\mathbf W_C+\lambda\mathbf W_N\|_2$.
On $E_h$, all eigenvalues lie in
$[a_h^-,a_h^+]=[\lambda_{\min}(\mathbf A_h)-R_A,\lambda_{\max}(\mathbf A_h)+R_A]$.
Convexity of the spectral norm bounds the maximum by the two endpoint values. The residual, including its scale $r_F$ and final one-Lipschitz tanh, therefore satisfies
\begin{align}
 L_{FC,h}
 &=r_FK_F\max_{\lambda\in\{a_h^-,a_h^+\}}
 \|\mathbf W_C+\lambda\mathbf W_N\|_2,\nonumber\\
 L_{FA,h}
 &=r_FK_F\|\mathbf W_N\|_2(\|\mathbf C_h\|_2+R_C).
 \label{eq:quant-residual}
\end{align}

For the graph encoders, let $L_U,L_V$ be their spectral-product bounds with only the first-layer concept columns retained. If $\mathbf U_h,\mathbf V_h$ are their center outputs, then the difference-of-Gram score has the uniform concept bound
\begin{equation}
 L_{\mathrm{score},h}
 =\frac{2[(\|\mathbf U_h\|_2+L_UR_C)L_U+
          (\|\mathbf V_h\|_2+L_VR_C)L_V]}{\sqrt{d_g}}.
 \label{eq:quant-score}
\end{equation}
This follows by expanding $\mathbf U\mathbf U^\top-\mathbf U'\mathbf U'^\top$ into two products, and likewise for $\mathbf V$.

For the scalar gate $g(x)=\tanh(x)\operatorname{sigmoid}((|x|-c_G)/\tau_G)$, its derivative is even. For $x\ge0$, put $u=(x-c_G)/\tau_G$ and use $\tanh(x)\le x$ and $\operatorname{sech}^2(x)\le1$. Then
\[
 g'(x)\le\operatorname{sigmoid}(u)+u\operatorname{sigmoid}'(u)
 +(c_G/\tau_G)\operatorname{sigmoid}'(u)
 \le1.1+\frac{c_G}{4\tau_G}.
\]
The derivative extends continuously through zero. Combining this with the direct product-rule bound gives
\begin{equation}
 L_g=\min\left(1+\frac1{4\tau_G},\
                    1.1+\frac{c_G}{4\tau_G}\right).
 \label{eq:quant-gate}
\end{equation}
The configured $c_G=0.10,\tau_G=0.05$ yield $L_g=1.6$.

\begin{lemma}[Constructive local transition matrix]
\label{lem:quant-transition}
Let $d=D(\mathbf s)$ and $\gamma_k=\gamma_k(\mathbf s)$, which are fixed here. Write
\[
 a_h^{\mathrm{lin}}=
 \max_{k,j}\left|1-\Delta\gamma_k-\Delta d\,
 \lambda_j(\mathbf L_{t(k)}(\mathbf A_h))\right|,
 \qquad t(k)=s\ \text{if }k\in\mathcal K_d,\quad u\ \text{otherwise}.
\]
A uniform two-block bound on $E_h$ is
\begin{equation}
 \mathbf M_h=
 \begin{pmatrix}
 a_h^{\mathrm{lin}}+\Delta d c_NR_A+\Delta L_{FC,h}
 &
 \Delta\{d[T(\mathbf C_h)+c_NR_C]+L_{FA,h}\}\\
 \eta_A L_gL_{\mathrm{score},h}&1-\eta_A
 \end{pmatrix}.
 \label{eq:quant-local-matrix}
\end{equation}
\end{lemma}

\noindent\emph{Proof.}
At fixed graph, the linear concept action is diagonalizable separately for each typed coordinate. Perturbing the graph within $E_h$ changes its norm by at most $\Delta d c_NR_A$. Equation~\eqref{eq:quant-residual} controls the residual concept block. At fixed concepts, equations~\eqref{eq:quant-incidence}--\eqref{eq:quant-degree-adjacency} and the residual graph bound give the first-row second entry. The graph proposal depends on concepts and fixed market/lead inputs, so equations~\eqref{eq:quant-score}--\eqref{eq:quant-gate} give its concept block; the carried graph contributes exactly $1-\eta_A$. Nonexpansive projections preserve all four inequalities. Telescoping through $(\mathbf C',\mathbf A)$, which lies in the product domain, establishes the joint bound. \hfill$\square$

\paragraph{Tighter registered-domain constants.}
The same geometry sharpens the domain-wide matrix in Appendix~\ref{app:gain-constants}. Put
$b_k=\max(|b_k^-|,|b_k^+|)$, $w_k=b_k^+-b_k^-$,
$B_C=\sqrt N\|\mathbf b\|_2$, and $a=\sqrt{(N-1)/N}B_A$.
Use the first-layer endpoint interval $[-a,a]$, the graph-input bound
$B_C\|\mathbf W_N\|_2$, and
\[
 T_{\mathrm{reg}}=
 \left[4(N-1)\sum_{k\in\mathcal K_d}b_k^2+
       \frac N2\sum_{k\in\mathcal K_u}w_k^2\right]^{1/2}.
\]
The Laplacian spectral upper bound is
$L_{\max}=\min(c_N,\sqrt N)B_A$; the $\sqrt N$ alternative follows by bounding its diagonal and off-diagonal Frobenius contributions. Bound the linear concept action at the endpoints of
$\gamma\in[\gamma_{\min},\gamma_{\max}]$, $D\in[0,D_{\max}]$ and $\lambda\in[0,L_{\max}]$.
Use equation~\eqref{eq:quant-gate}, the concept-restricted graph-encoder derivatives, and the registered encoder output bounds in the graph block. These choices are uniform over the original concept, graph, market and finite lead domains.

\subsection{Finite-horizon containment and admissible transition defects}
\label{app:quant-containment}

Let $\bar{\mathbf z}_h\in\mathcal C\times\mathcal A$ be an admissible comparison path and define its residual
$\boldsymbol\zeta_h=\bar{\mathbf z}_{h+1}-\Phi_h(\bar{\mathbf z}_h)$.
Let $\boldsymbol\varepsilon_h=(\|\boldsymbol\zeta_h^C\|_F,\|\boldsymbol\zeta_h^A\|_F)^\top$ and
$\boldsymbol\delta_h=(\|\mathbf C_h-\bar{\mathbf C}_h\|_F,
\|\mathbf A_h-\bar{\mathbf A}_h\|_F)^\top$.

\begin{theorem}[Uniform neighborhood propagation]
\label{thm:quant-containment}
Set $\mathbf v_0\ge\boldsymbol\delta_0$ and
$\mathbf v_{h+1}=\mathbf M_h\mathbf v_h+\boldsymbol\varepsilon_h$.
If $\mathbf v_h\le\mathbf r$ for every $h=0,\ldots,H$, then
$\bar{\mathbf z}_h\in E_h$ and $\boldsymbol\delta_h\le\mathbf v_h$ throughout the horizon. In particular, with
\begin{equation}
 \mathbf P_0=\mathbf I_2,\quad\mathbf S_0=0,\qquad
 \mathbf P_{h+1}=\mathbf M_h\mathbf P_h,\quad
 \mathbf S_{h+1}=\mathbf M_h\mathbf S_h+\mathbf I_2,
 \label{eq:quant-products}
\end{equation}
the bounds $\boldsymbol\delta_0\le\alpha\mathbf r$ and
$\boldsymbol\varepsilon_h\le\beta\mathbf r$ admit
\begin{equation}
 \mathbf v_h=\alpha\mathbf P_h\mathbf r+\beta\mathbf S_h\mathbf r.
 \label{eq:quant-defect-budget}
\end{equation}
\end{theorem}

\noindent\emph{Proof.}
The initial condition and admissibility give $\bar{\mathbf z}_0\in E_0$.
If $\bar{\mathbf z}_h\in E_h$, insert $\Phi_h(\bar{\mathbf z}_h)$ and apply Lemma~\ref{lem:quant-transition} to obtain
$\boldsymbol\delta_{h+1}\le\mathbf M_h\boldsymbol\delta_h+\boldsymbol\varepsilon_h
\le\mathbf v_{h+1}$.
The prefix bound and admissibility then imply $\bar{\mathbf z}_{h+1}\in E_{h+1}$.
The recurrences in equation~\eqref{eq:quant-products} give equation~\eqref{eq:quant-defect-budget} by induction. \hfill$\square$

For arbitrary residuals, the expanded expression is
$\mathbf P_h\boldsymbol\delta_0+\sum_{q=0}^{h-1}
\mathbf M_{h-1}\cdots\mathbf M_{q+1}\boldsymbol\varepsilon_q$,
where an empty product is the identity.
For zero residuals, write $\mathbf D_r=\operatorname{diag}(R_C,R_A)$ and
\begin{equation}
 B_h=\|\mathbf D_r^{-1}\mathbf P_h\mathbf D_r\|_\infty.
 \label{eq:quant-amplification}
\end{equation}
If every prefix satisfies $B_h\le1/\alpha$, then initial errors bounded by $\alpha\mathbf r$ remain in the neighborhoods, and $B_h$ bounds amplification in the weighted block-max norm.
With positive margins and denominators, a sufficient common residual fraction is any
\begin{equation}
 0\le\beta\le
 \min_{\substack{1\le h\le H\\ i\in\{C,A\}}}
 \frac{[\mathbf r-\alpha\mathbf P_h\mathbf r]_i}
      {[\mathbf S_h\mathbf r]_i}.
 \label{eq:quant-beta}
\end{equation}
An admissible comparison can also be generated by projected perturbations
$\bar{\mathbf z}_{h+1}=\Pi_{\mathcal C\times\mathcal A}
(\Phi_h(\bar{\mathbf z}_h)+\mathbf u_h)$.
Nonexpansiveness bounds each residual block by the corresponding forcing block.

\subsection{Uniform neural-head bounds}
\label{app:quant-heads}

The decoder uses nodewise scalar heads and pooled scalar heads. This subsection gives explicit neighborhood bounds for their arguments. Masked heads use the corresponding masked first-layer weights. Let $\mathbf v=\mathbf e_i$ for node $i$, or $\mathbf v=\mathbf1_N/N$ for a pooled head. Each first-layer preactivation has state-dependent part
$\mathbf v^\top\mathbf C\mathbf w_C+
\mathbf v^\top\mathbf A\mathbf C\mathbf w_N$.
At center $(\mathbf C_0,\mathbf A_0)$, its concept and graph derivative norms are
\begin{align}
 a_C&=\|\mathbf v\mathbf w_C^\top+
                  \mathbf A_0\mathbf v\mathbf w_N^\top\|_F,\nonumber\\
 a_A&=\|\operatorname{sym}_0[
          \mathbf v(\mathbf C_0\mathbf w_N)^\top]\|_F,
 \label{eq:quant-preactivation}
\end{align}
where $\operatorname{sym}_0$ symmetrizes and removes the diagonal. A preactivation radius is
$R_Ca_C+R_Aa_A+R_CR_A\|\mathbf v\|_2\|\mathbf w_N\|_2$.
For a node head, symmetry improves the last term to
$R_CR_A\|\mathbf w_N\|_2/\sqrt2$.
These follow by expanding the bilinear term exactly.

For $\phi(x)=x\operatorname{sigmoid}(x)$,
$-0.1\le\phi'(x)\le1.1$ and $|\phi''(x)|\le0.75$.
For completeness, the upper derivative bound is equivalent to
$1.1e^{-x}+0.1e^x+1.2-x\ge0$; this convex expression has minimum
$2.4-\log11>0$. The identity $\phi'(-x)=1-\phi'(x)$ gives the lower bound.
Also $2\operatorname{sigmoid}'(x)\le1/2$ and
$|x|\operatorname{sigmoid}'(x)\le1/4$, the latter from
$1+\cosh x\ge2|x|$, give the second-derivative bound.

Let $\mathbf a_1,\mathbf a_2$ be the center preactivations of the two hidden layers, and $\mathbf r_1$ the first-layer radii above. An activation interval is bounded by its endpoint values and, if it intersects $[-2,-1]$, by the lower bound $-1/e$. Indeed the unique stationary point solves $1+e^x+x=0$ and lies in that interval. Intersect the resulting activation-change radius with $1.1\mathbf r_1$. Multiplying by $|\mathbf W_2|$ gives second-layer radii $\mathbf r_2$; applying the same rule and $|\mathbf W_3|$ gives an output-argument radius. All absolute values here are entrywise.

Let $\mathbf D_j^0=\operatorname{diag}(\phi'(\mathbf a_j))$ and let
$\mathbf e_j$ bound the corresponding derivative-diagonal changes, with
\[
 e_{j,r}=\min\{0.75r_{j,r},\
                \max(\phi'(a_{j,r})+0.1,\ 1.1-\phi'(a_{j,r}))\}.
\]
For $\mathbf W_*=[\mathbf W_C,\mathbf W_N]$, the input-gradient difference expands exactly as
\begin{align}
 \mathbf J-\mathbf J_0
 ={}&\mathbf W_3\Delta\mathbf D_2\mathbf W_2\mathbf D_1^0\mathbf W_*
 +\mathbf W_3\mathbf D_2^0\mathbf W_2\Delta\mathbf D_1\mathbf W_*
 \nonumber\\
 &+\mathbf W_3\Delta\mathbf D_2\mathbf W_2\Delta\mathbf D_1\mathbf W_*.
 \label{eq:quant-gradient-variation}
\end{align}
An entrywise upper bound is the sum
\begin{align*}
 &|\mathbf W_3|\operatorname{diag}(\mathbf e_2)
       |\mathbf W_2\mathbf D_1^0\mathbf W_*|\\
 &\quad+|\mathbf W_3\mathbf D_2^0\mathbf W_2|
       \operatorname{diag}(\mathbf e_1)|\mathbf W_*|\\
 &\quad+|\mathbf W_3|\operatorname{diag}(\mathbf e_2)
       |\mathbf W_2|\operatorname{diag}(\mathbf e_1)|\mathbf W_*|.
\end{align*}
Split the center gradient into $\mathbf g_C,\mathbf g_N$ and the error box into blocks with Euclidean radii $e_C,e_N$.

For nodewise outputs, let $\mathbf J_{C,0}$ and $\mathbf J_{A,0}$ be the exact center Jacobian matrices, with graph coordinates $\sqrt2 A_{ij}$, and let $\bar e_C,\bar e_N,\bar g_N$ be the maximum nodewise values of $e_C,e_N,\|\mathbf g_N\|_2$. Uniform state-block constants are
\begin{align}
 L_C^{\mathrm{loc}}&=\|\mathbf J_{C,0}\|_2+
 \bar e_C+(\|\mathbf A_0\|_2+R_A)\bar e_N+R_A\bar g_N,\nonumber\\
 L_A^{\mathrm{loc}}&=\|\mathbf J_{A,0}\|_2+
 (\|\mathbf C_0\|_2+R_C)\bar e_N+R_C\bar g_N.
 \label{eq:quant-node-head}
\end{align}
For a pooled scalar output, its center derivative representers are
$\mathbf J_{C,0}=\mathbf v\mathbf g_C^\top+
\mathbf A_0\mathbf v\mathbf g_N^\top$ and
$\mathbf J_{A,0}=\operatorname{sym}_0[
\mathbf v(\mathbf C_0\mathbf g_N)^\top]$.
The corresponding constants are
\begin{align}
 L_C^{\mathrm{loc}}={}&\|\mathbf J_{C,0}\|_F+\|\mathbf v\|_2e_C
 +(\|\mathbf A_0\mathbf v\|_2+R_A\|\mathbf v\|_2)e_N
 +R_A\|\mathbf v\|_2\|\mathbf g_N\|_2,\nonumber\\
 L_A^{\mathrm{loc}}={}&\|\mathbf J_{A,0}\|_F+
 \|\mathbf v\|_2(\|\mathbf C_0\|_2+R_C)e_N+
 R_C\|\mathbf v\|_2\|\mathbf g_N\|_2.
 \label{eq:quant-pooled-head}
\end{align}
To verify these formulas, write the differential as
$\mathbf g_C^\top d(\mathbf v^\top\mathbf C)+
\mathbf g_N^\top d(\mathbf v^\top\mathbf A\mathbf C)$,
subtract its center differential and bound the gradient, graph and concept variations separately. The nodewise case uses the maximum row-gradient error and the graph/concept spectral norms; the pooled case retains $\|\mathbf A_0\mathbf v\|_2$. Integrating on the convex neighborhood proves the Lipschitz inequalities.

The spectral bounds from equation~\eqref{eq:quant-residual}, without $r_F$ and with pooling factor $1/\sqrt N$ where applicable, provide another valid choice. For a masked head with diagonal mask $\mathbf P_{\mathrm{free}}$, its graph-input bound uses $\|\mathbf C_h\mathbf P_{\mathrm{free}}\|_2+R_C$. Use the smaller constant for each state block of a softplus head. The argument interval can also be intersected with the displacement bound $L_CR_C+L_AR_A$; its softplus image supplies an output interval and a derivative bound by the sigmoid at its upper endpoint. For the downside scale, add the exact positive linear risk term before this transformation. The mean calculation retains its spectral bound, multiplied by its bounded-tanh scale and positive calibration coefficient. Include the asset return scales in the mean and asymmetric scale heads. This constructs the parameter intervals and block vectors
$\boldsymbol\ell_\mu,\boldsymbol\ell_+,\boldsymbol\ell_-,
\boldsymbol\ell_q,\boldsymbol\ell_\lambda,\boldsymbol\ell_\nu$.

\subsection{Precision, normalization and distributional coupling}
\label{app:quant-coupling}

At a fixed lead, write $\lambda=\lambda_Q$ and suppress the lead index.
For each parameter vector $\theta$, the two-component nonnegative vector
$\boldsymbol\ell_\theta$ means
\[
 \|\theta(\mathbf z)-\theta(\mathbf z')\|_2
 \le \ell_{\theta,C}\|\mathbf C-\mathbf C'\|_F+
       \ell_{\theta,A}\|\mathbf A-\mathbf A'\|_F.
\]
Scalar heads use absolute value. The following construction uses uniform head
intervals $\mathbf q^-\le\mathbf q\le\mathbf q^+$,
$0<\lambda^-\le\lambda\le\lambda^+$ and
$2<\nu^-\le\nu\le\nu^+$, together with the scale intervals, on $E_h$.

\subsubsection{A common precision enclosure}

Every edge in the symmetric graph ball satisfies
$|A_{ij}-A_{h,ij}|\le R_A/\sqrt2$. Retain the signed graph
\[
 A^{\mathrm{ret}}_{ij}
 =\operatorname{sign}(A_{h,ij})
       \max\{|A_{h,ij}|-R_A/\sqrt2,0\}.
\]
Its edges retain their signs and at least these magnitudes throughout the
neighborhood. By the edgewise positive-semidefinite decomposition in
equation~\eqref{eq:laplacian-quadratic},
\begin{align}
 \mathbf Q&\succeq
 \mathbf K_Q:=
 \operatorname{diag}(\mathbf q^-+\epsilon_Q\mathbf1)
       +\lambda^-\mathbf L_s(\mathbf A^{\mathrm{ret}})\succ0,
 \nonumber\\
 Q_{ii}&\le d_{Q,i}^+:=
 q_i^++\epsilon_Q+\lambda^+
 \left(\sum_j|A_{h,ij}|+\sqrt{\frac{N-1}{2}}R_A\right).
 \label{eq:quant-precision-enclosure}
\end{align}
The degree bound uses the symmetric-row bound in the proof of
Lemma~\ref{lem:quant-laplacian}. These bounds remain valid when $\mathbf q$,
$\lambda$ and $\mathbf A$ vary independently within their interval/graph
product enclosure, including parameter combinations not jointly attained
by a state.

The inverse-diagonal inequality
$(\mathbf Q^{-1})_{ii}\ge1/Q_{ii}$ follows from Cauchy--Schwarz applied to
$\mathbf Q^{1/2}\mathbf e_i$ and $\mathbf Q^{-1/2}\mathbf e_i$.
Thus $1/\max_i d_{Q,i}^+>\epsilon_\Sigma$ guarantees that the covariance
normalization floor $\epsilon_\Sigma=10^{-8}$ is inactive throughout this
parameter enclosure. This condition holds for every neighborhood reported
below.

\subsubsection{An inverse-root coupling bound}

The signed Laplacian also obeys the Frobenius inequality
\begin{equation}
 \|\mathbf L_s(\mathbf A)-\mathbf L_s(\mathbf A')\|_F
 \le\sqrt N\,\|\mathbf A-\mathbf A'\|_F.
 \label{eq:quant-laplacian-frobenius}
\end{equation}
Indeed its diagonal degree difference has squared norm at most
$(N-1)\|\Delta\mathbf A\|_F^2$, while its off-diagonal difference is
$-\Delta\mathbf A$; these supports are disjoint.
Consequently a precision block vector is
\begin{equation}
 \boldsymbol\ell_Q=
 \boldsymbol\ell_q+
 \bigl(\|\mathbf L_s(\mathbf A_h)\|_F+\sqrt N R_A\bigr)
       \boldsymbol\ell_\lambda+
 (0,\lambda^+\sqrt N)^\top .
 \label{eq:quant-precision-block}
\end{equation}

Let $m_Q=\lambda_{\min}(\mathbf K_Q)$ and
$d_\Sigma=\max\{1/\max_i d_{Q,i}^+,\epsilon_\Sigma\}$.
For the principal inverse root, the resolvent representation
\[
 \mathbf Q^{-1/2}=\frac1\pi\int_0^\infty
 t^{-1/2}(\mathbf Q+t\mathbf I)^{-1}\,dt
\]
gives a Frobenius derivative bound $1/(2m_Q^{3/2})$.
Its row norms are $\sqrt{\Sigma_{ii}}$.
The radial map $\mathbf v\mapsto
\mathbf v/\max(\|\mathbf v\|_2,\sqrt{\epsilon_\Sigma})$
has derivative norm at most
$1/\max(\|\mathbf v\|_2,\sqrt{\epsilon_\Sigma})$.
Along the convex precision segment this yields a normalized factor bound
\begin{equation}
 \boldsymbol\ell_{\mathrm{root}}=
 \frac{\boldsymbol\ell_Q}{2\sqrt{d_\Sigma}\,m_Q^{3/2}}.
 \label{eq:quant-root-bound}
\end{equation}
Coupling two Gaussian vectors through these factors and the same standard
Gaussian gives the corresponding $W_2$ upper bound. A shared independent
Gaussian accounts for fixed additive covariance jitter.

When the normalization floor is inactive, correlation is unchanged under
positive scalar rescaling of the precision. The equivalent matrix
\begin{equation}
 \mathbf T=\mathbf Q/\lambda
   =\mathbf L_s(\mathbf A)+\operatorname{diag}(\mathbf b),
 \qquad b_i=(q_i+\epsilon_Q)/\lambda
 \label{eq:quant-normalized-precision}
\end{equation}
has bounds
$b_i^-=(q_i^-+\epsilon_Q)/\lambda^+$,
$b_i^+=(q_i^++\epsilon_Q)/\lambda^-$,
$\mathbf K=\mathbf L_s(\mathbf A^{\mathrm{ret}})
             +\operatorname{diag}(\mathbf b^-)$, and
$T_{ii}\le d_i^+=\sum_j|A_{h,ij}|+
\sqrt{(N-1)/2}R_A+b_i^+$.
Another valid precision vector is
\[
 \boldsymbol\ell_T=
 \frac{\boldsymbol\ell_q}{\lambda^-}
 +\frac{\|\mathbf q^++\epsilon_Q\mathbf1\|_2}{(\lambda^-)^2}
       \boldsymbol\ell_\lambda+(0,\sqrt N)^\top .
\]
Replacing $(\mathbf Q,m_Q,d_\Sigma,\boldsymbol\ell_Q)$ in
equation~\eqref{eq:quant-root-bound} by
$(\mathbf T,\lambda_{\min}(\mathbf K),
1/\max_i d_i^+,\boldsymbol\ell_T)$ gives an additional coupling bound.

\subsubsection{Normalization-aware factor flow}
\label{app:quant-flow}

We next exploit the cancellation induced by correlation normalization.
Consider a differentiable positive-definite path $\mathbf Q(t)$ with
$\boldsymbol\Sigma=\mathbf Q^{-1}$ and $\mathbf H=\mathbf Q'$.
Starting from any covariance factor, solve
\[
 \mathbf V'=-\tfrac12\boldsymbol\Sigma\mathbf H\mathbf V,
 \qquad \mathbf V\mathbf V^\top=\boldsymbol\Sigma.
\]
Differentiation verifies that the factor covariance solves
$\boldsymbol\Sigma'=-\boldsymbol\Sigma\mathbf H\boldsymbol\Sigma$.
Normalize each row as
$\mathbf F_i=\mathbf V_i/\sqrt{\Sigma_{ii}}$.
With
$\mathbf E=\boldsymbol\Sigma^{1/2}\mathbf H
\boldsymbol\Sigma^{1/2}$ and
$\mathbf u_i=\boldsymbol\Sigma^{1/2}\mathbf e_i/\sqrt{\Sigma_{ii}}$,
direct differentiation gives
\begin{equation}
 \|\mathbf F_i'\|_2^2
 =\frac14\left[
   \mathbf u_i^\top\mathbf E^2\mathbf u_i
   -(\mathbf u_i^\top\mathbf E\mathbf u_i)^2\right].
 \label{eq:quant-factor-variance}
\end{equation}
Thus squared row speed is one quarter of a spectral variance and is
unchanged by adding a scalar multiple of the identity to $\mathbf E$.
Since $\sum_i\mathbf u_i\mathbf u_i^\top$ has the same spectrum as the
unjittered correlation $\mathbf R_0$, and a variable supported on
$[a,b]$ has variance at most $(b-a)^2/4$,
\begin{equation}
 \|\mathbf F'\|_F
 \le\min\left\{
 \frac{\sqrt{\lambda_{\max}(\mathbf R_0)}}2\|\mathbf E\|_F,\quad
 \frac{\sqrt N}{4}
       [\lambda_{\max}(\mathbf E)-\lambda_{\min}(\mathbf E)]
 \right\}.
 \label{eq:quant-flow-speed}
\end{equation}
The common-Gaussian path $\mathbf F(t)\mathbf Z$ bounds endpoint $W_2$
by the integral of this speed. Its endpoint factors need not be principal
roots: their covariances are the required correlations.

For $\mathbf T$ in equation~\eqref{eq:quant-normalized-precision}, a uniform
correlation spectral bound is
\begin{equation}
 r_*=\min\left\{N,\
 \lambda_{\max}\!\left[
    (\mathbf D^+)^{1/2}\mathbf K^{-1}(\mathbf D^+)^{1/2}\right]\right\},
 \qquad \mathbf D^+=\operatorname{diag}(d_i^+).
 \label{eq:quant-correlation-spectrum}
\end{equation}
To see this, $\mathbf T^{-1}\preceq\mathbf K^{-1}$ and its diagonal
entries are at least $1/d_i^+$. Move the diagonal normalization by
congruence, and use the equivalent spectrum of
$\mathbf K^{-1/2}\mathbf D\mathbf K^{-1/2}$ with
$\mathbf D\preceq\mathbf D^+$. The trace of a correlation is $N$.

Separate the parameter path into changes of $\mathbf q$, $\lambda$ and
$\mathbf A$ inside the common parameter enclosure. For a $\mathbf q$-only
path, let $v_i=(\log(q_i+\epsilon_Q))'$.
Its relative precision derivative is
$\mathbf W\operatorname{diag}(\mathbf v)\mathbf W^\top$, with
$\mathbf W=\mathbf T^{-1/2}\operatorname{diag}(\sqrt{\mathbf b})$ and
$\|\mathbf W\|_2\le1$ because
$\mathbf T\succeq\operatorname{diag}(\mathbf b)$.
Its Frobenius norm is at most $\|\mathbf v\|_2$ and its spectral width
at most $\sqrt2\|\mathbf v\|_2$.
For a $\lambda$-only path, the relative derivative is
$-(\log\lambda)'\mathbf W\mathbf W^\top$, with spectral width at most
$|(\log\lambda)'|$. Put
$c_*=\min\{\sqrt{r_*}/2,\sqrt{N/8}\}$.
The resulting factor-speed coefficients are $c_*$ for
$\log(\mathbf q+\epsilon_Q\mathbf1)$ and $\sqrt N/4$ for $\log\lambda$.
Their block vectors can use the smaller of the raw-argument head bound
and the corresponding positive-output bound divided by its lower
endpoint. Indeed
$[d/dx]\log(c+\operatorname{softplus}(x))\le1$ for $c\ge0$, since
$\operatorname{sigmoid}(x)\le\operatorname{softplus}(x)$.

It remains to control the graph path uniformly, including sign changes.
In edge coordinates $u_e=\sqrt2A_{ij}$, its relative derivative on a
fixed sign region is generated by
\[
 \mathbf L_s'=\frac1{\sqrt2}\sum_e
 \operatorname{sign}(A_e)u_e'\mathbf b_e\mathbf b_e^\top,\qquad
 \mathbf b_e=\mathbf e_i-\operatorname{sign}(A_e)\mathbf e_j.
\]
Congruence contraction from $\mathbf T\succeq\mathbf K$ gives
\[
 \|\mathbf T^{-1/2}\mathbf L_s'\mathbf T^{-1/2}\|_F
 \le\|\mathbf K^{-1/2}\mathbf L_s'\mathbf K^{-1/2}\|_F .
\]
For fixed edge signs, the squared operator norm of the latter map is
the largest eigenvalue of the nonnegative Gram matrix
$G_{ef}=(\mathbf b_e^\top\mathbf K^{-1}\mathbf b_f)^2/2$.
The derivative's diagonal edge-sign factors do not change this norm.

An edge has one allowed sign when $|A_{h,ij}|>R_A/\sqrt2$ and both
signs otherwise. Let $U_{ef}$ be the maximum of $G_{ef}$ over its two
edges' allowed signs. Every possible Gram matrix is bounded entrywise
by the symmetric nonnegative matrix $\mathbf U$.
Monotonicity of the spectral radius for nonnegative matrices therefore
gives the uniform relative graph coefficient
\begin{equation}
 b_A=\min\left\{\sqrt{\lambda_{\max}(\mathbf U)},\
                     \frac{\sqrt N}{\lambda_{\min}(\mathbf K)}\right\}.
 \label{eq:quant-edge-envelope}
\end{equation}
The second option follows from
equation~\eqref{eq:quant-laplacian-frobenius}. The graph segment has
finitely many sign changes, so integration and continuity cover zero
edges as well.

Combining these separated paths yields the Gaussian coupling vector
\begin{equation}
 \boldsymbol\ell_{\mathrm{flow}}
 =c_*\boldsymbol\ell_{\log(q+\epsilon_Q)}
 +\frac{\sqrt N}{4}\boldsymbol\ell_{\log\lambda}
 +(0,c_*b_A)^\top .
 \label{eq:quant-flow-block}
\end{equation}
Use the smaller of this and the two inverse-root bounds separately for
each state block to obtain $\boldsymbol\ell_{\mathrm{corr}}$.
Each alternative is a uniform bound with the other block fixed;
telescoping through $(\mathbf C',\mathbf A)$ in the convex product
neighborhood justifies their componentwise minimum. This is a bound
on a valid distributional coupling, not a requirement that one fixed
matrix-root representation have the same endpoint difference.

\subsubsection{Degrees of freedom and the complete return law}
\label{app:quant-nu}

The implemented one-lead innovation can be written
\begin{equation}
 \mathbf X_\nu=
 \frac{\sqrt{\nu-2}}{\sqrt{\max(\chi,t)}}\mathbf G,\qquad
 \chi\sim\operatorname{Gamma}(\nu/2,1/2),\quad
 \mathbf G\sim\mathcal N(\mathbf0,\mathbf B),\quad
 \mathbf B=\mathbf R_0+j\mathbf I_N,
 \label{eq:quant-mixture}
\end{equation}
independently, with rate parameter $1/2$.
Here $j=2\times10^{-5}$ includes both correlation jitters and
$t=10^{-8}$ is the chi floor; the ideal law takes $j=t=0$.
There is one shared chi variate across assets at a fixed lead.
Since
$\mathbb E[1/\max(\chi,t)]\le\mathbb E[1/\chi]=1/(\nu-2)$,
$\mathbb E\|\mathbf X_\nu\|_2^2\le\operatorname{tr}\mathbf B
\le N(1+j)$.

\begin{lemma}[Uniform degrees-of-freedom coefficient]
\label{lem:quant-nu}
For fixed $\mathbf B$ and $t\ge0$, on $\nu\ge\nu^->2$,
\begin{equation}
 W_1(\mathcal L(\mathbf X_\nu),\mathcal L(\mathbf X_{\nu'}))
 \le L_\nu(\mathbf B)|\nu-\nu'|,\qquad
 L_\nu(\mathbf B)=\sqrt{\operatorname{tr}\mathbf B}
 \left[\frac1{2(\nu^--2)}
       +\frac12\sqrt{\psi_1(\nu^-/2)}\right],
 \label{eq:quant-nu-lip}
\end{equation}
where $\psi_1$ is the trigamma function.
\end{lemma}

\noindent\emph{Proof.}
Use the dual characterization of $W_1$ and anchor a one-Lipschitz
test function at $f(\mathbf0)=0$.
At fixed $\chi,\mathbf G$,
$\partial_\nu\mathbf X_\nu=\mathbf X_\nu/[2(\nu-2)]$, so the
explicit scaling contribution is at most
$\sqrt{\operatorname{tr}\mathbf B}/[2(\nu-2)]$.
The gamma density's $\nu$-score is
\[
 s_\nu(\chi)=\tfrac12[\log\chi-\log2-\psi(\nu/2)],\qquad
 \mathbb Es_\nu^2=\tfrac14\psi_1(\nu/2).
\]
Independence, $|f(\mathbf X_\nu)|\le\|\mathbf X_\nu\|_2$, and
Cauchy--Schwarz bound its contribution by
\[
 \sqrt{(\nu-2)\operatorname{tr}\mathbf B}\,
 \mathbb E\frac{|s_\nu(\chi)|}{\sqrt{\max(\chi,t)}}
 \le\tfrac12\sqrt{\operatorname{tr}\mathbf B\,\psi_1(\nu/2)}.
\]
On every compact interval above two, differentiation is justified
by the gamma/Gaussian integrable envelope; at the origin its gamma
part is bounded by a multiple of
$\chi^{\nu^-/2-3/2}(1+|\log\chi|)$.
Smooth anchored mollifications extend the calculation to arbitrary
Lipschitz functions. Both displayed coefficients decrease with
$\nu$, yielding the interval-uniform bound after integration.
\hfill$\square$

Write
$a_\nu=[2(\nu^--2)]^{-1}+
\tfrac12\sqrt{\psi_1(\nu^-/2)}$.
The deterministic centering function used by the decoder satisfies
$\kappa(\nu)=\tfrac12\mathbb E|X_\nu^{\mathrm{ideal},1}|\le1/2$.
Applying Lemma~\ref{lem:quant-nu} to this ideal one-dimensional mixture
gives $L_\kappa\le a_\nu/2$.
This bounds the centering function in the implemented kernel without
identifying it with the positive-part mean of the jittered, floored
innovation. The exact numerical mean is specified in
equation~\eqref{eq:jitter-mean-bias}.

Let $\sigma_*=\max_i\{\sigma_i^{+,\max},\sigma_i^{-,\max}\}$ and let
$D_\sigma$ bound $\|\boldsymbol\sigma^+-\boldsymbol\sigma^-\|_2$
over the scale intervals. A complete decoder block vector is
\begin{align}
 \boldsymbol\ell_D={}&\boldsymbol\ell_\mu+
 \sqrt{\frac{1+j}{2}}\,
       \sqrt{\boldsymbol\ell_+^{\,2}+\boldsymbol\ell_-^{\,2}}
 +\tfrac12(\boldsymbol\ell_++\boldsymbol\ell_-)
 +\sigma_*\boldsymbol\ell_{\mathrm{corr}}\nonumber\\
 &+\left[\sigma_*\sqrt{N(1+j)}\,a_\nu+
                         D_\sigma a_\nu/2\right]
                         \boldsymbol\ell_\nu .
 \label{eq:quant-complete-decoder}
\end{align}
Squares, square roots and additions of two-component vectors are
componentwise. The fixed positive calibration coefficient multiplies
only $\boldsymbol\ell_\mu$, matching its action on the model.

To prove equation~\eqref{eq:quant-complete-decoder}, telescope changes
of mean, scales, correlation and degrees of freedom.
The innovation is symmetric with marginal second moment at most $1+j$;
its positive and negative parts have disjoint support and each half
of that second moment. Their scale-change coupling therefore costs
at most
$\sqrt{(1+j)/2}\sqrt{\|\Delta\boldsymbol\sigma^+\|_2^2+
\|\Delta\boldsymbol\sigma^-\|_2^2}$.
The deterministic centering costs at most
$\tfrac12(\|\Delta\boldsymbol\sigma^+\|_2+
\|\Delta\boldsymbol\sigma^-\|_2)$.
For a correlation change, share the chi variate and the additive
jitter noise in the Gaussian coupling.
The inverse-chi moment above makes the scale-mixture coupling no
larger than the Gaussian factor bound, and the piecewise scale map
is $\sigma_*$-Lipschitz. Finally,
Lemma~\ref{lem:quant-nu} gives the innovation's degrees-of-freedom
term, and $D_\sigma L_\kappa$ bounds the centering change.
All intermediate parameters lie in the same enclosure, so these
uniform inequalities can be combined.

Consequently $L_D=\max\{\ell_{D,C},\ell_{D,A}\}$ is a sufficient
coefficient for the state norm
$\|\Delta\mathbf C\|_F+\|\Delta\mathbf A\|_F$.
Retaining the two coefficients gives the sharper composition
\begin{equation}
 W_1(D_h(\mathbf z_h),D_h(\bar{\mathbf z}_h))
 \le\boldsymbol\ell_{D,h}^{\top}\mathbf v_h,\qquad
 W_1(D_h(\mathbf z_h),\mathbb P_h^\star)
 \le\boldsymbol\ell_{D,h}^{\top}\mathbf v_h+\varepsilon_{D,h}.
 \label{eq:quant-local-distribution}
\end{equation}
The first inequality is an explicit sensitivity guarantee for the
complete learned one-lead law on $\mathbb R^{32}$ with Euclidean
transport cost. The second additionally uses the specified
comparison-law discrepancy
$W_1(D_h(\bar{\mathbf z}_h),\mathbb P_h^\star)\le\varepsilon_{D,h}$.
The transition and decoder discrepancy terms remain explicit when
using the bound to compare with a reference forecasting process.

\subsection{Numerical consequences on all three rolling folds}
\label{app:quant-results}

We evaluate the same 15 reference forecasting checkpoints used in the rolling predictive comparison (Table~\ref{tab:rolling-results}): three folds, five seeds and 32 evenly spaced held-out origins per checkpoint, with five leads. This gives 480 trajectories and 9,600 readout neighborhoods
across the four Frobenius-radius pairs
$(R_C,R_A)=(0.001,0.0005),(0.01,0.005),(0.1,0.05),(1,0.5)$;
$(0.1,0.05)$ is primary. Bounds use the frozen learned maps and
their nominal rollouts.
The neighborhood calculation retains all five update matrices.
With zero transition defects and initial fraction $\alpha=0.1$, every prefix is certified in all
1,920 trajectory--radius cases.

Table~\ref{tab:quant-radii} combines the full state and decoder radius
results. State amplification is
$B_5=\|\operatorname{diag}(\mathbf r)^{-1}\mathbf P_5
\operatorname{diag}(\mathbf r)\|_\infty$.
At the primary radii, its medians are $1.163$, $1.091$ and $0.984$.
The complete implemented-kernel coefficient
$L_D=\max(\ell_{D,C},\ell_{D,A})$ uses the sum of the state-block
Frobenius norms and one-lead Euclidean transport cost.
It includes both correlation jitters, the chi floor, deterministic
centering and positive mean calibration. These are sufficient local sensitivity coefficients for the fitted kernel; comparison with a target law retains the reference decoder defect in equation~\eqref{eq:quant-local-distribution}.
Normalization-aware factor flow reduces the primary median $L_D$
from $377.402$, $375.453$, $147.056$ under the inverse-root coupling
to $36.084$, $43.536$, $31.318$ on the same neighborhoods.

\begin{table}[!htbp]
\centering
\small
\setlength{\tabcolsep}{3pt}
\caption{Complete four-radius state and decoder results, with
$R_A=R_C/2$. State columns give the maximum five-step amplification
bound over 160 trajectories per fold. Decoder columns give the median
above the maximum $L_D$ over 800 readout neighborhoods per fold and radius.
Maxima are rounded upward. All state prefixes satisfy containment
for initial fraction $0.1$ and zero transition defects.}
\label{tab:quant-primary}
\label{tab:quant-radii}
\label{tab:quant-decoder}
\begin{tabular}{r rrr lll}
\toprule
 & \multicolumn{3}{c}{Maximum $B_5$}
 & \multicolumn{3}{c}{$L_D$: median above maximum}\\
\cmidrule(lr){2-4}\cmidrule(lr){5-7}
$R_C$ & Fold 1 & Fold 2 & Fold 3 & Fold 1 & Fold 2 & Fold 3\\
\midrule
0.001 & 3.139 & 3.602 & 1.501 & \shortstack[r]{4.704\\66.332} & \shortstack[r]{7.008\\24.657} & \shortstack[r]{3.144\\23.977}\\[2pt]
0.010 & 3.142 & 3.607 & 1.502 & \shortstack[r]{6.411\\74.999} & \shortstack[r]{9.254\\32.009} & \shortstack[r]{4.516\\34.033}\\[2pt]
0.100 & 3.174 & 3.659 & 1.512 & \shortstack[r]{36.084\\344.821} & \shortstack[r]{43.536\\362.304} & \shortstack[r]{31.318\\370.639}\\[2pt]
1.000 & 3.515 & 4.205 & 1.614 & \shortstack[r]{1299.280\\12081.000} & \shortstack[r]{1018.518\\6210.613} & \shortstack[r]{592.450\\2933.766}\\
\bottomrule
\end{tabular}
\end{table}

Nonzero transition residuals also admit explicit budgets.
With $\boldsymbol\delta_0\le0.1\mathbf r$ and
$\boldsymbol\varepsilon_h\le0.05\mathbf r$, every prefix remains
inside its neighborhood in all 1,920 cases.
Primary-radius maximum normalized error bounds are $0.751$,
$0.843$ and $0.448$ in folds 1--3.
The common admissible fractions from equation~\eqref{eq:quant-beta},
minimized over primary trajectories and rounded downward, are
$0.078698$, $0.066577$ and $0.143265$.
These budgets are sufficient conditions on an admissible comparison
path; the full state-to-distribution composition is
equation~\eqref{eq:quant-local-distribution}.

\begin{table}[!htbp]
\centering
\small
\setlength{\tabcolsep}{5pt}
\caption{Registered-domain matrix spectral radii for the 15 reference forecasting checkpoints. Original and geometry-refined sufficient bounds are rounded upward to three decimals.}
\label{tab:quant-global-radii}
\begin{tabular}{r rr rr rr}
\toprule
 & \multicolumn{2}{c}{Fold 1} & \multicolumn{2}{c}{Fold 2} & \multicolumn{2}{c}{Fold 3}\\
\cmidrule(lr){2-3}\cmidrule(lr){4-5}\cmidrule(lr){6-7}
Seed & Original & Refined & Original & Refined & Original & Refined\\
\midrule
1 & 44.806 & 12.685 & 46.588 & 13.107 & 51.954 & 14.928\\
7 & 46.222 & 13.083 & 51.387 & 14.382 & 60.651 & 17.302\\
19 & 46.793 & 13.190 & 46.604 & 13.111 & 59.370 & 16.964\\
37 & 48.541 & 13.694 & 43.361 & 12.276 & 52.598 & 15.132\\
73 & 47.367 & 13.380 & 49.622 & 13.913 & 55.531 & 15.912\\
\bottomrule
\end{tabular}
\end{table}

Figure~\ref{fig:main-finite-horizon} displays the leadwise and radius-wise neighborhood bounds. Table~\ref{tab:quant-global-radii} separately reports the whole-domain structural radii: the geometry-refined range is $12.28$--$17.30$, compared with $43.36$--$60.65$ for the original sufficient matrix.

Calculations use double precision with relative $10^{-10}$ and
absolute $10^{-12}$ numerical cushions.
State checks cover all 2,880 nominal states, 75 dense linearizations
and 3,600 finite-perturbation lead cases.
Decoder checks cover 2,880 dense Jacobian block-bound comparisons,
8,640 finite head comparisons and 1,440 inverse-root factor comparisons.
The factor-flow extension adds 960 dense log-head block comparisons,
8,640 finite log-head comparisons and 4,320 Gaussian $W_2$ comparisons,
including graph sign changes.
The analytic inequalities establish neighborhood uniformity; the
checks verify their numerical evaluation.

\section{Matched forecasting comparisons and financial references}
\label{app:completed-experiments}
Parentheses denote sample SD in units of the last displayed decimal: for example, $6.8171(66)$ means $6.8171\pm0.0066$. The combined tables retain every method, fold, calibration setting, coordinate-by-lead error, response quantile and temporal sensitivity comparison. Full selected-run budgets and calibration coefficients are reported at the end of the appendix.

The experiments in this section compare fully specified forecasting pipelines on the same chronological targets. They complement the original comparisons with matched access to mean calibration, three-period backbone evaluations, financial reference forecasts, structural retraining, and direct tests of the predicted financial states. Each table identifies its experiment family; the original single-seed pilot and original comparison tables retain their own configurations.

\subsection{Common target, information sets, and model selection}
\label{app:matched-protocols}

All comparisons use the targets, asset order, chronological splits and purged origins in Appendix~\ref{app:experimental-protocol}, with the same five training seeds and training-only normalization. Within each fold, every method is evaluated on identical target tensors and origin indices.

The four backbone adapters receive the preceding 126 observations of the 32-asset excess-return panel. They do not receive concept, graph, OHLCV or FF5 predictor sequences; the factor file supplies the risk-free subtraction used in the return target. TREFIN instead forecasts through its measured concept, graph and market-state representation, which incorporates the specified price, volume and factor measurements. Thus shared splits and calibration provide a controlled comparison of these declared pipelines, while their information sets remain explicit.

For a fixed predictor with point forecast $\mu$ and scenarios $X^{(s)}$, all methods are eligible for the same validation-only positive mean calibration:
\begin{equation}
 X^{(s)}_{\varrho}=X^{(s)}+(\varrho-1)\mu,
 \qquad \varrho\in[0.05,1].
 \label{eq:revision-matched-mean-calibration}
\end{equation}
The selected checkpoint and scenario innovations are frozen before minimizing validation ES over $\varrho$. This changes the registered point forecast while preserving each scenario's innovation, dispersion and interval width. Validation uses 64 scenarios and test evaluation uses 256. TEDM supplies native stochastic scenarios; Timer-XL, TimeXer and TimeMixer++ use a declared centered joint training-residual adapter. Each residual is a complete $5\times32$ training residual path, preserving its empirical cross-asset and cross-lead structure. Its population mean is centered at zero, so the backbone forecast is the mean of the residual distribution. TREFIN retains its fitted asymmetric Student-$t$ decoder.

For each backbone, fold and seed, the prespecified candidates have learning rates $10^{-3}$ and $3\times10^{-4}$ and one fixed architecture. Both candidates use batch size 64, at most 100 complete data epochs and patience 15. Checkpoint and candidate selection minimize ES over all validation origins, using fixed validation scenarios. Testing follows selection and scalar calibration. An equal epoch cap does not imply equal optimization cost; the selected candidates' complete per-run epochs and update counts are reported in Appendix~\ref{app:resolved-comparisons}.

\paragraph{Timer-XL.}
The task-trained official OpenLTM backbone has width 128, three layers, four heads, feed-forward width 512, dropout 0.1 and native instance normalization. Six tokens of length 21 cover all 126 observations. Its last output token has length five and supplies the forecast. Training starts from initialization, minimizes last-token MSE, and uses Adam with cosine scheduling. The source revision is \url{https://github.com/thuml/OpenLTM/tree/0b3005099d380ecc00d512f72553c7fe8fccca99}.

\paragraph{TEDM.}
The official UNet, noise schedule, preconditioner and stochastic sampler are retained. A 112-position network window, 13-row conditioning offset and one padding row consume the 126 observed rows. The network has 32 base channels, two residual blocks per resolution, channel multipliers $[1,2,3,4,5]$, and attention at resolutions $[112,56,28,14]$. Five native rollout steps generate joint 32-asset scenarios. Training uses the weighted denoising objective, native Adam/plateau schedule, and an exponential moving average with decay 0.995 updated every 10 optimizer steps. Its point forecast is the finite-scenario mean: 64 scenarios at validation and 256 at test. The adapter preserves separate sampled-track and forecast-origin axes. A numerical guard for the cumulative-mean noise-scale ratio assigns scale one to its undefined $0/0$ case; defined finite ratios and the original clipping interval $[1,8]$ are preserved. The source revision is \url{https://gitlab.com/dlr-dw/tedm/-/tree/1d65888cc1ead587f738a0081a150d3c15d97b17}.

\paragraph{TimeXer.}
We use the authors' multivariate implementation in Time-Series-Library, revision \url{https://github.com/thuml/Time-Series-Library/tree/4e938a1767106324dd753b2a44832bf870a0252e}. Six 21-observation patches per asset retain all 126 rows, with the native global token and cross-asset variate embeddings. The architecture has three encoder layers, width 128, feed-forward width 512, four heads, dropout 0.1, native input normalization and a five-step output head. Training starts from initialization and uses MSE, Adam and cosine scheduling.

\paragraph{TimeMixer++.}
We use the maintained PyPOTS implementation, revision \url{https://github.com/WenjieDu/PyPOTS/tree/2271533587bab250163437ed39cfe13cefd8b80a}. It has two mixer blocks, model/feed-forward widths 32/64, three selected periods, three inception kernels, channel mixing and channel independence, and native reversible normalization. Two factor-three average-downsampling layers yield lengths 126/42/14. The supplied frequency-based time imaging, dual-axis attention, multiscale mixing and coarsest-scale forecast head are retained. During evaluation, period selection depends on each origin's own observed history, including when origins are batched; another origin's later history cannot enter the forecast. Training uses shuffled minibatches, MSE, Adam and cosine scheduling. The evaluated implementation uses training batches of 64 and inference batches of 32; numerical-agreement checks preserve the per-origin evaluation rule without assuming bitwise equivalence across CUDA batch layouts.

\subsection{Three-period matched prediction results}
\label{app:matched-comparisons}

The four backbones contribute 60 fitted runs across three folds and five seeds, compared with the 15 original TREFIN checkpoints in Table~\ref{tab:compact-matched-three-folds}. All metric reductions and seed aggregation follow Appendix~\ref{app:experimental-metrics}. Positive mean scaling preserves nondegenerate horizon correlations.

After calibration, TREFIN has the lowest MSE among these five pipelines in folds 1 and 3 and the lowest ES in folds 1 and 2. Its fold-2 MSE is approximately 0.049\% above Timer-XL, and its fold-3 ES is within 0.008\% of TimeMixer++. These rankings describe the observed fold means. The paired results in Table~\ref{tab:revision-backbone-circular-block-20} quantify the differences and their uncertainty.

\begingroup
\fontsize{9}{10.8}\selectfont
\setlength{\tabcolsep}{2pt}
\setlength{\LTpre}{\smallskipamount}
\setlength{\LTpost}{\smallskipamount}
\setlength{\LTcapwidth}{\linewidth}
\begin{longtable}{@{}llrrrrr@{}}
\caption{All three folds: all eight metrics before (Pre) and after (Post) validation-only mean calibration. Entries are five-seed means (sample SD in last-decimal units); e.g., $6.8171(66)=6.8171\pm0.0066$. MSE uses $10^4$; RMSE, MAE and ES use $10^2$; correlations are raw. The TREFIN correlation entries retain six decimals to preserve the precision of its original rolling results. Coverage is percent and width is percentage points of return. Inputs and adapters are specified in Appendix~\ref{app:matched-protocols}. Rows marked Both have identical reported Pre and Post values, including sample SD, and display those shared values once.}\label{tab:compact-matched-three-folds}\label{tab:rolling-results}\label{tab:compact-matched_fold1}\label{tab:revision-matched-fold1-point}\label{tab:revision-matched-fold1-distribution}\label{tab:revision-matched-fold1-intervals}\label{tab:compact-matched_fold2}\label{tab:revision-matched-fold2-point}\label{tab:revision-matched-fold2-distribution}\label{tab:revision-matched-fold2-intervals}\label{tab:compact-matched_fold3}\label{tab:revision-matched-fold3-point}\label{tab:revision-matched-fold3-distribution}\label{tab:revision-matched-fold3-intervals}\\
\toprule
Metric & Cal. & TEDM & Timer-XL & TimeXer & TimeMixer++ & TREFIN \\
\midrule
\endfirsthead
\multicolumn{7}{l}{\tablename~\thetable{} (continued)}\\
\toprule
Metric & Cal. & TEDM & Timer-XL & TimeXer & TimeMixer++ & TREFIN \\
\midrule
\endhead
\midrule
\multicolumn{7}{r}{Continued on next page}\\
\endfoot
\bottomrule
\endlastfoot
\multicolumn{7}{l}{\textbf{Fold 1}}\\*
MSE & Pre & $11.5255(142)$ & $6.9732(247)$ & $6.9771(215)$ & $6.9032(130)$ & $6.8542(414)$ \\
MSE & Post & $6.8296(3)$ & $6.8352(8)$ & $6.8370(10)$ & $6.8363(5)$ & $6.8171(66)$ \\
RMSE & Pre & $3.3949(21)$ & $2.6407(47)$ & $2.6414(41)$ & $2.6274(25)$ & $2.6180(79)$ \\
RMSE & Post & $2.6133(1)$ & $2.6144(2)$ & $2.6148(2)$ & $2.6146(1)$ & $2.6110(13)$ \\
MAE & Pre & $2.2967(6)$ & $1.6973(38)$ & $1.6955(34)$ & $1.6822(21)$ & $1.6764(66)$ \\
MAE & Post & $1.6743(0)$ & $1.6718(1)$ & $1.6720(1)$ & $1.6719(1)$ & $1.6704(3)$ \\
ES & Pre & $14.8430(31)$ & $9.3447(184)$ & $9.3333(148)$ & $9.2723(121)$ & $9.0060(359)$ \\
ES & Post & $10.5919(5)$ & $9.2117(26)$ & $9.2142(15)$ & $9.2123(5)$ & $8.9744(160)$ \\
msIC & Both & $0.0137(1)$ & $0.0029(76)$ & $0.0004(86)$ & $0.0025(74)$ & $0.005864(2442)$ \\
msIR & Both & $0.0281(2)$ & $0.0057(154)$ & $0.0008(170)$ & $0.0050(150)$ & $0.011915(5005)$ \\
Coverage & Pre & $21.453(32)$ & $76.988(204)$ & $77.146(170)$ & $77.571(87)$ & $80.030(350)$ \\
Coverage & Post & $30.306(25)$ & $77.404(178)$ & $77.482(115)$ & $77.594(27)$ & $80.123(289)$ \\
Width & Both & $1.4121(5)$ & $4.7251(267)$ & $4.7350(180)$ & $4.7564(51)$ & $5.2758(486)$ \\
\midrule
\multicolumn{7}{l}{\textbf{Fold 2}}\\*
MSE & Pre & $7.2998(61)$ & $4.1431(82)$ & $4.1353(64)$ & $4.1149(42)$ & $4.0897(68)$ \\
MSE & Post & $4.0795(0)$ & $4.0761(8)$ & $4.0767(3)$ & $4.0767(2)$ & $4.0781(22)$ \\
RMSE & Pre & $2.7018(11)$ & $2.0354(20)$ & $2.0335(16)$ & $2.0285(10)$ & $2.0223(17)$ \\
RMSE & Post & $2.0198(0)$ & $2.0189(2)$ & $2.0191(1)$ & $2.0191(0)$ & $2.0194(5)$ \\
MAE & Pre & $1.9809(6)$ & $1.4399(18)$ & $1.4382(12)$ & $1.4332(10)$ & $1.4323(11)$ \\
MAE & Post & $1.4305(0)$ & $1.4291(2)$ & $1.4292(1)$ & $1.4291(3)$ & $1.4299(4)$ \\
ES & Pre & $12.8252(34)$ & $7.7901(89)$ & $7.7831(68)$ & $7.7615(62)$ & $7.6502(44)$ \\
ES & Post & $9.1533(11)$ & $7.7254(11)$ & $7.7278(8)$ & $7.7263(3)$ & $7.6372(28)$ \\
msIC & Both & $0.0091(0)$ & $0.0136(97)$ & $0.0069(41)$ & $0.0031(41)$ & $-0.001864(2541)$ \\
msIR & Both & $0.0180(1)$ & $0.0272(192)$ & $0.0138(82)$ & $0.0062(81)$ & $-0.003721(5084)$ \\
Coverage & Pre & $21.895(20)$ & $81.682(49)$ & $81.667(93)$ & $81.921(92)$ & $85.811(861)$ \\
Coverage & Post & $30.157(43)$ & $81.968(24)$ & $81.947(104)$ & $82.075(80)$ & $85.795(849)$ \\
Width & Both & $1.2952(14)$ & $4.7968(21)$ & $4.7969(124)$ & $4.8144(100)$ & $5.5911(1311)$ \\
\midrule
\multicolumn{7}{l}{\textbf{Fold 3}}\\*
MSE & Pre & $5.9792(34)$ & $3.4420(98)$ & $3.4321(84)$ & $3.4218(40)$ & $3.3895(22)$ \\
MSE & Post & $3.4004(0)$ & $3.3905(13)$ & $3.3903(2)$ & $3.3905(2)$ & $3.3899(7)$ \\
RMSE & Pre & $2.4452(7)$ & $1.8553(26)$ & $1.8526(23)$ & $1.8498(11)$ & $1.8411(6)$ \\
RMSE & Post & $1.8440(0)$ & $1.8413(3)$ & $1.8413(1)$ & $1.8413(0)$ & $1.8412(2)$ \\
MAE & Pre & $1.7506(4)$ & $1.2525(30)$ & $1.2503(17)$ & $1.2473(12)$ & $1.2410(11)$ \\
MAE & Post & $1.2448(0)$ & $1.2415(3)$ & $1.2417(1)$ & $1.2418(1)$ & $1.2417(3)$ \\
ES & Pre & $11.7795(28)$ & $7.0745(124)$ & $7.0613(88)$ & $7.0473(44)$ & $7.0087(62)$ \\
ES & Post & $8.4141(5)$ & $7.0099(21)$ & $7.0100(3)$ & $7.0096(1)$ & $7.0101(54)$ \\
msIC & Both & $-0.0110(1)$ & $0.0117(102)$ & $0.0144(102)$ & $-0.0021(36)$ & $0.001848(2812)$ \\
msIR & Both & $-0.0234(1)$ & $0.0239(206)$ & $0.0295(206)$ & $-0.0041(71)$ & $0.003786(5554)$ \\
Coverage & Pre & $20.578(30)$ & $88.556(265)$ & $88.602(131)$ & $88.929(76)$ & $86.518(352)$ \\
Coverage & Post & $30.482(30)$ & $88.748(293)$ & $88.749(140)$ & $88.985(30)$ & $86.540(356)$ \\
Width & Both & $1.0919(5)$ & $5.1176(541)$ & $5.1185(289)$ & $5.1700(53)$ & $4.8879(730)$ \\
\end{longtable}
\endgroup

\begin{figure}[!htbp]

\centering
 \includegraphics[width=\linewidth]{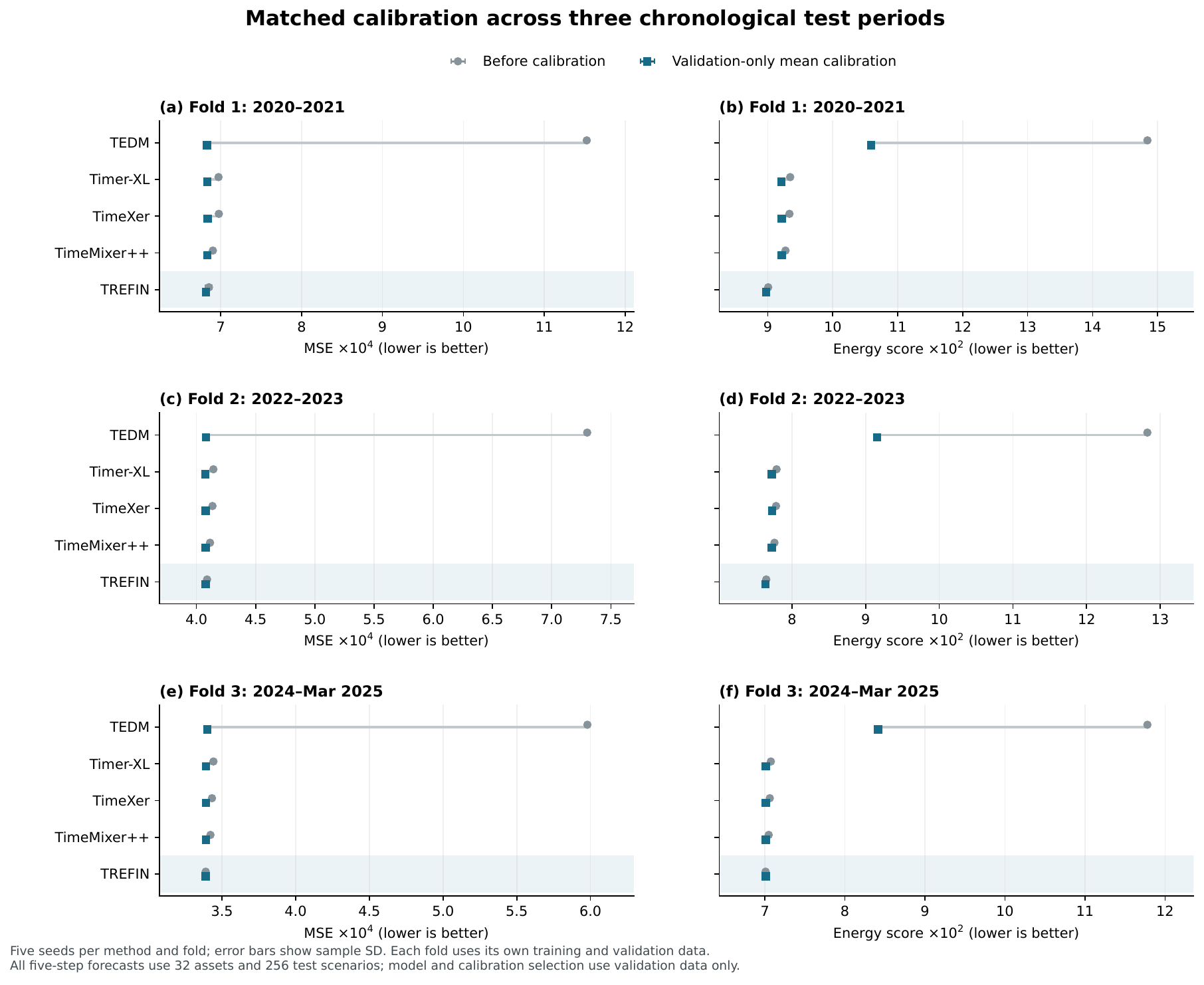}
 \caption{Matched mean calibration across the three chronological periods. Every method has five seeds per fold. Symbols show mean MSE or joint ES before/after validation-only mean shrinkage; error bars show sample SD across seeds. All methods align the same within-fold origins, 32 assets and five leads, with 256 test scenarios. TEDM uses native stochastic scenarios, the three point backbones use centered joint training-residual paths, and TREFIN uses its original probabilistic decoder. Axis ranges vary by fold; connected points belong to the same fixed predictor.}
 \label{fig:revision-crossfold-calibration}

\end{figure}

\subsection{Native implementations: inputs, candidates and matched calibration}
\label{app:native-calibration}

A separate fold-1 comparison evaluates nine native baseline implementations, each with five seeds. All nine are point forecasters with the same explicit centered joint training-residual scenario adapter. Their input channels and two original candidates are:

\begin{table}[!htbp]

\centering\fontsize{9}{10.8}\selectfont
\setlength{\tabcolsep}{3pt}
\caption{Inputs and two candidate specifications for the additional native comparison. $C_0,A_0,s_0$ are the measured 26-coordinate concepts, signed graph and three-coordinate market state. All histories end at the forecast origin.}
\label{tab:revision-native-adapters}
\begin{tabular}{>{\raggedright\arraybackslash}p{.19\linewidth}>{\raggedright\arraybackslash}p{.36\linewidth}>{\raggedright\arraybackslash}p{.39\linewidth}}
\toprule
Method & Actual predictors & Candidate specifications \\
\midrule
ShrunkVAR & All-asset return lags & (lags,ridge)=$(5,1),(21,10)$ \\
HistGradient-\newline Boosting & Own-return lags; $C_0$; signed/absolute graph degree; $s_0$; asset/lead indicators & (lags,LR,iterations,L2)=$(21,.05,120,1),\allowbreak(63,.03,180,3)$; 31 leaves \\
StateMLP & Flattened $C_0,A_0,s_0$ (1,859 inputs) & Two hidden layers, width 48 or 64 \\
RawHistoryMLP & $126\times32$ return history & Two hidden layers, width 22 or 32 \\
GRU & Same return history & (width,layers,dropout)=$(64,1,0),\allowbreak(96,2,.1)$ \\
DLinear & Same return history & Shared channel heads; moving-average window 21 or 63 \\
PatchTST-style & Same return history & (patch,stride,width)=$(16,8,32),\allowbreak(21,7,48)$; four heads, two layers, dropout .1 \\
iTransformer-style & Same return history & Width 32 or 64; four heads, two layers, dropout .1 \\
MASTER-style & 126 rows of return, $\log(1+\text{dollar volume})$ and signed-dollar-volume proxy; current-origin market mean/dispersion and FF5 & Width 32 or 48; four heads, dropout .1; one temporal and one stock-attention layer \\
\bottomrule
\end{tabular}

\end{table}

MASTER-style directly consumes current-origin FF5 predictors. Measured-state models obtain factor-related concepts through $C_0$; the other return-history models consume the listed return channels. Return scales and robust volume, order-flow and factor transformations use training statistics only. ShrunkVAR minimizes ridge-penalized squared error. HistGradientBoosting uses squared-error boosting without internal early stopping. Neural controls minimize training-scale MSE with AdamW, learning rate $10^{-3}$, weight decay $10^{-4}$, batch 64, cosine scheduling, gradient clipping at one, a 20-epoch cap and patience six. Validation ES selects checkpoints/candidates using 64 fixed scenarios and minimum improvement $10^{-6}$; test scoring uses 256 scenarios. Selected models are then frozen for the common positive mean calibration in Eq.~\eqref{eq:revision-matched-mean-calibration}.

The style suffixes identify the native implementations precisely; they are distinct from the pinned backbone implementations above and from the original comparison table. Within this additional ten-method set, TREFIN's MSE/RMSE/MAE ranks change from fourth to first after calibration; ES remains first and msIC/msIR remain fourth. Complete metric values, dispersion and per-seed scalar values follow; all ranks are determined by these six-metric results.

\FloatBarrier
\begingroup
\fontsize{9}{10.8}\selectfont
\setlength{\tabcolsep}{2pt}
\setlength{\LTpre}{\smallskipamount}
\setlength{\LTpost}{\smallskipamount}
\setlength{\LTcapwidth}{\linewidth}
\begin{longtable}{@{}llrrrrrr@{}}
\caption{Complete fold-1 native-implementation comparison, five-seed means (sample SD in last-decimal units). MSE uses $10^4$; RMSE, MAE and ES use $10^2$; correlations are raw. Pre/Post denote before/after mean calibration. HistGB denotes HistGradientBoosting; style suffixes distinguish native implementations from pinned backbones. Panel B retains every selected scalar. The TREFIN reference is reported once in the fold-1 panel of Table~\ref{tab:compact-matched-three-folds}, including both calibration conditions and seed SD.}\label{tab:compact-native_metrics}\label{tab:revision-native-point}\label{tab:revision-native-distribution}\label{tab:revision-native-rho}\label{tab:revision-native-ranks}\\
\toprule
\multicolumn{8}{l}{\textbf{A. All six metrics}}\\
Method & Cal. & MSE & RMSE & MAE & ES & msIC & msIR \\
\midrule
\endfirsthead
\multicolumn{8}{l}{\tablename~\thetable{} (continued)}\\
\toprule
\multicolumn{8}{l}{\textbf{A. All six metrics}}\\
Method & Cal. & MSE & RMSE & MAE & ES & msIC & msIR \\
\midrule
\endhead
\midrule
\multicolumn{8}{r}{Continued on next page}\\
\endfoot
\bottomrule
\endlastfoot
ShrunkVAR & Pre & $7.5290(0)$ & $2.7439(0)$ & $1.7839(0)$ & $9.8157(0)$ & $-0.0294(0)$ & $-0.0591(0)$ \\
ShrunkVAR & Post & $6.8411(0)$ & $2.6156(0)$ & $1.6725(0)$ & $9.2412(0)$ & $-0.0294(0)$ & $-0.0591(0)$ \\
HistGB & Pre & $6.9005(133)$ & $2.6269(25)$ & $1.6796(26)$ & $9.2642(144)$ & $0.0080(31)$ & $0.0178(69)$ \\
HistGB & Post & $6.8383(23)$ & $2.6150(4)$ & $1.6721(2)$ & $9.2333(9)$ & $0.0080(31)$ & $0.0178(69)$ \\
StateMLP & Pre & $6.8466(70)$ & $2.6166(13)$ & $1.6728(15)$ & $9.2238(73)$ & $-0.0001(31)$ & $-0.0001(61)$ \\
StateMLP & Post & $6.8311(42)$ & $2.6136(8)$ & $1.6709(4)$ & $9.2123(22)$ & $-0.0001(31)$ & $-0.0001(61)$ \\
RawHistoryMLP & Pre & $6.8981(101)$ & $2.6264(19)$ & $1.6853(11)$ & $9.2895(63)$ & $0.0002(57)$ & $0.0002(115)$ \\
RawHistoryMLP & Post & $6.8355(7)$ & $2.6145(1)$ & $1.6720(1)$ & $9.2194(9)$ & $0.0002(57)$ & $0.0002(115)$ \\
GRU & Pre & $6.8410(25)$ & $2.6155(5)$ & $1.6718(5)$ & $9.2152(16)$ & $0.0033(15)$ & $0.0066(30)$ \\
GRU & Post & $6.8347(13)$ & $2.6143(3)$ & $1.6713(3)$ & $9.2131(8)$ & $0.0033(15)$ & $0.0066(30)$ \\
DLinear & Pre & $6.8994(49)$ & $2.6267(9)$ & $1.6837(4)$ & $9.2726(10)$ & $0.0028(34)$ & $0.0059(69)$ \\
DLinear & Post & $6.8347(2)$ & $2.6143(0)$ & $1.6718(0)$ & $9.2137(5)$ & $0.0028(34)$ & $0.0059(69)$ \\
PatchTST-style & Pre & $6.8930(167)$ & $2.6255(32)$ & $1.6860(31)$ & $9.2849(154)$ & $0.0065(65)$ & $0.0137(133)$ \\
PatchTST-style & Post & $6.8337(7)$ & $2.6141(1)$ & $1.6718(1)$ & $9.2148(11)$ & $0.0065(65)$ & $0.0137(133)$ \\
iTransformer-style & Pre & $6.9261(151)$ & $2.6317(29)$ & $1.6880(16)$ & $9.2939(88)$ & $-0.0034(185)$ & $-0.0066(368)$ \\
iTransformer-style & Post & $6.8357(7)$ & $2.6145(1)$ & $1.6720(1)$ & $9.2149(4)$ & $-0.0034(185)$ & $-0.0066(368)$ \\
MASTER-style & Pre & $6.8309(80)$ & $2.6136(15)$ & $1.6708(8)$ & $9.2096(43)$ & $0.0115(93)$ & $0.0227(183)$ \\
MASTER-style & Post & $6.8260(69)$ & $2.6127(13)$ & $1.6707(6)$ & $9.2077(33)$ & $0.0115(93)$ & $0.0227(183)$ \\
\end{longtable}
\addtocounter{table}{-1}
\renewcommand{\theHtable}{\arabic{table}.panel2}
\begin{longtable}{@{}llrrrr@{}}
\toprule
\multicolumn{6}{l}{\textbf{B. Validation-selected mean scalars}}\\
Method & Seed 1 & Seed 7 & Seed 19 & Seed 37 & Seed 73 \\
\midrule
\endfirsthead
\multicolumn{6}{l}{\tablename~\thetable{} (continued)}\\
\toprule
\multicolumn{6}{l}{\textbf{B. Validation-selected mean scalars}}\\
Method & Seed 1 & Seed 7 & Seed 19 & Seed 37 & Seed 73 \\
\midrule
\endhead
\midrule
\multicolumn{6}{r}{Continued on next page}\\
\endfoot
\bottomrule
\endlastfoot
ShrunkVAR & 0.050000 & 0.050000 & 0.050000 & 0.050000 & 0.050000 \\
HistGB & 0.158502 & 0.103139 & 0.068523 & 0.242954 & 0.155648 \\
StateMLP & 0.458523 & 0.359896 & 0.373474 & 0.556024 & 0.403209 \\
RawHistoryMLP & 0.050000 & 0.050000 & 0.050000 & 0.050000 & 0.050000 \\
GRU & 0.384143 & 0.442757 & 0.264728 & 0.366441 & 0.378314 \\
DLinear & 0.050000 & 0.050000 & 0.050000 & 0.050000 & 0.050000 \\
PatchTST-style & 0.050000 & 0.050000 & 0.050000 & 0.050000 & 0.050000 \\
iTransformer-style & 0.050000 & 0.050000 & 0.050000 & 0.050000 & 0.050000 \\
MASTER-style & 0.255518 & 0.244818 & 0.392320 & 0.389507 & 0.376707 \\
\end{longtable}
\endgroup

\subsection{Zero, training-mean and causal EWMA--Student references}
\label{app:financial-references}

Zero and training-mean forecasts use exactly the original target tensors, asset order and held-out origins. The training mean is estimated separately for each asset from unique realized label dates in the purged training set, avoiding repeated weighting of labels that appear in overlapping forecast windows. These deterministic references provide a natural scale for the weak conditional means of daily returns.

The distributional reference has zero mean and EWMA covariance. Covariance initialization uses training observations; subsequent updates use only returns available through the current origin:
\begin{equation}
 Q_t=\lambda Q_{t-1}+(1-\lambda)r_t r_t^\top.
 \label{eq:revision-ewma}
\end{equation}
A ridge of $10^{-6}$ times the mean diagonal is added for numerical conditioning. Decay $\lambda\in\{.90,.94,.97,.99\}$ and degrees of freedom $\nu\in\{3,5,8,15,30\}$ are chosen by validation ES with common random numbers. Selected decays are $.97,.90,.97$ and $\nu=8$ in all folds. Student innovations are scaled to have the stated covariance; each forecast lead uses the same origin-specific covariance with independent Student draws across leads. Test evaluation uses 256 joint cross-sectional scenarios and the same leadwise ES as the other methods.

Point errors are close to the zero and training-mean references. Zero has lower mean MSE in fold 2, and the paired MSE intervals against zero include zero in folds 1 and 2. The small MSE advantage over zero in fold 3 is sensitive to block length. EWMA--Student has lower mean ES in all three periods, with the primary individual paired interval excluding zero only in fold 3 (Table~\ref{tab:compact-financial_paired}).

Paired reference inference averages TREFIN's seed losses within each origin, groups all leads/assets at that origin, and uses 5,000 circular-block bootstrap replicates. Differences are TREFIN minus the reference, so negative favors TREFIN. Block 20 is the primary displayed comparison; blocks 5 and 10 assess temporal sensitivity. These reference tests have their own explicitly reported unadjusted $p$ values and are separate from the six-comparator backbone family below.

\begingroup
\fontsize{9}{10.8}\selectfont
\setlength{\tabcolsep}{2pt}
\setlength{\LTpre}{\smallskipamount}
\setlength{\LTpost}{\smallskipamount}
\setlength{\LTcapwidth}{\linewidth}
\begin{longtable}{@{}llrrr@{}}
\caption{Financial references on the identical chronological targets. Deterministic references use one forecast per origin; TREFIN averages five calibrated models. Panel A uses MSE$\times10^4$, RMSE/MAE$\times10^2$. Panel B uses ES$\times10^2$ and TREFIN-minus-EWMA difference intervals $\times10^4$.}\label{tab:compact-financial_references}\label{tab:revision-financial-point}\label{tab:revision-financial-ewma}\\
\toprule
\multicolumn{5}{l}{\textbf{A. Point forecasts}}\\
Fold & Forecast & MSE & RMSE & MAE \\
\midrule
\endfirsthead
\multicolumn{5}{l}{\tablename~\thetable{} (continued)}\\
\toprule
\multicolumn{5}{l}{\textbf{A. Point forecasts}}\\
Fold & Forecast & MSE & RMSE & MAE \\
\midrule
\endhead
\midrule
\multicolumn{5}{r}{Continued on next page}\\
\endfoot
\bottomrule
\endlastfoot
1 & TREFIN (cal.) & 6.8171 & 2.6110 & 1.6704 \\
1 & Zero & 6.8360 & 2.6146 & 1.6721 \\
1 & Training mean & 6.8346 & 2.6143 & 1.6718 \\
2 & TREFIN (cal.) & 4.0781 & 2.0194 & 1.4299 \\
2 & Zero & 4.0761 & 2.0189 & 1.4295 \\
2 & Training mean & 4.0807 & 2.0201 & 1.4300 \\
3 & TREFIN (cal.) & 3.3899 & 1.8412 & 1.2417 \\
3 & Zero & 3.3905 & 1.8413 & 1.2420 \\
3 & Training mean & 3.3907 & 1.8414 & 1.2400 \\
\end{longtable}
\addtocounter{table}{-1}
\renewcommand{\theHtable}{\arabic{table}.panel2}
\begin{longtable}{@{}llrr@{}}
\toprule
\multicolumn{4}{l}{\textbf{B. Causal zero-mean EWMA--Student}}\\
Fold & TREFIN ES & EWMA ES & 95\% difference CI \\
\midrule
\endfirsthead
\multicolumn{4}{l}{\tablename~\thetable{} (continued)}\\
\toprule
\multicolumn{4}{l}{\textbf{B. Causal zero-mean EWMA--Student}}\\
Fold & TREFIN ES & EWMA ES & 95\% difference CI \\
\midrule
\endhead
\midrule
\multicolumn{4}{r}{Continued on next page}\\
\endfoot
\bottomrule
\endlastfoot
1 & 8.9744 & 8.9370 & $[-3.7935,10.8267]$ \\
2 & 7.6372 & 7.6325 & $[-2.0057,3.1344]$ \\
3 & 7.0101 & 6.9888 & $[0.6231,3.8611]$ \\
\end{longtable}
\endgroup

\begingroup
\fontsize{9}{10.8}\selectfont
\setlength{\tabcolsep}{2pt}
\setlength{\LTpre}{\smallskipamount}
\setlength{\LTpost}{\smallskipamount}
\setlength{\LTcapwidth}{\linewidth}
\begin{longtable}{@{}llrrrr@{}}
\caption{All financial-reference paired comparisons, TREFIN minus reference; negative favors TREFIN. MSE differences use $10^6$ and MAE/ES use $10^4$. Individual 95\% intervals and unadjusted two-sided $p$ values use 5,000 circular-block draws. Every comparison appears under all three block lengths.}\label{tab:compact-financial_paired}\label{tab:revision-paired-zero}\label{tab:revision-paired-trainmean}\label{tab:revision-paired-ewma}\\
\toprule
\multicolumn{6}{l}{\textbf{A. Primary 20-origin blocks}}\\
Fold & Reference & Loss & Difference & 95\% CI & $p$ \\
\midrule
\endfirsthead
\multicolumn{6}{l}{\tablename~\thetable{} (continued)}\\
\toprule
\multicolumn{6}{l}{\textbf{A. Primary 20-origin blocks}}\\
Fold & Reference & Loss & Difference & 95\% CI & $p$ \\
\midrule
\endhead
\midrule
\multicolumn{6}{r}{Continued on next page}\\
\endfoot
\bottomrule
\endlastfoot
1 & Zero & MSE & -1.8897 & $[-5.5108,1.2325]$ & 0.2655 \\
1 & Zero & MAE & -0.1665 & $[-0.4862,0.1139]$ & 0.2741 \\
2 & Zero & MSE & 0.2024 & $[-0.7492,1.2196]$ & 0.6983 \\
2 & Zero & MAE & 0.0426 & $[-0.1558,0.2681]$ & 0.6965 \\
3 & Zero & MSE & -0.0629 & $[-0.1222,-0.0047]$ & 0.03739 \\
3 & Zero & MAE & -0.0252 & $[-0.0426,-0.0096]$ & 0.003199 \\
1 & Train mean & MSE & -1.7460 & $[-4.3717,0.4519]$ & 0.1544 \\
1 & Train mean & MAE & -0.1368 & $[-0.4085,0.1217]$ & 0.3085 \\
2 & Train mean & MSE & -0.2543 & $[-0.7265,0.2597]$ & 0.3213 \\
2 & Train mean & MAE & -0.0073 & $[-0.1408,0.1328]$ & 0.9154 \\
3 & Train mean & MSE & -0.0816 & $[-0.9602,0.7132]$ & 0.8554 \\
3 & Train mean & MAE & 0.1710 & $[-0.0242,0.3557]$ & 0.07778 \\
1 & EWMA & ES & 3.7352 & $[-3.7935,10.8267]$ & 0.3121 \\
2 & EWMA & ES & 0.4723 & $[-2.0057,3.1344]$ & 0.7237 \\
3 & EWMA & ES & 2.1316 & $[0.6231,3.8611]$ & 0.0118 \\
\end{longtable}
\addtocounter{table}{-1}
\renewcommand{\theHtable}{\arabic{table}.panel2}
\begin{longtable}{@{}llrrrrr@{}}
\toprule
\multicolumn{7}{l}{\textbf{B. Temporal sensitivity}}\\
Fold & Reference & Loss & CI (5) & $p_5$ & CI (10) & $p_{10}$ \\
\midrule
\endfirsthead
\multicolumn{7}{l}{\tablename~\thetable{} (continued)}\\
\toprule
\multicolumn{7}{l}{\textbf{B. Temporal sensitivity}}\\
Fold & Reference & Loss & CI (5) & $p_5$ & CI (10) & $p_{10}$ \\
\midrule
\endhead
\midrule
\multicolumn{7}{r}{Continued on next page}\\
\endfoot
\bottomrule
\endlastfoot
1 & Zero & MSE & $[-5.7901,1.6491]$ & 0.3209 & $[-5.3686,1.3826]$ & 0.2667 \\
1 & Zero & MAE & $[-0.5290,0.1629]$ & 0.3437 & $[-0.5131,0.1519]$ & 0.3199 \\
2 & Zero & MSE & $[-0.6820,1.1566]$ & 0.6629 & $[-0.7874,1.2252]$ & 0.6805 \\
2 & Zero & MAE & $[-0.1443,0.2480]$ & 0.6627 & $[-0.1679,0.2579]$ & 0.6835 \\
3 & Zero & MSE & $[-0.1252,-0.0056]$ & 0.03979 & $[-0.1306,0.0000]$ & 0.05799 \\
3 & Zero & MAE & $[-0.0420,-0.0096]$ & 0.003999 & $[-0.0436,-0.0084]$ & 0.006999 \\
1 & Train mean & MSE & $[-4.7666,0.9757]$ & 0.2382 & $[-4.3075,0.4890]$ & 0.1538 \\
1 & Train mean & MAE & $[-0.4188,0.1370]$ & 0.3377 & $[-0.4239,0.1355]$ & 0.3309 \\
2 & Train mean & MSE & $[-0.7636,0.2344]$ & 0.3127 & $[-0.7704,0.2683]$ & 0.3261 \\
2 & Train mean & MAE & $[-0.1404,0.1162]$ & 0.9168 & $[-0.1481,0.1320]$ & 0.9112 \\
3 & Train mean & MSE & $[-0.9467,0.7425]$ & 0.8484 & $[-1.0072,0.7808]$ & 0.8604 \\
3 & Train mean & MAE & $[-0.0257,0.3697]$ & 0.08638 & $[-0.0367,0.3772]$ & 0.1086 \\
1 & EWMA & ES & $[-1.6783,9.5275]$ & 0.2014 & $[-2.2176,10.0452]$ & 0.2306 \\
2 & EWMA & ES & $[-1.8431,2.9386]$ & 0.6999 & $[-2.1602,3.1300]$ & 0.7259 \\
3 & EWMA & ES & $[0.4940,3.9957]$ & 0.0192 & $[0.4226,3.9260]$ & 0.0194 \\
\end{longtable}
\endgroup

\subsection{Paired temporal comparisons with TEDM and Timer-XL}
\label{app:paired-comparisons}

For each of the 500/496/306 test origins, we average the five seed-specific losses before temporal inference. All 32 assets and five leads stay grouped within their origin, and each fold remains a separate chronological series. Differences are comparator minus TREFIN, so positive values favor TREFIN. MSE is the primary point-loss comparison; MAE and ES are complementary. ES differences use float64 exact all-pairs distances on the 256 scenarios.

The primary circular-block bootstrap uses block length 20, 10,000 replicates and percentile 95\% intervals. Two-sided tests center the difference series under the null and use the $(1+k)/(B+1)$ correction. Holm adjustment covers the six comparator-by-fold comparisons separately for each loss. The same six-comparison family is used independently for block lengths 5 and 10 and for Diebold--Mariano tests with HAC lag 20, Bartlett weights and the Harvey small-sample correction. The reported intervals are individual comparison intervals. Across-seed SDs in the predictive tables describe fitting variability; they are not a substitute for these temporal comparisons.

\begingroup
\fontsize{9}{10.8}\selectfont
\setlength{\tabcolsep}{2pt}
\setlength{\LTpre}{\smallskipamount}
\setlength{\LTpost}{\smallskipamount}
\setlength{\LTcapwidth}{\linewidth}
\begin{longtable}{@{}llrrrrr@{}}
\caption{Matched comparator-minus-TREFIN paired losses; positive favors TREFIN. Units are MSE$\times10^6$, MAE/ES$\times10^4$. Five seeds are averaged within origin. Bootstrap intervals use 10,000 circular-block draws. Holm correction covers the six comparator-by-fold tests separately for each loss and each procedure. Panel B reports all alternative intervals and adjusted $p$ values; all unadjusted sensitivity $p$ values are in Table~\ref{tab:compact-raw_temporal_sensitivity}.}\label{tab:compact-backbone_paired}\label{tab:revision-backbone-circular-block-20}\label{tab:revision-backbone-circular-block-5}\label{tab:revision-backbone-circular-block-10}\label{tab:revision-backbone-DM-HAC20}\\
\toprule
\multicolumn{7}{l}{\textbf{A. Primary 20-origin blocks}}\\
Fold & Comparator & Loss & Diff. & 95\% CI & $p$ & Holm $p$ \\
\midrule
\endfirsthead
\multicolumn{7}{l}{\tablename~\thetable{} (continued)}\\
\toprule
\multicolumn{7}{l}{\textbf{A. Primary 20-origin blocks}}\\
Fold & Comparator & Loss & Diff. & 95\% CI & $p$ & Holm $p$ \\
\midrule
\endhead
\midrule
\multicolumn{7}{r}{Continued on next page}\\
\endfoot
\bottomrule
\endlastfoot
1 & TEDM & MSE & 1.2473 & $[-4.8265,6.3269]$ & 0.6541 & 1 \\
1 & TEDM & MAE & 0.3931 & $[0.0542,0.7606]$ & 0.0299 & 0.1495 \\
1 & TEDM & ES & 161.7531 & $[133.0704,199.1426]$ & 9.999e-05 & 0.0005999 \\
1 & Timer-XL & MSE & 1.8121 & $[-1.3430,5.4388]$ & 0.2788 & 1 \\
1 & Timer-XL & MAE & 0.1441 & $[-0.1258,0.4495]$ & 0.3192 & 1 \\
1 & Timer-XL & ES & 23.7372 & $[4.1320,52.3441]$ & 0.047 & 0.09399 \\
2 & TEDM & MSE & 0.1419 & $[-1.7541,1.8802]$ & 0.8771 & 1 \\
2 & TEDM & MAE & 0.0567 & $[-0.3564,0.4194]$ & 0.775 & 1 \\
2 & TEDM & ES & 151.6055 & $[137.5569,167.0051]$ & 9.999e-05 & 0.0005999 \\
2 & Timer-XL & MSE & -0.1981 & $[-1.4526,0.9359]$ & 0.7519 & 1 \\
2 & Timer-XL & MAE & -0.0874 & $[-0.3562,0.1459]$ & 0.4885 & 1 \\
2 & Timer-XL & ES & 8.8231 & $[3.4275,14.8578]$ & 0.0029 & 0.008699 \\
3 & TEDM & MSE & 1.0489 & $[-0.1112,2.1279]$ & 0.06509 & 0.3906 \\
3 & TEDM & MAE & 0.3076 & $[0.0776,0.5244]$ & 0.006499 & 0.039 \\
3 & TEDM & ES & 140.3983 & $[128.4447,154.0623]$ & 9.999e-05 & 0.0005999 \\
3 & Timer-XL & MSE & 0.0603 & $[-0.2394,0.3526]$ & 0.687 & 1 \\
3 & Timer-XL & MAE & -0.0252 & $[-0.0981,0.0478]$ & 0.4916 & 1 \\
3 & Timer-XL & ES & -0.0165 & $[-1.7614,2.0019]$ & 0.9865 & 0.9865 \\
\end{longtable}
\addtocounter{table}{-1}
\renewcommand{\theHtable}{\arabic{table}.panel2}
\begin{longtable}{@{}llrrrrrr@{}}
\toprule
\multicolumn{8}{l}{\textbf{B. Temporal sensitivity}}\\
Fold & Comparator & Loss & CI (5) & Holm (5) & CI (10) & Holm (10) & DM20 Holm \\
\midrule
\endfirsthead
\multicolumn{8}{l}{\tablename~\thetable{} (continued)}\\
\toprule
\multicolumn{8}{l}{\textbf{B. Temporal sensitivity}}\\
Fold & Comparator & Loss & CI (5) & Holm (5) & CI (10) & Holm (10) & DM20 Holm \\
\midrule
\endhead
\midrule
\multicolumn{8}{r}{Continued on next page}\\
\endfoot
\bottomrule
\endlastfoot
1 & TEDM & MSE & $[-5.8231,6.6995]$ & 1 & $[-5.2827,6.2260]$ & 1 & 1 \\
1 & TEDM & MAE & $[-0.0195,0.8072]$ & 0.312 & $[0.0209,0.7920]$ & 0.2325 & 0.159 \\
1 & TEDM & ES & $[143.9231,181.9651]$ & 0.0005999 & $[139.1216,189.8827]$ & 0.0005999 & 9.229e-20 \\
1 & Timer-XL & MSE & $[-1.7554,5.6354]$ & 1 & $[-1.4649,5.3139]$ & 1 & 1 \\
1 & Timer-XL & MAE & $[-0.1870,0.5008]$ & 1 & $[-0.1706,0.4863]$ & 1 & 1 \\
1 & Timer-XL & ES & $[11.3492,38.9322]$ & 0.0038 & $[7.5968,45.3416]$ & 0.0342 & 0.1276 \\
2 & TEDM & MSE & $[-1.5113,1.7776]$ & 1 & $[-1.6424,1.8853]$ & 1 & 1 \\
2 & TEDM & MAE & $[-0.3065,0.4032]$ & 1 & $[-0.3319,0.4293]$ & 1 & 1 \\
2 & TEDM & ES & $[141.7183,161.9807]$ & 0.0005999 & $[139.4259,164.5090]$ & 0.0005999 & 5.053e-84 \\
2 & Timer-XL & MSE & $[-1.2453,0.7991]$ & 1 & $[-1.3787,0.9114]$ & 1 & 1 \\
2 & Timer-XL & MAE & $[-0.3130,0.1247]$ & 1 & $[-0.3387,0.1442]$ & 1 & 1 \\
2 & Timer-XL & ES & $[4.8608,13.0005]$ & 0.0005999 & $[4.2470,13.9873]$ & 0.0012 & 0.01044 \\
3 & TEDM & MSE & $[-0.1240,2.1659]$ & 0.426 & $[-0.1552,2.2320]$ & 0.5099 & 0.3991 \\
3 & TEDM & MAE & $[0.0839,0.5207]$ & 0.0384 & $[0.0705,0.5382]$ & 0.05819 & 0.0422 \\
3 & TEDM & ES & $[130.5706,150.4240]$ & 0.0005999 & $[128.8738,152.7920]$ & 0.0005999 & 1.371e-96 \\
3 & Timer-XL & MSE & $[-0.2398,0.3601]$ & 1 & $[-0.2688,0.3846]$ & 1 & 1 \\
3 & Timer-XL & MAE & $[-0.0984,0.0491]$ & 1 & $[-0.1022,0.0531]$ & 1 & 1 \\
3 & Timer-XL & ES & $[-1.7824,1.7410]$ & 0.9844 & $[-1.8917,1.9536]$ & 0.986 & 0.9863 \\
\end{longtable}
\endgroup

\section{Structural retraining and predictive financial states}
\label{app:structural-retraining}

\subsection{Matched variants and validation-selected configurations}

All five variants are trained from initialization on fold 1 with seeds $1,7,19,37,73$, the same prepared data, AdamW, batch size 64, a 20-epoch cap and patience six. Checkpoints minimize validation ES and then receive identical validation-only positive mean calibration. This comparison measures performance after the remaining parameters have adapted; the frozen-input interventions instead measure dependence of an already fitted forecast on its inputs.

NoGraph zeros the explicit $A$ channel at input, every transition and decoding, and sets its graph-target loss to zero. The market state, including its residual-dependence summary, is retained. Signed-only and unsigned-only replace the transition Laplacian for every concept coordinate, leaving the decoder unchanged. No state supervision sets $\lambda_C=\lambda_A=0$ with the forward architecture retained.

The fixed configuration has $r_F=.01$, $\eta_A=.10$, $\lambda_C=.25$ and $\lambda_A=.08$. A second comparison gives each variant four candidate slots: this base; slow graph ($\eta_A=.02$); stronger dynamics ($r_F=.05$); and weaker supervision ($\lambda_C=.10,\lambda_A=.02$). Required zero losses override these values; duplicate effective configurations are evaluated once. Calibrated validation ES on seed 1 chooses the configuration, which is frozen for five-seed retraining. Full and signed-only choose stronger dynamics; NoGraph chooses weaker concept supervision with graph loss zero; unsigned-only and no-state-supervision choose slow graph.

Full has lower mean MSE, ES and concept MAE than NoGraph under both protocols. The explicit graph enters typed propagation, the relational decoder feature $AC$, and the signed-Laplacian contribution to joint-return precision, so these retrainings evaluate the complete pathway. Removing state supervision substantially increases future-concept MAE. Unsigned-only lowers ES under both protocols. Signed-only slightly lowers ES under the fixed configuration, and its paired ES interval includes zero after validation selection (Table~\ref{tab:compact-structural_fixed_paired}). Typing specifies how financial quantities propagate. Negative edges can favor opposing directional values under the signed rule, and the unsigned graph term smooths risk-like quantities by edge magnitude.

The summary state metrics average future leads 1--5 within each run before computing seed SD. Paired candidate-minus-Full loss differences first average matched seeds within origin and then use 5,000 circular-block bootstrap replicates. Block 20 is primary; blocks 5 and 10 are included. Holm correction covers the four variants separately for MSE and ES; supplementary MAE tests are unadjusted.

\begingroup
\fontsize{9}{10.8}\selectfont
\setlength{\tabcolsep}{2pt}
\setlength{\LTpre}{\smallskipamount}
\setlength{\LTpost}{\smallskipamount}
\setlength{\LTcapwidth}{\linewidth}
\begin{longtable}{@{}llrrrrrr@{}}
\caption{Both fold-1 structural protocols, five-seed means (sample SD in last-decimal units). Pre/Post are before/after the same validation-only mean calibration. MSE uses $10^4$; RMSE, MAE and ES use $10^2$; correlations are raw. State metrics average future leads 1--5. NoGraph removes the explicit graph while retaining the market-state dependence summary.}\label{tab:compact-structural_aggregate}\label{tab:main-structure}\label{tab:revision-structural-fixed-point}\label{tab:revision-structural-fixed-distribution}\label{tab:revision-structural-fixed}\label{tab:revision-structural-selected-point}\label{tab:revision-structural-selected-distribution}\label{tab:revision-structural-selected}\\
\toprule
\multicolumn{8}{l}{\textbf{Fixed: all return metrics}}\\
Variant & Cal. & MSE & RMSE & MAE & ES & msIC & msIR \\
\midrule
\endfirsthead
\multicolumn{8}{l}{\tablename~\thetable{} (continued)}\\
\toprule
\multicolumn{8}{l}{\textbf{Fixed: all return metrics}}\\
Variant & Cal. & MSE & RMSE & MAE & ES & msIC & msIR \\
\midrule
\endhead
\midrule
\multicolumn{8}{r}{Continued on next page}\\
\endfoot
\bottomrule
\endlastfoot
Full & Pre & $6.8548(412)$ & $2.6182(79)$ & $1.6765(66)$ & $9.0074(309)$ & $0.0057(27)$ & $0.0116(56)$ \\
Full & Post & $6.8174(65)$ & $2.6110(12)$ & $1.6703(3)$ & $8.9752(180)$ & $0.0057(27)$ & $0.0116(56)$ \\
NoGraph & Pre & $6.8422(157)$ & $2.6158(30)$ & $1.6740(16)$ & $9.0681(274)$ & $0.0071(41)$ & $0.0144(83)$ \\
NoGraph & Post & $6.8268(92)$ & $2.6128(18)$ & $1.6717(11)$ & $9.0569(297)$ & $0.0071(41)$ & $0.0144(83)$ \\
Signed-only & Pre & $6.8535(402)$ & $2.6179(77)$ & $1.6763(64)$ & $9.0055(287)$ & $0.0059(29)$ & $0.0119(59)$ \\
Signed-only & Post & $6.8176(64)$ & $2.6110(12)$ & $1.6703(3)$ & $8.9746(183)$ & $0.0059(29)$ & $0.0119(59)$ \\
Unsigned-only & Pre & $6.8395(204)$ & $2.6152(39)$ & $1.6741(30)$ & $8.9879(348)$ & $0.0065(31)$ & $0.0132(64)$ \\
Unsigned-only & Post & $6.8185(68)$ & $2.6112(13)$ & $1.6704(3)$ & $8.9695(315)$ & $0.0065(31)$ & $0.0132(64)$ \\
No state sup. & Pre & $6.8346(174)$ & $2.6143(33)$ & $1.6727(28)$ & $8.9820(398)$ & $0.0027(38)$ & $0.0054(77)$ \\
No state sup. & Post & $6.8211(23)$ & $2.6117(4)$ & $1.6705(3)$ & $8.9714(321)$ & $0.0027(38)$ & $0.0054(77)$ \\
\end{longtable}
\addtocounter{table}{-1}
\renewcommand{\theHtable}{\arabic{table}.panel2}
\begin{longtable}{@{}llrrrrrr@{}}
\toprule
\multicolumn{8}{l}{\textbf{Selected: all return metrics}}\\
Variant & Cal. & MSE & RMSE & MAE & ES & msIC & msIR \\
\midrule
\endfirsthead
\multicolumn{8}{l}{\tablename~\thetable{} (continued)}\\
\toprule
\multicolumn{8}{l}{\textbf{Selected: all return metrics}}\\
Variant & Cal. & MSE & RMSE & MAE & ES & msIC & msIR \\
\midrule
\endhead
\midrule
\multicolumn{8}{r}{Continued on next page}\\
\endfoot
\bottomrule
\endlastfoot
Full & Pre & $6.8555(442)$ & $2.6183(84)$ & $1.6766(69)$ & $9.0083(308)$ & $0.0063(19)$ & $0.0128(40)$ \\
Full & Post & $6.8170(55)$ & $2.6109(10)$ & $1.6703(3)$ & $8.9754(191)$ & $0.0063(19)$ & $0.0128(40)$ \\
NoGraph & Pre & $6.8422(157)$ & $2.6158(30)$ & $1.6740(16)$ & $9.0682(273)$ & $0.0071(41)$ & $0.0143(83)$ \\
NoGraph & Post & $6.8268(93)$ & $2.6128(18)$ & $1.6717(11)$ & $9.0569(296)$ & $0.0071(41)$ & $0.0143(83)$ \\
Signed-only & Pre & $6.8521(407)$ & $2.6176(78)$ & $1.6762(65)$ & $9.0061(283)$ & $0.0064(21)$ & $0.0129(43)$ \\
Signed-only & Post & $6.8170(55)$ & $2.6109(11)$ & $1.6703(3)$ & $8.9756(193)$ & $0.0064(21)$ & $0.0129(43)$ \\
Unsigned-only & Pre & $6.8441(198)$ & $2.6161(38)$ & $1.6744(34)$ & $8.9696(266)$ & $0.0066(28)$ & $0.0134(56)$ \\
Unsigned-only & Post & $6.8193(43)$ & $2.6114(8)$ & $1.6703(3)$ & $8.9495(211)$ & $0.0066(28)$ & $0.0134(56)$ \\
No state sup. & Pre & $6.8299(99)$ & $2.6134(19)$ & $1.6719(17)$ & $8.9652(149)$ & $0.0035(22)$ & $0.0072(45)$ \\
No state sup. & Post & $6.8192(44)$ & $2.6114(8)$ & $1.6701(3)$ & $8.9560(183)$ & $0.0035(22)$ & $0.0072(45)$ \\
\end{longtable}
\addtocounter{table}{-1}
\renewcommand{\theHtable}{\arabic{table}.panel3}
\begin{longtable}{@{}llrr@{}}
\toprule
\multicolumn{4}{l}{\textbf{Future states (unchanged by mean calibration)}}\\
Protocol & Variant & Concept MAE & Graph IoU \\
\midrule
\endfirsthead
\multicolumn{4}{l}{\tablename~\thetable{} (continued)}\\
\toprule
\multicolumn{4}{l}{\textbf{Future states (unchanged by mean calibration)}}\\
Protocol & Variant & Concept MAE & Graph IoU \\
\midrule
\endhead
\midrule
\multicolumn{4}{r}{Continued on next page}\\
\endfoot
\bottomrule
\endlastfoot
Fixed & Full & $0.4923(37)$ & $0.7209(8)$ \\
Fixed & NoGraph & $0.5140(205)$ & $0.0000(0)$ \\
Fixed & Signed-only & $0.4928(45)$ & $0.7209(8)$ \\
Fixed & Unsigned-only & $0.4930(46)$ & $0.7208(9)$ \\
Fixed & No state sup. & $0.7087(40)$ & $0.7208(12)$ \\
Selected & Full & $0.4925(47)$ & $0.7209(7)$ \\
Selected & NoGraph & $0.5141(205)$ & $0.0000(0)$ \\
Selected & Signed-only & $0.4928(47)$ & $0.7208(8)$ \\
Selected & Unsigned-only & $0.4920(17)$ & $0.7937(3)$ \\
Selected & No state sup. & $0.7098(52)$ & $0.7935(4)$ \\
\end{longtable}
\endgroup

\begingroup
\fontsize{9}{10.8}\selectfont
\setlength{\tabcolsep}{2pt}
\setlength{\LTpre}{\smallskipamount}
\setlength{\LTpost}{\smallskipamount}
\setlength{\LTcapwidth}{\linewidth}
\begin{longtable}{@{}llrrrrrr@{}}
\caption{Complete future-lead structural diagnostics under both protocols; five-seed mean (sample SD in last-decimal units). Concept MAE uses robust-standardized coordinates, graph MAE uses off-diagonal weights, and graph IoU uses strict $|A_{ij}|>.05$.}\label{tab:compact-structural_leads}\label{tab:revision-structural-fixed-concept-mae}\label{tab:revision-structural-fixed-graph-iou-lead}\label{tab:revision-structural-fixed-graph-mae-lead}\label{tab:revision-structural-selected-concept-mae}\label{tab:revision-structural-selected-graph-iou-lead}\label{tab:revision-structural-selected-graph-mae-lead}\\
\toprule
\multicolumn{8}{l}{\textbf{All variants and future leads}}\\
Protocol & Variant & Metric & $h=1$ & $h=2$ & $h=3$ & $h=4$ & $h=5$ \\
\midrule
\endfirsthead
\multicolumn{8}{l}{\tablename~\thetable{} (continued)}\\
\toprule
\multicolumn{8}{l}{\textbf{All variants and future leads}}\\
Protocol & Variant & Metric & $h=1$ & $h=2$ & $h=3$ & $h=4$ & $h=5$ \\
\midrule
\endhead
\midrule
\multicolumn{8}{r}{Continued on next page}\\
\endfoot
\bottomrule
\endlastfoot
Fixed & Full & Concept MAE & $0.3270(11)$ & $0.4316(25)$ & $0.5112(37)$ & $0.5713(51)$ & $0.6202(63)$ \\
Fixed & NoGraph & Concept MAE & $0.3346(69)$ & $0.4469(143)$ & $0.5336(211)$ & $0.6001(274)$ & $0.6548(330)$ \\
Fixed & Signed-only & Concept MAE & $0.3272(13)$ & $0.4320(30)$ & $0.5118(45)$ & $0.5720(61)$ & $0.6212(76)$ \\
Fixed & Unsigned-only & Concept MAE & $0.3273(13)$ & $0.4322(30)$ & $0.5120(47)$ & $0.5723(63)$ & $0.6214(79)$ \\
Fixed & No state sup. & Concept MAE & $0.4118(14)$ & $0.5929(26)$ & $0.7378(39)$ & $0.8533(53)$ & $0.9477(68)$ \\
Fixed & Full & Graph IoU & $0.8809(8)$ & $0.7862(9)$ & $0.7091(7)$ & $0.6432(10)$ & $0.5851(8)$ \\
Fixed & NoGraph & Graph IoU & $0.0000(0)$ & $0.0000(0)$ & $0.0000(0)$ & $0.0000(0)$ & $0.0000(0)$ \\
Fixed & Signed-only & Graph IoU & $0.8810(6)$ & $0.7862(8)$ & $0.7091(6)$ & $0.6432(10)$ & $0.5850(9)$ \\
Fixed & Unsigned-only & Graph IoU & $0.8807(9)$ & $0.7861(10)$ & $0.7091(8)$ & $0.6429(12)$ & $0.5849(10)$ \\
Fixed & No state sup. & Graph IoU & $0.8807(13)$ & $0.7863(17)$ & $0.7091(7)$ & $0.6428(13)$ & $0.5853(11)$ \\
Fixed & Full & Graph MAE & $0.0036(0)$ & $0.0064(0)$ & $0.0087(0)$ & $0.0106(0)$ & $0.0122(0)$ \\
Fixed & NoGraph & Graph MAE & $0.0215(0)$ & $0.0215(0)$ & $0.0215(0)$ & $0.0215(0)$ & $0.0215(0)$ \\
Fixed & Signed-only & Graph MAE & $0.0036(0)$ & $0.0064(0)$ & $0.0087(0)$ & $0.0106(0)$ & $0.0122(0)$ \\
Fixed & Unsigned-only & Graph MAE & $0.0036(0)$ & $0.0064(0)$ & $0.0087(0)$ & $0.0106(0)$ & $0.0122(1)$ \\
Fixed & No state sup. & Graph MAE & $0.0036(0)$ & $0.0064(0)$ & $0.0087(0)$ & $0.0106(0)$ & $0.0122(0)$ \\
Selected & Full & Concept MAE & $0.3271(13)$ & $0.4318(31)$ & $0.5115(47)$ & $0.5716(64)$ & $0.6207(79)$ \\
Selected & NoGraph & Concept MAE & $0.3346(69)$ & $0.4470(143)$ & $0.5337(210)$ & $0.6003(273)$ & $0.6551(328)$ \\
Selected & Signed-only & Concept MAE & $0.3271(13)$ & $0.4319(31)$ & $0.5117(47)$ & $0.5720(64)$ & $0.6212(79)$ \\
Selected & Unsigned-only & Concept MAE & $0.3270(4)$ & $0.4315(10)$ & $0.5110(17)$ & $0.5709(24)$ & $0.6198(30)$ \\
Selected & No state sup. & Concept MAE & $0.4123(22)$ & $0.5937(38)$ & $0.7389(54)$ & $0.8547(68)$ & $0.9494(82)$ \\
Selected & Full & Graph IoU & $0.8807(5)$ & $0.7863(8)$ & $0.7092(6)$ & $0.6431(8)$ & $0.5852(7)$ \\
Selected & NoGraph & Graph IoU & $0.0000(0)$ & $0.0000(0)$ & $0.0000(0)$ & $0.0000(0)$ & $0.0000(0)$ \\
Selected & Signed-only & Graph IoU & $0.8807(6)$ & $0.7862(8)$ & $0.7091(6)$ & $0.6431(10)$ & $0.5851(9)$ \\
Selected & Unsigned-only & Graph IoU & $0.9252(2)$ & $0.8558(2)$ & $0.7901(4)$ & $0.7273(5)$ & $0.6701(1)$ \\
Selected & No state sup. & Graph IoU & $0.9250(5)$ & $0.8556(5)$ & $0.7897(5)$ & $0.7272(5)$ & $0.6701(2)$ \\
Selected & Full & Graph MAE & $0.0036(0)$ & $0.0064(0)$ & $0.0087(0)$ & $0.0106(0)$ & $0.0122(0)$ \\
Selected & NoGraph & Graph MAE & $0.0215(0)$ & $0.0215(0)$ & $0.0215(0)$ & $0.0215(0)$ & $0.0215(0)$ \\
Selected & Signed-only & Graph MAE & $0.0036(0)$ & $0.0064(0)$ & $0.0087(0)$ & $0.0106(0)$ & $0.0122(0)$ \\
Selected & Unsigned-only & Graph MAE & $0.0022(0)$ & $0.0042(0)$ & $0.0061(0)$ & $0.0078(0)$ & $0.0093(0)$ \\
Selected & No state sup. & Graph MAE & $0.0022(0)$ & $0.0042(0)$ & $0.0061(0)$ & $0.0078(0)$ & $0.0093(0)$ \\
\end{longtable}
\endgroup

\newpage
% Exact-value consolidation; primary CI/Diff columns are reordered to share compact widths.
\begingroup
\fontsize{9}{10.8}\selectfont
\setlength{\tabcolsep}{2pt}
\setlength{\LTpre}{\smallskipamount}
\setlength{\LTpost}{\smallskipamount}
\setlength{\LTcapwidth}{\linewidth}
\begin{longtable}{@{}llrrrr@{}}
\caption{Fixed and validation-selected structural paired differences, variant minus Full; positive favors Full. MSE uses $10^6$ and MAE/ES use $10^4$. Blocks contain consecutive origins and use 5,000 bootstrap draws. Within each configuration group, Holm correction covers four variants separately for MSE and ES; MAE $p$ values are unadjusted. Panels A and C give the primary 20-origin analysis; panels B and D retain all sensitivity intervals and the applicable $p$ values.}\label{tab:compact-structural_fixed_paired}\label{tab:revision-structural-fixed-paired20}\label{tab:revision-structural-fixed-paired5}\label{tab:revision-structural-fixed-paired10}\label{tab:compact-structural_selected_paired}\label{tab:revision-structural-selected-paired20}\label{tab:revision-structural-selected-paired5}\label{tab:revision-structural-selected-paired10}\\
\toprule
\endfirsthead
\multicolumn{6}{l}{\tablename~\thetable{} (continued)}\\
\toprule
\endhead
\midrule
\multicolumn{6}{r}{Continued on next page}\\
\endfoot
\bottomrule
\endlastfoot
\multicolumn{6}{l}{\textbf{A. Fixed configuration: primary 20-origin blocks}}\\*
Variant & Loss & 95\% CI & Diff. & $p$ & Holm $p$ \\*
\midrule
NoGraph & MSE & $[-0.7378,2.8514]$ & 0.9376 & 0.3035 & 0.9106 \\*
NoGraph & MAE & $[-0.0367,0.2967]$ & 0.1329 & 0.1084 & -- \\*
NoGraph & ES & $[4.0701,13.8892]$ & 8.1625 & 0.005399 & 0.0162 \\*
Signed-only & MSE & $[-0.0085,0.0521]$ & 0.0143 & 0.3733 & 0.9106 \\*
Signed-only & MAE & $[-0.0011,0.0039]$ & 0.0011 & 0.3971 & -- \\*
Signed-only & ES & $[-0.1093,-0.0142]$ & -0.0603 & 0.0174 & 0.03479 \\*
Unsigned-only & MSE & $[-0.0297,0.2952]$ & 0.1087 & 0.1796 & 0.7183 \\*
Unsigned-only & MAE & $[-0.0010,0.0246]$ & 0.0105 & 0.1078 & -- \\*
Unsigned-only & ES & $[-0.8754,-0.3468]$ & -0.5763 & 0.0003999 & 0.0016 \\*
No state sup. & MSE & $[-0.5036,1.3002]$ & 0.3642 & 0.3721 & 0.9106 \\*
No state sup. & MAE & $[-0.0473,0.0910]$ & 0.0187 & 0.6061 & -- \\*
No state sup. & ES & $[-1.1784,0.4297]$ & -0.3877 & 0.3321 & 0.3321 \\
\midrule
\multicolumn{6}{l}{\textbf{B. Fixed configuration: block-length sensitivity}}\\*
Variant & Loss & CI (5) & $p$ (5) & CI (10) & $p$ (10) \\*
\midrule
NoGraph & MSE & $[-0.6638,2.5054]$ & 0.9478 & $[-0.7046,2.7409]$ & 0.874 \\*
NoGraph & MAE & $[-0.0485,0.3058]$ & 0.1446 & $[-0.0568,0.3125]$ & 0.157 \\*
NoGraph & ES & $[5.3609,11.4218]$ & 0.0007998 & $[4.6492,12.6719]$ & 0.002999 \\*
Signed-only & MSE & $[-0.0167,0.0575]$ & 0.9478 & $[-0.0139,0.0540]$ & 0.874 \\*
Signed-only & MAE & $[-0.0015,0.0040]$ & 0.4247 & $[-0.0016,0.0039]$ & 0.4393 \\*
Signed-only & ES & $[-0.1096,-0.0163]$ & 0.03399 & $[-0.1140,-0.0130]$ & 0.04639 \\*
Unsigned-only & MSE & $[-0.0681,0.3295]$ & 0.9478 & $[-0.0225,0.2767]$ & 0.6215 \\*
Unsigned-only & MAE & $[-0.0030,0.0260]$ & 0.1532 & $[-0.0017,0.0245]$ & 0.115 \\*
Unsigned-only & ES & $[-0.7941,-0.3820]$ & 0.0007998 & $[-0.8158,-0.3685]$ & 0.0007998 \\*
No state sup. & MSE & $[-0.7473,1.5541]$ & 0.9478 & $[-0.7112,1.4712]$ & 0.874 \\*
No state sup. & MAE & $[-0.0666,0.1090]$ & 0.6781 & $[-0.0644,0.1099]$ & 0.6859 \\*
No state sup. & ES & $[-1.2307,0.5893]$ & 0.3911 & $[-1.2494,0.5409]$ & 0.3851 \\
\midrule
\multicolumn{6}{l}{\textbf{C. Validation-selected configuration: primary 20-origin blocks}}\\*
Variant & Loss & 95\% CI & Diff. & $p$ & Holm $p$ \\*
\midrule
NoGraph & MSE & $[-0.7220,2.9655]$ & 0.9837 & 0.2975 & 1 \\*
NoGraph & MAE & $[-0.0349,0.2987]$ & 0.1345 & 0.1034 & -- \\*
NoGraph & ES & $[4.0505,13.8668]$ & 8.1522 & 0.005399 & 0.0108 \\*
Signed-only & MSE & $[-0.0700,0.0755]$ & 0.0018 & 0.9598 & 1 \\*
Signed-only & MAE & $[-0.0066,0.0063]$ & -0.0002 & 0.9638 & -- \\*
Signed-only & ES & $[-0.0422,0.1124]$ & 0.0270 & 0.4939 & 0.4939 \\*
Unsigned-only & MSE & $[-0.1350,0.7186]$ & 0.2298 & 0.2887 & 1 \\*
Unsigned-only & MAE & $[-0.0329,0.0380]$ & 0.0007 & 0.9684 & -- \\*
Unsigned-only & ES & $[-4.2017,-1.3616]$ & -2.5826 & 0.0022 & 0.006599 \\*
No state sup. & MSE & $[-0.2137,0.8667]$ & 0.2207 & 0.4305 & 1 \\*
No state sup. & MAE & $[-0.0752,0.0338]$ & -0.0227 & 0.4021 & -- \\*
No state sup. & ES & $[-2.8405,-1.0558]$ & -1.9330 & 0.0002 & 0.0007998 \\
\midrule
\multicolumn{6}{l}{\textbf{D. Validation-selected configuration: block-length sensitivity}}\\*
Variant & Loss & CI (5) & $p$ (5) & CI (10) & $p$ (10) \\*
\midrule
NoGraph & MSE & $[-0.6287,2.5727]$ & 0.8782 & $[-0.6596,2.8464]$ & 1 \\*
NoGraph & MAE & $[-0.0459,0.3065]$ & 0.1376 & $[-0.0541,0.3147]$ & 0.1492 \\*
NoGraph & ES & $[5.3626,11.3819]$ & 0.0007998 & $[4.6449,12.6358]$ & 0.002 \\*
Signed-only & MSE & $[-0.0987,0.1006]$ & 1 & $[-0.0849,0.0823]$ & 1 \\*
Signed-only & MAE & $[-0.0076,0.0074]$ & 0.965 & $[-0.0072,0.0071]$ & 0.9682 \\*
Signed-only & ES & $[-0.0375,0.0994]$ & 0.4415 & $[-0.0452,0.1071]$ & 0.4963 \\*
Unsigned-only & MSE & $[-0.2530,0.8476]$ & 1 & $[-0.2269,0.8121]$ & 1 \\*
Unsigned-only & MAE & $[-0.0360,0.0424]$ & 0.9738 & $[-0.0376,0.0431]$ & 0.9706 \\*
Unsigned-only & ES & $[-3.5695,-1.7580]$ & 0.0007998 & $[-3.8335,-1.5747]$ & 0.0007998 \\*
No state sup. & MSE & $[-0.2810,0.8667]$ & 1 & $[-0.2378,0.8509]$ & 1 \\*
No state sup. & MAE & $[-0.0782,0.0380]$ & 0.4487 & $[-0.0819,0.0365]$ & 0.4507 \\*
No state sup. & ES & $[-2.8196,-0.9454]$ & 0.0012 & $[-2.8704,-0.9572]$ & 0.0007998 \\
\end{longtable}
\endgroup

\begingroup
\fontsize{9}{10.8}\selectfont
\setlength{\tabcolsep}{2pt}
\setlength{\LTpre}{\smallskipamount}
\setlength{\LTpost}{\smallskipamount}
\setlength{\LTcapwidth}{\linewidth}
\begin{longtable}{@{}llrrrr@{}}
\caption{Unadjusted two-sided temporal-sensitivity $p$ values. All corresponding confidence intervals and Holm-adjusted values appear in Tables~\ref{tab:compact-backbone_paired} and \ref{tab:compact-structural_fixed_paired}. The backbone bootstrap uses 10,000 draws and the structural bootstrap uses 5,000; DM uses HAC lag 20.}\label{tab:compact-raw_temporal_sensitivity}\\
\toprule
\multicolumn{6}{l}{\textbf{A. Matched backbone comparisons}}\\
Fold & Comparator & Loss & $p_5$ & $p_{10}$ & DM $p$ \\
\midrule
\endfirsthead
\multicolumn{6}{l}{\tablename~\thetable{} (continued)}\\
\toprule
\multicolumn{6}{l}{\textbf{A. Matched backbone comparisons}}\\
Fold & Comparator & Loss & $p_5$ & $p_{10}$ & DM $p$ \\
\midrule
\endhead
\midrule
\multicolumn{6}{r}{Continued on next page}\\
\endfoot
\bottomrule
\endlastfoot
1 & TEDM & MSE & 0.6963 & 0.6747 & 0.6596 \\
1 & TEDM & MAE & 0.06239 & 0.0465 & 0.0318 \\
1 & TEDM & ES & 9.999e-05 & 9.999e-05 & 2.307e-20 \\
1 & Timer-XL & MSE & 0.3375 & 0.2819 & 0.2841 \\
1 & Timer-XL & MAE & 0.4117 & 0.3746 & 0.322 \\
1 & Timer-XL & ES & 0.0019 & 0.0171 & 0.06381 \\
2 & TEDM & MSE & 0.8597 & 0.8779 & 0.8804 \\
2 & TEDM & MAE & 0.7654 & 0.7681 & 0.7827 \\
2 & TEDM & ES & 9.999e-05 & 9.999e-05 & 1.011e-84 \\
2 & Timer-XL & MSE & 0.7072 & 0.7262 & 0.7489 \\
2 & Timer-XL & MAE & 0.4261 & 0.4651 & 0.4931 \\
2 & Timer-XL & ES & 9.999e-05 & 0.0004 & 0.003479 \\
3 & TEDM & MSE & 0.07099 & 0.08499 & 0.06652 \\
3 & TEDM & MAE & 0.006399 & 0.009699 & 0.007033 \\
3 & TEDM & ES & 9.999e-05 & 9.999e-05 & 2.284e-97 \\
3 & Timer-XL & MSE & 0.694 & 0.7266 & 0.6976 \\
3 & Timer-XL & MAE & 0.4996 & 0.5357 & 0.5122 \\
3 & Timer-XL & ES & 0.9844 & 0.986 & 0.9863 \\
\end{longtable}
\addtocounter{table}{-1}
\renewcommand{\theHtable}{\arabic{table}.panel2}
\begin{longtable}{@{}llrrr@{}}
\toprule
\multicolumn{5}{l}{\textbf{B. Structural comparisons}}\\
Protocol & Variant & Loss & $p_5$ & $p_{10}$ \\
\midrule
\endfirsthead
\multicolumn{5}{l}{\tablename~\thetable{} (continued)}\\
\toprule
\multicolumn{5}{l}{\textbf{B. Structural comparisons}}\\
Protocol & Variant & Loss & $p_5$ & $p_{10}$ \\
\midrule
\endhead
\midrule
\multicolumn{5}{r}{Continued on next page}\\
\endfoot
\bottomrule
\endlastfoot
Fixed & NoGraph & MSE & 0.237 & 0.2913 \\
Fixed & NoGraph & MAE & 0.1446 & 0.157 \\
Fixed & NoGraph & ES & 0.0002 & 0.0009998 \\
Fixed & Signed-only & MSE & 0.4501 & 0.4155 \\
Fixed & Signed-only & MAE & 0.4247 & 0.4393 \\
Fixed & Signed-only & ES & 0.017 & 0.0232 \\
Fixed & Unsigned-only & MSE & 0.2793 & 0.1554 \\
Fixed & Unsigned-only & MAE & 0.1532 & 0.115 \\
Fixed & Unsigned-only & ES & 0.0002 & 0.0002 \\
Fixed & No state sup. & MSE & 0.5207 & 0.4873 \\
Fixed & No state sup. & MAE & 0.6781 & 0.6859 \\
Fixed & No state sup. & ES & 0.3911 & 0.3851 \\
Selected & NoGraph & MSE & 0.2196 & 0.2747 \\
Selected & NoGraph & MAE & 0.1376 & 0.1492 \\
Selected & NoGraph & ES & 0.0002 & 0.0009998 \\
Selected & Signed-only & MSE & 0.972 & 0.963 \\
Selected & Signed-only & MAE & 0.965 & 0.9682 \\
Selected & Signed-only & ES & 0.4415 & 0.4963 \\
Selected & Unsigned-only & MSE & 0.4189 & 0.3775 \\
Selected & Unsigned-only & MAE & 0.9738 & 0.9706 \\
Selected & Unsigned-only & ES & 0.0002 & 0.0002 \\
Selected & No state sup. & MSE & 0.4681 & 0.4383 \\
Selected & No state sup. & MAE & 0.4487 & 0.4507 \\
Selected & No state sup. & ES & 0.0005999 & 0.0002 \\
\end{longtable}
\endgroup

\begin{figure}[!htbp]

\centering
 \includegraphics[width=\linewidth]{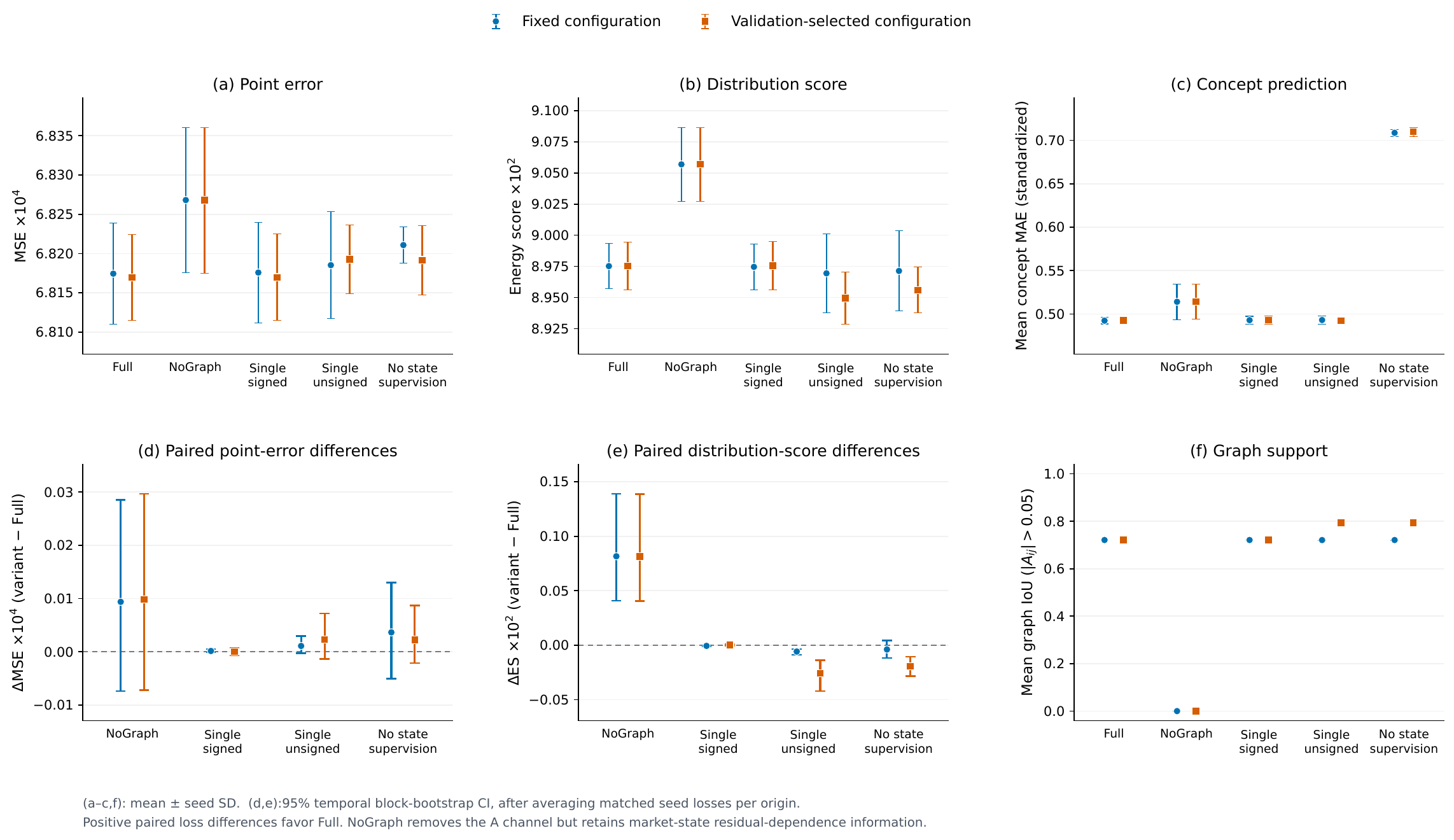}
 \caption{Fold-1 structural comparisons with fixed and validation-selected configurations. Every variant has five seeds and the same positive mean calibration. Panels (a--c,f) show seed means and sample SD. Concept MAE and graph IoU average future leads 1--5 within each run. Panels (d,e) show candidate-minus-Full differences and individual 95\% paired circular-block-bootstrap intervals with 20-origin blocks; positive favors Full. NoGraph removes the explicit graph throughout the model but retains the market-state residual-dependence summary.}
 \label{fig:revision-structural}

\end{figure}

\FloatBarrier
\subsection{Learned graph evolution versus a retained initial graph}
\label{app:frozen-graph-retraining}

Full and FrozenGraph are retrained across all three chronological folds with seeds $1,7,19,37,73$. FrozenGraph sets $\widehat A_h=A_0$ at every future lead while retaining typed concept propagation, relational decoder features $A_0C_h$, signed return precision, and the measured market state. Thus both models receive the initial relational information. The comparison measures the predictive effect of learning its future evolution after the remaining parameters adapt. It complements the NoGraph comparison, which removes the explicit graph throughout the architecture.

Both variants use the original fold-specific prepared data and principal optimizer/budget settings in Table~\ref{tab:configuration-summary}, including AdamW, clipping, batch 64, a 20-epoch cap, patience six and 16/64/256 train/validation/test scenarios. Each fold-by-variant search uses seed 1 and the same four candidate slots specified in Appendix~\ref{app:structural-retraining}. FrozenGraph omits its parameter-independent graph-target loss. Its augmented transition gain is $\left[\begin{smallmatrix}m_{CC}&m_{CA}\\0&1\end{smallmatrix}\right]$, retaining concept sensitivity to the initial graph; the penalty coefficient $.1$ and target $.995$ are unchanged. Inactive graph-refresh parameters make its slow-graph slot identical to the base, evaluated once without reallocating the slot.

Checkpoint selection minimizes validation ES before calibration. Each candidate then receives the same validation-only mean calibration, with $\varrho\in[.05,1]$, tolerance $10^{-5}$ and unchanged innovations. The lowest calibrated validation ES selects the configuration; exact ties follow the candidate order above. Training and validation arrays exclude every test origin during this stage. All six fold-by-variant choices are frozen before any final test evaluation. The selected seed-1 checkpoint is reused; the other four seeds train independently with the selected configuration and receive the same validation-only calibration. There are 21 distinct search fits, 24 additional selected fits and 30 final evaluations.

The tables report five-seed means and sample SD. State errors exclude the anchored lead zero. Paired differences align seeds and test origins within each fold; each origin retains all five leads and all 32 assets. Full/FrozenGraph target tensors and origin order are identical, and every FrozenGraph rollout satisfies $\widehat A_h=A_0$ exactly. Runs use an NVIDIA RTX PRO 6000 Blackwell Server Edition, PyTorch 2.8.0 and CUDA 12.8, with six workers and two CPU threads per worker. This selected-configuration study is separate from the 15 reference forecasting checkpoints used for the rolling predictive comparison and the quantitative theory analysis in Appendix~\ref{app:quantitative-theory}.

\begin{figure}[H]
\centering
\includegraphics[width=\linewidth]{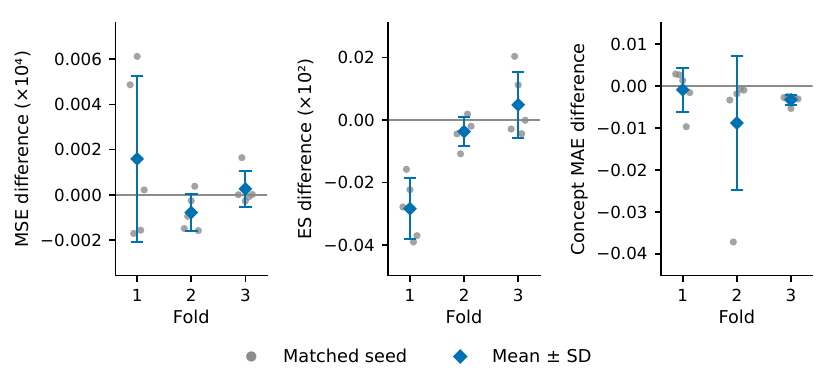}
\caption{Matched Full/FrozenGraph differences across three periods. Gray points are the five paired seed differences (FrozenGraph minus Full); diamonds and bars show their mean and sample SD. Positive values favor Full for the displayed errors. Concept MAE averages future leads 1--5 in robust-standardized coordinates.}
\label{fig:frozen-graph-paired}
\end{figure}

Table~\ref{tab:main-frozen-graph} presents the main comparison. Full selects stronger dynamics, weaker supervision and the base configuration in folds 1--3; FrozenGraph selects the base, base and stronger-dynamics configurations. Full has lower mean MSE in folds 1 and 3 and lower ES in fold 3, while FrozenGraph has lower ES in folds 1 and 2 and lower concept MAE in every fold. The point errors are closely matched, and the return-score effect of graph updating varies by period. Table~\ref{tab:frozen-graph-full-metrics} reports all return and state metrics; Figure~\ref{fig:frozen-graph-paired} shows every matched-seed difference.

FrozenGraph also has lower continuous graph MAE and higher graph-support IoU in all three folds. These state diagnostics quantify agreement with the measured future graphs; Full/FrozenGraph separately measures the effect of changing the retained graph on the fitted predictor. Together with Full/NoGraph, the controls distinguish access to relational information from the incremental effect of learning its future updates. Table~\ref{tab:frozen-graph-seeds} records each selected run, and Table~\ref{tab:frozen-graph-leads} gives every future lead.

\begingroup
\fontsize{9}{10.8}\selectfont
\setlength{\tabcolsep}{2.5pt}
\setlength{\LTpre}{\smallskipamount}
\setlength{\LTpost}{\smallskipamount}
\setlength{\LTcapwidth}{\linewidth}
\begin{longtable}{@{}lllrrrrrr@{}}
\caption{Complete three-fold Full/FrozenGraph comparison. Five-seed means with sample SD in last-decimal units. Pre/Post are before/after validation-only mean calibration. MSE uses $10^4$; RMSE, MAE and ES use $10^2$; msIC/msIR are raw. Coverage is percent and width is percentage points of return. State errors exclude lead zero and are unchanged by mean calibration.}\label{tab:frozen-graph-full-metrics}\\
\toprule
\multicolumn{9}{l}{\textbf{Return forecasts}} \\
Fold & Variant & Cal. & MSE & RMSE & MAE & ES & msIC & msIR \\
\midrule
\endfirsthead
\multicolumn{9}{l}{\tablename~\thetable{} (continued)}\\
\toprule
\multicolumn{9}{l}{\textbf{Return forecasts}} \\
Fold & Variant & Cal. & MSE & RMSE & MAE & ES & msIC & msIR \\
\midrule
\endhead
\midrule
\multicolumn{9}{r}{Continued on next page}\\
\endfoot
\bottomrule
\endlastfoot
1 & Full & Pre & $6.8555(442)$ & $2.6183(84)$ & $1.6766(69)$ & $9.0095(347)$ & $0.0063(19)$ & $0.0128(40)$ \\
1 & Full & Post & $6.8169(59)$ & $2.6109(11)$ & $1.6704(5)$ & $8.9770(144)$ & $0.0063(19)$ & $0.0128(40)$ \\
1 & FrozenGraph & Pre & $6.8416(208)$ & $2.6156(40)$ & $1.6740(30)$ & $8.9667(206)$ & $0.0074(37)$ & $0.0149(74)$ \\
1 & FrozenGraph & Post & $6.8185(31)$ & $2.6112(6)$ & $1.6704(2)$ & $8.9485(135)$ & $0.0074(37)$ & $0.0149(74)$ \\
\addlinespace[2pt]
2 & Full & Pre & $4.0916(65)$ & $2.0228(16)$ & $1.4326(11)$ & $7.6524(75)$ & $-0.0019(26)$ & $-0.0037(52)$ \\
2 & Full & Post & $4.0787(25)$ & $2.0196(6)$ & $1.4301(4)$ & $7.6379(40)$ & $-0.0019(26)$ & $-0.0037(52)$ \\
2 & FrozenGraph & Pre & $4.0902(77)$ & $2.0224(19)$ & $1.4324(15)$ & $7.6476(60)$ & $-0.0034(21)$ & $-0.0069(41)$ \\
2 & FrozenGraph & Post & $4.0779(20)$ & $2.0194(5)$ & $1.4299(4)$ & $7.6342(45)$ & $-0.0034(21)$ & $-0.0069(41)$ \\
\addlinespace[2pt]
3 & Full & Pre & $3.3895(22)$ & $1.8411(6)$ & $1.2410(11)$ & $7.0079(72)$ & $0.0018(28)$ & $0.0038(55)$ \\
3 & Full & Post & $3.3899(8)$ & $1.8412(2)$ & $1.2417(4)$ & $7.0094(52)$ & $0.0018(28)$ & $0.0038(55)$ \\
3 & FrozenGraph & Pre & $3.3900(30)$ & $1.8412(8)$ & $1.2410(9)$ & $7.0125(50)$ & $0.0010(29)$ & $0.0021(60)$ \\
3 & FrozenGraph & Post & $3.3902(1)$ & $1.8412(0)$ & $1.2418(0)$ & $7.0142(71)$ & $0.0010(29)$ & $0.0021(60)$ \\
\end{longtable}
\addtocounter{table}{-1}
\renewcommand{\theHtable}{\arabic{table}.panel2}
\begin{longtable}{@{}llrrrrrr@{}}
\toprule
\multicolumn{8}{l}{\textbf{Calibrated intervals and future states}} \\
Fold & Variant & 90\% cov. & Width & Concept MAE & Graph MAE & Graph RMSE & Graph IoU \\
\midrule
\endfirsthead
\multicolumn{8}{l}{\tablename~\thetable{} (continued)}\\
\toprule
\multicolumn{8}{l}{\textbf{Calibrated intervals and future states}} \\
Fold & Variant & 90\% cov. & Width & Concept MAE & Graph MAE & Graph RMSE & Graph IoU \\
\midrule
\endhead
\midrule
\multicolumn{8}{r}{Continued on next page}\\
\endfoot
\bottomrule
\endlastfoot
1 & Full & $80.123(209)$ & $5.2726(439)$ & $0.4925(47)$ & $0.008316(26)$ & $0.023629(33)$ & $0.7209(7)$ \\
1 & FrozenGraph & $81.312(522)$ & $5.5229(1106)$ & $0.4916(11)$ & $0.005588(0)$ & $0.019200(0)$ & $0.8074(0)$ \\
2 & Full & $85.868(759)$ & $5.5720(1329)$ & $0.4700(187)$ & $0.006864(7)$ & $0.021639(7)$ & $0.7589(2)$ \\
2 & FrozenGraph & $86.042(685)$ & $5.6126(1289)$ & $0.4611(30)$ & $0.003778(0)$ & $0.014256(0)$ & $0.8413(0)$ \\
3 & Full & $86.518(397)$ & $4.8895(739)$ & $0.4360(8)$ & $0.007128(4)$ & $0.021646(11)$ & $0.7441(2)$ \\
3 & FrozenGraph & $86.311(678)$ & $4.8651(1022)$ & $0.4327(7)$ & $0.004239(0)$ & $0.015127(0)$ & $0.8195(0)$ \\
\end{longtable}
\endgroup

\begingroup
\fontsize{9}{10.8}\selectfont
\setlength{\tabcolsep}{2.5pt}
\setlength{\LTpre}{\smallskipamount}
\setlength{\LTpost}{\smallskipamount}
\setlength{\LTcapwidth}{\linewidth}
\begin{longtable}{@{}llrlrrrr@{}}
\caption{All 30 selected-configuration evaluations. Candidate codes are Base, Slow graph, Strong dynamics and Weak state supervision, as defined in Appendix~\ref{app:frozen-graph-retraining}. Epoch denotes the validation-selected checkpoint; $\varrho$ is the subsequent validation-only mean calibration. MSE and ES are calibrated and use $10^4$ and $10^2$. Each fold/variant shares one frozen candidate across all seeds; seed 1 reuses its selected checkpoint.}\label{tab:frozen-graph-seeds}\\
\toprule
Fold & Variant & Seed & Candidate & Epoch & $\varrho$ & MSE & ES \\
\midrule
\endfirsthead
\multicolumn{8}{l}{\tablename~\thetable{} (continued)}\\
\toprule
Fold & Variant & Seed & Candidate & Epoch & $\varrho$ & MSE & ES \\
\midrule
\endhead
\midrule
\multicolumn{8}{r}{Continued on next page}\\
\endfoot
\bottomrule
\endlastfoot
1 & Full & 1 & Strong & 5 & 0.332740 & 6.816110 & 8.970685 \\
1 & Full & 7 & Strong & 4 & 0.468060 & 6.820136 & 8.983718 \\
1 & Full & 19 & Strong & 5 & 0.543908 & 6.807233 & 8.957389 \\
1 & Full & 37 & Strong & 3 & 0.708494 & 6.822390 & 8.996007 \\
1 & Full & 73 & Strong & 4 & 0.377363 & 6.818480 & 8.977006 \\
\addlinespace[2pt]
1 & FrozenGraph & 1 & Base & 4 & 0.395054 & 6.820977 & 8.942811 \\
1 & FrozenGraph & 7 & Base & 4 & 0.522177 & 6.818434 & 8.967914 \\
1 & FrozenGraph & 19 & Base & 5 & 0.479578 & 6.813355 & 8.935054 \\
1 & FrozenGraph & 37 & Base & 4 & 0.645133 & 6.820831 & 8.956952 \\
1 & FrozenGraph & 73 & Base & 4 & 0.351585 & 6.818701 & 8.939986 \\
\addlinespace[2pt]
2 & Full & 1 & Weak & 3 & 0.411041 & 4.077498 & 7.638746 \\
2 & Full & 7 & Weak & 2 & 0.479572 & 4.081086 & 7.638220 \\
2 & Full & 19 & Weak & 3 & 0.410596 & 4.078166 & 7.640244 \\
2 & Full & 37 & Weak & 5 & 0.359845 & 4.075558 & 7.631046 \\
2 & Full & 73 & Weak & 6 & 0.469935 & 4.081300 & 7.641217 \\
\addlinespace[2pt]
2 & FrozenGraph & 1 & Base & 3 & 0.438364 & 4.076013 & 7.634280 \\
2 & FrozenGraph & 7 & Base & 2 & 0.426556 & 4.080141 & 7.627362 \\
2 & FrozenGraph & 19 & Base & 3 & 0.388039 & 4.077906 & 7.637133 \\
2 & FrozenGraph & 37 & Base & 5 & 0.375567 & 4.075941 & 7.632896 \\
2 & FrozenGraph & 73 & Base & 6 & 0.440572 & 4.079722 & 7.639203 \\
\addlinespace[2pt]
3 & Full & 1 & Base & 4 & 0.050000 & 3.390154 & 7.010365 \\
3 & Full & 7 & Base & 2 & 0.167509 & 3.388520 & 7.005941 \\
3 & Full & 19 & Base & 2 & 0.050000 & 3.390289 & 7.002540 \\
3 & Full & 37 & Base & 3 & 0.050000 & 3.390370 & 7.015685 \\
3 & Full & 73 & Base & 4 & 0.050000 & 3.390186 & 7.012281 \\
\addlinespace[2pt]
3 & FrozenGraph & 1 & Strong & 4 & 0.050000 & 3.390160 & 7.007439 \\
3 & FrozenGraph & 7 & Strong & 2 & 0.050000 & 3.390166 & 7.026265 \\
3 & FrozenGraph & 19 & Strong & 4 & 0.050000 & 3.390022 & 7.013733 \\
3 & FrozenGraph & 37 & Strong & 3 & 0.050000 & 3.390287 & 7.011279 \\
3 & FrozenGraph & 73 & Strong & 4 & 0.050000 & 3.390205 & 7.012152 \\
\end{longtable}
\endgroup

\begingroup
\fontsize{9}{10.8}\selectfont
\setlength{\tabcolsep}{2.5pt}
\setlength{\LTpre}{\smallskipamount}
\setlength{\LTpost}{\smallskipamount}
\setlength{\LTcapwidth}{\linewidth}
\begin{longtable}{@{}llrrrrrr@{}}
\caption{Future-state accuracy at every lead in the matched Full/FrozenGraph study. Five-seed means with sample SD in last-decimal units. Concept persistence is $C_0$; FrozenGraph is exactly graph persistence $A_0$. Graph MAE/RMSE use continuous off-diagonal weights; IoU uses $|A_{ij}|>0.05$. These are the selected study checkpoints, separate from the reference cohort in Table~\ref{tab:revision-persistence-all-leads}.}\label{tab:frozen-graph-leads}\\
\toprule
Fold & Variant & Lead & Concept MAE & $C_0$ MAE & Graph MAE & Graph RMSE & Graph IoU \\
\midrule
\endfirsthead
\multicolumn{8}{l}{\tablename~\thetable{} (continued)}\\
\toprule
Fold & Variant & Lead & Concept MAE & $C_0$ MAE & Graph MAE & Graph RMSE & Graph IoU \\
\midrule
\endhead
\midrule
\multicolumn{8}{r}{Continued on next page}\\
\endfoot
\bottomrule
\endlastfoot
1 & Full & 1 & $0.3271(13)$ & $0.3383(0)$ & $0.003604(12)$ & $0.012175(10)$ & $0.8807(5)$ \\
1 & Full & 2 & $0.4318(31)$ & $0.4502(0)$ & $0.006426(24)$ & $0.018306(22)$ & $0.7863(8)$ \\
1 & Full & 3 & $0.5115(47)$ & $0.5378(0)$ & $0.008716(25)$ & $0.023354(29)$ & $0.7092(6)$ \\
1 & Full & 4 & $0.5716(64)$ & $0.6033(0)$ & $0.010620(34)$ & $0.027716(41)$ & $0.6431(8)$ \\
1 & Full & 5 & $0.6207(79)$ & $0.6515(0)$ & $0.012212(37)$ & $0.031541(48)$ & $0.5852(7)$ \\
\addlinespace[2pt]
1 & FrozenGraph & 1 & $0.3269(3)$ & $0.3383(0)$ & $0.001865(0)$ & $0.011091(0)$ & $0.9358(0)$ \\
1 & FrozenGraph & 2 & $0.4313(7)$ & $0.4502(0)$ & $0.003729(0)$ & $0.015685(0)$ & $0.8715(0)$ \\
1 & FrozenGraph & 3 & $0.5106(11)$ & $0.5378(0)$ & $0.005589(0)$ & $0.019202(0)$ & $0.8074(0)$ \\
1 & FrozenGraph & 4 & $0.5703(15)$ & $0.6033(0)$ & $0.007448(0)$ & $0.022167(0)$ & $0.7433(0)$ \\
1 & FrozenGraph & 5 & $0.6189(20)$ & $0.6515(0)$ & $0.009308(0)$ & $0.024781(0)$ & $0.6791(0)$ \\
\addlinespace[2pt]
2 & Full & 1 & $0.3146(59)$ & $0.3262(0)$ & $0.002964(2)$ & $0.010075(2)$ & $0.8992(0)$ \\
2 & Full & 2 & $0.4203(128)$ & $0.4417(0)$ & $0.005282(4)$ & $0.016015(4)$ & $0.8180(2)$ \\
2 & Full & 3 & $0.4901(191)$ & $0.5216(0)$ & $0.007172(8)$ & $0.021121(6)$ & $0.7500(2)$ \\
2 & Full & 4 & $0.5417(252)$ & $0.5797(0)$ & $0.008770(13)$ & $0.025638(11)$ & $0.6883(5)$ \\
2 & Full & 5 & $0.5831(306)$ & $0.6240(0)$ & $0.010132(10)$ & $0.029662(10)$ & $0.6389(4)$ \\
\addlinespace[2pt]
2 & FrozenGraph & 1 & $0.3118(9)$ & $0.3262(0)$ & $0.001260(0)$ & $0.008234(0)$ & $0.9471(0)$ \\
2 & FrozenGraph & 2 & $0.4143(20)$ & $0.4417(0)$ & $0.002528(0)$ & $0.011662(0)$ & $0.8938(0)$ \\
2 & FrozenGraph & 3 & $0.4811(30)$ & $0.5216(0)$ & $0.003781(0)$ & $0.014261(0)$ & $0.8412(0)$ \\
2 & FrozenGraph & 4 & $0.5298(41)$ & $0.5797(0)$ & $0.005035(0)$ & $0.016455(0)$ & $0.7885(0)$ \\
2 & FrozenGraph & 5 & $0.5686(51)$ & $0.6240(0)$ & $0.006288(0)$ & $0.018389(0)$ & $0.7359(0)$ \\
\addlinespace[2pt]
3 & Full & 1 & $0.2983(6)$ & $0.3115(0)$ & $0.003108(1)$ & $0.010366(5)$ & $0.8844(2)$ \\
3 & Full & 2 & $0.3922(8)$ & $0.4215(0)$ & $0.005505(3)$ & $0.016198(8)$ & $0.8002(2)$ \\
3 & Full & 3 & $0.4537(9)$ & $0.4995(0)$ & $0.007459(4)$ & $0.021188(12)$ & $0.7363(1)$ \\
3 & Full & 4 & $0.4993(10)$ & $0.5595(0)$ & $0.009091(6)$ & $0.025583(12)$ & $0.6745(1)$ \\
3 & Full & 5 & $0.5367(10)$ & $0.6069(0)$ & $0.010475(5)$ & $0.029487(15)$ & $0.6253(4)$ \\
\addlinespace[2pt]
3 & FrozenGraph & 1 & $0.2973(4)$ & $0.3115(0)$ & $0.001427(0)$ & $0.008764(0)$ & $0.9392(0)$ \\
3 & FrozenGraph & 2 & $0.3900(7)$ & $0.4215(0)$ & $0.002833(0)$ & $0.012362(0)$ & $0.8794(0)$ \\
3 & FrozenGraph & 3 & $0.4503(8)$ & $0.4995(0)$ & $0.004239(0)$ & $0.015127(0)$ & $0.8195(0)$ \\
3 & FrozenGraph & 4 & $0.4948(9)$ & $0.5595(0)$ & $0.005646(0)$ & $0.017459(0)$ & $0.7597(0)$ \\
3 & FrozenGraph & 5 & $0.5311(10)$ & $0.6069(0)$ & $0.007052(0)$ & $0.019515(0)$ & $0.6999(0)$ \\
\end{longtable}
\endgroup

\FloatBarrier

\subsection{Concept and graph persistence at every future lead}
\label{app:persistence-reference}

This diagnostic uses the 15 reference forecasting checkpoints. The persistence forecasts $\widehat C_h=C_0$ and $\widehat A_h=A_0$ use the same projected future measurements, origins and asset order as TREFIN. Lead zero is anchored and excluded. Concept errors use training-fitted robust-standardized coordinates. Graph support is the strict set $\{(i,j):i\ne j,|A_{ij}|>.05\}$; IoU is computed per origin, with an empty union assigned zero. Continuous graph MAE instead averages absolute off-diagonal weight errors.

Averaging equally over coordinates, future leads, assets, origins and seeds, learned concepts reduce MAE relative to persistence by 4.64\%, 6.82\% and 9.12\% in folds 1--3. After each coordinate is averaged over all five future leads, 12/26, 15/26 and 17/26 coordinates improve. Lead-specific counts in the table answer a different question and are reported separately.

Graph persistence has higher support IoU and lower continuous off-diagonal MAE at every lead in all three folds, including lead five, which spans a graph refit. Both forecasts are scored against the same measurements, refitted every five observations and held between refits. Signed continuous weights enter typed propagation, relational readout and joint-return precision. Full/NoGraph tests the contribution of this complete graph pathway after adaptation; the matched Full/FrozenGraph study in Appendix~\ref{app:frozen-graph-retraining} directly evaluates learning graph updates while retaining the initial graph. The latter yields period-dependent return effects and lower state errors for FrozenGraph.

The small additive-residual bound $r_F=.01$ does not make the full system linear: concept--graph coupling, graph proposal encoders/gates and the decoder remain nonlinear. When graph projection is inactive, the recurrence expands as
\begin{equation}
 \widehat A_h=(1-\eta_A)^h A_0+
 \eta_A\sum_{q=0}^{h-1}(1-\eta_A)^{h-1-q}G_q.
 \label{eq:revision-graph-carry}
\end{equation}
The explicit carry term after five steps has coefficient $(1-\eta_A)^5=.9^5\simeq.59$. The proposals also depend on evolved concepts and earlier graphs, so this coefficient is not the total sensitivity to $A_0$; the literal expansion is not imposed when projection is active.

\begingroup
\fontsize{9}{10.8}\selectfont
\setlength{\tabcolsep}{2pt}
\setlength{\LTpre}{\smallskipamount}
\setlength{\LTpost}{\smallskipamount}
\setlength{\LTcapwidth}{\linewidth}
\begin{longtable}{@{}llrrrrr@{}}
\caption{Matched persistence at all 15 fold/lead combinations. C denotes standardized concept MAE and A denotes graph-support IoU. Learned graph values are five-seed means (sample SD in last-decimal units). Panel B gives continuous off-diagonal MAE and recorded block-5 95\% learned-minus-persistence intervals; positive favors learned for IoU and persistence for MAE. Support is strict $|A_{ij}|>.05$ off diagonal, with empty-union IoU zero.}\label{tab:compact-persistence_aggregate}\label{tab:revision-persistence-all-leads}\label{tab:revision-graph-continuous-support}\\
\toprule
\multicolumn{7}{l}{\textbf{A. Concept errors, graph support and coordinate counts}}\\
Fold & Lead & C learned & C persist. & A learned & A persist. & Wins/26 \\
\midrule
\endfirsthead
\multicolumn{7}{l}{\tablename~\thetable{} (continued)}\\
\toprule
\multicolumn{7}{l}{\textbf{A. Concept errors, graph support and coordinate counts}}\\
Fold & Lead & C learned & C persist. & A learned & A persist. & Wins/26 \\
\midrule
\endhead
\midrule
\multicolumn{7}{r}{Continued on next page}\\
\endfoot
\bottomrule
\endlastfoot
1 & 1 & 0.3270 & 0.3383 & $0.8809(8)$ & 0.9358 & 15 \\
1 & 2 & 0.4316 & 0.4502 & $0.7863(9)$ & 0.8715 & 15 \\
1 & 3 & 0.5112 & 0.5378 & $0.7092(7)$ & 0.8074 & 13 \\
1 & 4 & 0.5712 & 0.6033 & $0.6431(10)$ & 0.7433 & 12 \\
1 & 5 & 0.6201 & 0.6515 & $0.5851(8)$ & 0.6791 & 12 \\
2 & 1 & 0.3129 & 0.3262 & $0.8992(0)$ & 0.9471 & 19 \\
2 & 2 & 0.4167 & 0.4417 & $0.8180(3)$ & 0.8938 & 15 \\
2 & 3 & 0.4846 & 0.5216 & $0.7501(4)$ & 0.8412 & 15 \\
2 & 4 & 0.5346 & 0.5797 & $0.6886(6)$ & 0.7885 & 15 \\
2 & 5 & 0.5744 & 0.6240 & $0.6394(6)$ & 0.7359 & 15 \\
3 & 1 & 0.2983 & 0.3115 & $0.8844(2)$ & 0.9392 & 21 \\
3 & 2 & 0.3922 & 0.4215 & $0.8001(2)$ & 0.8794 & 19 \\
3 & 3 & 0.4537 & 0.4995 & $0.7363(1)$ & 0.8195 & 17 \\
3 & 4 & 0.4993 & 0.5595 & $0.6745(1)$ & 0.7597 & 17 \\
3 & 5 & 0.5367 & 0.6069 & $0.6252(4)$ & 0.6999 & 17 \\
\end{longtable}
\addtocounter{table}{-1}
\renewcommand{\theHtable}{\arabic{table}.panel2}
\begin{longtable}{@{}llrrrr@{}}
\toprule
\multicolumn{6}{l}{\textbf{B. Continuous graph errors and intervals}}\\
Fold & Lead & MAE learned & MAE persist. & MAE difference CI & IoU difference CI \\
\midrule
\endfirsthead
\multicolumn{6}{l}{\tablename~\thetable{} (continued)}\\
\toprule
\multicolumn{6}{l}{\textbf{B. Continuous graph errors and intervals}}\\
Fold & Lead & MAE learned & MAE persist. & MAE difference CI & IoU difference CI \\
\midrule
\endhead
\midrule
\multicolumn{6}{r}{Continued on next page}\\
\endfoot
\bottomrule
\endlastfoot
1 & 1 & $0.0036(0)$ & 0.0019 & $[0.0017,0.0018]$ & $[-0.0595,-0.0502]$ \\
1 & 2 & $0.0064(0)$ & 0.0037 & $[0.0026,0.0028]$ & $[-0.0911,-0.0796]$ \\
1 & 3 & $0.0087(0)$ & 0.0056 & $[0.0029,0.0033]$ & $[-0.1043,-0.0919]$ \\
1 & 4 & $0.0106(0)$ & 0.0074 & $[0.0028,0.0035]$ & $[-0.1086,-0.0916]$ \\
1 & 5 & $0.0122(0)$ & 0.0093 & $[0.0023,0.0034]$ & $[-0.1049,-0.0822]$ \\
2 & 1 & $0.0030(0)$ & 0.0013 & $[0.0017,0.0017]$ & $[-0.0529,-0.0429]$ \\
2 & 2 & $0.0053(0)$ & 0.0025 & $[0.0027,0.0028]$ & $[-0.0819,-0.0700]$ \\
2 & 3 & $0.0072(0)$ & 0.0038 & $[0.0033,0.0035]$ & $[-0.0976,-0.0847]$ \\
2 & 4 & $0.0088(0)$ & 0.0050 & $[0.0036,0.0039]$ & $[-0.1083,-0.0918]$ \\
2 & 5 & $0.0101(0)$ & 0.0063 & $[0.0036,0.0041]$ & $[-0.1064,-0.0868]$ \\
3 & 1 & $0.0031(0)$ & 0.0014 & $[0.0016,0.0017]$ & $[-0.0609,-0.0492]$ \\
3 & 2 & $0.0055(0)$ & 0.0028 & $[0.0026,0.0027]$ & $[-0.0866,-0.0724]$ \\
3 & 3 & $0.0075(0)$ & 0.0042 & $[0.0031,0.0034]$ & $[-0.0915,-0.0754]$ \\
3 & 4 & $0.0091(0)$ & 0.0056 & $[0.0033,0.0036]$ & $[-0.0950,-0.0762]$ \\
3 & 5 & $0.0105(0)$ & 0.0071 & $[0.0032,0.0037]$ & $[-0.0873,-0.0618]$ \\
\end{longtable}
\endgroup

\FloatBarrier
\newpage
\begingroup
\fontsize{9}{10.8}\selectfont
\setlength{\tabcolsep}{2pt}
\setlength{\LTpre}{\smallskipamount}
\setlength{\LTpost}{\smallskipamount}
\begin{longtable}{@{}lrrrrr@{}}
\caption{All 26 coordinates and all five future leads in all three folds. Every cell is learned/persistence MAE in robust-standardized units. Learned values average the five fitted models; persistence is fixed by the data.}\label{tab:compact-concept_all_folds}\label{tab:revision-concept-fold1-learned-mae}\label{tab:revision-concept-fold1-persistence-mae}\label{tab:revision-concept-fold2-learned-mae}\label{tab:revision-concept-fold2-persistence-mae}\label{tab:revision-concept-fold3-learned-mae}\label{tab:revision-concept-fold3-persistence-mae}\\
\toprule
Coordinate & $h=1$ & $h=2$ & $h=3$ & $h=4$ & $h=5$\\
\midrule
\endfirsthead
\multicolumn{6}{l}{\tablename~\thetable{} (continued)}\\
\toprule
Coordinate & $h=1$ & $h=2$ & $h=3$ & $h=4$ & $h=5$\\
\midrule
\endhead
\midrule
\multicolumn{6}{r}{Continued on next page}\\
\endfoot
\bottomrule
\endlastfoot
\multicolumn{6}{l}{\textbf{Fold 1: learned / persistence}}\\*
\midrule
momentum\_5 & 1.2377/1.3417 & 1.3795/1.5999 & 1.4653/1.8009 & 1.4736/1.9067 & 1.4481/1.9373\\
momentum\_21 & 0.6525/0.6754 & 0.8410/0.8962 & 0.9798/1.0819 & 1.0641/1.2162 & 1.1194/1.3010\\
momentum\_63 & 0.3751/0.3788 & 0.5025/0.5150 & 0.6086/0.6315 & 0.6879/0.7241 & 0.7469/0.7931\\
momentum\_126 & 0.2711/0.2714 & 0.3658/0.3686 & 0.4496/0.4556 & 0.5138/0.5253 & 0.5646/0.5804\\
up\_semivar\_5 & 0.6594/0.7170 & 0.9224/1.0510 & 1.0405/1.2344 & 1.0906/1.3342 & 1.1165/1.3880\\
up\_semivar\_21 & 0.1727/0.2028 & 0.2863/0.3217 & 0.3769/0.4107 & 0.4517/0.4792 & 0.5180/0.5364\\
up\_semivar\_63 & 0.0714/0.0826 & 0.1267/0.1355 & 0.1762/0.1785 & 0.2217/0.2151 & 0.2649/0.2487\\
up\_semivar\_126 & 0.0498/0.0465 & 0.0926/0.0777 & 0.1325/0.1044 & 0.1706/0.1280 & 0.2075/0.1503\\
down\_semivar\_5 & 0.6146/0.6614 & 0.8829/0.9955 & 0.9986/1.1748 & 1.0508/1.2753 & 1.0721/1.3275\\
down\_semivar\_21 & 0.1538/0.1828 & 0.2602/0.2945 & 0.3470/0.3813 & 0.4215/0.4500 & 0.4870/0.5065\\
down\_semivar\_63 & 0.0688/0.0783 & 0.1253/0.1311 & 0.1762/0.1756 & 0.2235/0.2143 & 0.2681/0.2491\\
down\_semivar\_126 & 0.0479/0.0456 & 0.0900/0.0778 & 0.1299/0.1060 & 0.1680/0.1315 & 0.2046/0.1553\\
jump\_share\_5 & 0.8204/0.8763 & 0.8402/0.9469 & 0.8655/1.0396 & 0.8592/1.0759 & 0.8397/1.0790\\
jump\_share\_21 & 1.1257/1.1521 & 1.3387/1.3875 & 1.4970/1.5964 & 1.6356/1.7942 & 1.7288/1.9405\\
jump\_share\_63 & 0.2410/0.2427 & 0.3040/0.3065 & 0.3530/0.3600 & 0.4023/0.4153 & 0.4415/0.4596\\
jump\_share\_126 & 0.1173/0.1149 & 0.1527/0.1471 & 0.1816/0.1746 & 0.2089/0.2014 & 0.2323/0.2238\\
log\_illiquidity\_5 & 0.4349/0.4381 & 0.5334/0.5379 & 0.5919/0.5902 & 0.6374/0.6259 & 0.6731/0.6433\\
log\_illiquidity\_21 & 0.1388/0.1349 & 0.1917/0.1810 & 0.2361/0.2179 & 0.2741/0.2469 & 0.3083/0.2713\\
log\_illiquidity\_63 & 0.0597/0.0498 & 0.0950/0.0700 & 0.1283/0.0876 & 0.1601/0.1035 & 0.1908/0.1178\\
log\_illiquidity\_126 & 0.0412/0.0262 & 0.0729/0.0378 & 0.1035/0.0483 & 0.1335/0.0582 & 0.1627/0.0673\\
order\_flow & 0.2022/0.2026 & 0.2256/0.2308 & 0.2969/0.2988 & 0.3252/0.3349 & 0.3633/0.3709\\
MKT--RF beta & 0.1313/0.1160 & 0.2379/0.2033 & 0.3382/0.2868 & 0.4350/0.3670 & 0.5282/0.4447\\
SMB beta & 0.2249/0.2171 & 0.3650/0.3342 & 0.4791/0.4246 & 0.5905/0.5131 & 0.6919/0.5930\\
HML beta & 0.2751/0.2526 & 0.4740/0.4082 & 0.6548/0.5449 & 0.8187/0.6663 & 0.9760/0.7796\\
RMW beta & 0.1482/0.1218 & 0.2463/0.1901 & 0.3272/0.2409 & 0.4016/0.2848 & 0.4714/0.3248\\
CMA beta & 0.1667/0.1659 & 0.2693/0.2590 & 0.3569/0.3354 & 0.4318/0.3980 & 0.4978/0.4508\\
\addlinespace
\multicolumn{6}{l}{\textbf{Fold 2: learned / persistence}}\\*
\midrule
momentum\_5 & 1.0669/1.1607 & 1.2791/1.4852 & 1.3320/1.6372 & 1.3359/1.7136 & 1.3236/1.7634\\
momentum\_21 & 0.5797/0.6005 & 0.7933/0.8488 & 0.9178/1.0130 & 0.9994/1.1341 & 1.0580/1.2354\\
momentum\_63 & 0.3380/0.3415 & 0.4826/0.4936 & 0.5815/0.6035 & 0.6569/0.6907 & 0.7206/0.7679\\
momentum\_126 & 0.2435/0.2444 & 0.3518/0.3556 & 0.4282/0.4358 & 0.4890/0.5015 & 0.5421/0.5598\\
up\_semivar\_5 & 0.7285/0.7787 & 1.0131/1.1578 & 1.1254/1.3607 & 1.1628/1.4724 & 1.1687/1.5297\\
up\_semivar\_21 & 0.1854/0.2113 & 0.3014/0.3385 & 0.3868/0.4308 & 0.4534/0.5013 & 0.5086/0.5578\\
up\_semivar\_63 & 0.0740/0.0846 & 0.1274/0.1390 & 0.1718/0.1811 & 0.2104/0.2160 & 0.2454/0.2470\\
up\_semivar\_126 & 0.0449/0.0463 & 0.0810/0.0766 & 0.1131/0.1006 & 0.1427/0.1211 & 0.1707/0.1396\\
down\_semivar\_5 & 0.6276/0.6688 & 0.8974/1.0165 & 1.0071/1.1968 & 1.0529/1.2976 & 1.0684/1.3555\\
down\_semivar\_21 & 0.1548/0.1795 & 0.2569/0.2894 & 0.3333/0.3684 & 0.3955/0.4307 & 0.4501/0.4828\\
down\_semivar\_63 & 0.0641/0.0740 & 0.1110/0.1220 & 0.1497/0.1595 & 0.1839/0.1907 & 0.2155/0.2186\\
down\_semivar\_126 & 0.0417/0.0425 & 0.0746/0.0708 & 0.1036/0.0934 & 0.1303/0.1129 & 0.1555/0.1307\\
jump\_share\_5 & 0.8270/0.8886 & 0.8471/0.9641 & 0.8712/1.0543 & 0.8624/1.0864 & 0.8399/1.0817\\
jump\_share\_21 & 1.1666/1.1993 & 1.4000/1.4578 & 1.5772/1.7001 & 1.7321/1.9201 & 1.8377/2.0825\\
jump\_share\_63 & 0.2427/0.2461 & 0.3100/0.3142 & 0.3631/0.3734 & 0.4143/0.4319 & 0.4562/0.4796\\
jump\_share\_126 & 0.1218/0.1206 & 0.1613/0.1566 & 0.1922/0.1872 & 0.2227/0.2177 & 0.2492/0.2433\\
log\_illiquidity\_5 & 0.4425/0.4496 & 0.5320/0.5449 & 0.5760/0.5897 & 0.6057/0.6157 & 0.6300/0.6329\\
log\_illiquidity\_21 & 0.1436/0.1399 & 0.1969/0.1850 & 0.2377/0.2158 & 0.2739/0.2418 & 0.3063/0.2620\\
log\_illiquidity\_63 & 0.0614/0.0511 & 0.0968/0.0697 & 0.1290/0.0841 & 0.1596/0.0970 & 0.1892/0.1083\\
log\_illiquidity\_126 & 0.0431/0.0267 & 0.0752/0.0370 & 0.1060/0.0455 & 0.1357/0.0533 & 0.1645/0.0603\\
order\_flow & 0.1991/0.1988 & 0.2340/0.2366 & 0.3029/0.3033 & 0.3365/0.3415 & 0.3781/0.3823\\
MKT--RF beta & 0.0911/0.0985 & 0.1508/0.1502 & 0.2012/0.1908 & 0.2495/0.2274 & 0.2946/0.2606\\
SMB beta & 0.1162/0.1186 & 0.1851/0.1844 & 0.2375/0.2310 & 0.2840/0.2705 & 0.3267/0.3047\\
HML beta & 0.1613/0.1479 & 0.2732/0.2331 & 0.3676/0.2993 & 0.4515/0.3538 & 0.5263/0.4010\\
RMW beta & 0.1853/0.1884 & 0.2986/0.2914 & 0.3865/0.3685 & 0.4634/0.4336 & 0.5309/0.4880\\
CMA beta & 0.1839/0.1736 & 0.3028/0.2663 & 0.4025/0.3381 & 0.4942/0.3983 & 0.5768/0.4495\\
\addlinespace
\multicolumn{6}{l}{\textbf{Fold 3: learned / persistence}}\\*
\midrule
momentum\_5 & 0.8902/0.9737 & 1.0576/1.2368 & 1.0971/1.3561 & 1.1222/1.4506 & 1.1287/1.5114\\
momentum\_21 & 0.4813/0.5038 & 0.6548/0.7084 & 0.7624/0.8527 & 0.8435/0.9770 & 0.8967/1.0702\\
momentum\_63 & 0.2831/0.2878 & 0.4019/0.4144 & 0.4879/0.5094 & 0.5622/0.5956 & 0.6187/0.6646\\
momentum\_126 & 0.2022/0.2037 & 0.2912/0.2952 & 0.3570/0.3643 & 0.4153/0.4273 & 0.4617/0.4787\\
up\_semivar\_5 & 0.6743/0.7169 & 0.9182/1.0485 & 1.0076/1.2250 & 1.0376/1.3290 & 1.0434/1.3876\\
up\_semivar\_21 & 0.1784/0.2041 & 0.2911/0.3283 & 0.3752/0.4202 & 0.4450/0.4970 & 0.5032/0.5589\\
up\_semivar\_63 & 0.0706/0.0811 & 0.1201/0.1337 & 0.1606/0.1754 & 0.1968/0.2125 & 0.2294/0.2451\\
up\_semivar\_126 & 0.0422/0.0438 & 0.0732/0.0728 & 0.0995/0.0964 & 0.1234/0.1174 & 0.1458/0.1363\\
down\_semivar\_5 & 0.6967/0.7240 & 0.9858/1.1151 & 1.1002/1.3337 & 1.1410/1.4633 & 1.1488/1.5414\\
down\_semivar\_21 & 0.1619/0.1845 & 0.2678/0.3017 & 0.3481/0.3894 & 0.4146/0.4589 & 0.4709/0.5164\\
down\_semivar\_63 & 0.0689/0.0785 & 0.1201/0.1320 & 0.1632/0.1752 & 0.2014/0.2119 & 0.2362/0.2439\\
down\_semivar\_126 & 0.0441/0.0448 & 0.0784/0.0761 & 0.1085/0.1019 & 0.1360/0.1245 & 0.1615/0.1446\\
jump\_share\_5 & 0.8515/0.9107 & 0.8879/1.0069 & 0.9223/1.1152 & 0.9089/1.1420 & 0.8933/1.1474\\
jump\_share\_21 & 1.3519/1.3809 & 1.6380/1.6975 & 1.8512/1.9756 & 2.0346/2.2243 & 2.1950/2.4426\\
jump\_share\_63 & 0.2840/0.2878 & 0.3664/0.3731 & 0.4335/0.4477 & 0.4934/0.5160 & 0.5498/0.5793\\
jump\_share\_126 & 0.1482/0.1473 & 0.1983/0.1947 & 0.2386/0.2356 & 0.2763/0.2741 & 0.3123/0.3099\\
log\_illiquidity\_5 & 0.4355/0.4399 & 0.5306/0.5446 & 0.5766/0.5965 & 0.6013/0.6240 & 0.6251/0.6472\\
log\_illiquidity\_21 & 0.1386/0.1365 & 0.1898/0.1845 & 0.2274/0.2186 & 0.2596/0.2453 & 0.2876/0.2676\\
log\_illiquidity\_63 & 0.0570/0.0498 & 0.0878/0.0692 & 0.1154/0.0840 & 0.1416/0.0971 & 0.1666/0.1084\\
log\_illiquidity\_126 & 0.0383/0.0256 & 0.0653/0.0359 & 0.0908/0.0441 & 0.1156/0.0515 & 0.1397/0.0579\\
order\_flow & 0.2086/0.2076 & 0.2434/0.2480 & 0.3146/0.3130 & 0.3513/0.3584 & 0.3948/0.3993\\
MKT--RF beta & 0.0482/0.0502 & 0.0784/0.0794 & 0.1041/0.1031 & 0.1288/0.1251 & 0.1522/0.1452\\
SMB beta & 0.1072/0.1134 & 0.1718/0.1802 & 0.2231/0.2323 & 0.2670/0.2778 & 0.3053/0.3174\\
HML beta & 0.0889/0.0936 & 0.1464/0.1500 & 0.1950/0.1954 & 0.2387/0.2360 & 0.2774/0.2711\\
RMW beta & 0.1097/0.1118 & 0.1776/0.1736 & 0.2336/0.2219 & 0.2842/0.2652 & 0.3304/0.3040\\
CMA beta & 0.0950/0.0984 & 0.1547/0.1577 & 0.2016/0.2044 & 0.2421/0.2447 & 0.2802/0.2826\\
\addlinespace
\end{longtable}
\endgroup

\begin{figure}[H]

\centering
 \includegraphics[width=1.0\linewidth]{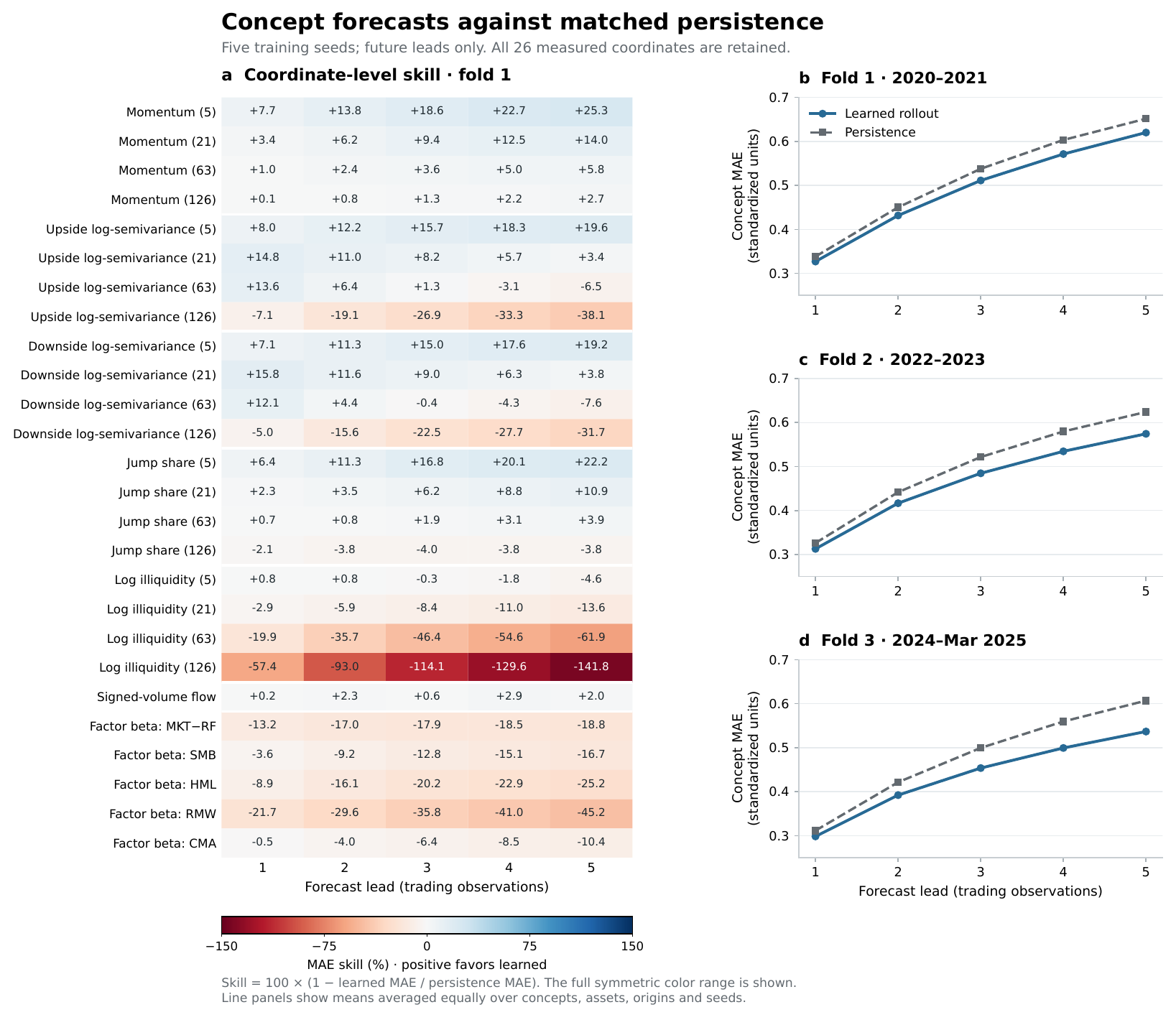}
 \caption{Concept forecasts against matched persistence. The fold-1 heatmap shows $100(1-\mathrm{MAE}_{\mathrm{learned}}/\allowbreak\mathrm{MAE}_{\mathrm{persistence}})$ for all 26 coordinates and leads 1--5; its symmetric linear color scale is centered at zero without clipping. The other panels show absolute concept MAE in each chronological fold. Targets use training-fitted robust standardization and projection. All coordinate/fold values appear in the accompanying tables.}
 \label{fig:revision-concept-persistence}

\end{figure}

\subsection{Direct point-mean responses to all measured concepts}
\label{app:mean-responses}

The mean head $\mu$ is the registered point forecast and the expectation of the ideal return law; Appendix~\ref{sec:decoder} gives the numerical centering expression for the implemented sampler. It reads $[\widehat C_{h,i:},(\widehat A_h\widehat C_h)_{i:},s_t,e_h]$ in Eqs.~\eqref{eq:decoder-features}--\eqref{eq:decoder-mean}. There is no raw-history bypass. We compute the own-asset partial derivative $\partial\mu_{h,i}/\partial\widehat C_{h,ik}$ at evolved predicted states, holding the decoder graph, other concept coordinates, market state, forecast lead and fitted parameters fixed. All 26 coordinates, five leads, 32 evenly spaced test origins per fold, 32 assets and five seeds are included, giving 25,600 derivatives per coordinate and fold. This is a direct conditional decoder response, not a total derivative through rerolled states or an identified causal effect.

The values include each checkpoint's original positive mean scalar and are expressed in basis points of the calibrated mean parameter per robust-standardized concept unit. For fixed $\varrho>0$, $\partial\mu/\partial C=\varrho\,\partial\mu_{\rm str}/\partial C$. Across the evaluated derivatives, the sign-mismatch count is zero and the maximum absolute discrepancy from this identity is $2.62\times10^{-10}$. Shrinkage changes amplitude while preserving the named-input route and direct response signs.

The largest fold-1 mean absolute responses are CMA exposure, SMB exposure, signed-volume flow and 21-observation momentum. Their signed medians are $-.637,.661,.558,-.518$ basis points per standardized unit, respectively. The positive flow response and negative momentum response identify flow-aligned and reversal-like responses in the fitted point forecast; the distributions below show their context dependence. The stronger structural sign guarantee for the designated downside-scale channel remains distinct from these empirical mean responses.

\FloatBarrier
\begingroup
\fontsize{9}{10.8}\selectfont
\setlength{\tabcolsep}{2pt}
\setlength{\LTpre}{\smallskipamount}
\setlength{\LTpost}{\smallskipamount}
\begin{longtable}{@{}lrrrrrr@{}}
\caption{Complete direct own-asset mean-response distributions in all three folds: 25,600 derivatives per coordinate. Values are basis points of the calibrated mean parameter per standardized concept unit. All quantiles and mean absolute responses are retained.}\label{tab:compact-mean_responses}\label{tab:revision-mean-responses-fold1}\label{tab:revision-mean-responses-fold2}\label{tab:revision-mean-responses-fold3}\\
\toprule
Coordinate & 5\% & 25\% & Median & 75\% & 95\% & Mean abs.\\
\midrule
\endfirsthead
\multicolumn{7}{l}{\tablename~\thetable{} (continued)}\\
\toprule
Coordinate & 5\% & 25\% & Median & 75\% & 95\% & Mean abs.\\
\midrule
\endhead
\midrule
\multicolumn{7}{r}{Continued on next page}\\
\endfoot
\bottomrule
\endlastfoot
\multicolumn{7}{l}{\textbf{Fold 1}}\\*
\midrule
momentum\_5 & -0.530 & -0.205 & -0.089 & -0.004 & 0.155 & 0.172\\
momentum\_21 & -1.412 & -0.791 & -0.518 & -0.322 & -0.140 & 0.613\\
momentum\_63 & -1.218 & -0.427 & -0.170 & -0.027 & 0.119 & 0.343\\
momentum\_126 & -0.328 & 0.027 & 0.309 & 0.550 & 1.250 & 0.447\\
up\_semivar\_5 & -0.738 & -0.397 & -0.237 & -0.099 & 0.165 & 0.302\\
up\_semivar\_21 & -1.249 & -0.772 & -0.502 & -0.300 & -0.094 & 0.571\\
up\_semivar\_63 & -0.617 & -0.339 & -0.205 & -0.066 & 0.153 & 0.256\\
up\_semivar\_126 & -0.863 & -0.408 & -0.243 & -0.145 & 0.032 & 0.328\\
down\_semivar\_5 & -0.895 & -0.440 & -0.239 & -0.097 & 0.078 & 0.322\\
down\_semivar\_21 & -0.714 & -0.258 & 0.012 & 0.180 & 0.525 & 0.291\\
down\_semivar\_63 & -1.309 & -0.796 & -0.508 & -0.263 & -0.037 & 0.579\\
down\_semivar\_126 & -0.834 & -0.507 & -0.353 & -0.212 & 0.041 & 0.392\\
jump\_share\_5 & -0.685 & -0.316 & -0.153 & -0.047 & 0.104 & 0.232\\
jump\_share\_21 & -0.847 & -0.457 & -0.274 & -0.130 & 0.070 & 0.338\\
jump\_share\_63 & -0.701 & -0.189 & -0.050 & 0.078 & 0.344 & 0.226\\
jump\_share\_126 & -0.342 & -0.012 & 0.155 & 0.337 & 0.664 & 0.269\\
log\_illiquidity\_5 & -0.239 & -0.061 & 0.048 & 0.184 & 0.451 & 0.165\\
log\_illiquidity\_21 & -0.253 & -0.057 & 0.093 & 0.259 & 0.792 & 0.240\\
log\_illiquidity\_63 & -0.385 & -0.205 & -0.002 & 0.177 & 0.719 & 0.264\\
log\_illiquidity\_126 & -0.685 & -0.339 & -0.185 & 0.044 & 0.540 & 0.312\\
order\_flow & 0.178 & 0.369 & 0.558 & 0.827 & 1.439 & 0.653\\
MKT--RF beta & -0.939 & -0.378 & -0.193 & -0.043 & 0.214 & 0.320\\
SMB beta & 0.298 & 0.479 & 0.661 & 0.918 & 1.477 & 0.744\\
HML beta & -0.188 & 0.163 & 0.433 & 0.783 & 1.557 & 0.574\\
RMW beta & -0.268 & -0.064 & 0.094 & 0.267 & 0.604 & 0.222\\
CMA beta & -1.791 & -0.968 & -0.637 & -0.417 & -0.206 & 0.769\\
\addlinespace
\multicolumn{7}{l}{\textbf{Fold 2}}\\*
\midrule
momentum\_5 & -0.387 & -0.159 & -0.042 & 0.055 & 0.226 & 0.146\\
momentum\_21 & -0.902 & -0.568 & -0.369 & -0.213 & -0.094 & 0.419\\
momentum\_63 & -0.694 & -0.345 & -0.167 & -0.049 & 0.074 & 0.244\\
momentum\_126 & -0.212 & 0.044 & 0.209 & 0.438 & 0.721 & 0.299\\
up\_semivar\_5 & -0.568 & -0.305 & -0.149 & -0.064 & 0.045 & 0.210\\
up\_semivar\_21 & -0.811 & -0.465 & -0.253 & -0.140 & 0.005 & 0.326\\
up\_semivar\_63 & -0.477 & -0.188 & -0.056 & 0.044 & 0.197 & 0.160\\
up\_semivar\_126 & -0.370 & -0.174 & -0.074 & 0.006 & 0.159 & 0.139\\
down\_semivar\_5 & -0.308 & -0.109 & 0.005 & 0.151 & 0.474 & 0.176\\
down\_semivar\_21 & -0.532 & -0.080 & 0.077 & 0.186 & 0.496 & 0.232\\
down\_semivar\_63 & -0.978 & -0.552 & -0.379 & -0.263 & -0.133 & 0.444\\
down\_semivar\_126 & -0.681 & -0.426 & -0.307 & -0.203 & 0.016 & 0.331\\
jump\_share\_5 & -0.592 & -0.370 & -0.163 & -0.046 & 0.059 & 0.230\\
jump\_share\_21 & -0.535 & -0.296 & -0.188 & -0.096 & 0.050 & 0.222\\
jump\_share\_63 & -0.155 & 0.008 & 0.101 & 0.204 & 0.383 & 0.155\\
jump\_share\_126 & -0.095 & 0.072 & 0.166 & 0.274 & 0.459 & 0.199\\
log\_illiquidity\_5 & -0.375 & -0.200 & -0.088 & 0.009 & 0.232 & 0.160\\
log\_illiquidity\_21 & -0.271 & -0.097 & 0.007 & 0.119 & 0.332 & 0.140\\
log\_illiquidity\_63 & -0.300 & -0.096 & 0.004 & 0.105 & 0.306 & 0.136\\
log\_illiquidity\_126 & -0.730 & -0.423 & -0.283 & -0.166 & -0.029 & 0.321\\
order\_flow & -0.328 & -0.017 & 0.119 & 0.254 & 0.467 & 0.205\\
MKT--RF beta & -0.151 & 0.007 & 0.098 & 0.207 & 0.390 & 0.154\\
SMB beta & 0.156 & 0.298 & 0.416 & 0.565 & 0.855 & 0.451\\
HML beta & -0.126 & 0.045 & 0.170 & 0.332 & 0.611 & 0.235\\
RMW beta & -0.223 & -0.013 & 0.075 & 0.172 & 0.362 & 0.146\\
CMA beta & -0.938 & -0.542 & -0.328 & -0.183 & -0.035 & 0.393\\
\addlinespace
\multicolumn{7}{l}{\textbf{Fold 3}}\\*
\midrule
momentum\_5 & -0.066 & -0.023 & -0.008 & 0.004 & 0.024 & 0.021\\
momentum\_21 & -0.173 & -0.077 & -0.042 & -0.022 & -0.003 & 0.059\\
momentum\_63 & -0.077 & -0.018 & 0.000 & 0.009 & 0.025 & 0.021\\
momentum\_126 & -0.016 & 0.016 & 0.044 & 0.073 & 0.120 & 0.051\\
up\_semivar\_5 & -0.065 & -0.033 & -0.010 & 0.004 & 0.018 & 0.023\\
up\_semivar\_21 & -0.202 & -0.066 & -0.033 & -0.012 & 0.022 & 0.060\\
up\_semivar\_63 & -0.043 & -0.023 & -0.008 & 0.009 & 0.075 & 0.026\\
up\_semivar\_126 & -0.090 & -0.042 & -0.007 & 0.003 & 0.021 & 0.028\\
down\_semivar\_5 & -0.041 & -0.012 & 0.002 & 0.018 & 0.052 & 0.022\\
down\_semivar\_21 & -0.053 & -0.025 & 0.002 & 0.018 & 0.044 & 0.025\\
down\_semivar\_63 & -0.233 & -0.098 & -0.061 & -0.042 & -0.022 & 0.085\\
down\_semivar\_126 & -0.182 & -0.076 & -0.049 & -0.036 & -0.020 & 0.067\\
jump\_share\_5 & -0.024 & -0.007 & 0.002 & 0.017 & 0.043 & 0.016\\
jump\_share\_21 & -0.061 & -0.032 & -0.019 & -0.006 & 0.071 & 0.033\\
jump\_share\_63 & -0.008 & 0.018 & 0.036 & 0.055 & 0.105 & 0.042\\
jump\_share\_126 & -0.011 & 0.011 & 0.024 & 0.045 & 0.074 & 0.031\\
log\_illiquidity\_5 & -0.092 & -0.013 & 0.004 & 0.022 & 0.055 & 0.029\\
log\_illiquidity\_21 & -0.053 & -0.019 & -0.006 & 0.006 & 0.031 & 0.020\\
log\_illiquidity\_63 & -0.072 & -0.018 & -0.005 & 0.006 & 0.030 & 0.021\\
log\_illiquidity\_126 & -0.192 & -0.068 & -0.036 & -0.021 & -0.001 & 0.060\\
order\_flow & -0.047 & -0.008 & 0.011 & 0.029 & 0.075 & 0.029\\
MKT--RF beta & -0.015 & 0.002 & 0.019 & 0.042 & 0.114 & 0.034\\
SMB beta & -0.014 & 0.008 & 0.023 & 0.053 & 0.282 & 0.067\\
HML beta & -0.018 & 0.005 & 0.025 & 0.049 & 0.129 & 0.041\\
RMW beta & -0.018 & 0.006 & 0.021 & 0.041 & 0.073 & 0.030\\
CMA beta & -0.076 & -0.047 & -0.029 & -0.012 & 0.120 & 0.051\\
\addlinespace
\end{longtable}
\endgroup

\begin{figure}[H]

\centering
 \includegraphics[width=1.0\linewidth]{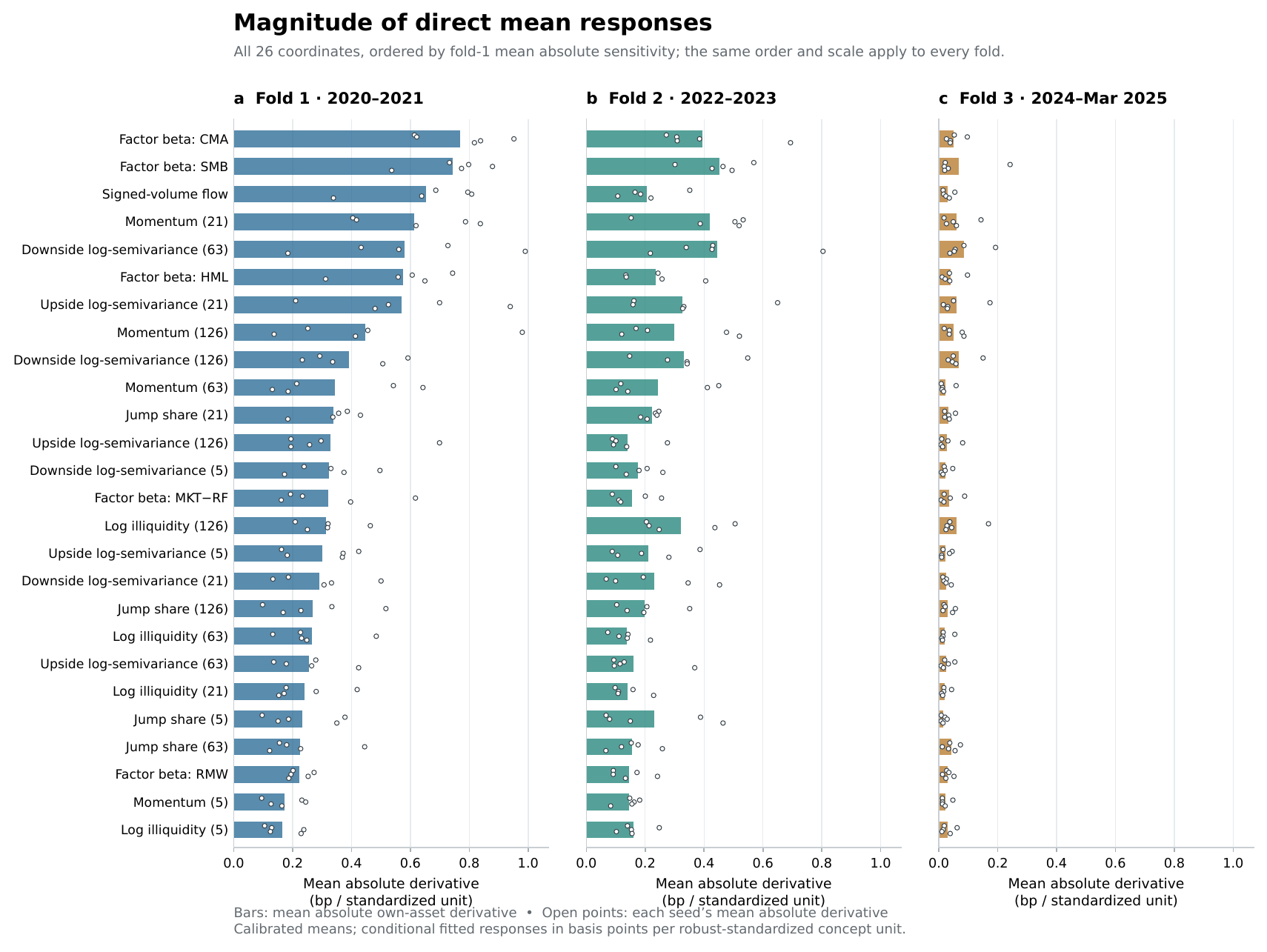}
 \caption{Magnitude of direct mean responses using the same derivative sample. Bars are pooled mean absolute derivatives, and five open points show the corresponding seed-specific means. Coordinates are ordered by fold-1 magnitude and retain that order across periods. Values include each model's validation-fitted positive mean scalar. All panels share the same axis and units.}
 \label{fig:revision-mean-magnitude}

\end{figure}

\section{Positive innovation scaling and interval calibration}
\label{app:interval-calibration}

Mean calibration translates scenarios and therefore does not alter interval width. To calibrate dispersion separately, we freeze all 15 original checkpoints, their state trajectories and their mean-shrinkage coefficients, and transform innovations relative to the registered point forecast:
\begin{equation}
 \widetilde Y=\mu+a(Y-\mu),\qquad a>0.
 \label{eq:revision-innovation-scaling}
\end{equation}
Every point forecast and state prediction remains unchanged. Both asymmetric scale parameters and the corresponding mean-correction term are multiplied by $a$, while correlation and degrees of freedom are preserved. For each designated risk coordinate, holding the decoder graph, other states and current calibration factor fixed,
\begin{equation}
 \frac{\partial\widetilde\sigma^-}{\partial c_j}
 =a\frac{\partial\sigma^-}{\partial c_j}\ge0.
 \label{eq:revision-scale-monotonicity}
\end{equation}
The adjustment therefore preserves the stated direct conditional downside-scale response.

Fixed validation ES selects one positive factor per model by validation energy score. Fixed validation 90\% selects a factor for pooled 90\% validation coverage. Both use 256 validation scenarios and freeze the factor for the full test period. Causal rolling 90\% is a separate sequential protocol: at raw origin $t$, only a forecast origin $u$ satisfying $u+5\le t$ can contribute its realized conformity scores. The window contains the 126 most recent completed origins, initialized from the latest eligible validation origins. For error $e=y-\mu$, the required scale is $e/q_{.95}$ when $e\ge0$ and $e/q_{.05}$ otherwise, using the corresponding centered marginal scenario quantile. Pooling the $5\times32$ scores from each eligible origin, the scale is the higher empirical 90th percentile, clipped to $[.25,4]$. The window, target and bounds are fixed, and the scale is held constant during the current-origin state intervention.

Rolling calibration uses completed test outcomes causally and is separate from static validation calibration, without a finite-sample coverage theorem. Table~\ref{tab:revision-interval-all-methods} reports coverage, width and ES; point forecasts and state trajectories remain unchanged.

\begingroup
\fontsize{9}{10.8}\selectfont
\setlength{\tabcolsep}{2pt}
\setlength{\LTpre}{\smallskipamount}
\setlength{\LTpost}{\smallskipamount}
\setlength{\LTcapwidth}{\linewidth}
\begin{longtable}{@{}llrrr@{}}
\caption{Positive innovation-scale adjustments: five-seed mean (sample SD in last-decimal units). Coverage is percent, width is percentage points of return, ES is multiplied by $10^2$. Fixed methods use validation only; rolling uses completed past outcomes. All preserve the registered point forecast and state trajectory. The Original reference, including seed SD, is the TREFIN Post/Both entry in Table~\ref{tab:compact-matched-three-folds}; its three unchanged rows are not duplicated here.}\label{tab:compact-interval_calibration}\label{tab:revision-interval-all-methods}\\
\toprule
\multicolumn{5}{l}{\textbf{Three folds and three adjustments}}\\
Fold & Method & Coverage & Width & ES \\
\midrule
\endfirsthead
\multicolumn{5}{l}{\tablename~\thetable{} (continued)}\\
\toprule
\multicolumn{5}{l}{\textbf{Three folds and three adjustments}}\\
Fold & Method & Coverage & Width & ES \\
\midrule
\endhead
\midrule
\multicolumn{5}{r}{Continued on next page}\\
\endfoot
\bottomrule
\endlastfoot
1 & Fixed validation ES & $82.586(409)$ & $5.6840(663)$ & $8.9238(177)$ \\
1 & Fixed validation 90\% & $84.440(227)$ & $6.0331(518)$ & $8.8940(141)$ \\
1 & Causal rolling 90\% & $88.652(71)$ & $7.4184(843)$ & $8.9608(289)$ \\
2 & Fixed validation ES & $91.148(907)$ & $6.7569(2442)$ & $7.6510(153)$ \\
2 & Fixed validation 90\% & $92.988(384)$ & $7.3419(1525)$ & $7.6976(206)$ \\
2 & Causal rolling 90\% & $90.422(20)$ & $6.6024(638)$ & $7.6495(85)$ \\
3 & Fixed validation ES & $87.753(286)$ & $5.1074(509)$ & $7.0006(44)$ \\
3 & Fixed validation 90\% & $89.007(280)$ & $5.3647(519)$ & $6.9960(39)$ \\
3 & Causal rolling 90\% & $89.125(117)$ & $5.4173(337)$ & $7.0009(42)$ \\
\end{longtable}
\endgroup

\section{Resolved configurations and experiment correspondence}
\label{app:resolved-comparisons}

Table~\ref{tab:revision-resolved-trefin} and Appendix~\ref{app:experimental-protocol} specify the principal configuration, effective training-selected graph penalty and prepared-data identity. The original pilot's uncalibrated protocol and parameter-independent graph loss are detailed in Appendix~\ref{app:structural-pilot}; its exact settings and epochs appear below. Source revisions, input channels, objectives and selection budgets distinguish the baseline families in Appendices~\ref{app:matched-protocols} and \ref{app:native-calibration}. The following table records every selected learning rate, epoch, optimizer-update count and mean scalar.

\begingroup
\fontsize{9}{10.8}\selectfont
\setlength{\tabcolsep}{2pt}
\setlength{\LTpre}{\smallskipamount}
\setlength{\LTpost}{\smallskipamount}
\setlength{\LTcapwidth}{\linewidth}
\begin{longtable}{@{}llrrrrr@{}}
\caption{Complete selected-candidate records for all 60 backbone runs. Panel A gives the selected learning rate; every Panel B cell gives best checkpoint epoch / completed epochs / optimizer updates. Columns identify training seeds. Each candidate uses the declared fixed architecture, and both learning-rate candidates are selected on validation ES. Panel C reports all validation-selected positive mean scalars; Panel D retains the distinct original seed-1 pilot. Models and scenario innovations are fixed during scalar selection. Pilot rows are uncalibrated; its NoGraph graph loss has fixed weight .08, whereas the new structural studies set that constant term to zero. Grouped rows share all five seed values; the four backbones are TEDM, Timer-XL, TimeXer and TimeMixer++.}\label{tab:compact-selected-calibration-pilot}\label{tab:compact-selected_run_budgets}\label{tab:revision-matched-fold1-selection}\label{tab:revision-matched-fold2-selection}\label{tab:revision-matched-fold3-selection}\label{tab:compact-calibration_and_pilot}\label{tab:revision-matched-fold1-rho}\label{tab:revision-matched-fold2-rho}\label{tab:revision-matched-fold3-rho}\label{tab:revision-resolved-pilot}\\
\toprule
\endfirsthead
\multicolumn{7}{l}{\tablename~\thetable{} (continued)}\\
\toprule
Fold & Method & Seed 1 & Seed 7 & Seed 19 & Seed 37 & Seed 73 \\
\midrule
\endhead
\midrule
\multicolumn{7}{r}{Continued on next page}\\
\endfoot
\bottomrule
\endlastfoot
\multicolumn{7}{l}{\textbf{A. Selected learning rates}}\\*
Fold & Method & Seed 1 & Seed 7 & Seed 19 & Seed 37 & Seed 73 \\*
\midrule
1--3 & TEDM & 0.0010 & 0.0010 & 0.0010 & 0.0010 & 0.0010 \\
1 & Timer-XL & 0.0003 & 0.0003 & 0.0003 & 0.0003 & 0.0003 \\
1 & TimeXer & 0.0010 & 0.0003 & 0.0003 & 0.0003 & 0.0003 \\
1 & TimeMixer++ & 0.0010 & 0.0010 & 0.0010 & 0.0010 & 0.0010 \\
2 & Timer-XL & 0.0010 & 0.0010 & 0.0003 & 0.0003 & 0.0010 \\
2 & TimeXer & 0.0003 & 0.0003 & 0.0003 & 0.0003 & 0.0010 \\
2 & TimeMixer++ & 0.0010 & 0.0010 & 0.0003 & 0.0010 & 0.0010 \\
3 & Timer-XL & 0.0010 & 0.0010 & 0.0010 & 0.0010 & 0.0003 \\
3 & TimeXer & 0.0010 & 0.0003 & 0.0010 & 0.0010 & 0.0010 \\
3 & TimeMixer++ & 0.0010 & 0.0010 & 0.0003 & 0.0003 & 0.0010 \\
\midrule
\multicolumn{7}{l}{\textbf{B. Best checkpoint / completed epochs / optimizer updates}}\\*
Fold & Method & Seed 1 & Seed 7 & Seed 19 & Seed 37 & Seed 73 \\*
\midrule
1 & TEDM & 100/100/3400 & 100/100/3400 & 99/100/3400 & 99/100/3400 & 98/100/3400 \\
1 & Timer-XL & 2/17/578 & 5/20/680 & 2/17/578 & 4/19/646 & 1/16/544 \\
1 & TimeXer & 1/16/544 & 1/16/544 & 2/17/578 & 4/19/646 & 1/16/544 \\
1 & TimeMixer++ & 3/18/612 & 3/18/612 & 2/17/578 & 3/18/612 & 2/17/578 \\
2 & TEDM & 100/100/4200 & 97/100/4200 & 99/100/4200 & 100/100/4200 & 99/100/4200 \\
2 & Timer-XL & 2/17/714 & 4/19/798 & 2/17/714 & 2/17/714 & 3/18/756 \\
2 & TimeXer & 3/18/756 & 2/17/714 & 2/17/714 & 1/16/672 & 3/18/756 \\
2 & TimeMixer++ & 2/17/714 & 5/20/840 & 10/25/1050 & 3/18/756 & 2/17/714 \\
3 & TEDM & 100/100/5000 & 99/100/5000 & 99/100/5000 & 99/100/5000 & 99/100/5000 \\
3 & Timer-XL & 3/18/900 & 11/26/1300 & 6/21/1050 & 2/17/850 & 3/18/900 \\
3 & TimeXer & 1/16/800 & 2/17/850 & 6/21/1050 & 4/19/950 & 6/21/1050 \\
3 & TimeMixer++ & 1/16/800 & 2/17/850 & 7/22/1100 & 4/19/950 & 1/16/800 \\
\midrule
\multicolumn{7}{l}{\textbf{C. Mean scalars in all folds}}\\*
Fold & Method & Seed 1 & Seed 7 & Seed 19 & Seed 37 & Seed 73 \\*
\midrule
1 & All four backbones & 0.050000 & 0.050000 & 0.050000 & 0.050000 & 0.050000 \\
1 & TREFIN & 0.310089 & 0.449700 & 0.540934 & 0.717940 & 0.370919 \\
2--3 & TEDM & 0.050000 & 0.050000 & 0.050000 & 0.050000 & 0.050000 \\
2 & Timer-XL & 0.052271 & 0.138327 & 0.103568 & 0.130499 & 0.050000 \\
2 & TimeXer & 0.123992 & 0.078396 & 0.085684 & 0.050000 & 0.050000 \\
2 & TimeMixer++ & 0.096214 & 0.206764 & 0.105130 & 0.065969 & 0.050000 \\
2 & TREFIN & 0.413387 & 0.484664 & 0.403966 & 0.360697 & 0.489754 \\
3 & Timer-XL & 0.207700 & 0.176445 & 0.134856 & 0.146509 & 0.111915 \\
3 & TimeXer & 0.050000 & 0.106258 & 0.058615 & 0.065661 & 0.050000 \\
3 & TimeMixer++ & 0.058905 & 0.050000 & 0.060086 & 0.050000 & 0.050000 \\
3 & TREFIN & 0.050000 & 0.160070 & 0.050000 & 0.050000 & 0.050000 \\
\midrule
\multicolumn{7}{l}{\textbf{D. Original fold-1 pilot}}\\*
Variant & Epochs & Best epoch & Val. ES & MSE $10^4$ & ES $10^2$ & \\*
\midrule
Full & 11 & 5 & .06359918 & 6.9169 & 9.0526 & \\*
NoGraph & 10 & 4 & .06402534 & 6.8495 & 9.0557 & \\
\end{longtable}
\endgroup

\end{document}